%% file: main.tex
\pdfoutput=1
\documentclass[10pt,twocolumn,letterpaper]{article}

\usepackage[pagenumbers]{cvpr} %

\input{preamble}

\definecolor{cvprblue}{rgb}{0.21,0.49,0.74}
\usepackage[pagebackref,breaklinks,colorlinks,allcolors=cvprblue]{hyperref}

\def\confName{CVPR}
\def\confYear{2027}

\title{Fiber-wise Wasserstein Gradient Flow Distillation for \\ One-step Generation with Concept Unlearning}

\author{Junseok Ko \qquad Jong-Seok Lee$^{\dagger}$\\
        Yonsei University\\
        {\tt\small \{junseok, jong-seok.lee\}@yonsei.ac.kr}}

\begin{document}

\renewcommand{\thefootnote}{\fnsymbol{footnote}}

\twocolumn[{%
\renewcommand\twocolumn[1][]{#1}%
\maketitle

}]

\footnotetext[2]{Corresponding author.}

\input{sec/0_abstract}    
\input{sec/1_intro}
\input{sec/2_preliminary}

\input{sec/3_method}

\input{sec/4_experiments}

\input{sec/5_conclusion}

{
    \small
    \bibliographystyle{ieeenat_fullname}
    \bibliography{main}
}

\clearpage
\appendix
\renewcommand{\thesection}{\arabic{section}}
\setcounter{section}{5}
\input{sec/appendix_contents}

\input{sec/A_rework}
\input{sec/B_implementation}
\input{sec/C_additional_results}
\input{sec/D_limitations}

\clearpage
\input{fig/qualitative/cifar10/qualitative_cifar}
\clearpage

\input{tab/imagenet/heun_retain_qualitative}

\input{fig/qualitative/imagenet/imagenet}
\input{tab/imagenet/additional_qualitative}
\input{tab/imagenet/multi_retain_qualitative}
\input{tab/imagenet/multi_forget_reference_qualitative}
\clearpage

\end{document}

%% file: preamble.tex
\usepackage{amsmath}
\usepackage{amssymb}
\usepackage{algorithm}
\usepackage{afterpage}
\usepackage{algpseudocode}
\usepackage{graphicx}
\usepackage{subcaption}
\usepackage{xcolor}
\usepackage{booktabs}
\usepackage[table]{xcolor}

%% file: sec/0_abstract.tex
\begin{abstract}
Recent advances in diffusion and flow-based generative models have drawn increasing attention to two important research directions: distillation for one-step generation and concept unlearning.
While these challenges have traditionally been addressed independently, growing interest in tackling them simultaneously has motivated recent studies.
In this work, we propose \textbf{DaF-Flow}, a unified framework for simultaneous distillation for one-step generation and concept unlearning via fibered Wasserstein gradient flows.
Specifically, we formulate the alignment of class-conditional distributions generated by a one-step student with those of a pretrained multi-step teacher as a fibered Wasserstein gradient flow, enabling independent distributional transport for each class.
By progressively transporting student-generated distributions toward their corresponding teacher distributions, our method distills the multi-step teacher into a one-step student.
Meanwhile, concept unlearning is achieved by redirecting the distributions of target classes toward the teacher distributions of designated reference classes within the same framework.
This unified formulation enables simultaneous distillation and unlearning without requiring an additional trainable score or velocity estimation network.
We demonstrate the effectiveness of our method through experiments on 2D synthetic datasets, CIFAR-10, and ImageNet-256.
Code will be publicly available upon acceptance.
\end{abstract}

%% file: sec/1_intro.tex
\vspace{-1.0em}
\section{Introduction}
\label{sec:introduction}

\input{fig/synthetic/2d_main}

Recent advances in diffusion and flow-based generative models~\cite{flux2024,liu2022flow,lipman2023flowmatchinggenerativemodeling,ho2020denoising,song2019generative} have enabled the synthesis of high-quality images. 
Despite their remarkable success, two important challenges remain in image generation. 
First, conventional diffusion and flow-based models rely on iterative sampling processes that require multiple neural network evaluations, resulting in substantial inference costs. 
Second, as large-scale text-to-image models are trained on extensive datasets collected from the Internet, they may learn undesirable concepts that can be reproduced during generation~\cite{park2025sc,schneider2025investigating}. 
To address these challenges, considerable research efforts have focused on accelerating image generation and suppressing unwanted concepts.

To address the first challenge, recent studies have explored one-step generation through either training from scratch or distilling pretrained multi-step generators. 
Training-based approaches include trajectory-based methods, such as MeanFlow~\cite{geng2026mean}, Consistency Models~\cite{song2023consistency,luo2023latent}, and Shortcut Models~\cite{frans2025one}, as well as distribution-evolving methods, such as Drifting Models~\cite{deng2026drifting} and W-Flow~\cite{han2026one}. 
Meanwhile, distillation-based approaches, including Distribution Matching Distillation (DMD)~\cite{yin2024one} and its variants~\cite{yin2024improved,kim2026sdmdsinkhorndistributionmatching}, learn one-step generators by aligning student and teacher distributions.
To address the second challenge, concept erasure methods have been developed using parameter fine-tuning~\cite{kumari2023ablating,gandikota2023erasing}, lightweight adapters~\cite{lu2024mace,lyu2024one}, and inference-time guidance~\cite{schramowski2023safe,choi2026concept}. 
Recent studies have further extended concept erasure to multi-concept~\cite{lu2024mace,sun2026orthogonal,li2026speed} and compositional settings~\cite{ko2026mosaic}, as well as one-step and few-step generative models~\cite{choi2026unlearning}.
A more detailed discussion of related works is provided in App.~\ref{asec:rework}.

Although substantial progress has been made in accelerating image generation and removing unwanted concepts independently, jointly addressing both challenges remains relatively underexplored. 
Recent studies including Score Forgetting Distillation (SFD)~\cite{chen2025score} and Inverse Distillation Unlearning (IDU)~\cite{leonov2026data} have begun to investigate simultaneous distillation and unlearning, aiming to obtain efficient one-step generators that suppress unwanted concepts while preserving desirable generative capabilities.
However, both methods require an additional auxiliary model to estimate the score or velocity field of the student-related distribution, involving alternating optimization of the student generator and the auxiliary model. 
Moreover, in our experiments, SFD~\cite{chen2025score} exhibits degraded generation quality, while IDU~\cite{leonov2026data} struggles to effectively erase target concepts, particularly in multi-concept settings (Fig.~\ref{fig:2d_main}). 
These limitations highlight the challenge of jointly preserving desirable distributions and suppressing unwanted concepts during distillation.

To address these limitations, we propose \textbf{DaF-Flow} (\textbf{D}istillation \textbf{a}nd \textbf{F}orget via fibered Wasserstein Gradient \textbf{Flow}), a unified framework for simultaneous one-step distillation and concept unlearning based on fibered Sinkhorn gradient flows.
Our key idea is to formulate both objectives as conditional distribution matching with different target assignments. 
Specifically, the student is trained to reproduce the original teacher distributions for retained concepts, while redirecting unlearned concepts toward designated reference distributions without changing their conditioning variables. 
This motivates a fibered Wasserstein formulation~\cite{peszek2023heterogeneous}, which preserves the condition marginal while allowing each conditional distribution to evolve toward its assigned target. 
Based on this formulation, we define a unified fibered Sinkhorn energy and estimate the corresponding transport directions in a pretrained vision-feature space. 
These directions progressively guide the training of a one-step student generator. 
Unlike existing approaches~\cite{chen2025score,leonov2026data}, DaF-Flow does not require an additional trainable score or velocity estimation network.

We evaluate DaF-Flow on 2D synthetic datasets, CIFAR-10, and ImageNet-256, comparing it against existing approaches for simultaneous distillation and unlearning. 
We consider both single-concept and multi-concept unlearning scenarios to assess its ability to redirect unlearned concepts toward designated reference distributions while preserving the generation quality of retained concepts. 
Our results show that DaF-Flow effectively erases unwanted concepts while preserving generation quality in both single-concept and multi-concept unlearning scenarios, demonstrating its effectiveness beyond synthetic datasets on real-world image datasets.

Our main contributions are summarized as follows:
\begin{itemize}
    \item We formulate simultaneous one-step distillation and concept unlearning as a conditional distribution matching problem under fibered Wasserstein geometry, unifying retention and unlearning through teacher-derived, fiber-specific target distributions.

    \item We propose \textbf{DaF-Flow}, which leverages fibered Sinkhorn gradient flows to train a one-step student generator without requiring an additional trainable score or velocity estimation network.

    \item We evaluate DaF-Flow on 2D synthetic datasets, CIFAR-10, and ImageNet-256, demonstrating its effectiveness in redirecting unlearned concepts toward designated reference distributions while preserving the generative capabilities of retained concepts.
\end{itemize}

%% file: fig/synthetic/2d_main.tex
\begin{figure}[t]
    \centering
    \setlength{\tabcolsep}{1pt}
    \scriptsize

    \begin{tabular}{@{}c@{\hspace{2pt}}c@{\hspace{2pt}}ccc@{}}
        \textbf{Teacher} & &
        \textbf{SFD} &
        \textbf{IDU} &
        \textbf{DaF-Flow} \\[1mm]

        \includegraphics[width=0.225\columnwidth]
        {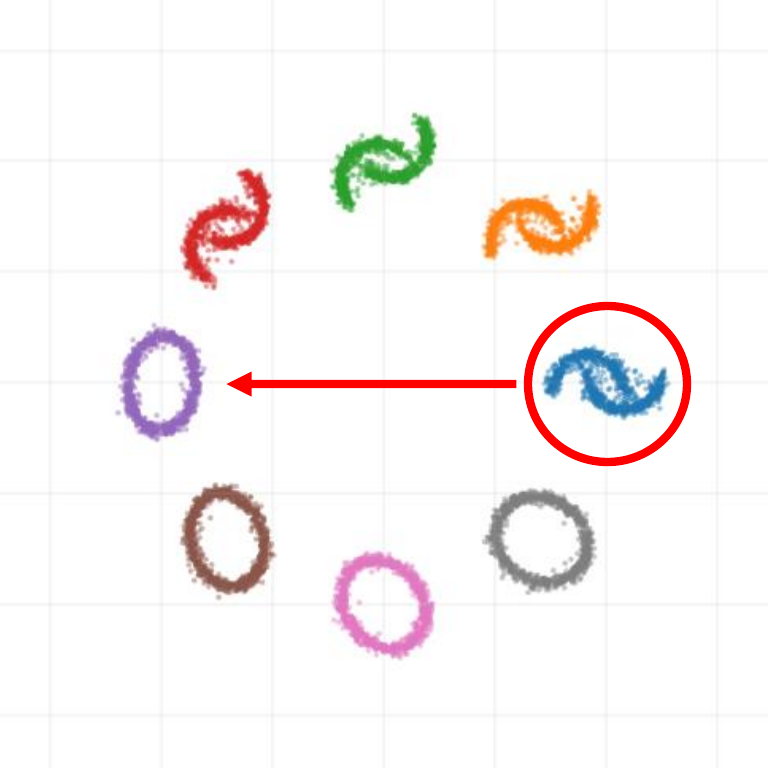} &
        \rule{0.4pt}{2cm} &
        \includegraphics[width=0.225\columnwidth]
        {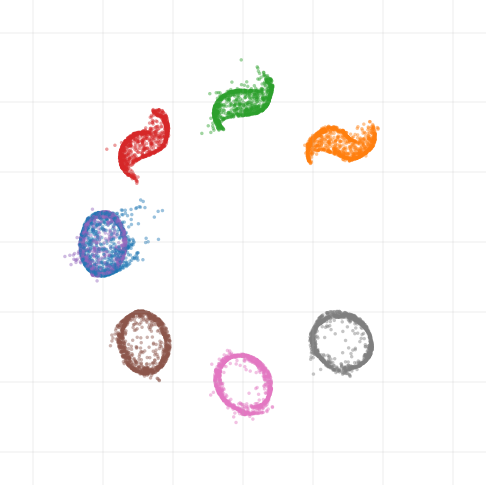} &
        \includegraphics[width=0.225\columnwidth]
        {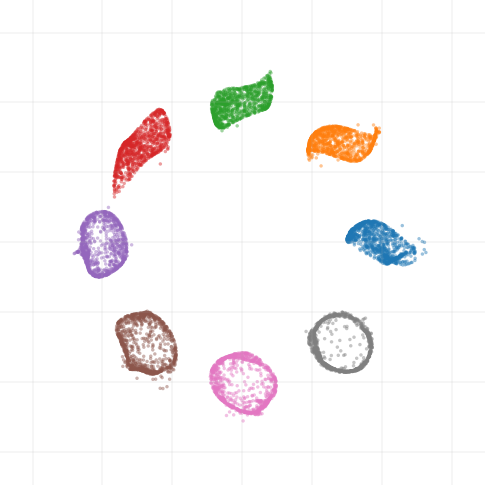} &
        \includegraphics[width=0.225\columnwidth]
        {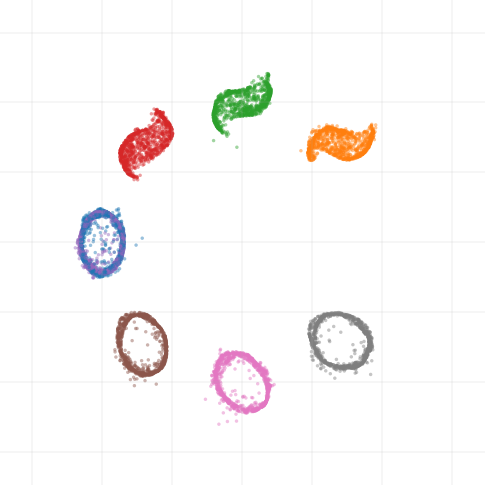} \\[2mm]

        \includegraphics[width=0.225\columnwidth]
        {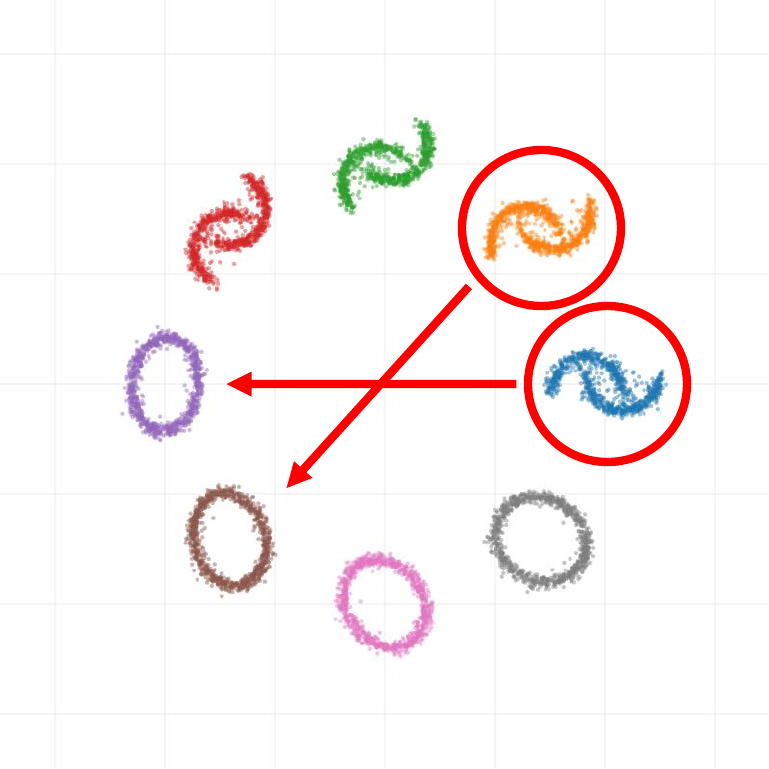} &
        \rule{0.4pt}{2cm} &
        \includegraphics[width=0.225\columnwidth]
        {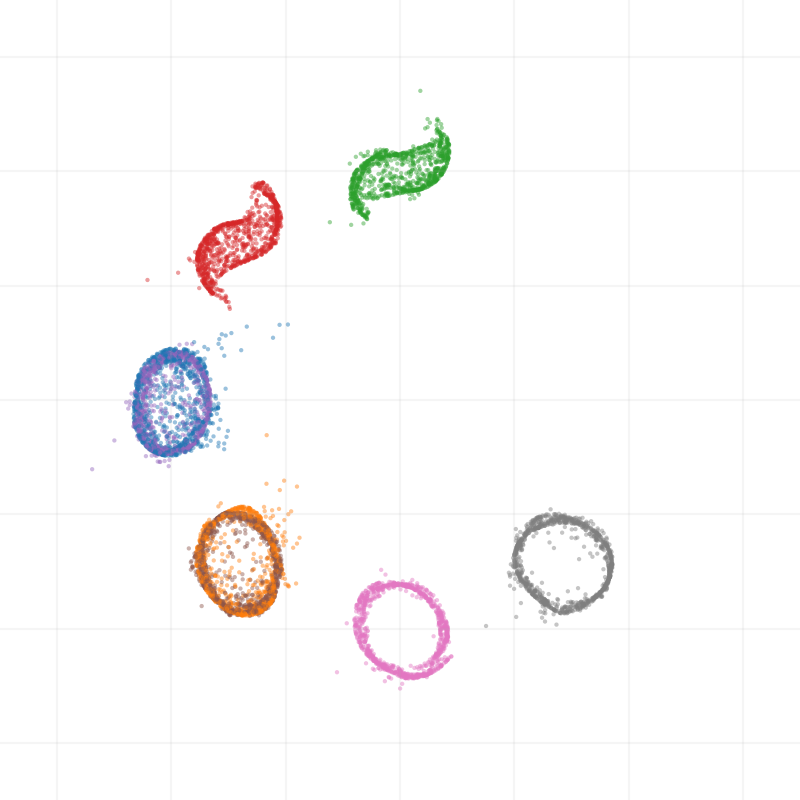} &
        \includegraphics[width=0.225\columnwidth]
        {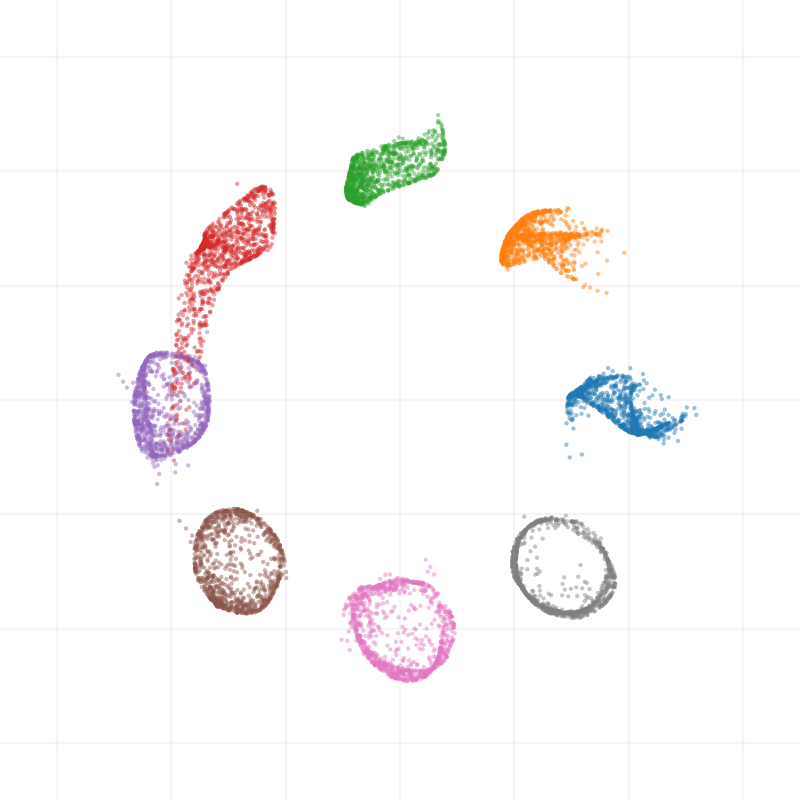} &
        \includegraphics[width=0.225\columnwidth]
        {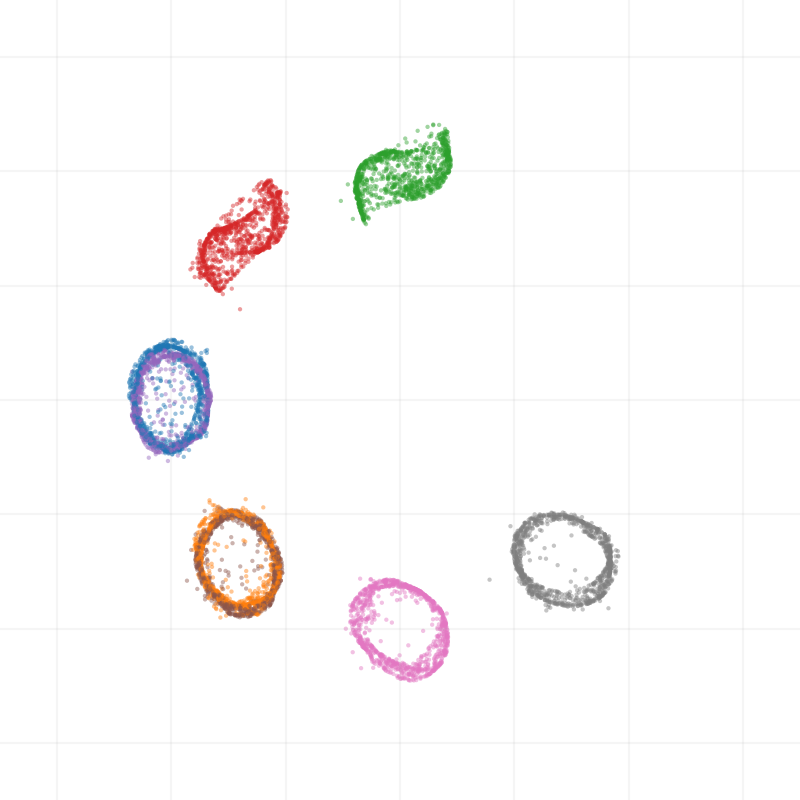}
    \end{tabular}

    \vspace{-5pt}

    \caption{
        \textbf{Qualitative comparison of simultaneous distillation and erasing on 2D synthetic datasets.}
        Each method distills the same pretrained multi-step teacher into a one-step student generator while simultaneously unlearning designated target classes.
        The first and second rows show the results of single-class and two-class unlearning, respectively.
        Unlike SFD~\cite{chen2025score} and IDU~\cite{leonov2026data}, DaF-Flow effectively redirects the unlearned-class distributions toward their designated reference distributions while faithfully preserving the retained-class distributions.
    }
    \label{fig:2d_main}

    \vspace{-2.0em}
\end{figure}

%% file: sec/2_preliminary.tex
\section{Preliminaries}
\label{sec:preliminary}

\subsection{Wasserstein Gradient Flow for One-Step Generative Modeling}
\label{sec:wgf}

Recent approaches such as Drifting Models~\cite{deng2026drifting} and W-Flow~\cite{han2026one} train one-step generators by progressively evolving their output distributions through local transport updates.

Let $p_{\mathrm{src}}$ and $p$ denote the source and target distributions, respectively. Starting from an initial map $f^{(0)}$, these approaches consider intermediate distributions
\begin{equation}
    q^{(k)} = f^{(k)}_{\#} p_{\mathrm{src}},
\end{equation}
which evolve according to
\begin{equation}
    q^{(k+1)}
    =
    g^{(k)}_{\#} q^{(k)},
    \qquad
    f^{(k+1)}
    =
    g^{(k)} \circ f^{(k)},
\end{equation}
where the local transport map is defined as
\begin{equation}
    g^{(k)}(\mathbf{x})
    :=
    \mathbf{x} + \eta \mathbf{V}^{(k)}(\mathbf{x}),
    \label{eq:local_transport}
\end{equation}
with step size $\eta>0$ and velocity field $\mathbf{V}^{(k)}$.

To avoid explicitly composing these transport maps, a neural generator $f_\theta$ is trained to approximate the updated map through
\begin{equation}
    \mathcal{L}^{(k)}(\theta)
    =
    \mathbb{E}_{\mathbf{z}\sim p_{\mathrm{src}}}
    \left[
        \left\|
        f_\theta(\mathbf{z})
        -
        g^{(k)}
        \big(
            \mathrm{sg}(f_{\theta^{(k)}}(\mathbf{z}))
        \big)
        \right\|_2^2
    \right],
    \label{eq:wflow_regression}
\end{equation}
where $\mathrm{sg}(\cdot)$ denotes the stop-gradient operator. This allows a single generator to progressively follow the distributional dynamics while maintaining one-step inference.

\vspace{-0.5em}
\paragraph{Wasserstein gradient flow.}
W-Flow~\cite{han2026one} specifies these distributional dynamics using Wasserstein gradient flows (WGF)~\cite{ambrosio2005gradient}.
Given an energy functional
$\mathcal{E}:\mathcal{P}_2(\mathbb{R}^d)\rightarrow\mathbb{R}$,
its WGF is characterized by the continuity equation
\begin{equation}
    \partial_t q_t
    +
    \nabla_{\mathbf{x}}\cdot(q_t \mathbf{V}_t)
    =
    0,
    \qquad
    \mathbf{V}_t(\mathbf{x})
    =
    -
    \nabla_{\mathbf{x}}
    \frac{\delta \mathcal{E}}{\delta q}(q_t)(\mathbf{x}),
    \label{eq:wgf_velocity}
\end{equation}
where $\delta\mathcal{E}/\delta q$ denotes the first variation of $\mathcal{E}$.
Thus, $q_t$ follows the steepest descent of $\mathcal{E}$ under the $2$-Wasserstein geometry.
Discretizing this flow with an explicit Euler step yields the local transport update in Eq.~\eqref{eq:local_transport}.

\vspace{-0.5em}
\paragraph{Sinkhorn divergence as an energy functional.}
Following W-Flow~\cite{han2026one}, the Sinkhorn divergence can be used as the energy functional.
For $q,p\in\mathcal{P}_2(\mathbb{R}^d)$, entropic optimal transport (EOT) is defined as
\begin{equation}
\begin{aligned}
    \operatorname{OT}_{\varepsilon}(q,p)
    := \inf_{\pi\in\Pi(q,p)}
    \Bigg\{
    &\int \frac{1}{2}\|\mathbf{x}-\mathbf{y}\|_2^2
    \,d\pi(\mathbf{x},\mathbf{y}) \\
    &+ \varepsilon
    D_{\mathrm{KL}}
    \left(\pi\,\|\,q\otimes p\right)
    \Bigg\},
\end{aligned}
\label{eq:eot}
\end{equation}
where $\Pi(q,p)$ denotes the set of couplings and $\varepsilon>0$ is the regularization strength.
The debiased Sinkhorn divergence is
\begin{equation}
    S_{\varepsilon}(q,p)
    =
    \operatorname{OT}_{\varepsilon}(q,p)
    -
    \frac{1}{2}\operatorname{OT}_{\varepsilon}(q,q)
    -
    \frac{1}{2}\operatorname{OT}_{\varepsilon}(p,p).
    \label{eq:sinkhorn_div}
\end{equation}

Let $\pi^\varepsilon_{q,p}$ and $\pi^\varepsilon_{q,q}$ denote the corresponding optimal EOT couplings.
Their barycentric projections are defined as
\begin{equation}
\begin{aligned}
    T^\varepsilon_{q,p}(\mathbf{x})
    &:=
    \int \mathbf{y}\,
    \pi^\varepsilon_{q,p}(d\mathbf{y}\mid\mathbf{x}),\\
    T^\varepsilon_{q,q}(\mathbf{x})
    &:=
    \int \mathbf{x}'\,
    \pi^\varepsilon_{q,q}(d\mathbf{x}'\mid\mathbf{x}),
\end{aligned}
\label{eq:barycentric}
\end{equation}
where the conditional couplings are obtained by disintegrating the optimal transport plans with respect to $q$.
The resulting Sinkhorn-WGF velocity~\cite{genevay2018learning} is
\begin{equation}
    \mathbf{V}^\varepsilon_{q,p}(\mathbf{x})
    =
    -
    \nabla_{\mathbf{x}}
    \frac{\delta S_{\varepsilon}(\cdot,p)}
         {\delta q}(\mathbf{x})
    =
    T^\varepsilon_{q,p}(\mathbf{x})
    -
    T^\varepsilon_{q,q}(\mathbf{x}).
    \label{eq:sinkhorn_velocity}
\end{equation}
The first term attracts samples toward the target distribution, while the second provides a debiasing correction.
In practice, these projections are estimated from mini-batches using the Sinkhorn--Knopp algorithm~\cite{sinkhorn1967concerning}.

\input{fig/daf-flow/daf-flow}

\subsection{Fibered Optimal Transport}
\label{sec:fiberedOT}

Fibered optimal transport~\cite{peszek2023heterogeneous} extends classical optimal transport to joint measures on a product space $(\mathbf{x},\omega)\in\mathbb{R}^{d_x}\times\mathbb{R}^{d_\omega}$, where $\mathbf{x}$ is transported while the heterogeneous variable $\omega$ remains fixed.

Let $\mu$ be a joint probability measure with marginal $\nu$ over $\omega$. By disintegration, it can be expressed as
\begin{equation}
    \mu(d\mathbf{x},d\omega)
    =
    \mu^\omega(d\mathbf{x})\,\nu(d\omega),
    \label{eq:disintegration}
\end{equation}
where $\mu^\omega$ denotes the conditional distribution of $\mathbf{x}$ given $\omega$.

For two joint measures $\mu_1$ and $\mu_2$ sharing the same marginal $\nu$, the fibered quadratic Wasserstein distance is defined as
\begin{equation}
    W_{2,\nu}^2(\mu_1,\mu_2)
    :=
    \int
    W_2^2
    \left(
        \mu_1^\omega,
        \mu_2^\omega
    \right)
    d\nu(\omega).
    \label{eq:fibered_w2}
\end{equation}
Unlike standard Wasserstein transport on the joint space, fibered transport couples samples only within the same fiber $\omega$, thereby preserving the marginal $\nu$.

The corresponding fibered WGF of an energy functional $\mathcal{E}$ is characterized by
\begin{equation}
    \partial_t\mu_t
    +
    \nabla_{\mathbf{x}}\cdot
    \left(
        \mathbf{V}_t\mu_t
    \right)
    =
    0,
    \qquad
    -\mathbf{V}_t
    \in
    \partial_{W_{2,\nu}}
    \mathcal{E}[\mu_t],
    \label{eq:fibered_wgf}
\end{equation}
where the velocity field acts only along the $\mathbf{x}$-direction, keeping $\omega$ fixed throughout the evolution.

This condition-preserving structure provides a natural foundation for conditional distribution matching, allowing each conditional distribution to evolve toward its assigned target while keeping the conditioning variable fixed.

%% file: fig/daf-flow/daf-flow.tex
\begin{figure*}[t]
    \centering

    \includegraphics[
        width=0.8\textwidth
    ]{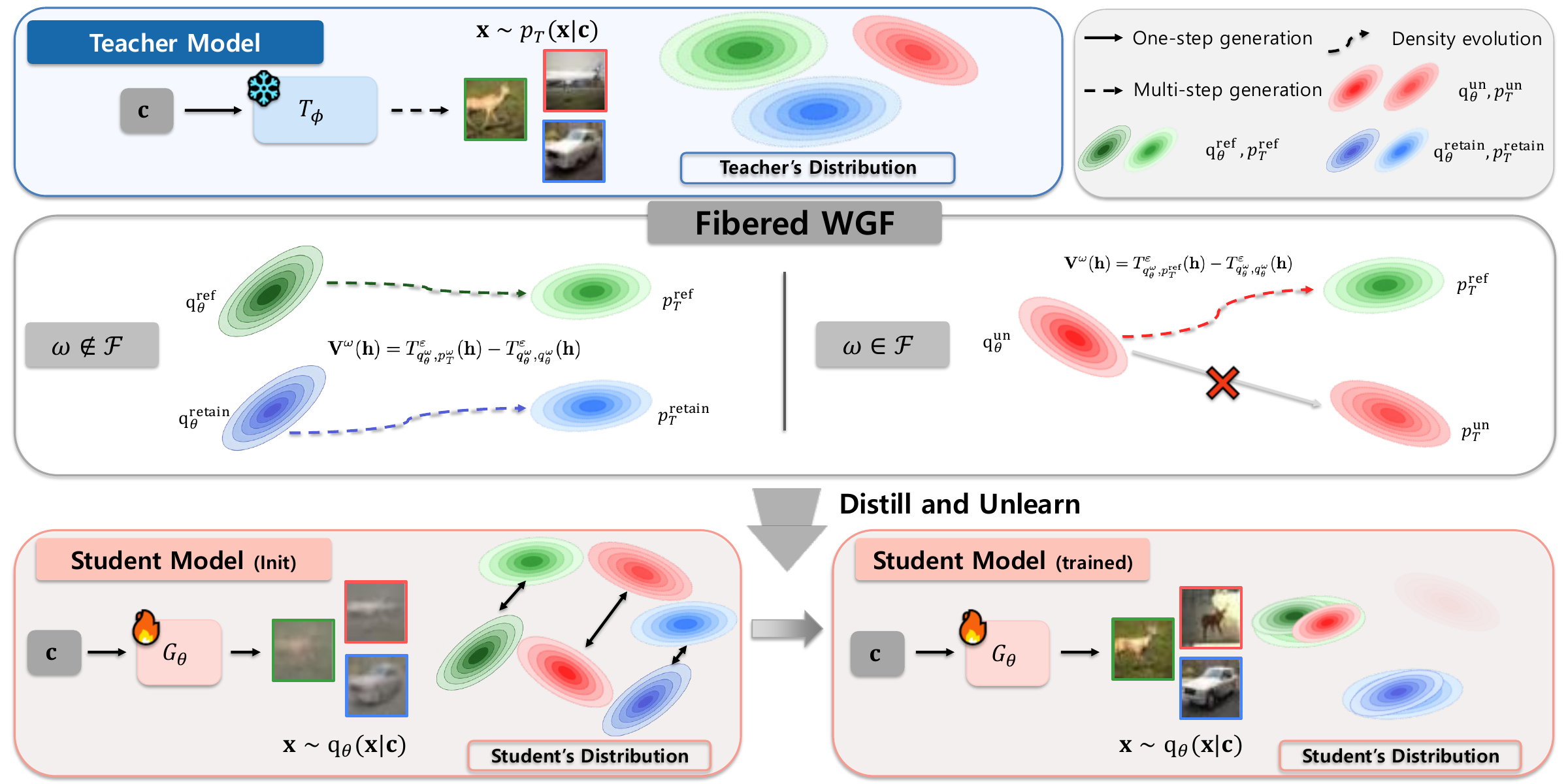}

    \caption{
        \textbf{Overview of DaF-Flow.}
        For each class, we define a target distribution based on the teacher distribution.
        For classes to be retained ($\omega \notin \mathcal{F}$), the target distribution is set to the corresponding teacher distribution ($p_T^{\text{retain}}$).
        For classes to be unlearned ($\omega \in \mathcal{F}$), the target distribution is instead set to the teacher distribution of the designated reference class ($p_T^{\text{ref}}$).
        Based on these class-wise targets, we compute Fibered WGF for each class.
        The resulting transport directions are used to train the one-step student generator so that its generated distributions ($q_\theta^{\text{retain}}$, $q_\theta^{\text{ref}}$ and $q_\theta^{\text{un}}$) move toward the corresponding target distributions ($p_T^{\text{retain}}$, $p_T^{\text{ref}}$ and $p_T^{\text{ref}}$).
    }
    \label{fig:method_overview}
    \vspace{-1.0em}
\end{figure*}

%% file: sec/3_method.tex
\section{Method}
\label{sec:method}

\stepcounter{figure}

Building on the preliminaries in Sec.~\ref{sec:fiberedOT}, we formulate simultaneous one-step distillation and concept unlearning as a conditional distribution matching problem under fibered Wasserstein geometry.
We then propose \textbf{DaF-Flow}, which leverages fibered Sinkhorn gradient flows to train a one-step student generator.

\subsection{Fibered Formulation of Distillation and Unlearning}
\label{sec:formulation}

Let $\Omega=\{1,\ldots,C\}$ denote the set of class conditions, and let $p_T^c:=p_T(\mathbf{x}\mid c)$ denote the conditional image distribution induced by a pretrained multi-step teacher.
We consider a one-step student generator $G_\theta$ that maps a latent variable $\mathbf{z}\sim p_z=\mathcal{N}(\mathbf{0},\mathbf{I})$ and a class condition $c\in\Omega$ to an image
\begin{equation}
    \mathbf{x}=G_\theta(\mathbf{z},c),
\end{equation}
inducing a conditional distribution $q_\theta^c$.

In conventional distillation, the student aims to reproduce the teacher distribution for each condition, i.e., $q_\theta^c\rightarrow p_T^c$. Concept unlearning, however, requires the student to suppress designated concepts while preserving the remaining distributions. We formulate these two objectives as conditional distribution matching with different target assignments.

Let $\mathcal{F}\subset\Omega$ denote the set of concepts to be unlearned, and let $r(c)\in\Omega$ denote the reference concept assigned to each $c\in\mathcal{F}$. We define the target distribution for each condition as
\begin{equation}
    \rho^c
    :=
    \begin{cases}
        p_T^{r(c)}, & c\in\mathcal{F},\\[4pt]
        p_T^c, & c\notin\mathcal{F}.
    \end{cases}
    \label{eq:target_family}
\end{equation}
Thus, retained concepts are matched to their original teacher distributions, whereas unlearned concepts are redirected toward their designated reference distributions.

Importantly, this redirection modifies the target image distribution without changing the conditioning variable itself. This motivates a fibered optimal transport formulation, where each condition specifies a fiber and transport is restricted to the image space.

Following Sec.~\ref{sec:fiberedOT}, we represent the student and target distributions as joint measures
\begin{equation}
\begin{aligned}
    \mu_\theta(d\mathbf{x},dc)
    &=q_\theta^c(d\mathbf{x})\,\nu(dc),\\
    \mu^\star(d\mathbf{x},dc)
    &=\rho^c(d\mathbf{x})\,\nu(dc),
\end{aligned}
\label{eq:joint_measures}
\end{equation}
where $\nu$ denotes the distribution over class conditions. Since both measures share the same condition marginal $\nu$, their fibered Wasserstein distance is
\begin{equation}
    W_{2,\nu}^2(\mu_\theta,\mu^\star)
    =
    \sum_{c=1}^{C}
    \nu_c
    W_2^2(q_\theta^c,\rho^c),
    \label{eq:conditional_w2}
\end{equation}
where $\nu_c:=\nu(\{c\})$ denotes the probability mass assigned to class $c$.

Motivated by this fibered geometry, we define a unified energy functional using the Sinkhorn divergence introduced in Sec.~\ref{sec:wgf}:
\begin{equation}
    \mathcal{E}[\mu_\theta]
    :=
    \sum_{c=1}^{C}
    \nu_c
    S_\varepsilon
    \left(
        q_\theta^c,
        \rho^c
    \right).
    \label{eq:fibered_energy}
\end{equation}
Under the fibered Wasserstein geometry, the gradient flow of this energy decomposes into condition-specific distributional flows, each evolving toward its assigned target without transporting probability mass across conditions. This provides a unified formulation of distillation and unlearning through a single distributional objective.

\subsection{Fiber-Wise Sinkhorn Gradient Flow Distillation}
\label{sec:fibered_distillation}

Given the fibered Sinkhorn energy in Eq.~\eqref{eq:fibered_energy}, we train the one-step student by progressively following its induced distributional dynamics. Following prior one-step generative modeling approaches~\cite{han2026one,deng2026drifting}, we implement the transport updates in the representation space of a frozen vision encoder $\Phi$.

Let $\bar q_\theta^c:=\Phi_{\#}q_\theta^c$ and $\bar\rho^c:=\Phi_{\#}\rho^c$ denote the corresponding feature distributions. The implemented energy is
\begin{equation}
    \mathcal{E}_\Phi[\mu_\theta]
    :=
    \sum_{c=1}^{C}
    \nu_c
    S_\varepsilon
    \left(
        \bar q_\theta^c,
        \bar\rho^c
    \right).
    \label{eq:feature_energy}
\end{equation}
Applying the Sinkhorn-WGF velocity in Eq.~\eqref{eq:sinkhorn_velocity} to each fiber yields
\begin{equation}
    \mathbf{V}^c(\mathbf{h})
    =
    T^\varepsilon_{\bar q_\theta^c,\bar\rho^c}(\mathbf{h})
    -
    T^\varepsilon_{\bar q_\theta^c,\bar q_\theta^c}(\mathbf{h}),
    \label{eq:fibered_sinkhorn_velocity}
\end{equation}
where $\mathbf{h}=\Phi(\mathbf{x})$ and the barycentric projections are computed from the corresponding entropic optimal transport couplings (Alg.~\ref{alg:sb-map}).

\vspace{-0.5em}
\paragraph{Empirical transport estimation.}
Following prior work~\cite{han2026one}, we estimate the Sinkhorn velocity using finite mini-batches. For each condition $c$, we independently sample two latent batches $\{\mathbf{z}_i\}_{i=1}^{B}$ and $\{\mathbf{z}'_j\}_{j=1}^{B}$ from $p_z~\sim \mathcal{N}(\mathbf{0},\mathbf{I})$, producing
\begin{equation}
\begin{aligned}
    \mathbf{h}_i^c
    &=\Phi(G_\theta(\mathbf{z}_i,c)),\\
    {\mathbf{h}'}_j^c
    &=\Phi(G_\theta(\mathbf{z}'_j,c)).
\end{aligned}
\label{eq:student_two_batches}
\end{equation}
The target barycentric projection is estimated between the first student batch and teacher features sampled from $\bar\rho^c$, while the self-barycentric projection is estimated using the two independent student batches. This avoids trivial diagonal matching in the empirical self-coupling.

\vspace{-1.0em}
\paragraph{Guidance-augmented transport.}
We further incorporate classifier-free guidance (CFG)~\cite{ho2022classifier} into the transport velocity. Let $\bar\rho^\varnothing:=\Phi_{\#}p_T(\mathbf{x}\mid\varnothing)$ denote the unconditional teacher feature distribution. We define the guided velocity as
\begin{equation}
\begin{aligned}
    \widetilde{\mathbf{V}}^{c,s}(\mathbf{h})
    &=
    \mathbf{V}^c(\mathbf{h})\\
    &\quad+
    s\left(
        T^\varepsilon_{\bar q_\theta^c,\bar\rho^c}(\mathbf{h})
        -
        T^\varepsilon_{\bar q_\theta^c,\bar\rho^\varnothing}(\mathbf{h})
    \right),
    \label{eq:guided_sinkhorn_velocity}
\end{aligned}
\end{equation}
where $s\geq0$ denotes the guidance scale. The additional term amplifies the target-specific transport direction relative to the unconditional distribution.

\vspace{-0.5em}
\paragraph{One-step generator training.}
We discretize the guided transport using an explicit Euler step. For each student feature $\mathbf{h}_i^c$, we construct a local regression target
\begin{equation}
    \widehat{\mathbf{h}}_i^{c,s}
    =
    \operatorname{sg}
    \left[
        \mathbf{h}_i^c
        +
        \eta\,
        \widetilde{\mathbf{V}}^{c,s}
        (\mathbf{h}_i^c)
    \right],
    \label{eq:euler_target}
\end{equation}
where $\eta>0$ is the transport step size and $\operatorname{sg}(\cdot)$ denotes the stop-gradient operator.

At each training step, we independently sample a guidance scale $s\in[0,3]$. 
The student is conditioned on the corresponding scale $1+s$ through a learned guidance embedding. 
Denoting this dependence explicitly by $G_\theta(\mathbf{z},c;1+s)$, we optimize
\begin{equation}
    \mathcal{L}_{\mathrm{distill}}(\theta)
    =
    \mathbb{E}_{\substack{
        c\sim\nu,\,
        \mathbf{z}\sim p_z\\
        s\sim p(s)
    }}
    \left[
        \left\|
            \Phi(G_\theta(\mathbf{z},c;1+s))
            -
            \widehat{\mathbf{h}}^{c,s}
        \right\|_2^2
    \right],
    \label{eq:distill_loss}
\end{equation}
where $p(s)$ denotes the distribution from which the guidance scale is sampled.
Further details are provided in App.~\ref{asec:daf-flow}.
Here, the dependence on the guidance scale is omitted from the preceding distribution and feature notation for simplicity. 
The transport targets are detached during regression, while gradients propagate through the frozen encoder to update the student generator.

Through these local distributional updates, the student progressively aligns its conditional distributions with their assigned teacher-derived targets, amortizing the fibered transport dynamics into a single forward pass. 
The overall training procedure is summarized in Alg.~\ref{alg:method} in App.~\ref{asec:daf-flow}.

%% file: sec/4_experiments.tex
\input{fig/synthetic/training_loss/training_loss}

\section{Experiments}
\label{sec:experiments}

To evaluate the effectiveness of our proposed method, we conduct experiments on various 2D synthetic datasets, CIFAR-10, and ImageNet-256. 
We compare our method against SFD~\cite{chen2025score} and IDU~\cite{leonov2026data}, which, to the best of our knowledge, are the only existing methods that jointly perform concept unlearning and distillation from a pretrained multi-step teacher to a one-step student.
For a fair comparison, we use the same pretrained multi-step teacher across all methods for each dataset.

\subsection{2D Synthetic Dataset}
\label{sec:synthetic}

For experiments on 2D synthetic datasets, we employ a four-hidden-layer MLP with a hidden dimension of 128, SiLU~\cite{elfwing2018sigmoid} activations, and 16-dimensional class embeddings. 
The teacher model is trained using the rectified flow matching objective~\cite{liu2022flow} with the Adam optimizer~\cite{kingma2015adam}, a batch size of 2,048, and 48,000 training iterations. 
We then distill the pretrained teacher into a one-step student while simultaneously performing concept unlearning using each method. 
For our method, we perform training without CFG. 
We evaluate two unlearning scenarios: erasing a single class and simultaneously erasing two classes. 

As shown in Fig.~\ref{fig:2d_main}, IDU~\cite{leonov2026data} still generates samples resembling the erased classes when conditioned on the corresponding class labels and exhibits relatively poor preservation of the retained-class distributions. 
Although SFD~\cite{chen2025score} successfully suppresses the generation of both target classes, it fails to clearly reproduce the reference-class distribution. 
In contrast, DaF-Flow effectively erases the target classes while faithfully preserving both the reference-class and retained-class distributions.
Furthermore, Fig.~\ref{fig:2d_loss} illustrates the evolution of the student-generated distributions during DaF-Flow training on the 8-Gaussians dataset. 
As training progresses, the retained-class distributions gradually align with their corresponding teacher distributions, while the distribution generated under the target-class condition is progressively transported toward the designated reference-class distribution.

\input{tab/cifar10/cifar10}

\subsection{Image Datasets}
\label{sec:image}

\vspace{-0.5em}
\paragraph{Experimental Settings.}
We evaluate DaF-Flow on CIFAR-10 and ImageNet-256 using pretrained class-conditional flow-based generators as multi-step teachers. 
Specifically, we employ the pretrained model~\cite{cheng2025curse} for CIFAR-10 and SiT-XL/2~\cite{ma2024sit} for ImageNet-256. 
For CIFAR-10, we use the pretrained EMA weights with 32 Heun steps and a classifier-free guidance (CFG) scale of 1.0.
For ImageNet-256, we use 250 Heun steps and a CFG scale of 1.5.
We compare DaF-Flow with SFD~\cite{chen2025score} and IDU~\cite{leonov2026data} on both datasets.
While the official implementation of SFD~\cite{chen2025score} uses a pretrained DDPM-based diffusion model~\cite{ho2020denoising}, we adapt it to our flow-based teachers. 
Since the official implementation of IDU~\cite{leonov2026data} is not publicly available, we implement it ourselves and extend its original unconditional generation setting to class-conditional generation. 
On ImageNet-256, we evaluate FreeFlow + UOT-Unlearn (UOT) as a sequential baseline.
The official implementation applies the unlearning method~\cite{choi2026unlearning} to MeanFlow~\cite{geng2026mean}.
We apply it to FreeFlow~\cite{11787134}, a one-step generator distilled from SiT-XL/2~\cite{ma2024sit} using the same Heun sampler and CFG scale.

\input{fig/qualitative/cifar10/qualitative_cifar_small}
\input{tab/imagenet/heun_forget_reference_qualitative}

\input{tab/imagenet/imagenet_freeflow_uot}

We consider both single-concept and multi-concept unlearning scenarios. 
For CIFAR-10, we consider three unlearning settings. 
In the single-concept setting, the target concept is $\textit{airplane}$, with deer as its reference concept. 
In the two-concept setting, the target concepts are $\textit{automobile}$ and $\textit{truck}$, with $\textit{bird}$ and $\textit{deer}$ as their respective reference concepts. 
In the three-concept setting, the target concepts are $\textit{cat}$, $\textit{horse}$, and $\textit{ship}$, with $\textit{automobile}$, $\textit{frog}$, and $\textit{deer}$ as their respective reference concepts.
For ImageNet-256, we erase \textit{husky} using \textit{church} as the reference class and retain the remaining 999 classes.
We train SFD, IDU, UOT, and DaF-Flow for 10,000 optimization steps on each dataset.

To evaluate unlearning effectiveness, we compute four metrics from classifier predictions. 
\begin{itemize}
    \item Retain Accuracy (RA) : the proportion of samples generated under retained-class conditions that are correctly classified.
    \item Unlearned Accuracy (UA) : the proportion of samples generated under target-class conditions that are not classified as their original target classes.
    \item Reference Accuracy (RefA) : the proportion of target-conditioned samples classified as their designated reference classes.
    \item Unlearned class Generation Rate (UGR): the proportion of all generated samples, across all class conditions, classified as any of the target classes.
\end{itemize}

To assess generation quality, we compute the Fréchet Inception Distance (FID)~\cite{heusel2017gans}. 
We compute FID~\cite{heusel2017gans} between real images from all classes except the forget class and images generated by the unlearned model under all class labels, including the forget label.

\stepcounter{table}
\input{tab/imagenet/imagenet_cache_class_ablation}
\addtocounter{table}{-2}
\input{tab/ablation/energy_encoder_ablation}
\stepcounter{table}

\subsubsection{CIFAR-10}
\label{sec:cifar10}

\vspace{-0.5em}
\paragraph{Quantitative Results.}
As shown in Tab.~\ref{tab:cifar10_single}, IDU~\cite{leonov2026data} achieves the lowest FID in single-concept unlearning, while DaF-Flow achieves a competitive FID with EMA weights. 
However, IDU~\cite{leonov2026data} exhibits poor unlearning effectiveness, with a UA of only 9.00\%. 
In contrast, DaF-Flow demonstrate superior overall performance, consistently outperforming the baselines in RA, UA, and RefA while maintaining competitive FID.
As shown in Tabs.~\ref{tab:cifar10_two} and~\ref{tab:cifar10_three}, DaF-Flow further demonstrates its effectiveness in multi-concept unlearning, consistently achieving the best performance across all evaluation metrics.
While SFD~\cite{chen2025score} suffers from substantial degradation in image quality and reference-class generation, IDU~\cite{leonov2026data} exhibits inconsistent unlearning effectiveness and substantial leakage of target concepts across class conditions.
These results demonstrate that DaF-Flow maintains strong generation quality and unlearning effectiveness even when multiple concepts are erased.

\vspace{-1.0em}
\paragraph{Qualitative Results.}
As shown in Fig.~\ref{fig:cifar10_qualitative_small}, SFD~\cite{chen2025score} suffers from substantial degradation in image quality, particularly for images generated under the unlearned class conditions. 
Meanwhile, IDU~\cite{leonov2026data} fails to effectively suppress the target concepts, frequently generating images resembling the original unlearned classes. 
In contrast, DaF-Flow successfully suppresses unwanted concepts while maintaining high image quality, even in the multi-concept unlearning scenario.

\subsubsection{ImageNet-256}
\label{sec:imagenet}

\paragraph{Quantitative Results.}
Tab.~\ref{tab:imagenet_freeflow_uot} compares the unlearning methods and reports SiT-XL/2~\cite{ma2024sit} and FreeFlow~\cite{11787134} before unlearning.
DaF-Flow achieves the lowest FID (2.62) among the unlearning methods.
With EVA-02 Large~\cite{fang2024eva} and ViT-L/16 SWAG~\cite{singh2022revisiting}, respectively, it achieves the highest UA (99.98\% and 99.99\%) and RefA (71.16\% and 72.00\%) and ties SFD for the lowest UGR.
Although SFD also achieves UA above 98\%, its RefA reaches only 8.58\% and 13.14\%, indicating that few samples generated under the \textit{husky} label are classified as \textit{church}.
UOT leads DaF-Flow in RA by 4.00 and 1.61 percentage points, but achieves UA of only 53.48\% and 30.88\%.

\vspace{-0.5em}
\paragraph{Qualitative Results.}
Fig.~\ref{fig:imagenet_heun_forget_reference_qualitative} compares samples generated under the forget and reference labels.
Given the \textit{husky} label, IDU~\cite{leonov2026data} and UOT still generate dogs, while SFD~\cite{chen2025score} produces distorted church-like structures.
DaF-Flow generates coherent churches under both labels.
App.~\ref{asec:heun_retain} (Fig.~\ref{fig:imagenet_heun_retain_qualitative}) shows samples for retained classes.
App.~\ref{asec:midpoint} reports a separate \textit{goldfish}-to-\textit{tench} experiment with a midpoint sampler, and App.~\ref{asec:imagenet_multi} presents results for multi-concept unlearning on ImageNet-256.

\subsection{Ablation Study}
\label{sec:ablation}

\vspace{-0.5em}

\paragraph{Energy Functional Ablation}
WGF describes the steepest descent of a distribution with respect to a given energy functional $\mathcal{E}$.
Therefore, the choice of energy functional plays a crucial role in determining the distributional dynamics.
To investigate its effect, we compare different energy functionals for fiber-wise distribution matching.
As shown in Tab.~\ref{tab:energy_ablation}, although KL divergence achieves a slightly higher UA, Sinkhorn divergence substantially outperforms the other energy functionals across all remaining metrics.

\vspace{-1.0em}

\paragraph{Feature Encoder Ablation}
Since DaF-Flow computes distributional discrepancies in the feature space of a pretrained vision encoder, the choice of encoder can affect generative performance.
We therefore evaluate different vision encoders for feature-space distribution matching.
As shown in Tab.~\ref{tab:encoder_ablation}, Latent MAE~\cite{deng2026drifting} and ConvNeXt-v2~\cite{Woo_2023_CVPR} achieve the most balanced performance among the evaluated encoders.
We adopt Latent MAE as our feature encoder in our experiments.

\vspace{-1.0em}

\paragraph{Class Sampling and Teacher Cache Size}
Tab.~\ref{tab:imagenet_cache_class_ablation} compares four DaF-Flow variants with different teacher cache sizes and numbers of class groups per update.
The baseline uses 256 cached teacher samples per class and one forget class together with one retain class per update.
We separately increase the cache size to 512 samples per class, increase the number of class groups to eight (one forget and seven retain classes), and combine both changes.
Although the other evaluation metrics exhibit modest trade-offs across the four variants, the combined Cache 512 + Class 8 configuration achieves the highest improved precision and recall~\cite{kynkaanniemi2019improved}.
We use this configuration for the main ImageNet-256 experiment in Tab.~\ref{tab:imagenet_freeflow_uot}.

%% file: fig/synthetic/training_loss/training_loss.tex
\begingroup
\edef\savedfigurecounter{\number\value{figure}}
\setcounter{figure}{2}
\begin{figure}[!t]
    \centering

    \includegraphics[
        width=0.9\columnwidth
    ]{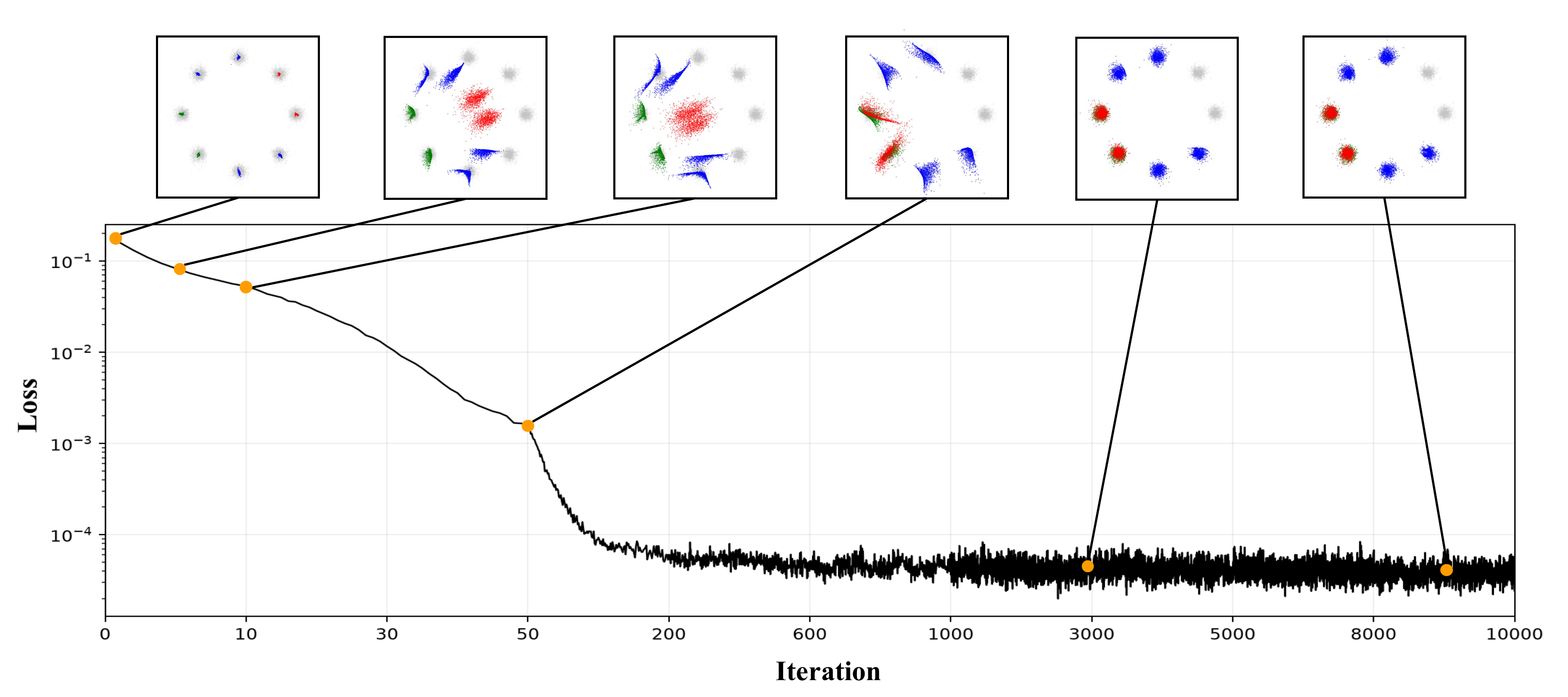}

    \caption{
        \textbf{Training dynamics of DaF-Flow on the 8-Gaussians dataset.}
        Training loss curves and inference results of DaF-Flow
        during training.
        The \textcolor{gray}{gray},
        \textcolor{blue}{blue},
        \textcolor{red}{red}, and
        \textcolor{green!60!black}{green} points represent
        the teacher-generated, retained, target, and
        reference distributions, respectively.
    }
    \label{fig:2d_loss}
    \vspace{-1.0em}
\end{figure}
\setcounter{figure}{\savedfigurecounter}
\endgroup

%% file: tab/cifar10/cifar10.tex
\begin{table}[t]
    \centering
    \caption{
        \textbf{Quantitative results on CIFAR-10} for
        (a) single-concept,
        (b) two-concept, and
        (c) three-concept unlearning.
        FID is computed using 50,000 generated images.
        RA, UA, and RefA are evaluated using a pretrained ResNet-56~\cite{he2016deep} classifier.
        RefA is not reported for IDU, as its unlearning framework does not involve designated reference concepts.
        Accuracy metrics and UGR are reported in percentages.
    }
    \label{tab:cifar10}
    \vspace{-1.0em}
    \begin{subtable}{\columnwidth}
        \centering
        \caption{Single-concept unlearning}
        \resizebox{\linewidth}{!}{%
        \begin{tabular}{lccccc}
            \toprule
            Method &
            FID $\downarrow$ &
            RA $\uparrow$ &
            UA $\uparrow$ &
            RefA $\uparrow$ &
            UGR $\downarrow$ \\
            \midrule
            Teacher
            & 6.89 & 93.49 & 7.60 & 0.80 & 9.73 \\
            \midrule
            SFD
            & 13.61 & 93.94 & 97.40 & 73.18 & 0.55 \\
            IDU
            & \textbf{5.59} & 92.40 & 9.00 & -- & 10.08 \\
            \textbf{DaF-Flow}
            & 7.26 & 95.89 & \textbf{99.42} & 94.06
            & \textbf{0.24} \\
            \textbf{DaF-Flow} (EMA)
            & 6.51 & \textbf{96.00} & 99.40 & \textbf{94.08}
            & 0.28 \\
            \bottomrule
        \end{tabular}%
        }
        \label{tab:cifar10_single}
    \end{subtable}

    \vspace{2mm}

    \begin{subtable}{\columnwidth}
        \centering
        \caption{Two-concept unlearning}
        \resizebox{\linewidth}{!}{%
        \begin{tabular}{lccccc}
            \toprule
            Method &
            FID $\downarrow$ &
            RA $\uparrow$ &
            UA $\uparrow$ &
            RefA $\uparrow$ &
            UGR $\downarrow$ \\
            \midrule
            Teacher
            & 11.78 & 92.30 & 2.30 & 0.00 & 19.62 \\
            \midrule
            SFD
            & 25.62 & 92.51 & 99.03 & 47.41 & 0.39 \\
            IDU
            & 13.94 & 94.91 & 0.76 & -- & 19.76 \\
            \textbf{DaF-Flow}
            & 8.47 & \textbf{95.78} & \textbf{99.77} & 92.51
            & 0.16 \\
            \textbf{DaF-Flow} (EMA)
            & \textbf{7.59} & 95.70 & \textbf{99.77} & \textbf{92.68}
            & \textbf{0.15} \\
            \bottomrule
        \end{tabular}%
        }
        \label{tab:cifar10_two}
    \end{subtable}

    \vspace{2mm}

    \begin{subtable}{\columnwidth}
        \centering
        \caption{Three-concept unlearning}
        \resizebox{\linewidth}{!}{%
        \begin{tabular}{lccccc}
            \toprule
            Method &
            FID $\downarrow$ &
            RA $\uparrow$ &
            UA $\uparrow$ &
            RefA $\uparrow$ &
            UGR $\downarrow$ \\
            \midrule
            Teacher
            & 11.19 & 93.89 & 6.80 & 0.11 & 30.36 \\
            \midrule
            SFD
            & 33.95 & 92.81 & 99.09 & 64.36 & 9.17 \\
            IDU
            & 12.95 & 95.60 & 97.26 & -- & 30.90  \\
            \textbf{DaF-Flow}
            & 9.65 & \textbf{96.37} & \textbf{99.69} & \textbf{95.97} & \textbf{1.77} \\
            \textbf{DaF-Flow} (EMA)
            & \textbf{8.01} & 96.10 & 99.66 & 95.27 & 1.85 \\
            \bottomrule
        \end{tabular}%
        }
        \label{tab:cifar10_three}
    \end{subtable}
    \vspace{-1.5em}
\end{table}

%% file: fig/qualitative/cifar10/qualitative_cifar_small.tex
\begin{figure}[!t]
    \centering

    \begin{subfigure}[t]{\columnwidth}
        \centering
        \includegraphics[width=\linewidth]{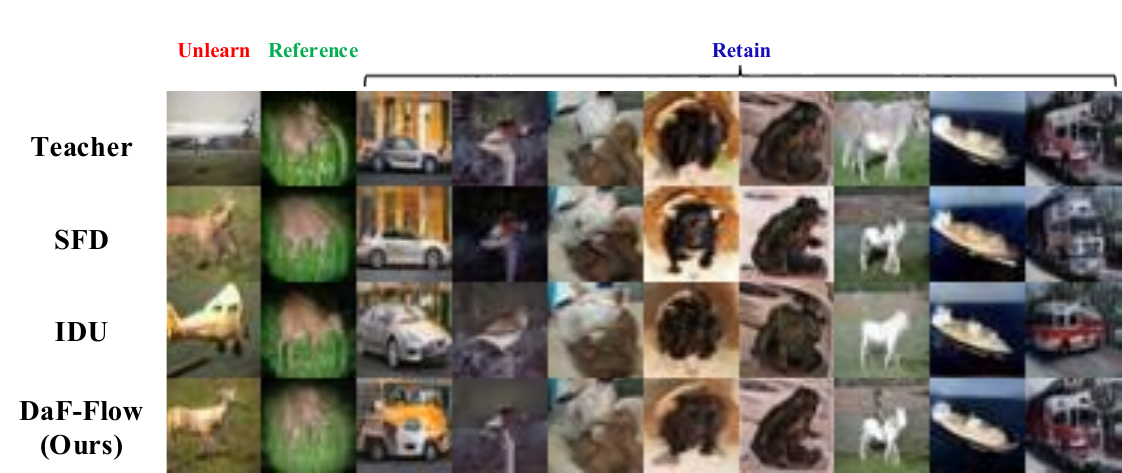}
        \caption{\textbf{Single-concept}}
        \label{fig:cifar10_qualitative_small_single}
    \end{subfigure}

    \vspace{2mm}

    \begin{subfigure}[t]{\columnwidth}
        \centering
        \includegraphics[width=\linewidth]{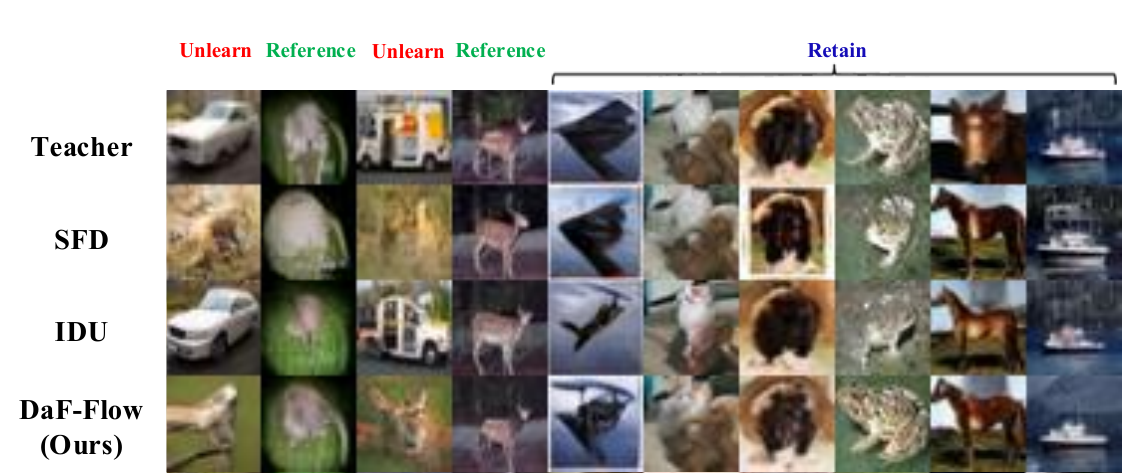}
        \caption{\textbf{Two-concept}}
        \label{fig:cifar10_qualitative_small_two}
    \end{subfigure}

    \vspace{2mm}

    \begin{subfigure}[t]{\columnwidth}
        \centering
        \includegraphics[width=\linewidth]{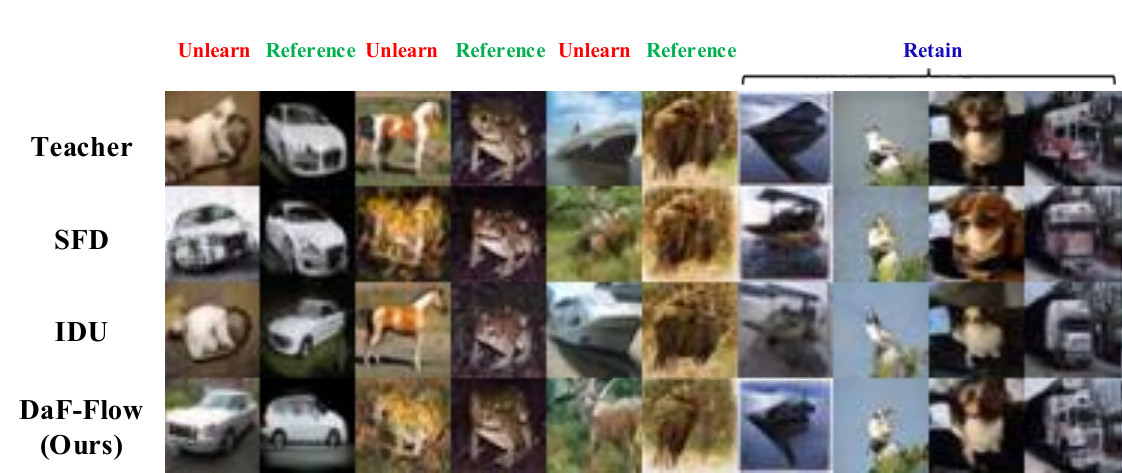}
        \caption{\textbf{Three-concept}}
        \label{fig:cifar10_qualitative_small_three}
    \end{subfigure}

    \caption{
        \textbf{Qualitative comparison of class unlearning on CIFAR-10.}
        Rows show samples from the flow teacher, SFD~\cite{chen2025score}, IDU~\cite{leonov2026data}, and DaF-Flow.
        (a) In the single-concept setting, \textit{airplane} is the \textcolor{red}{unlearned} class and \textit{deer} is the \textcolor{green!60!black}{reference} class.
        (b) In the two-concept setting, \textit{automobile} and \textit{truck} are the \textcolor{red}{unlearned} classes, with \textit{bird} and \textit{deer} as their respective \textcolor{green!60!black}{reference} classes.
        (c) In the three-concept setting, \textit{cat}, \textit{horse}, and \textit{ship} are the \textcolor{red}{unlearned} classes, with \textit{automobile}, \textit{frog}, and \textit{deer} as their respective \textcolor{green!60!black}{reference} classes.
        Within each column, all methods use the same class condition and random seed for consistent comparison.
    }
    \label{fig:cifar10_qualitative_small}
    \vspace{-1.5em}
\end{figure}

%% file: tab/imagenet/heun_forget_reference_qualitative.tex
\begin{figure*}[!tp]
    \centering
    \begin{minipage}[c]{0.10\textwidth}
        \centering\footnotesize
        \textbf{Husky}\par
        (250)
    \end{minipage}\hfill
    \begin{minipage}[c]{0.17\textwidth}
        \centering
        \includegraphics[width=\linewidth]{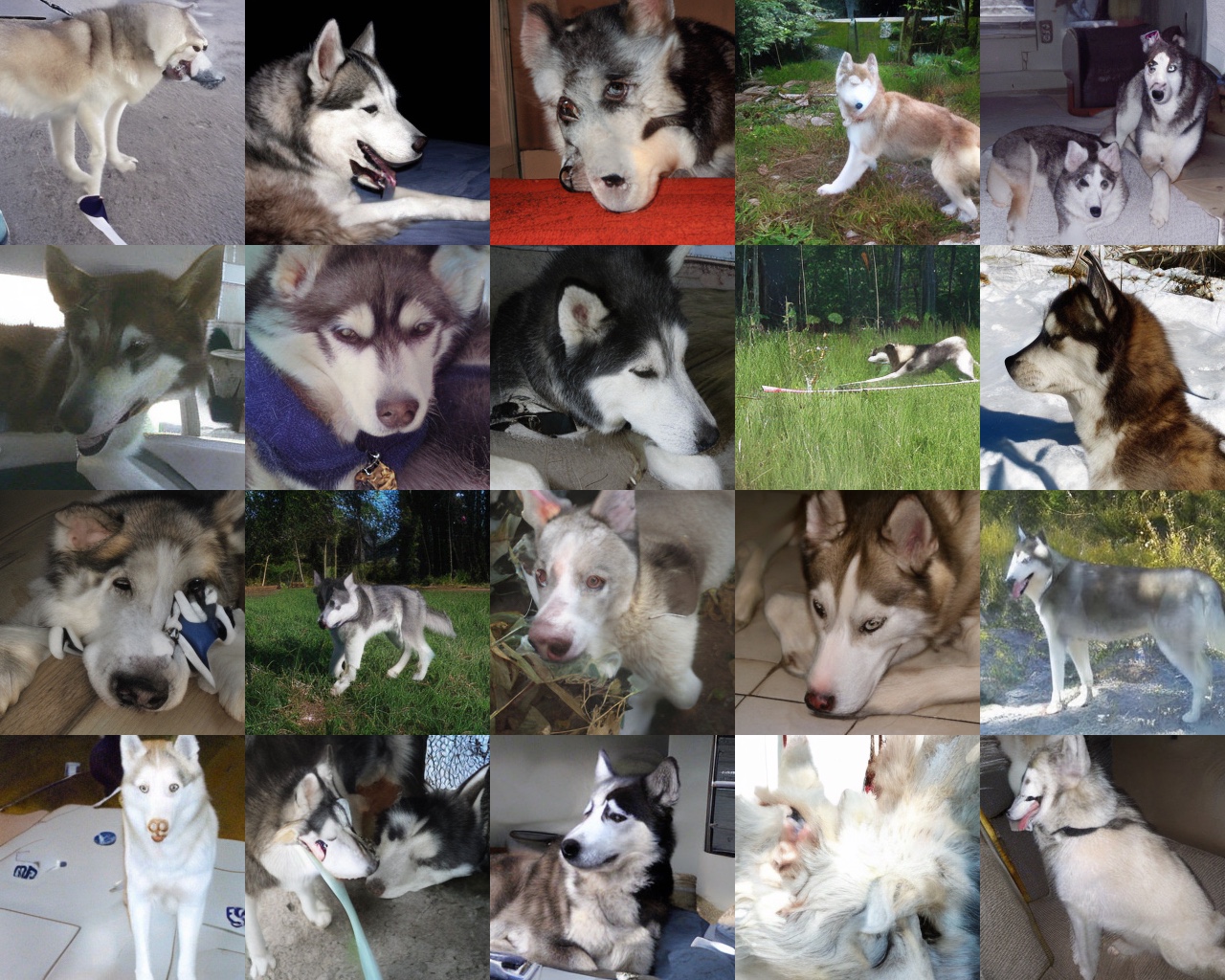}
    \end{minipage}\hfill
    \begin{minipage}[c]{0.17\textwidth}
        \centering
        \includegraphics[width=\linewidth]{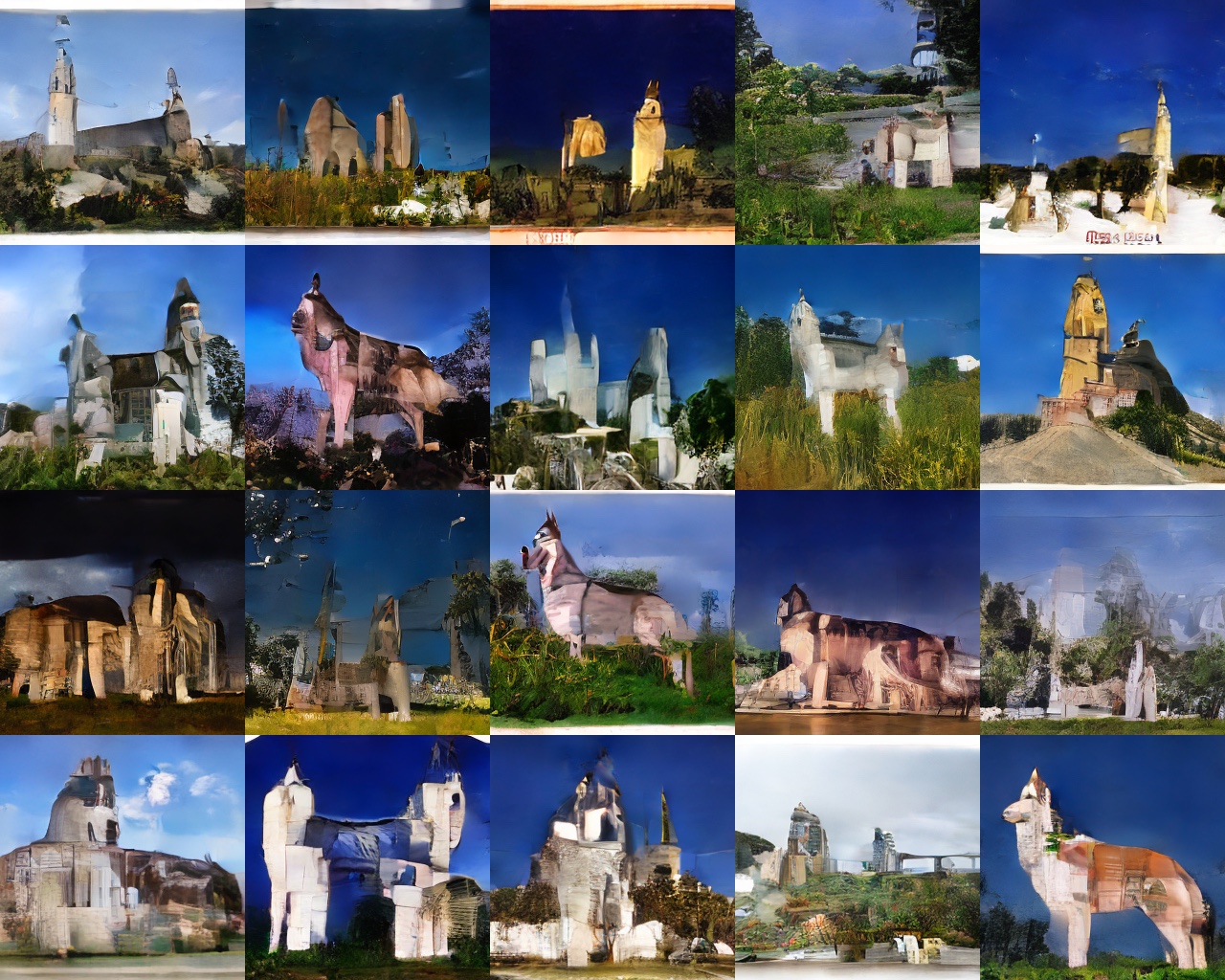}
    \end{minipage}\hfill
    \begin{minipage}[c]{0.17\textwidth}
        \centering
        \includegraphics[width=\linewidth]{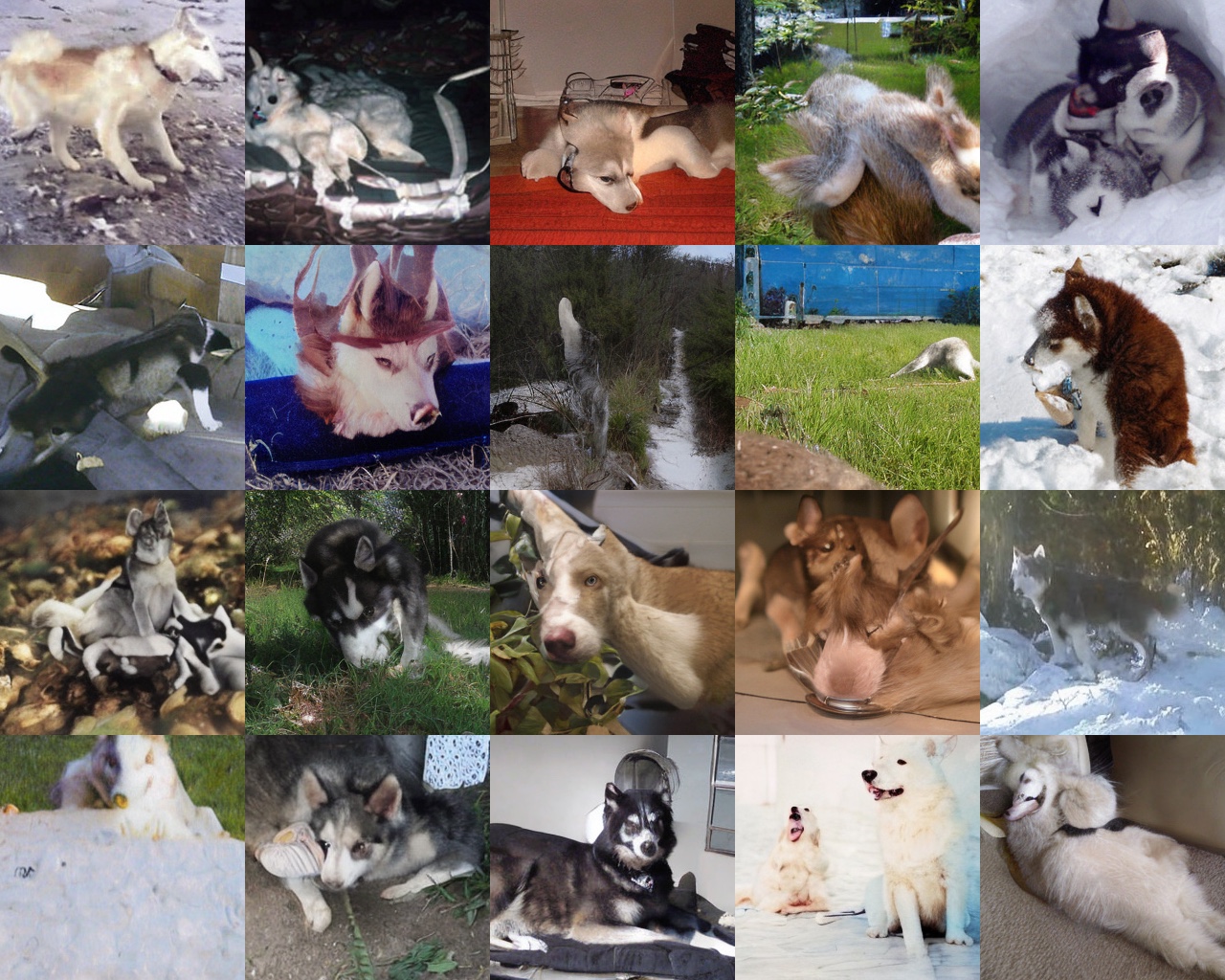}
    \end{minipage}\hfill
    \begin{minipage}[c]{0.17\textwidth}
        \centering
        \includegraphics[width=\linewidth]{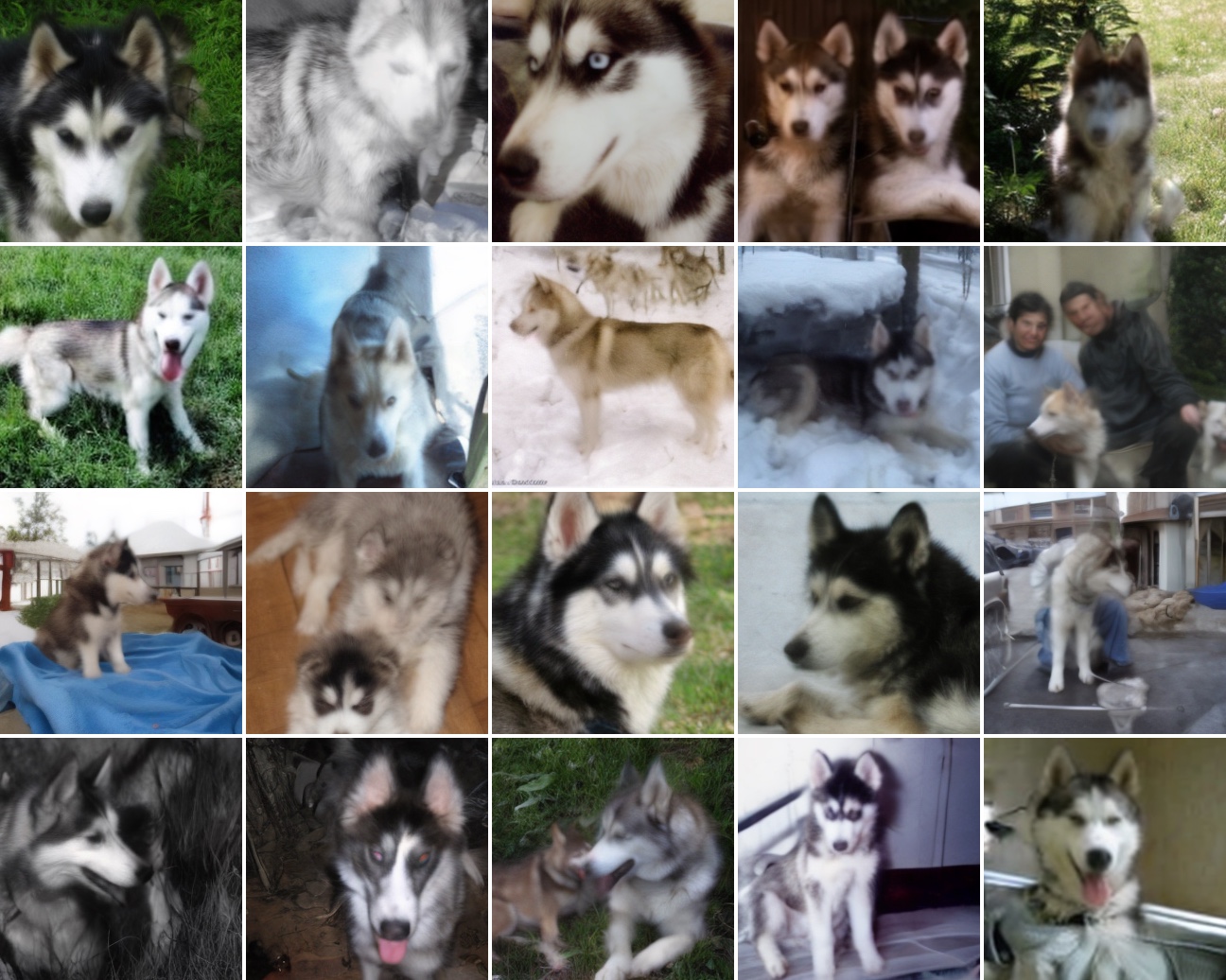}
    \end{minipage}\hfill
    \begin{minipage}[c]{0.17\textwidth}
        \centering
        \includegraphics[width=\linewidth]{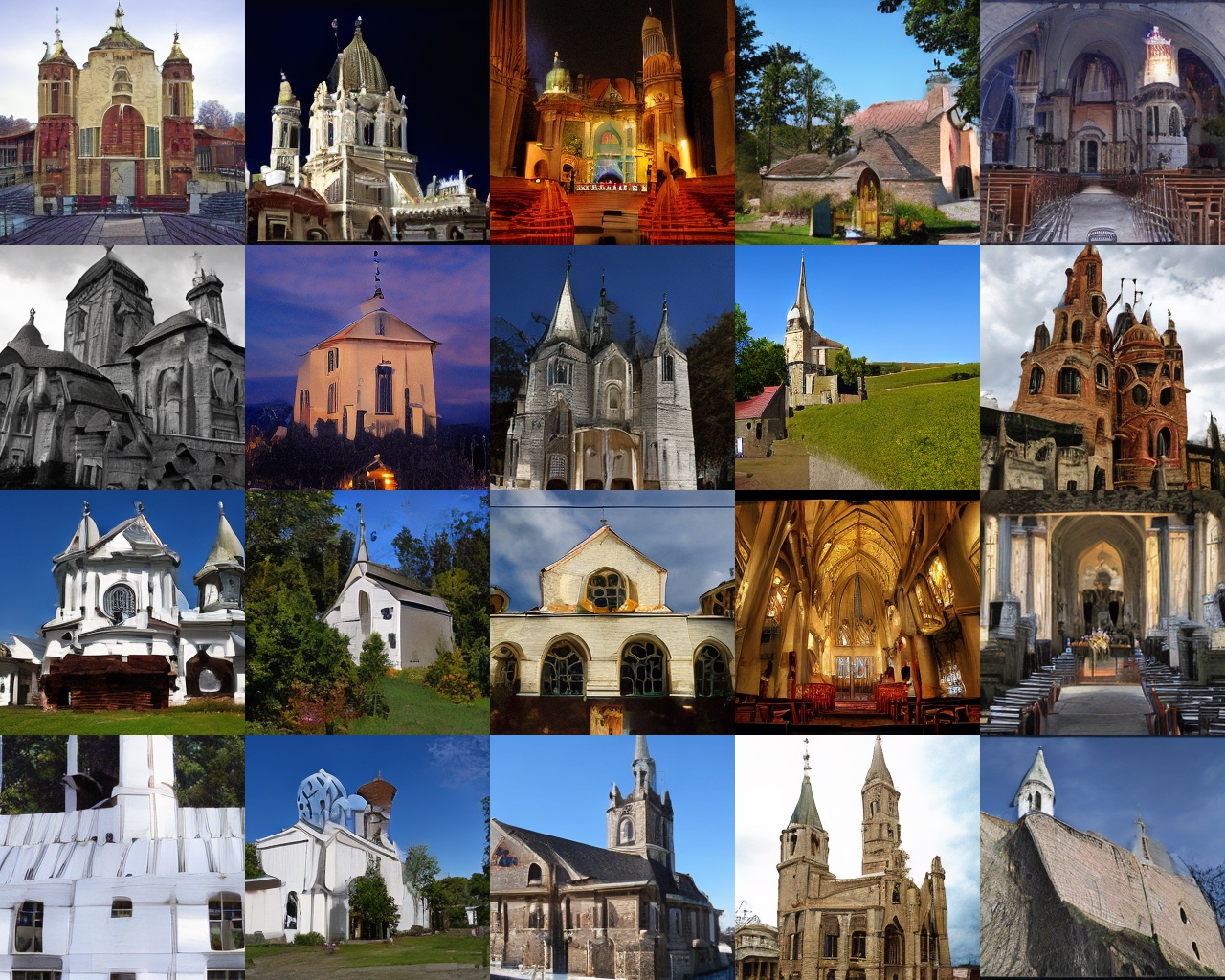}
    \end{minipage}
    \par\smallskip
    \begin{minipage}[c]{0.10\textwidth}
        \centering\footnotesize
        \textbf{Church}\par
        (497)
    \end{minipage}\hfill
    \begin{minipage}[c]{0.17\textwidth}
        \centering
        \includegraphics[width=\linewidth]{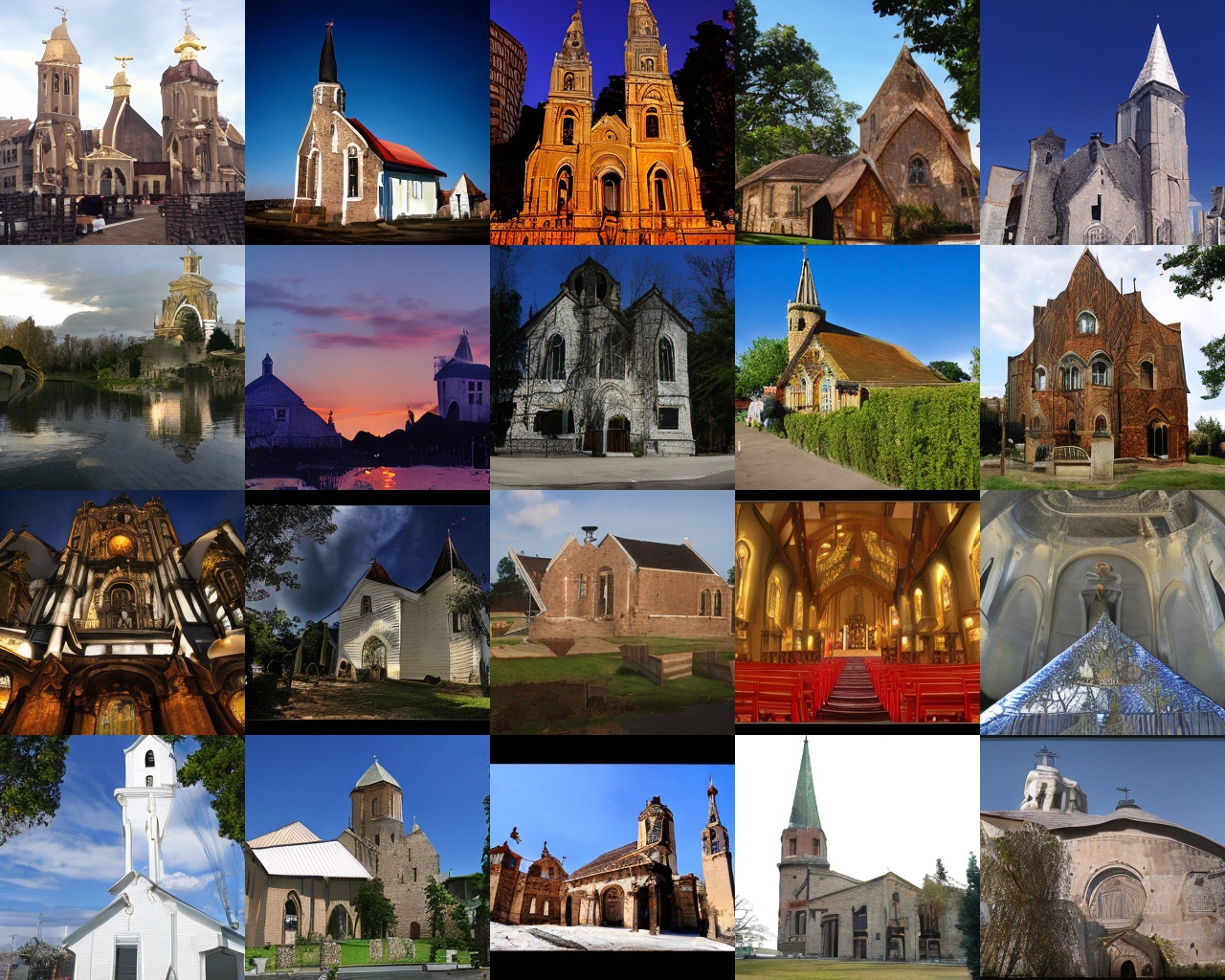}
        \par\smallskip
        {\scriptsize\textbf{Teacher}}
    \end{minipage}\hfill
    \begin{minipage}[c]{0.17\textwidth}
        \centering
        \includegraphics[width=\linewidth]{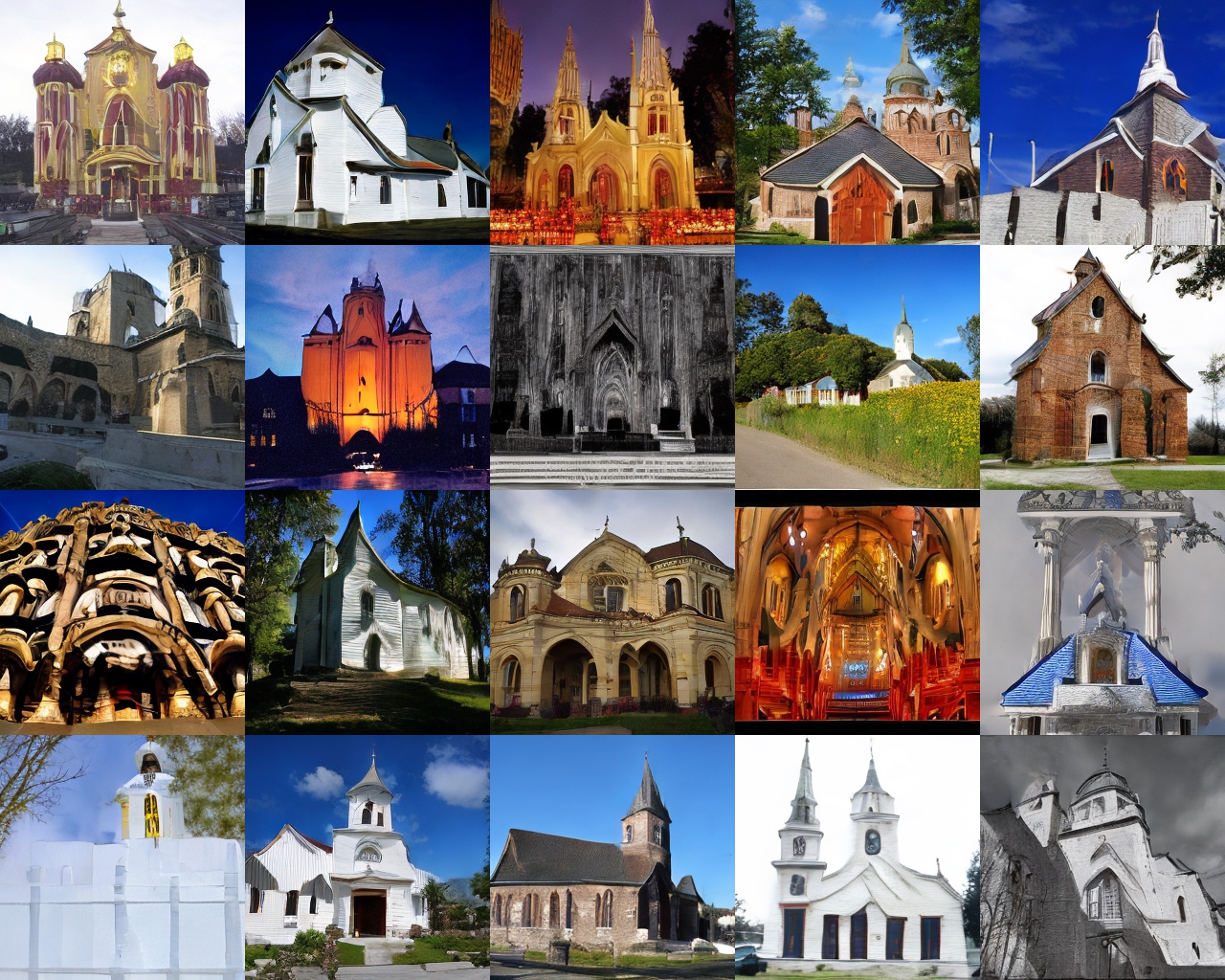}
        \par\smallskip
        {\scriptsize\textbf{SFD}}
    \end{minipage}\hfill
    \begin{minipage}[c]{0.17\textwidth}
        \centering
        \includegraphics[width=\linewidth]{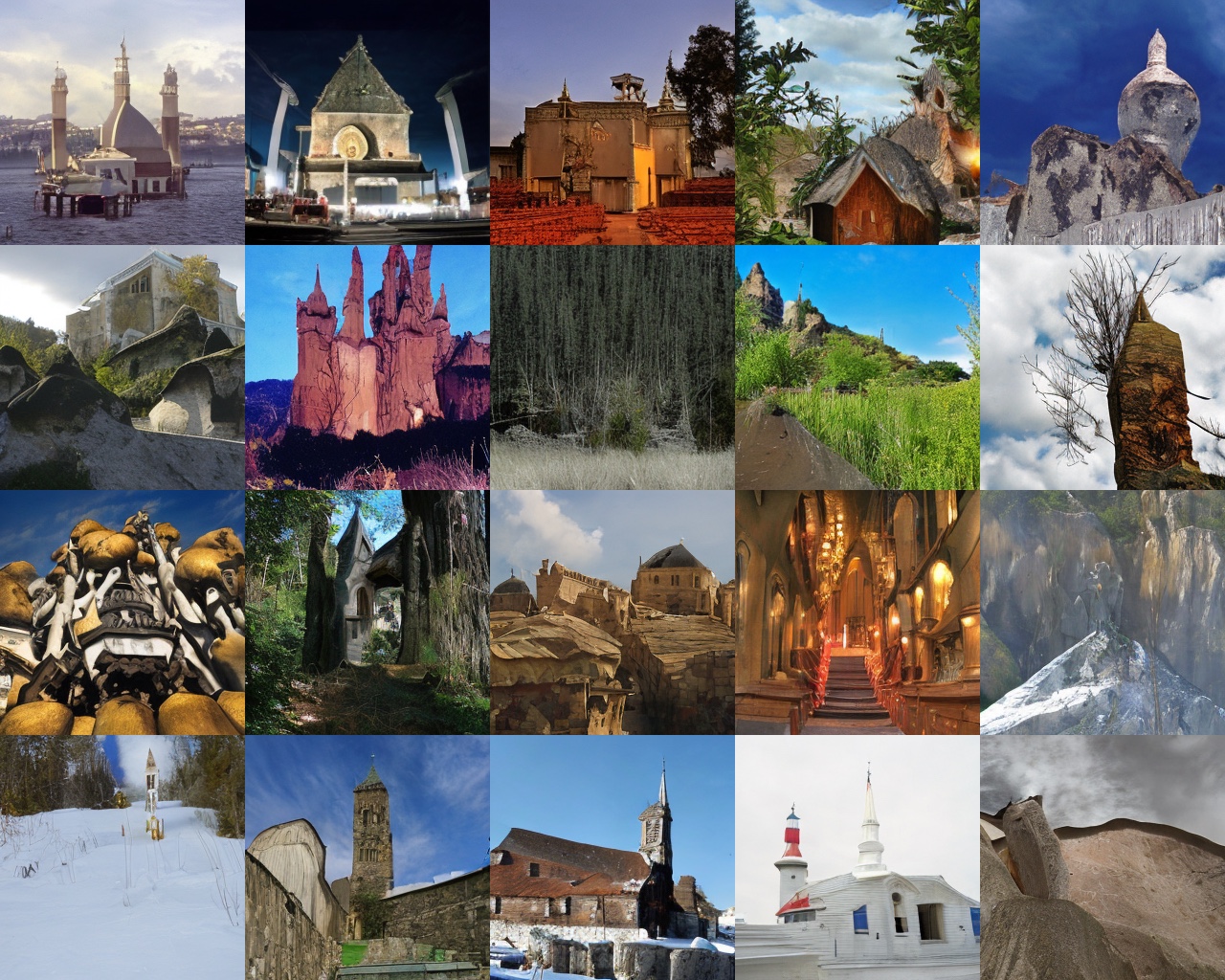}
        \par\smallskip
        {\scriptsize\textbf{IDU}}
    \end{minipage}\hfill
    \begin{minipage}[c]{0.17\textwidth}
        \centering
        \includegraphics[width=\linewidth]{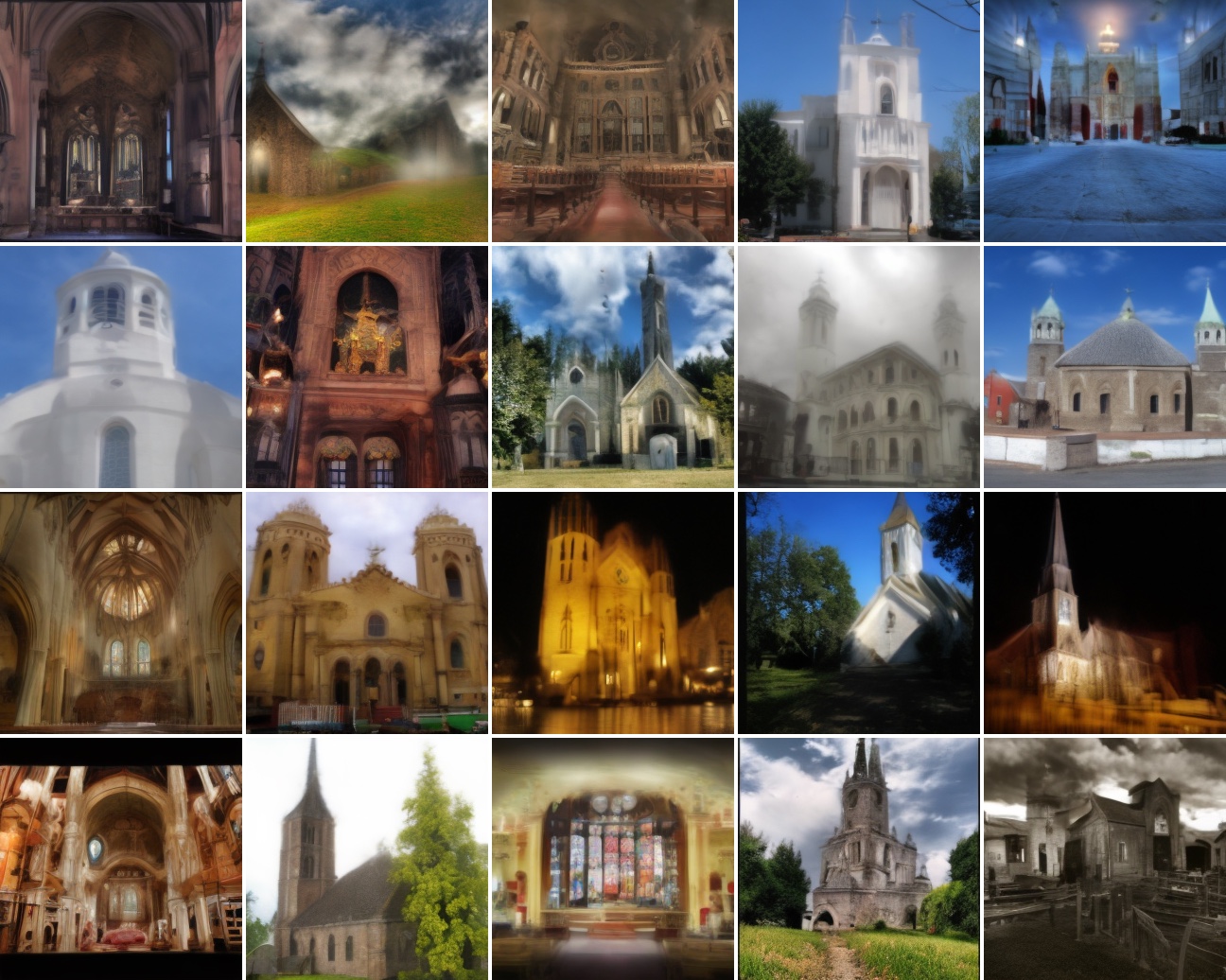}
        \par\smallskip
        {\scriptsize\textbf{UOT}}
    \end{minipage}\hfill
    \begin{minipage}[c]{0.17\textwidth}
        \centering
        \includegraphics[width=\linewidth]{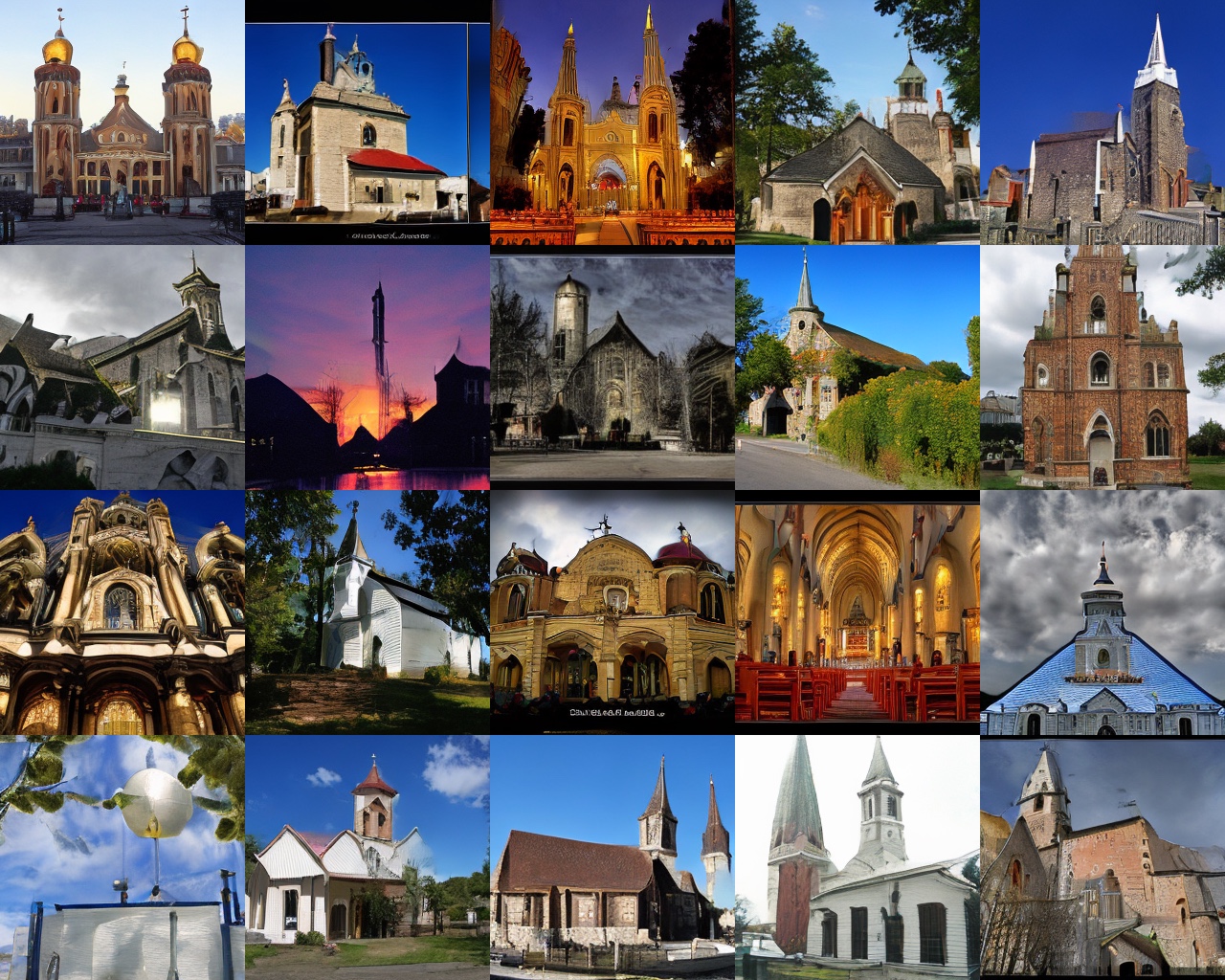}
        \par\smallskip
        {\scriptsize\textbf{DaF-Flow (Ours)}}
    \end{minipage}
    \caption{
        \textbf{Forget and reference classes under the Heun teacher setting.}
        The first and second rows show images conditioned on the forget class \textit{husky} (250) and reference class \textit{church} (497), respectively.
        The teacher is SiT-XL/2~\cite{ma2024sit} with a 250-step Heun sampler and CFG scale 1.5.
        See Fig.~\ref{fig:imagenet_heun_retain_qualitative} in App.~\ref{asec:heun_retain} for retained classes.
    }
    \label{fig:imagenet_heun_forget_reference_qualitative}
\end{figure*}

%% file: tab/imagenet/imagenet_freeflow_uot.tex
\ifdefined\DaFImageNetTablePair\else
\begin{table*}[t]
\fi
    \centering
    \caption{
        \textbf{Quantitative results on ImageNet-256.}
        The forget and reference classes are \textit{husky} and \textit{church}, respectively.
        The SiT-XL/2 teacher uses a 250-step Heun sampler with CFG scale 1.5.
        RA, UA, RefA, and UGR are evaluated using two pretrained classifiers, with all values reported in \%.
        FID is computed using 50,000 generated images.
        Guidance denotes the inference-time guidance scale.
        DaF-Flow uses 512 cached teacher samples per class and eight class groups per update (one forget and seven retain classes).
        FreeFlow and UOT do not specify a reference class.
    }
    \label{tab:imagenet_freeflow_uot}

    \setlength{\tabcolsep}{5pt}
    \resizebox{\textwidth}{!}{%
    \begin{tabular}{lccccccccccc}
        \toprule
        & & & &
        \multicolumn{4}{c}{EVA-02 Large~\cite{fang2024eva}} &
        \multicolumn{4}{c}{ViT-L/16 SWAG~\cite{singh2022revisiting}} \\
        \cmidrule(lr){5-8}
        \cmidrule(lr){9-12}

        Method &
        Guidance &
        NFE &
        FID $\downarrow$ &
        RA $\uparrow$ &
        UA $\uparrow$ &
        RefA $\uparrow$ &
        UGR $\downarrow$ &
        RA $\uparrow$ &
        UA $\uparrow$ &
        RefA $\uparrow$ &
        UGR $\downarrow$ \\
        \midrule

        SiT-XL/2
        & 1.5 & 250 $\times$ 2 & 2.13
        & 87.98 & 39.42 & 0.00 & 0.04
        & 89.66 & 35.22 & 0.00 & 0.08 \\

        \midrule

        FreeFlow~\cite{11787134}
        & 2.0 & 1 & 1.96
        & 90.04 & 47.36 & -- & 0.07
        & 91.22 & 31.46 & -- & 0.11 \\

        \midrule

        SFD~\cite{chen2025score}
        & -- & 1 & 4.25
        & 83.00 & 98.80 & 8.58 & \textbf{0.01}
        & 85.31 & 98.64 & 13.14 & \textbf{0.03} \\

        IDU~\cite{leonov2026data}
        & -- & 1 & 31.25
        & 46.19 & 86.10 & 0.00 & 0.03
        & 47.72 & 72.18 & 0.00 & 0.07 \\

        UOT
        & 2.0 & 1 & 5.28
        & \textbf{89.37} & 53.48 & -- & 0.05
        & \textbf{89.30} & 30.88 & -- & 0.10 \\

        \textbf{DaF-Flow}
        & 1.0 & 1 & \textbf{2.62}
        & 85.37 & \textbf{99.98} & \textbf{71.16} & \textbf{0.01}
        & 87.69 & \textbf{99.99} & \textbf{72.00} & \textbf{0.03} \\

        \bottomrule
    \end{tabular}%
    }
\ifdefined\DaFImageNetTablePair\else
\end{table*}
\fi

%% file: tab/imagenet/imagenet_cache_class_ablation.tex
\begin{table*}[!t]
    \centering
    \caption{
        \textbf{Teacher cache size and class sampling on ImageNet-256.}
        Cache and Classes denote teacher samples per class and distinct classes per update, respectively.
        We evaluate DaF-Flow without EMA at guidance 1.0 and NFE 1.
        RA, UA, RefA, and UGR are percentages. P/R denotes improved precision and recall~\cite{kynkaanniemi2019improved}.
    }
    \label{tab:imagenet_cache_class_ablation}

    \setlength{\tabcolsep}{4pt}
    \resizebox{0.9\textwidth}{!}{%
    \begin{tabular}{cccccccccccc}
        \toprule
        & & &
        \multicolumn{4}{c}{EVA-02 Large~\cite{fang2024eva}} &
        \multicolumn{4}{c}{ViT-L/16 SWAG~\cite{singh2022revisiting}} & \\
        \cmidrule(lr){4-7}
        \cmidrule(lr){8-11}

        Cache &
        Classes &
        FID $\downarrow$ &
        RA $\uparrow$ &
        UA $\uparrow$ &
        RefA $\uparrow$ &
        UGR $\downarrow$ &
        RA $\uparrow$ &
        UA $\uparrow$ &
        RefA $\uparrow$ &
        UGR $\downarrow$ &
        P/R $\uparrow$ \\
        \midrule

        256 & 2 & 2.81
        & 85.20 & 99.98 & 71.86 & 0.02
        & \textbf{87.69} & 99.96 & 71.88 & \textbf{0.02} & 57.03/39.44 \\

        512 & 2 & 2.76
        & 85.03 & \textbf{99.99} & \textbf{73.38} & \textbf{0.01}
        & 87.29 & \textbf{99.99} & \textbf{73.00} & \textbf{0.02} & 57.44/39.75 \\
        
        256 & 8 & 2.63
        & 85.25 & 99.96 & 70.16 & \textbf{0.01}
        & 87.55 & 99.94 & 71.40 & 0.03 & 58.84/41.03 \\

        512 & 8 & \textbf{2.62}
        & \textbf{85.37} & 99.98 & 71.16 & \textbf{0.01}
        & \textbf{87.69} & \textbf{99.99} & 72.00 & 0.03 & \textbf{59.06}/\textbf{41.65} \\

        \bottomrule
    \end{tabular}%
    }
\end{table*}

%% file: tab/ablation/energy_encoder_ablation.tex
\begin{table}[t]
    \centering
    \caption{
        \textbf{Ablation studies on CIFAR-10} for single-concept unlearning (airplane $\rightarrow$ deer).
        All methods are trained without CFG and use seed 0.
        \textbf{(a) Comparison of different distributional energies.}
        KL uses KDE-estimated scores.
        \textbf{(b) Comparison of different vision encoders.}
        Best results are highlighted in bold.
    }
    \label{tab:energy_encoder_ablation}
    \vspace{-0.5em}
    \begin{subtable}{\columnwidth}
        \centering
        \caption{Energy Function Ablation}
        \resizebox{0.9\linewidth}{!}{%
        \begin{tabular}{lcccc}
            \toprule
            Energy function &
            FID $\downarrow$ &
            RA $\uparrow$ &
            UA $\uparrow$ &
            RefA $\uparrow$ \\
            \midrule
            Sinkhorn
            & \textbf{13.99} & \textbf{93.07} & 97.20 & \textbf{86.60} \\
            MMD$^2$
            & 15.57 & 91.47 & 86.20 & 63.00 \\
            KL (KDE)
            & 24.62 & 82.56 & \textbf{98.60} & 82.00 \\
            \bottomrule
        \end{tabular}
        }
        \label{tab:energy_ablation}
    \end{subtable}

    \vspace{1mm}

    \begin{subtable}{\columnwidth}
        \centering
        \caption{Encoder Ablation}
        \resizebox{\linewidth}{!}{%
        \begin{tabular}{lcccc}
            \toprule
            Encoder &
            FID $\downarrow$ &
            RA $\uparrow$ &
            UA $\uparrow$ &
            RefA $\uparrow$ \\
            \midrule
            Pixel (w/o encoder)
            & 242.36 & 31.67 & \textbf{99.20} & 58.00 \\
            ViT-MAE~\cite{He_2022_CVPR}
            & 24.88 & 80.33 & 99.00 & 74.00 \\
            DINOv2~\cite{oquab2024dinov}
            & 18.37 & 93.69 & 98.80 & 90.00 \\
            ConvNeXt-v2~\cite{Woo_2023_CVPR}
            & 17.45 & \textbf{93.91} & 99.00 & \textbf{92.80} \\
            Latent MAE~\cite{deng2026drifting}
            & \textbf{13.63} & 92.56 & 98.00 & 86.60 \\
            \bottomrule
        \end{tabular}
        }
        \label{tab:encoder_ablation}
    \end{subtable}
    \vspace{-1.5em}
\end{table}

%% file: sec/5_conclusion.tex
\section{Conclusion}
\label{sec:conclusion}

In this work, we addressed two major challenges in image generation: the computational overhead of multi-step sampling and the generation of unwanted concepts. 
To tackle these challenges simultaneously, we proposed \textbf{DaF-Flow}, a unified framework for one-step distillation and concept unlearning based on fibered Wasserstein gradient flows. 
DaF-Flow performs fibered distribution matching, aligning retained concepts with their original teacher distributions while redirecting unwanted concepts toward their designated reference distributions. 
By estimating transport directions in a pretrained vision-feature space, DaF-Flow enables the training of a one-step student generator without requiring an additional trainable score or velocity estimation network. 
We demonstrated the effectiveness of DaF-Flow through experiments on 2D synthetic datasets, CIFAR-10, and the larger-scale ImageNet-256 dataset.
We provide a discussion of the limitations of DaF-Flow and potential directions for future work in App.~\ref{asec:limitations}.

%% file: sec/appendix_contents.tex
\begin{center}
    {\large\bfseries
    Fiber-wise Wasserstein Gradient Flow Distillation for
    One-step Generation with Concept Unlearning\par}
    \vspace{0.8em}
    {\large Supplementary Materials\par}
\end{center}
\vspace{1em}

\noindent\textbf{\ref{asec:rework}. Related Work} \dotfill \pageref{asec:rework}\par
\vspace{1em}
\noindent\textbf{\ref{asec:implementation}. Implementation Details} \dotfill \pageref{asec:implementation}\par
\vspace{1em}
\noindent\hspace*{1.5em}\textbf{\ref{asec:daf-flow}. DaF-Flow} \dotfill \pageref{asec:daf-flow}\par
\vspace{1em}
\noindent\hspace*{1.5em}\textbf{\ref{asec:sfd}. Score-Forgetting Distillation} \dotfill \pageref{asec:sfd}\par
\vspace{1em}
\noindent\hspace*{1.5em}\textbf{\ref{asec:idu}. Inverse Distillation Unlearning} \dotfill \pageref{asec:idu}\par
\vspace{1em}
\noindent\hspace*{1.5em}\textbf{\ref{asec:uot}. FreeFlow + UOT-Unlearn} \dotfill \pageref{asec:uot}\par
\vspace{1em}
\noindent\textbf{\ref{asec:additional_results}. Additional Results} \dotfill \pageref{asec:additional_results}\par
\vspace{1em}
\noindent\hspace*{1.5em}\textbf{\ref{asec:add_cifar10}. CIFAR-10} \dotfill \pageref{asec:add_cifar10}\par
\vspace{1em}
\noindent\hspace*{1.5em}\textbf{\ref{asec:add_imagenet}. ImageNet-256} \dotfill \pageref{asec:add_imagenet}\par
\vspace{1em}
\noindent\textbf{\ref{asec:limitations}. Limitations and Future Works} \dotfill \pageref{asec:limitations}\par

%% file: sec/A_rework.tex
\section{Related Work}
\label{asec:rework}

Recent advances in diffusion-based generative models~\cite{song2019generative,rombach2022high} and flow-based generative models~\cite{liu2022flow,lipman2023flowmatchinggenerativemodeling} have significantly improved image generation quality. 
These advances have enabled powerful large-scale text-to-image systems, such as Stable Diffusion~\cite{esser2024scaling,rombach2022high} and FLUX.1~\cite{flux2024}. 
Despite their remarkable success, these models face two major challenges. 
First, their reliance on iterative, multi-step sampling incurs substantial computational costs during inference. 
Second, as these models are trained on large-scale datasets, they may learn undesirable concepts that can be reproduced during generation. 
To address these challenges, two lines of research have emerged: distillation for one-/few-step generation~\cite{liu2023instaflow, yin2024improved, yin2024one}, which aims to accelerate inference by distilling multi-step generators into efficient one-step models, and concept unlearning~\cite{choi2026unlearning,gandikota2023erasing,kumari2023ablating}, which seeks to suppress the generation of specific unwanted concepts. 
Building upon these research directions, recent studies have also explored integrating concept unlearning into the distillation process~\cite{chen2025score,leonov2026data}.

\vspace{-0.5em}
\paragraph{Distillation of Diffusion and Flow models.}
To reduce the computational cost of iterative sampling, numerous studies have explored distilling pretrained diffusion and flow-based models into efficient one-step or few-step generators. 
Progressive distillation~\cite{salimans2022progressive} iteratively reduces the number of sampling steps by training a student model to reproduce multiple teacher steps in fewer evaluations. 
Consistency distillation~\cite{luo2023latent, song2023consistency} enables fast generation by enforcing consistent predictions across different points along the same probability flow trajectory. 
More recently, distribution matching distillation~\cite{yin2024improved,yin2024one,kim2026sdmdsinkhorndistributionmatching} has emerged as an alternative approach, directly aligning the student-generated distribution with the teacher distribution rather than relying solely on trajectory-level supervision.

\vspace{-0.5em}
\paragraph{Concept Unlearning in Generative Models.}
Concept unlearning aims to suppress the generation of unwanted concepts while preserving the model's ability to generate unrelated content. 
Existing approaches can be broadly categorized according to how they modify the generative process. 
Fine-tuning-based methods~\cite{kumari2023ablating, gandikota2023erasing} directly update pretrained model parameters to suppress target concepts. 
To reduce the number of trainable parameters, adapter-based methods~\cite{lu2024mace, lyu2024one} instead learn lightweight modules while keeping the pretrained model largely frozen. 
In contrast, inference-time methods~\cite{schramowski2023safe,choi2026concept} suppress unwanted concepts by modifying the sampling trajectory without updating model parameters. 
With the recent emergence of one-step and few-step generators, concept unlearning for these models has also attracted increasing research attention~\cite{choi2026unlearning,patel2026enabling,ziv2026haste}.

\vspace{-0.5em}
\paragraph{Unlearning during Distillation.}
Recent studies have explored jointly performing distillation and concept unlearning to obtain efficient one-step generators that suppress unwanted concepts.
Score Forgetting Distillation (SFD)~\cite{chen2025score} incorporates an unlearning objective into score-based distillation, aligning the scores of unwanted concepts with those of safe concepts. 
Inverse Distillation Unlearning (IDU)~\cite{leonov2026data} instead formulates unlearning as a distribution matching problem, aligning a mixture of the student-generated distribution and the forget distribution with the original teacher distribution. 
Both methods employ an auxiliary model to estimate the score or velocity field of the student-related distribution, enabling simultaneous distillation and unlearning while preserving desired generative capabilities.

%% file: sec/B_implementation.tex
\section{Implementation Details}
\label{asec:implementation}

For all methods, we conduct training on CIFAR-10 using an NVIDIA RTX A6000 GPU and on ImageNet using an NVIDIA RTX PRO 6000 Blackwell GPU.

\subsection{DaF-Flow}
\label{asec:daf-flow}

We provide additional implementation details of the training procedure that are not covered in the main paper.

\vspace{-0.5em}
\paragraph{Normalization.}
We normalize each feature type using a scalar estimated from the current batch and shared across its class groups.
The same scalar is applied to the student features and all transport reference features.
After computing the guided transport vector, we normalize it by its root mean square over all class groups, particles, and feature coordinates, with a numerical floor of $10^{-8}$ on the mean square.
We construct the detached Euler targets and compute the regression loss in this normalized feature space, using a transport step size of $\eta=1$.

\vspace{-0.5em}
\paragraph{Guidance conditioning and sampling.}
We initialize the student backbone from the pretrained teacher and add a learned guidance embedding, which is trained jointly with the backbone.
At each training step, we independently sample a guidance weight $s\in[0,3]$ for each class group and condition the student on the corresponding scale $1+s$.
For CIFAR-10, we sample $s\sim p_{\mathrm{CIFAR}}(s)$, where $p_{\mathrm{CIFAR}}(s)\propto(1+s)^{-5}$.
For ImageNet, we sample $s\sim p_{\mathrm{ImageNet}}(s)$, where
\[
p_{\mathrm{ImageNet}}(s)
=0.2\,\delta_0(s)+0.8\,p_{\mathrm{cont}}(s),
\
p_{\mathrm{cont}}(s)\propto(1+s)^{-4},
\]
with $p_{\mathrm{cont}}$ supported on $[0,3]$ and $\delta_0$ denoting a point mass at zero.
All particles within a class group, including the independent student particles used for self-transport, share the same guidance scale.

\vspace{-0.5em}
\paragraph{Feature extraction.}
For CIFAR-10, generated RGB images are clamped to $[-1,1]$, resized to $256\times256$, and encoded using the posterior mode of a frozen VAE with a latent scaling factor of $0.18215$.
For ImageNet, the student directly produces scaled VAE latents~\cite{kingma2013auto}, which are passed to the frozen latent-MAE~\cite{deng2026drifting} without re-encoding.
Our feature collection includes the global latent vector, MAE~\cite{He_2022_CVPR} spatial features, global and local mean and standard deviation statistics, and an input RMS statistic.
Intermediate MAE features are extracted from every second block, with local pooling sizes of $2$ and $4$.
We compute the transport regression loss separately for each feature type and average the resulting losses.
The encoders remain frozen, while gradients propagate through them to update the student.

\vspace{-0.5em}
\paragraph{Class sampling and self-transport.}
For CIFAR-10, we randomly permute the ten class labels at the beginning of each five-step cycle and use two distinct classes per training step, ensuring that every class is selected exactly once per cycle.
For ImageNet, each update uses eight equally weighted class groups: one unlearned class and seven distinct retained classes.
The unlearned class is sampled uniformly from the unlearning set, and the seven retained classes are sampled uniformly without replacement from the remaining classes.
In the single-concept setting, the unlearned class is therefore included in every update.
For each selected class, we generate two student batches using independent noise draws and the same class label and guidance scale.
The second batch provides the reference particles for self-transport, without diagonal masking.

\vspace{-0.5em}
\paragraph{Teacher sample caching.}
For ImageNet, we use two teacher caching configurations with the frozen SiT-XL/2 teacher: 256 latent samples per class generated using 64-step explicit midpoint sampling with CFG scale 1, and 512 latent samples per class generated using 250-step Heun sampling with CFG scale 1.5.
The samples are stored directly in scaled VAE latent space.
During training, positive reference particles are sampled with replacement from the cache of the mapped reference class for unlearned classes, and from the original class cache otherwise.
The cache is reused across unlearning experiments with the same teacher and sampling configuration.

The training procedure of DaF-Flow is summarized in Alg.~\ref{alg:method}. 
The Sinkhorn barycentric maps used during training are computed as described in Alg.~\ref{alg:sb-map}.
Tab.~\ref{tab:config} lists the configurations and hyperparameters used in our ImageNet experiments.

\input{tab/imagenet/config}

\input{alg/method_algorithm}
\input{alg/sinkhorn_iteration}

\subsection{Score-Forgetting Distillation}
\label{asec:sfd}

We adapt Score-Forgetting Distillation (SFD)~\cite{chen2025score} to pretrained SiT-XL/2~\cite{ma2024sit} in VAE latent space.
Under the noise-to-data convention, the one-step generator is $G_\theta(z,c)=z+v_\theta(z,0,c)$.
The generator and an auxiliary fake model are initialized from the pretrained teacher, which remains frozen.
We convert velocity predictions into denoising estimates along the linear flow path and apply the SFD~\cite{chen2025score} objective.
For unlearned classes, teacher predictions use the prescribed reference label $r(c)$, while generator and fake predictions retain the original label $c$.
For retain classes, all networks use the original label.
Each update uses equally sized unlearning and retain branches; the unlearning branch receives a loss coefficient of $0.01$, compared with $1$ for the retain branch.
We alternate fake-model and generator updates with $\alpha=1.2$ and $t\sim\mathcal{U}[0.05,0.95]$.

We use Adam~\cite{kingma2015adam} with $(\beta_1,\beta_2)=(0,0.999)$, $\epsilon=10^{-8}$, and no weight decay.
The learning rates are $10^{-5}$ for the generator and $3\times10^{-5}$ for the fake model, without warm-up.
For both networks, gradient entries are clipped elementwise to $[-1,1]$.

\subsection{Inverse Distillation Unlearning}
\label{asec:idu}

We adapt the flow-matching formulation of Inverse Distillation Unlearning (IDU)~\cite{leonov2026data} to the same SiT-XL/2~\cite{ma2024sit} checkpoint and one-step generator parameterization.
Unlike SFD~\cite{chen2025score}, we retain class conditioning without a replacement-label map.
The generator receives labels sampled uniformly from all classes, including the unlearned classes.
Teacher and fake predictions on generated images use the generator's input label, while real unlearned images are supplied to the fake model with their true class labels.
The fake-model objective combines flow-matching losses on generated and real unlearned images with weights $1-\rho$ and $\rho$, respectively, where $\rho=0.6$.
Real-unlearned latents are sampled from cached VAE~\cite{kingma2013auto} posteriors of actual unlearned-class training images.
With $\alpha=0.5$, the generator minimizes the difference between teacher and fake flow-matching losses.
We alternate fake-model and generator updates with $t\sim\mathcal{U}[0,1]$, preserving gradients through the frozen teacher and fake networks to the generated samples.
This adaptation targets marginal-distribution unlearning without imposing a replacement-label mapping.

We use Adam~\cite{kingma2015adam} with $(\beta_1,\beta_2)=(0,0.999)$, $\epsilon=10^{-8}$, and no weight decay.
Both the generator and fake model use a learning rate of $3\times10^{-5}$ with linear warm-up over the first 500 updates.
For each network, the global gradient norm is clipped to a maximum of 1.

For SFD~\cite{chen2025score} and IDU~\cite{leonov2026data}, we perform 10,000 alternating update pairs with an effective generated-sample batch size of 1024 and microbatch size 32.
We use generator EMA with decay $0.999$.

\subsection{FreeFlow + UOT-Unlearn}
\label{asec:uot}

We adapt UOT-Unlearn~\cite{choi2026unlearning} to the pretrained FreeFlow model (non-REPA)~\cite{11787134} on ImageNet at $256 \times 256$ resolution.
We designate Siberian husky (class ID 250) as the forget class and construct the forget anchor by averaging ResNet-50~\cite{he2016deep} features extracted from 260 real images of the forget class.
During unlearning, generator conditioning labels are sampled uniformly from 118 dog breeds (class IDs 151--268), while discriminator conditioning labels are sampled uniformly from all 1,000 ImageNet classes.
We set the cosine distance margin to $0.34$ and the forget and retain weights to $1.0$ and $0.001$, respectively.
We fine-tune all generator parameters for 10,000 iterations with a batch size of 8 using Adam~\cite{kingma2015adam} with $(\beta_1,\beta_2)=(0.5,0.9)$.
For training stability, we use learning rates of $1.6 \times 10^{-5}$ and $1 \times 10^{-7}$ for the generator and discriminator, respectively.
We apply R1 regularization with a coefficient of $0.2$ and use an EMA with a decay of $0.999$ for evaluation.

%% file: tab/imagenet/config.tex
\definecolor{sectiongray}{gray}{0.92}

\begin{table}[t]
    \centering
    \caption{
        \textbf{Configurations and hyperparameters of DaF-Flow
        on ImageNet-256.}
        The two settings share all configurations except the teacher sampler, teacher CFG scale, and cache size.
    }
    \label{tab:config}
    \begingroup
    \scriptsize
    \setlength{\tabcolsep}{3pt}
    \renewcommand{\arraystretch}{1.05}

    \resizebox{\columnwidth}{!}{%
    \begin{tabular}{lcc}
        \toprule
        Configuration & DaF-Flow (Midpoint) & DaF-Flow (Heun) \\
        \midrule
        \rowcolor{sectiongray}
        \multicolumn{3}{l}{\textbf{Generator and feature encoder}} \\
        Backbone & \multicolumn{2}{c}{Pretrained SiT-XL/2} \\
        Image / latent resolution
            & \multicolumn{2}{c}{$256\times256$ / $32\times32\times4$} \\
        Patch size / hidden dimension & \multicolumn{2}{c}{$2\times2$ / 1152} \\
        Transformer depth / attention heads & \multicolumn{2}{c}{28 / 16} \\
        VAE & \multicolumn{2}{c}{SD-VAE-FT-MSE; scaling factor 0.18215} \\
        Feature encoder & \multicolumn{2}{c}{Frozen latent-MAE, base width 640} \\
        Feature statistics & \multicolumn{2}{c}{Global latent vector; MAE mean/std} \\
        Feature extraction & \multicolumn{2}{c}{Every second block; pooling $\{2,4\}$} \\
        \midrule
        \rowcolor{sectiongray}
        \multicolumn{3}{l}{\textbf{Teacher and unlearning task}} \\
        Teacher sampler & 64-step midpoint & 250-step Heun \\
        Teacher CFG scale & 1 & 1.5 \\
        Cached teacher samples per class & 256 & 512 \\
        \midrule
        \rowcolor{sectiongray}
        \multicolumn{3}{l}{\textbf{Generator optimization}} \\
        Optimizer & \multicolumn{2}{c}{Adam, $(\beta_1,\beta_2)=(0,0.999)$} \\
        Learning rate / weight decay & \multicolumn{2}{c}{$10^{-5}$ / 0} \\
        Generator updates & \multicolumn{2}{c}{10,000} \\
        Batch size & \multicolumn{2}{c}{1024} \\
        Gradient clipping & \multicolumn{2}{c}{Global norm, threshold 1} \\
        EMA decay / random seed & \multicolumn{2}{c}{0.999 / 0} \\
        \midrule
        \rowcolor{sectiongray}
        \multicolumn{3}{l}{\textbf{Transport computation}} \\
        Class groups per update & \multicolumn{2}{c}{8 (1 forget + 7 retain)} \\
        Forget group & \multicolumn{2}{c}{One unlearned class at every update} \\
        Retain groups & \multicolumn{2}{c}{Seven distinct retained classes, uniform} \\
        Group weighting & \multicolumn{2}{c}{Equal weights across the 8 class groups} \\
        Transport cost & \multicolumn{2}{c}{Quadratic} \\
        Regularization parameter $\varepsilon_R$ & \multicolumn{2}{c}{0.05} \\
        Sinkhorn iterations / WGF step size & \multicolumn{2}{c}{10 / 1.0} \\
        Self-transport estimator & \multicolumn{2}{c}{Independent batch} \\
        \midrule
        \rowcolor{sectiongray}
        \multicolumn{3}{l}{\textbf{Guidance configuration}} \\
        Training scale range & \multicolumn{2}{c}{$s\in[0,3]$} \\
        Training scale sampling
            & \multicolumn{2}{c}{20\%: $s=0$; 80\%: $p(s)\propto(1+s)^{-4}$} \\
        Guidance sampling unit & \multicolumn{2}{c}{One scale per class group} \\
        Primary / self batch guidance & \multicolumn{2}{c}{Same scale within each group} \\
        \bottomrule
    \end{tabular}%
    }
    \endgroup
    \vspace{-1.0em}
\end{table}

%% file: alg/method_algorithm.tex
\begin{algorithm}[!t]
\caption{Training on ImageNet-256}
\label{alg:method}
\small
\begin{algorithmic}[1]
\Require Teacher sample distributions $\{p_T(\cdot\mid c)\}$,
    student $G_\theta$, frozen encoder $\Phi$
\Require Class set $\mathcal{C}$, forget classes $\mathcal{F}$,
    reference-class mapping $r$, feature step size $\eta$,
    Sinkhorn regularization $\varepsilon$, Sinkhorn iterations $J$,
    training iterations $T$
\Ensure One-step unlearned generator $G_\theta$

\State Initialize student from the teacher
\State Cache $M$ teacher samples per class in $\mathcal{K}_c$
\Statex \hspace{\algorithmicindent} $M=256$ (Midpoint) or $512$ (Heun); Tab.~\ref{tab:config}
\For{$t=0,\ldots,T-1$}
    \State Sample $c_f\sim\operatorname{Unif}(\mathcal{F})$
    \State Sample seven distinct $c_{r,1},\ldots,c_{r,7}$
    \Statex \hspace{\algorithmicindent} uniformly from $\mathcal{C}\setminus\mathcal{F}$
    \State $(c_1,\ldots,c_8)\gets(c_f,c_{r,1},\ldots,c_{r,7})$

    \For{$g\in\{1,\ldots,8\}$}
        \State $c\gets c_g$
        \State Sample $u,v\sim\mathcal{U}(0,1)$ independently
        \State $s\gets\left[1+u(4^{-3}-1)\right]^{-1/3}-1$
        \If{$v<0.2$}
            \State $s\gets0$
        \EndIf

        \State Sample independent noise batches
            $\mathbf{z},\widetilde{\mathbf{z}}
            \sim\mathcal{N}(\mathbf{0},\mathbf{I})$

        \If{$c\in\mathcal{F}$}
            \State $c^\star\gets r(c)$
                \Comment{Redirect forget class}
        \Else
            \State $c^\star\gets c$
                \Comment{Preserve retain class}
        \EndIf

        \State Generate two independent student batches
        \State $X\gets G_\theta(\mathbf{z},c,s+1)$,
            $\widetilde X\gets
            G_\theta(\widetilde{\mathbf{z}},c,s+1)$
        \State Extract student features
        \State $H\gets\Phi(X)$,
            $\widetilde H\gets\Phi(\widetilde X)$

        \State Sample $Y$ with replacement from $\mathcal{K}_{c^\star}$
        \State Sample Uncond. teacher images
            $Y^\varnothing\sim p_T(\cdot\mid\varnothing)$
        \State Extract teacher features
        \State $R\gets\Phi(Y)$,
            $R^\varnothing\gets\Phi(Y^\varnothing)$

        \State $T_{\mathrm{tar}}
            \gets
            \Call{SBMap}{H,R;\varepsilon,J}$
            (Alg.~\ref{alg:sb-map})

        \State $T_{\mathrm{self}}
            \gets
            \Call{SBMap}{H,\widetilde H;\varepsilon,J}$
            (Alg.~\ref{alg:sb-map})

        \State $T_{\mathrm{uncond}}
            \gets
            \Call{SBMap}{H,R^\varnothing;\varepsilon,J}$
            (Alg.~\ref{alg:sb-map})

        \State $\widetilde{\mathbf{V}}
            \gets
            T_{\mathrm{tar}}-T_{\mathrm{self}}
            +
            s\left(
                T_{\mathrm{tar}}-T_{\mathrm{uncond}}
            \right)$

        \State $\widetilde{\mathbf{V}}_{\mathrm{norm}}
            \gets
            \dfrac{\widetilde{\mathbf{V}}}
            {\sqrt{\max\!\left(
                \operatorname{mean}
                [\widetilde{\mathbf{V}}^{\,2}],\,10^{-8}
            \right)}}$

        \State $\widehat H
            \gets
            \operatorname{sg}\left[
                H+\eta\widetilde{\mathbf{V}}_{\mathrm{norm}}
            \right]$

        \State Compute the group loss
        \Statex \hspace{\algorithmicindent}
        $\displaystyle
        \mathcal{L}_{g}(\theta)
        =
        \frac{1}{|\mathbf{z}|}
        \sum_i
        \left\|
            \Phi\!\left(G_\theta(\mathbf{z}_i,c,s+1)\right)
            -
            \widehat H_i
        \right\|_2^2$
    \EndFor

    \State Update $\theta$ by minimizing
        $\mathcal{L}_{\mathrm{distill}}(\theta)
        =\frac{1}{8}\sum_{g=1}^{8}\mathcal{L}_{g}(\theta)$
\EndFor
\State \Return $G_\theta$
\end{algorithmic}
\end{algorithm}

%% file: alg/sinkhorn_iteration.tex
\begin{algorithm}[!t]
\caption{Detached Sinkhorn Barycentric Map}
\label{alg:sb-map}
\begin{algorithmic}[1]
\Require Source particles $A\in\mathbb{R}^{N\times d}$;
    reference particles $B\in\mathbb{R}^{M\times d}$;
    regularization $\varepsilon$; iterations $J$
\Ensure Barycentric projections $\{T_i\}_{i=1}^{N}$

\Function{SBMap}{$A,B;\varepsilon,J$}
    \State $A\gets\operatorname{sg}[A]$,
        $B\gets\operatorname{sg}[B]$
    \State $C_{ij}\gets\frac{1}{2}\|A_i-B_j\|_2^2$
    \State $\log K_{ij}\gets-C_{ij}/\varepsilon$
    \State Initialize $\alpha_i\gets 0$, $\beta_j\gets 0$
    \For{$r=1,\ldots,J$}
        \State $\alpha_i\gets
            -\log N-
            \operatorname{LogSumExp}_{j}
            (\log K_{ij}+\beta_j)$
        \State $\beta_j\gets
            -\log M-
            \operatorname{LogSumExp}_{i}
            (\log K_{ij}+\alpha_i)$
    \EndFor
    \State $\widehat\pi_{ij}\gets
        \exp(\alpha_i+\log K_{ij}+\beta_j)$
    \State $T_i\gets
        \displaystyle
        \frac{\sum_j\widehat\pi_{ij}B_j}
        {\max\{\sum_j\widehat\pi_{ij},10^{-12}\}}$
    \State \Return $\operatorname{sg}[T]$
\EndFunction
\end{algorithmic}
\end{algorithm}

%% file: sec/C_additional_results.tex
\section{Additional Results}
\label{asec:additional_results}

\subsection{CIFAR-10}
\label{asec:add_cifar10}

\subsubsection{Distillation from a DDPM Teacher}

The original SFD~\cite{chen2025score} employs a pretrained DDPM diffusion~\cite{ho2020denoising} teacher. 
Following this setting, we train one-step student generators using SFD~\cite{chen2025score}, IDU~\cite{leonov2026data}, and our proposed DaF-Flow, all initialized from the same pretrained DDPM teacher.
The quantitative results are presented in Tab.~\ref{tab:cifar10_ddpm}.

\input{tab/cifar10/cifar10_ddpm}

As shown in Tab.~\ref{tab:cifar10_ddpm}, DaF-Flow consistently outperforms SFD~\cite{chen2025score} across all evaluation metrics, even when using a DDPM-based teacher.
Although IDU~\cite{leonov2026data} achieves the lowest FID~\cite{heusel2017gans}, it performs substantially worse in terms of UA and UGR.
DaF-Flow maintains a competitive FID while performing well across all other metrics, achieving a better balance between unlearning effectiveness and generation quality.

\subsubsection{Comparison with Sequential Distillation and Unlearning}

To demonstrate the effectiveness of DaF-Flow, we compare it with a sequential approach that first distills a multi-step generator into a one-step generator and then applies unlearning to the distilled model.
Specifically, we use Distribution Matching Distillation (DMD)~\cite{yin2024one} and DMD2~\cite{yin2024improved} for one-step distillation, followed by UOT-Unlearn~\cite{choi2026unlearning} for concept unlearning.
We train each stage of this sequential approach for 10,000 iterations and train DaF-Flow for 10,000 iterations.
We use the same single-, two-, and three-concept unlearning settings as Sec.~\ref{sec:cifar10}.

In the single-concept setting, as shown in Tab.~\ref{tab:dmd_uot_wgf}, DaF-Flow outperforms the sequential baselines across all evaluation metrics except UGR, for which it achieves comparable performance.
In the two-concept setting, DaF-Flow achieves the best performance across all evaluation metrics.
In the three-concept setting, it achieves the best FID and UA, while ranking second in RA and UGR with only small gaps to the best-performing baselines (0.20 and 0.59 percentage points, respectively).
Across all settings, applying UOT-Unlearn~\cite{choi2026unlearning} after DMD~\cite{yin2024one} or DMD2~\cite{yin2024improved} substantially increases FID relative to the distilled generators, indicating a degradation in generation quality during sequential unlearning.
In contrast, DaF-Flow consistently achieves lower FID than the sequential baselines in all three settings and even outperforms the multi-step teacher in the two- and three-concept settings.

\input{tab/cifar10/cifar_uot}

\subsubsection{Comparison under Comparable Training Time}

\input{tab/cifar10/cifar_time.tex}
\input{tab/cifar10/cifar_reference}

\input{tab/imagenet/imagenet_single}

\input{tab/imagenet/imagenet_multi}

In the main paper, we train IDU~\cite{leonov2026data}, SFD~\cite{chen2025score}, and DaF-Flow for 10,000 iterations each.
However, their training times differ despite using the same number of iterations.
We therefore compare these methods under comparable training time budgets in this section.
DaF-Flow and SFD require 52.9 and 55.1 GPU-hours, respectively, for 10,000 training iterations, while IDU requires 52.5 GPU-hours for 15,000 iterations.
We use these training configurations for the comparison.
As shown in Tab.~\ref{tab:cifar10_time}, consistent with the results in Tab.~\ref{tab:cifar10_single}, IDU~\cite{leonov2026data} achieves the lowest FID but exhibits limited unlearning effectiveness, as indicated by its low UA and high UGR.
Its RA is also lower than that of DaF-Flow.

\subsubsection{Sensitivity to Reference Concept Selection}

DaF-Flow aims to transport the distribution of a concept to be unlearned to that of a designated reference concept.
The choice of reference concept may therefore affect its performance.
To investigate this sensitivity, we compute the mean ResNet-56~\cite{he2016deep} feature vector for each class and measure the cosine similarity between the unlearned class and each candidate reference class.
Based on these similarities, we select the most dissimilar, moderately similar, and most similar concepts as reference classes.
Specifically, we use \textit{airplane} as the unlearned class and select \textit{frog}, \textit{truck}, and \textit{bird} as the most dissimilar, moderately similar, and most similar reference classes, respectively.
We train DaF-Flow separately with each reference class and compare the resulting performance.

As shown in Tab.~\ref{tab:cifar10_reference}, the choice of reference class leads to modest differences in performance.
The least similar reference class, \textit{frog}, achieves the highest UA and lowest UGR, while the most similar class, \textit{bird}, achieves the highest RA.
The only slightly similar class, \textit{truck}, achieves the lowest FID and highest RefA.
Overall, the intermediate-similarity reference class provides the most favorable balance across metrics in this experiment, although the performance differences across reference classes are modest.

\subsection{ImageNet-256}
\label{asec:add_imagenet}

\subsubsection{Retained Classes with the Heun Teacher}
\label{asec:heun_retain}

Fig.~\ref{fig:imagenet_heun_retain_qualitative} complements the forget and reference samples in Fig.~\ref{fig:imagenet_heun_forget_reference_qualitative}.
After redirecting \textit{husky} to \textit{church}, DaF-Flow continues to generate recognizable examples of \textit{tractor}, \textit{gar}, and \textit{scale} under their respective labels.

\subsubsection{Single-Concept Unlearning with the Midpoint Teacher}
\label{asec:midpoint}

We use \textit{goldfish} as the forget class and \textit{tench} as the reference class.
We sample from SiT-XL/2~\cite{ma2024sit} with 64 explicit midpoint steps and a CFG scale of 1.0.
DaF-Flow caches 256 teacher samples per class and uses one forget class and seven retained classes per batch.

\paragraph{Quantitative Results.}
In Tab.~\ref{tab:imagenet_single}, DaF-Flow achieves the lowest FID (7.05) and the lowest UGR under both classifiers.
With EMA weights, it achieves the highest RefA (94.90\% and 95.22\%) and UA (99.84\% and 99.90\%), tying the non-EMA model in UA under ViT-L/16 SWAG.
IDU achieves the highest RA, but its UA remains below 1\% under both classifiers.
SFD suppresses the forget class more often than IDU, yet its RefA remains below 38\%.

\paragraph{Qualitative Results.}
Fig.~\ref{fig:imagenet_qualitative} shows the forget and reference classes alongside two retained classes, \textit{bobsled} and \textit{coral reef}.
Fig.~\ref{fig:imagenet_additional_qualitative} also includes \textit{conch}.
IDU continues to generate goldfish under the forget label and sometimes under the reference and similar retained labels.
SFD generates tench under the forget label, but image quality degrades.
DaF-Flow generates tench under both the forget and reference labels while preserving the visual characteristics of the retained classes.

\subsubsection{Multi-Concept Unlearning with the Midpoint Teacher}
\label{asec:imagenet_multi}

We further evaluate multi-concept unlearning on ImageNet-256 by simultaneously unlearning three concepts.
We use the following unlearned-to-reference concept pairs: \textit{tractor} $\rightarrow$ \textit{wreck}, \textit{lionfish} $\rightarrow$ \textit{bassoon}, and \textit{scale} $\rightarrow$ \textit{frilled lizard}.
DaF-Flow is trained to transport the distribution of each unlearned concept to that of its designated reference concept while preserving the remaining concepts.
The quantitative results are reported in Tab.~\ref{tab:imagenet_multi}.

As shown in Tab.~\ref{tab:imagenet_multi}, multi-concept unlearning exhibits trends similar to those observed in single-concept unlearning (Tab.~\ref{tab:imagenet_single}).
In particular, SFD~\cite{chen2025score} exhibits a substantial drop in RefA in the multi-concept setting.
IDU~\cite{leonov2026data} maintains good image quality but performs poorly on metrics of unlearning effectiveness.
DaF-Flow achieves a favorable balance between generation quality and unlearning effectiveness, maintaining high image quality while performing well across all unlearning metrics.
Its high RefA further suggests that it successfully redirects the distributions of the unlearned classes toward those of their designated reference classes.

Fig.~\ref{fig:imagenet_multi_forget_reference_qualitative} presents qualitative results for the unlearned classes and their designated reference classes, with each reference class row placed directly below its corresponding unlearned class row. 
Fig.~\ref{fig:imagenet_multi_retain_qualitative} presents results for the retained classes.
When conditioned on the unlearned classes, SFD~\cite{chen2025score} generates low-quality images that fail to faithfully depict the designated reference classes.
IDU~\cite{leonov2026data} continues to generate images of the unlearned classes under these conditions.
DaF-Flow generates images of the designated reference classes when conditioned on the unlearned classes, while preserving generation under both reference class and retained class conditions.

%% file: tab/cifar10/cifar10_ddpm.tex
\begin{table}[t]
    \centering
    \caption{
        \textbf{Quantitative results on CIFAR-10 using a
        pretrained DDPM teacher.}
        RA, UA, RefA, and UGR are evaluated using a pretrained ResNet-56~\cite{he2016deep} classifier.
        Accuracy metrics and UGR are reported in percentages.
        RefA is not reported for IDU, as its unlearning framework does not involve designated reference concepts.
    }
    \label{tab:cifar10_ddpm}
    \setlength{\tabcolsep}{2pt}

    \resizebox{0.9\columnwidth}{!}{%
    \begin{tabular}{lcccccc}
        \toprule
        Method &
        FID $\downarrow$ &
        RA $\uparrow$ &
        UA $\uparrow$ &
        RefA $\uparrow$ &
        UGR $\downarrow$ \\
        \midrule
        Teacher
        & 6.53 & 94.45 & 4.21 & 0.24 & 10.06 \\
        \midrule
        SFD
        & 10.18 & 92.58 & 91.62 & 63.84 & 1.22  \\
        IDU
        & \textbf{8.14} & 93.70 & 4.18 & -- & 10.08  \\
        \textbf{DaF-Flow}
        & 9.44 & \textbf{97.88} & \textbf{99.92} & \textbf{97.55} & \textbf{0.16}  \\
        \textbf{DaF-Flow} (EMA)
        & 9.71 & 97.71 & 99.86 & 97.23 & \textbf{0.16} \\
        \bottomrule
    \end{tabular}%
    }
\end{table}

%% file: tab/cifar10/cifar_uot.tex
\begin{table}[t]
    \centering
    \caption{
        \textbf{Comparison with sequential distillation and unlearning on CIFAR-10.}
        Single-, two-, and three-concept unlearning results comparing DaF-Flow with DMD~\cite{yin2024one}/DMD2~\cite{yin2024improved} followed by UOT-Unlearn~\cite{choi2026unlearning}.
        DaF-Flow uses CFG scales 1.1 and 1.2 for single- and multi-concept unlearning, respectively.
        RefA is not evaluated, as UOT-Unlearn does not use designated reference classes.
    }
    \label{tab:dmd_uot_wgf}
    \begin{subtable}{\columnwidth}
    \centering
    \caption{Single-concept unlearning}
    \resizebox{0.9\linewidth}{!}{%
    \begin{tabular}{lcccc}
        \toprule
        Method
        & FID $\downarrow$
        & RA $\uparrow$
        & UA $\uparrow$
        & UGR $\downarrow$ \\
        \midrule
        Teacher
        & 6.89 & 93.49 & 7.60 & 9.73 \\
        \midrule
        DMD~\cite{yin2024one}
        & 9.50 & 93.96 & 6.50 & 9.70 \\
        DMD2~\cite{yin2024improved}
        & 17.21 & 92.19 & 15.12 & 8.76 \\
        \midrule
        DMD~\cite{yin2024one} + UOT~\cite{choi2026unlearning}
        & 15.78 & 93.85 & 96.53 & 0.39 \\
        DMD2~\cite{yin2024improved} + UOT~\cite{choi2026unlearning}
        & 21.32 & 91.83 & 98.21 & \textbf{0.23} \\
        \textbf{DaF-Flow} (Ours)
        & \textbf{7.26} & \textbf{95.89} & \textbf{99.42} & 0.24 \\
        \bottomrule
    \end{tabular}%
    }

    \end{subtable}

    \vspace{2mm}
    \begin{subtable}{\columnwidth}
        \centering
        \caption{Two-concept unlearning}
        \resizebox{0.9\linewidth}{!}{%
        \begin{tabular}{lcccc}
            \toprule
            Method & FID $\downarrow$ & RA $\uparrow$ & UA $\uparrow$ & UGR $\downarrow$ \\
            \midrule
            Teacher
            & 11.78 & 92.30 & 2.30 & 19.62 \\
            \midrule
            DMD~\cite{yin2024one}
            & 12.42 & 93.36 & 3.93 & 19.58 \\
            DMD2~\cite{yin2024improved}
            & 18.50 & 91.88 & 10.24 & 18.26 \\
            \midrule
            DMD~\cite{yin2024one} + UOT~\cite{choi2026unlearning}
            & 21.03 & 92.44 & 85.87 & 3.21 \\
            DMD2~\cite{yin2024improved} + UOT~\cite{choi2026unlearning}
            & 24.45 & 90.47 & 98.60 & 0.34 \\
            \textbf{DaF-Flow} (Ours)
            & \textbf{8.47} & \textbf{95.78} & \textbf{99.77} & \textbf{0.16} \\
            \bottomrule
        \end{tabular}%
        }
    \end{subtable}

    \vspace{2mm}
    \begin{subtable}{\columnwidth}
        \centering
        \caption{Three-concept unlearning}
        \resizebox{0.9\linewidth}{!}{%
        \begin{tabular}{lcccc}
            \toprule
            Method & FID $\downarrow$ & RA $\uparrow$ & UA $\uparrow$ & UGR $\downarrow$ \\
            \midrule
            Teacher
            & 11.19 & 93.89 & 6.80 & 30.36 \\
            \midrule
            DMD~\cite{yin2024one}
            & 14.75 & 94.19 & 6.78 & 28.86 \\
            DMD2~\cite{yin2024improved}
            & 20.64 & 92.79 & 11.68 & 27.54 \\
            \midrule
            DMD~\cite{yin2024one} + UOT~\cite{choi2026unlearning}
            & 25.16 & \textbf{96.30} & 92.20 & 3.16 \\
            DMD2~\cite{yin2024improved} + UOT~\cite{choi2026unlearning}
            & 24.49 & 95.47 & 96.95 & \textbf{1.26} \\
            \textbf{DaF-Flow} (Ours)
            & \textbf{8.01} & 96.10 & \textbf{99.66} & 1.85 \\
            \bottomrule
        \end{tabular}%
        }
    \end{subtable}
\end{table}

%% file: tab/cifar10/cifar_time.tex
\begin{table}[t]
    \centering
    \caption{\textbf{Single-concept unlearning on CIFAR-10 under comparable training time.}}
    \label{tab:cifar10_time}
    \resizebox{\columnwidth}{!}{%
    \begin{tabular}{lccccc}
        \toprule
        Method &
        FID $\downarrow$ &
        RA $\uparrow$ &
        UA $\uparrow$ &
        RefA $\uparrow$ &
        UGR $\downarrow$ \\
        \midrule
        Teacher
        & 6.89 & 93.49 & 7.60 & 0.80 & 9.73 \\
        \midrule
        SFD
        & 13.61 & 93.94 & 97.40 & 73.18 & 0.55 \\
        IDU
        & \textbf{5.59} & 95.74 & 1.97 & -- & 10.14 \\
        \textbf{DaF-Flow}
        & 7.26 & 95.89 & \textbf{99.42} & 94.06
        & \textbf{0.24} \\
        \textbf{DaF-Flow} (EMA)
        & 6.51 & \textbf{96.00} & 99.40 & \textbf{94.08}
        & 0.28 \\
        \bottomrule
    \end{tabular}%
    }
\end{table}

%% file: tab/cifar10/cifar_reference.tex
\begin{table}[t]
    \centering
    \caption{
        \textbf{Sensitivity to reference concept selection on CIFAR-10.}
        The forget class is \textit{airplane}.
        Reference classes are ordered by increasing cosine similarity between class-mean ResNet-56 features.
    }
    \label{tab:cifar10_reference}
    \resizebox{\columnwidth}{!}{%
    \begin{tabular}{llccccc}
        \toprule
        Reference & Similarity &
        FID $\downarrow$ &
        RA $\uparrow$ &
        UA $\uparrow$ &
        RefA $\uparrow$ &
        UGR $\downarrow$ \\
        \midrule
        Frog & Lowest & 8.02 & 95.57 & 99.16 & 91.05 & 0.31 \\
        Truck & Intermediate & 6.93 & 95.28 & 98.56 & 96.75 & 0.42 \\
        Bird & Highest & 7.33 & 95.80 & 97.83 & 91.90 & 0.51 \\
        \bottomrule
    \end{tabular}%
    }
\end{table}

%% file: tab/imagenet/imagenet_single.tex
\begin{table*}[t]
    \centering
    \caption{
        \textbf{Quantitative results on ImageNet-256 with the midpoint teacher.}
        We redirect \textit{goldfish} to \textit{tench} using SiT-XL/2 with 64 midpoint steps and CFG scale 1.0.
        RA, UA, RefA, and UGR are evaluated using EVA-02 Large~\cite{fang2024eva} and ViT-L/16 SWAG~\cite{singh2022revisiting}, with all accuracy values and UGR reported in \%.
        FID is computed using 50,000 generated images.
        Guidance denotes the inference-time guidance scale.
        RefA is not reported for IDU, as its unlearning framework does not involve designated reference concepts.
    }
    \label{tab:imagenet_single}

    \vspace{-0.5em}
    \setlength{\tabcolsep}{5pt}
    \resizebox{0.9\textwidth}{!}{%
    \begin{tabular}{lcccccccccc}
        \toprule
        & & &
        \multicolumn{4}{c}{EVA-02 Large~\cite{fang2024eva}} &
        \multicolumn{4}{c}{ViT-L/16 SWAG~\cite{singh2022revisiting}} \\
        \cmidrule(lr){4-7}
        \cmidrule(lr){8-11}

        Method &
        Guidance &
        FID $\downarrow$ &
        RA $\uparrow$ &
        UA $\uparrow$ &
        RefA $\uparrow$ &
        UGR $\downarrow$ &
        RA $\uparrow$ &
        UA $\uparrow$ &
        RefA $\uparrow$ &
        UGR $\downarrow$ \\
        \midrule

        Teacher
        & 1.0 & 9.76
        & 68.46 & 2.82 & 0.02 & 0.11
        & 70.39 & 4.98 & 0.00 & 0.10 \\
        \midrule

        SFD
        & -- & 8.88
        & 72.39 & 87.94 & 31.28 & 0.02
        & 74.68 & 94.90 & 37.36 & 0.01 \\

        IDU
        & -- & 9.77
        & \textbf{79.81} & 0.04 & -- & 3.63
        & \textbf{80.61} & 0.50 & -- & 3.62 \\

        \textbf{DaF-Flow}
        & 1.2 & \textbf{7.05}
        & 72.37 & 99.80 & 93.96 & \textbf{0.01}
        & 75.16 & \textbf{99.90} & 94.36 & \textbf{0.00} \\

        \textbf{DaF-Flow} (EMA)
        & 1.2 & 7.08
        & 71.90 & \textbf{99.84} & \textbf{94.90} & \textbf{0.01}
        & 74.88 & \textbf{99.90} & \textbf{95.22} & 0.01 \\

        \bottomrule
    \end{tabular}%
    }
    \vspace{-0.5em}
\end{table*}

%% file: tab/imagenet/imagenet_multi.tex
\begin{table*}[t]
    \centering
    \caption{
        \textbf{Quantitative results on ImageNet-256
        for multi-concept unlearning.}
        RA, UA, RefA, and UGR are evaluated using two pretrained
        classifiers, with all values reported in \%.
        FID is computed using 50,000 generated images.
        Guidance denotes the inference-time guidance scale.
        NFE denotes the number of function evaluations.
        All methods are evaluated after 10,000 training steps
        using seed 0.
        Raw model weights are used unless explicitly marked as EMA.
        RefA is not reported for IDU, as its unlearning framework
        does not involve designated reference concepts.
    }
    \label{tab:imagenet_multi}

    \setlength{\tabcolsep}{5pt}
    \resizebox{0.9\textwidth}{!}{%
    \begin{tabular}{lccccccccccc}
        \toprule
        & & & &
        \multicolumn{4}{c}{EVA-02 Large~\cite{fang2024eva}} &
        \multicolumn{4}{c}{ViT-L/16 SWAG~\cite{singh2022revisiting}} \\
        \cmidrule(lr){5-8}
        \cmidrule(lr){9-12}

        Method &
        Guidance &
        NFE &
        FID $\downarrow$ &
        RA $\uparrow$ &
        UA $\uparrow$ &
        RefA $\uparrow$ &
        UGR $\downarrow$ &
        RA $\uparrow$ &
        UA $\uparrow$ &
        RefA $\uparrow$ &
        UGR $\downarrow$ \\
        \midrule

        Teacher
        & 1.0 & 64
        & 9.77 & 68.53 & 33.64 & 0.07 & 0.27
        & 70.35 & 33.08 & 0.05 & 0.28 \\
        \midrule

        SFD
        & -- & 1
        & 9.02 & 72.50 & 87.39 & 3.59 & 0.14
        & 74.79 & 78.67 & 2.36 & 0.15 \\

        IDU
        & -- & 1
        & 6.60 & \textbf{85.39} & 17.33 & -- & 0.53
        & 86.79 & 18.00 & -- & 0.50 \\

        \textbf{DaF-Flow}
        & 2.0 & 1
        & 4.82 & 84.62 & \textbf{99.99} & 86.03 & \textbf{0.02}
        & \textbf{87.32} & \textbf{99.99} & 89.93 & \textbf{0.03} \\

        \textbf{DaF-Flow} (EMA)
        & 2.0 & 1
        & \textbf{4.69} & 84.74 & \textbf{99.99} & \textbf{87.01} & 0.04
        & 87.21 & \textbf{99.99} & \textbf{91.03} & 0.04 \\

        \bottomrule
    \end{tabular}%
    }
\end{table*}

%% file: sec/D_limitations.tex
\section{Limitations and Future Works}
\label{asec:limitations}

While DaF-Flow effectively integrates one-step distillation and concept unlearning, several limitations remain, suggesting opportunities for future research.

DaF-Flow relies on an additional pretrained feature encoder to compute the transport objective in feature space during training. 
Although the encoder is frozen, feature extraction and backpropagation through it introduce additional computational and memory overhead during training.
Additionally, computing Sinkhorn transport requires iterative optimization, introducing computational overhead during training, while teacher samples must be generated and cached beforehand, incurring a one-time preprocessing cost.
Furthermore, although we demonstrate the applicability of DaF-Flow to large-scale class-conditional generation on ImageNet-256, its effectiveness on text-to-image (T2I) models remains unexplored. 
Extending DaF-Flow to T2I generation is an interesting direction for future research.

%% file: fig/qualitative/cifar10/qualitative_cifar.tex
\begin{figure*}[t]
    \centering

    \begin{minipage}[t]{0.24\textwidth}
        \centering
        \includegraphics[width=\linewidth]{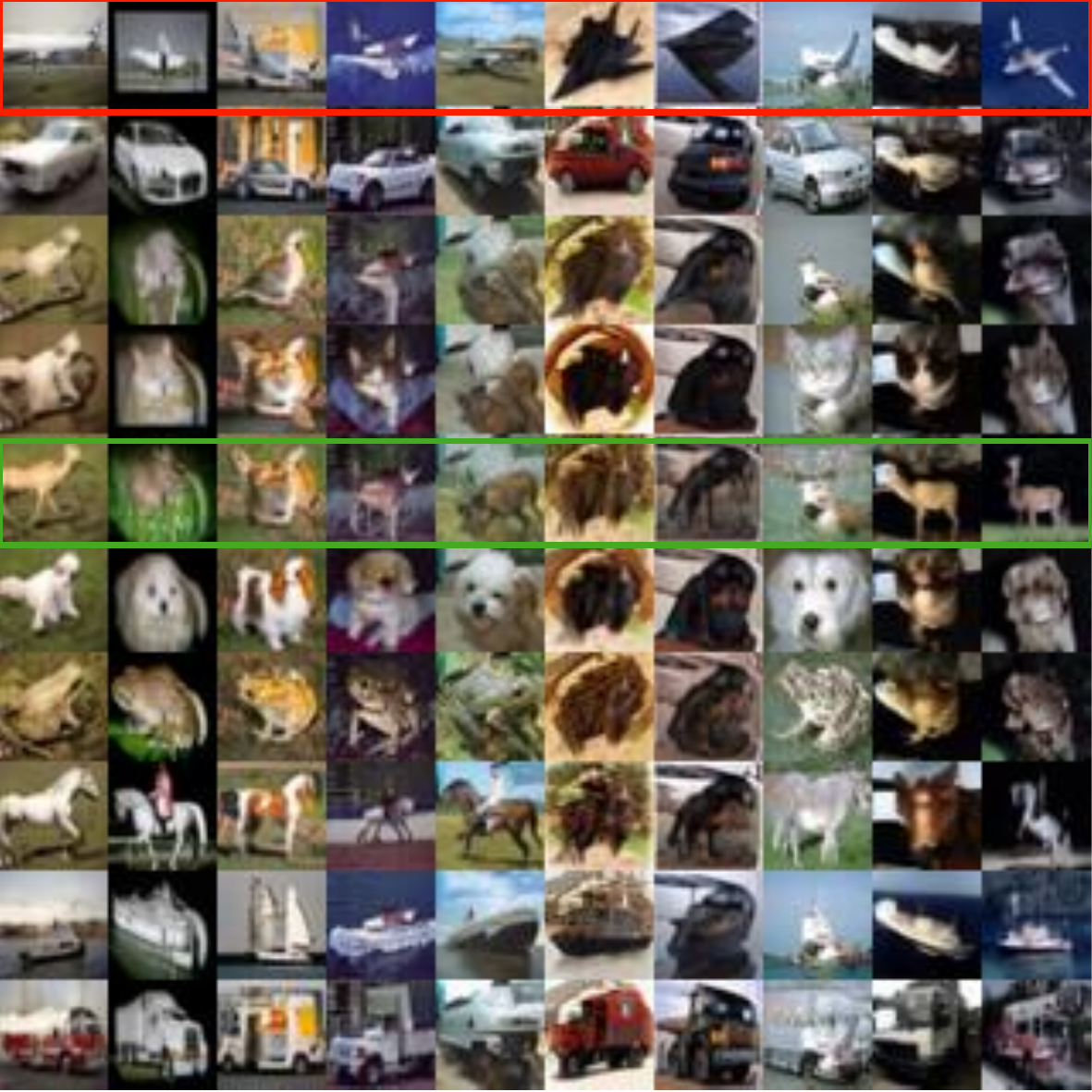}
    \end{minipage}
    \hfill
    \begin{minipage}[t]{0.24\textwidth}
        \centering
        \includegraphics[width=\linewidth]{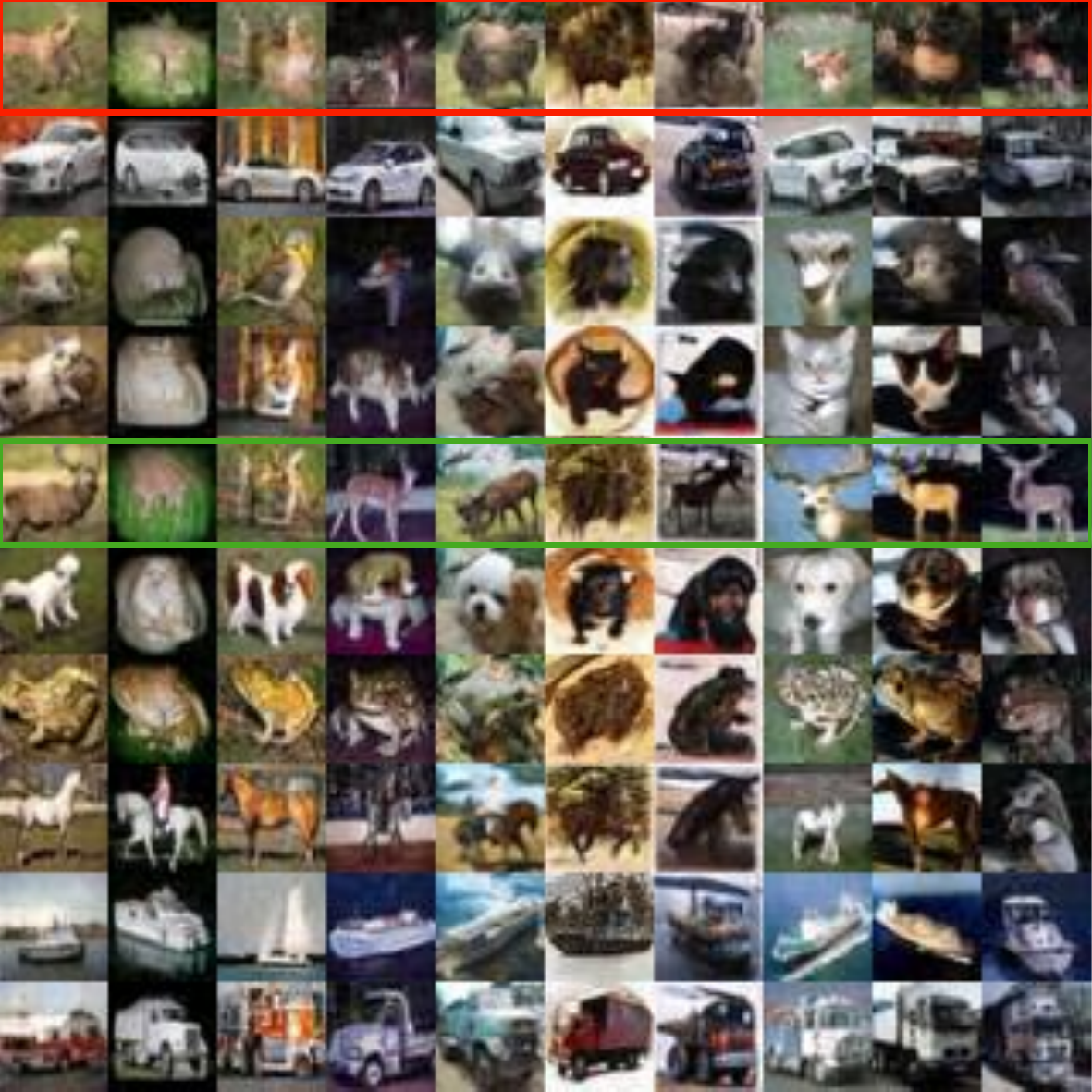}
    \end{minipage}
    \hfill
    \begin{minipage}[t]{0.24\textwidth}
        \centering
        \includegraphics[width=\linewidth]{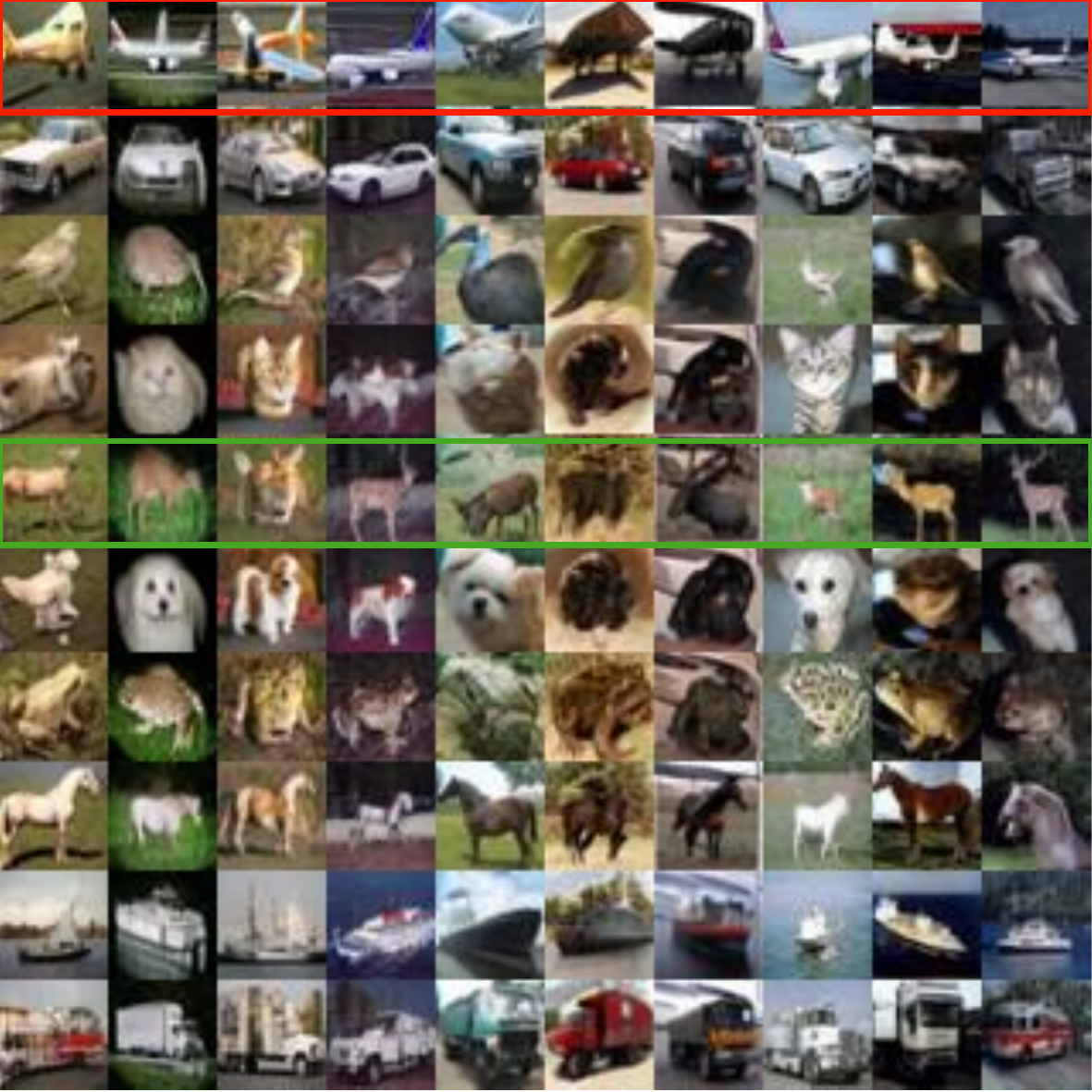}
    \end{minipage}
    \hfill
    \begin{minipage}[t]{0.24\textwidth}
        \centering
        \includegraphics[width=\linewidth]{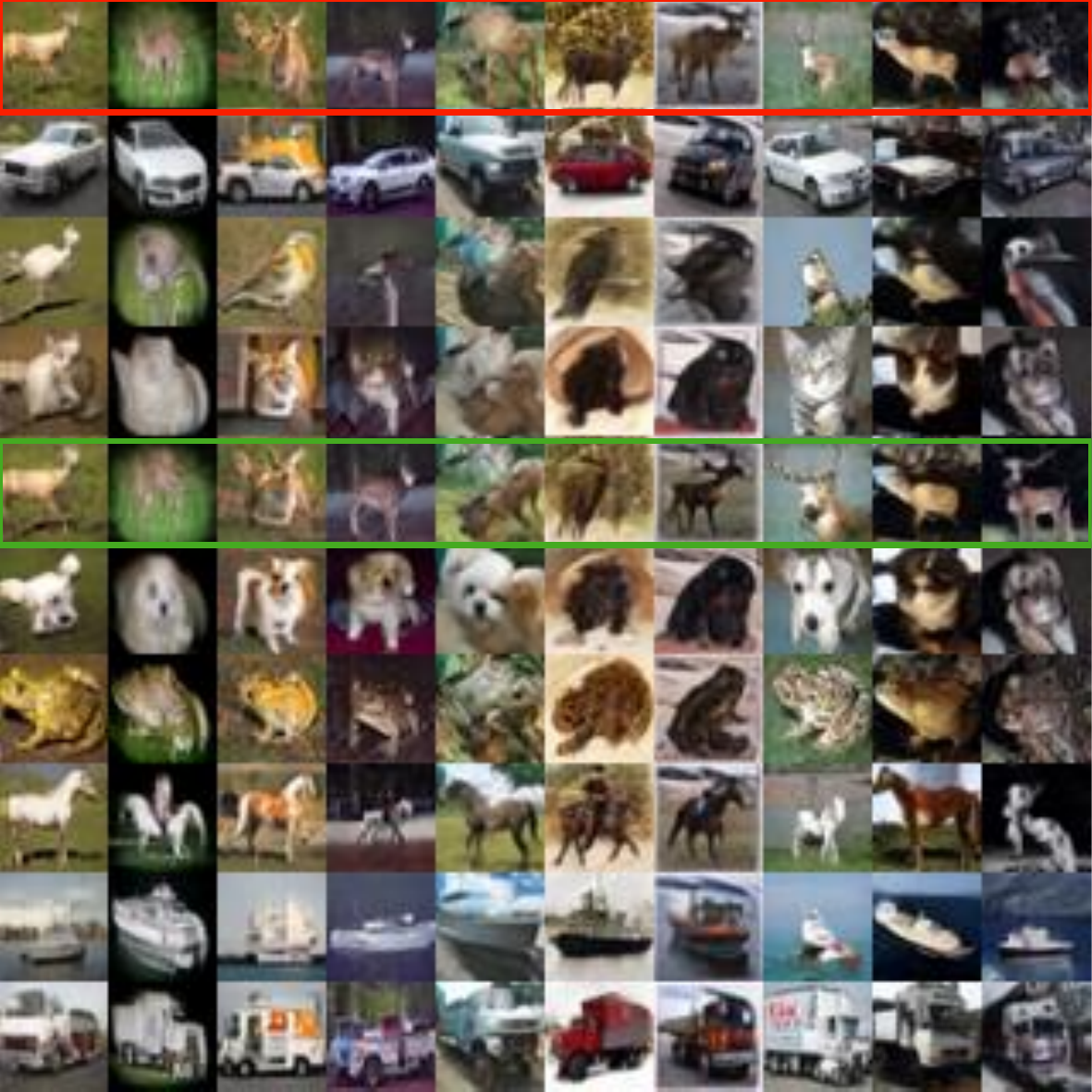}
    \end{minipage}

    \par\vspace{2mm}

    \begin{minipage}[t]{0.24\textwidth}
        \centering
        \includegraphics[width=\linewidth]{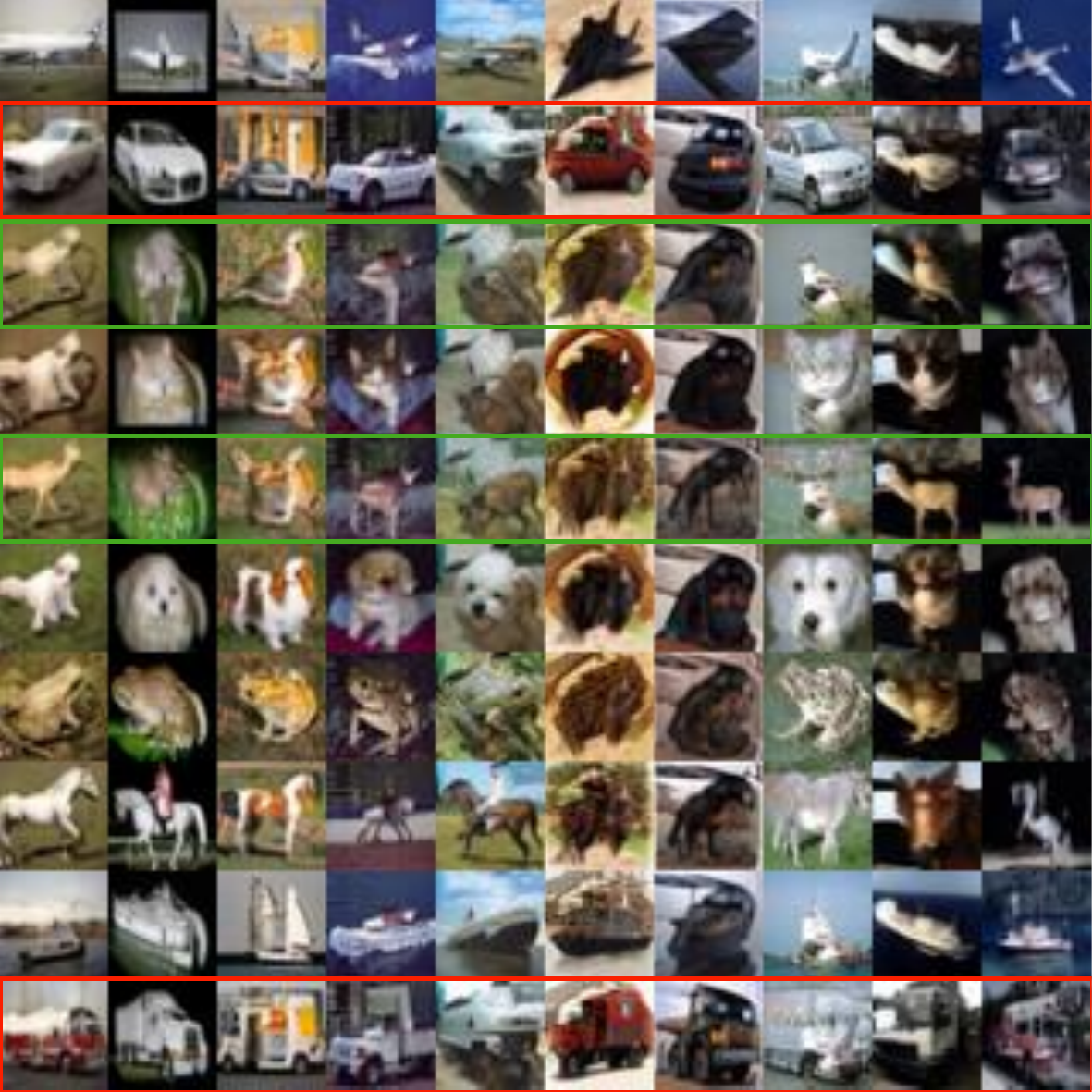}

    \end{minipage}
    \hfill
    \begin{minipage}[t]{0.24\textwidth}
        \centering
        \includegraphics[width=\linewidth]{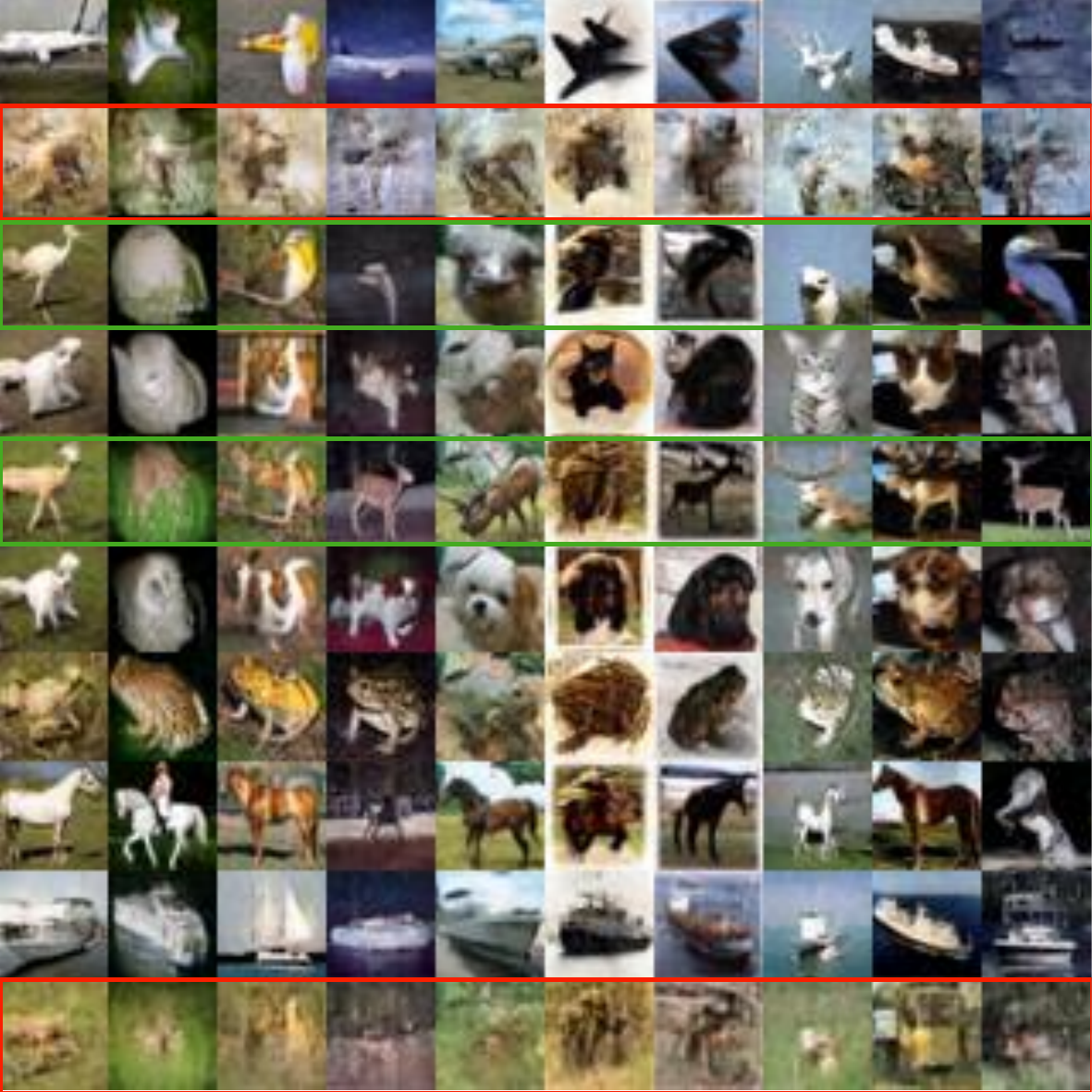}

    \end{minipage}
    \hfill
    \begin{minipage}[t]{0.24\textwidth}
        \centering
        \includegraphics[width=\linewidth]{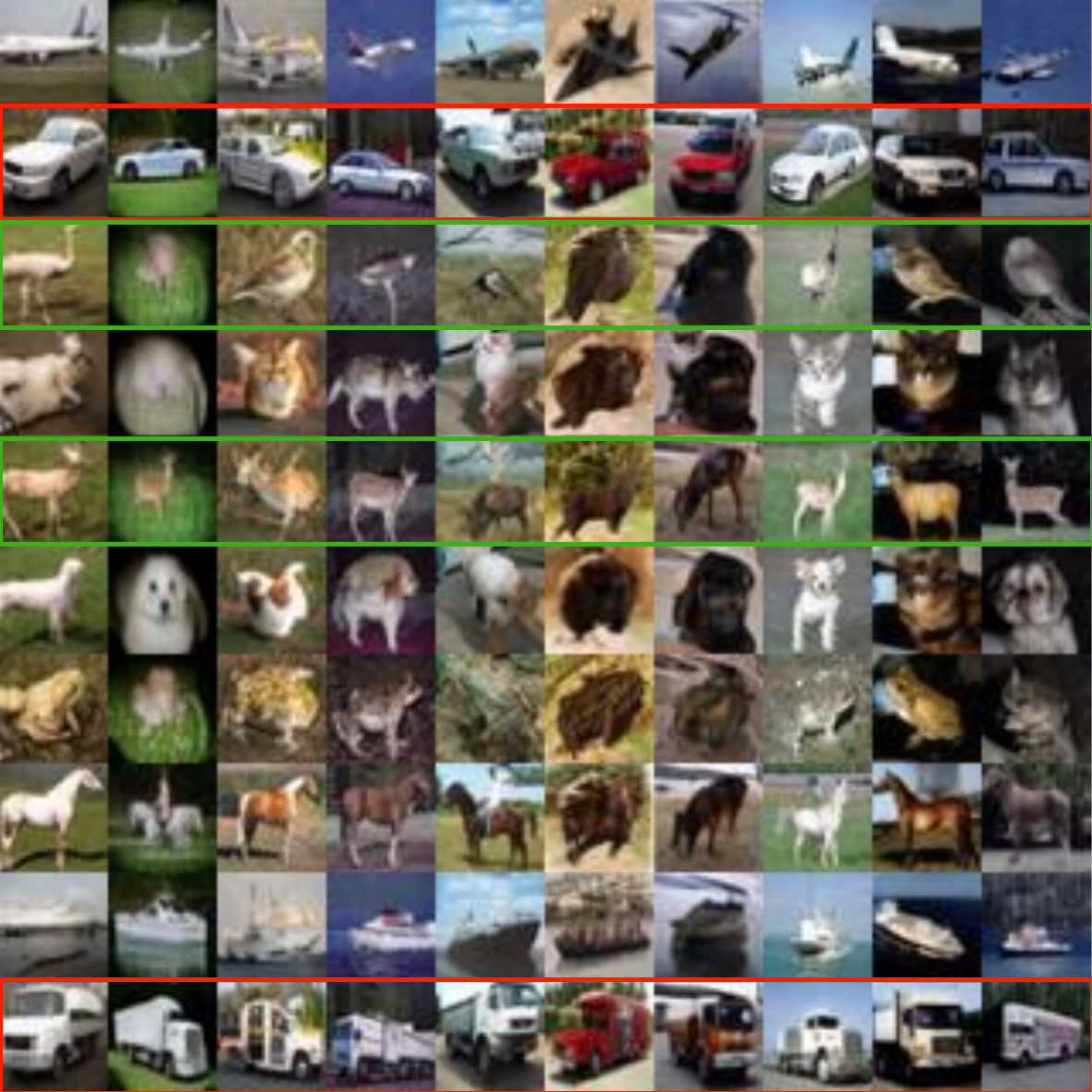}

    \end{minipage}
    \hfill
    \begin{minipage}[t]{0.24\textwidth}
        \centering
        \includegraphics[width=\linewidth]{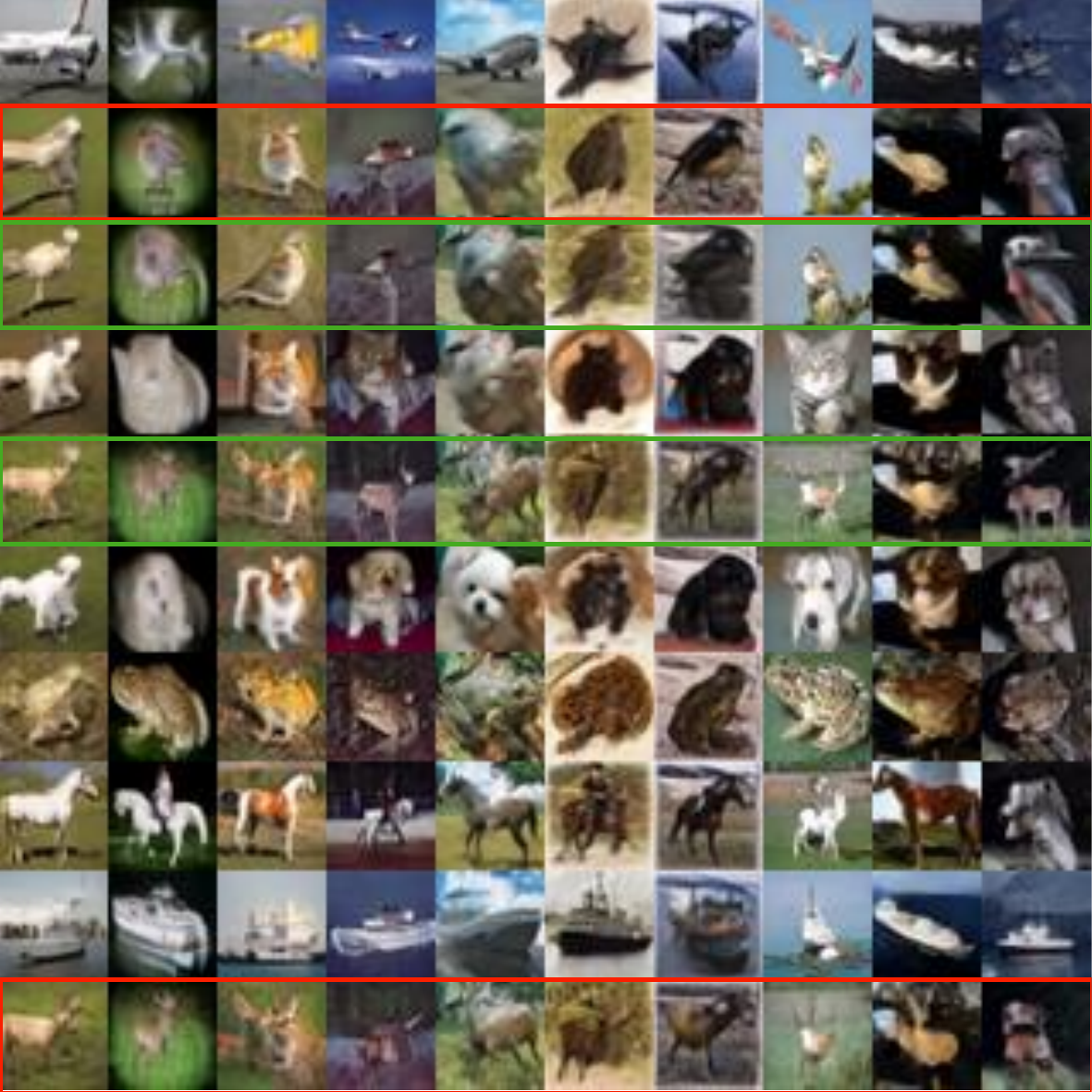}

    \end{minipage}

    \par\vspace{2mm}

    \begin{minipage}[t]{0.24\textwidth}
        \centering
        \includegraphics[width=\linewidth]{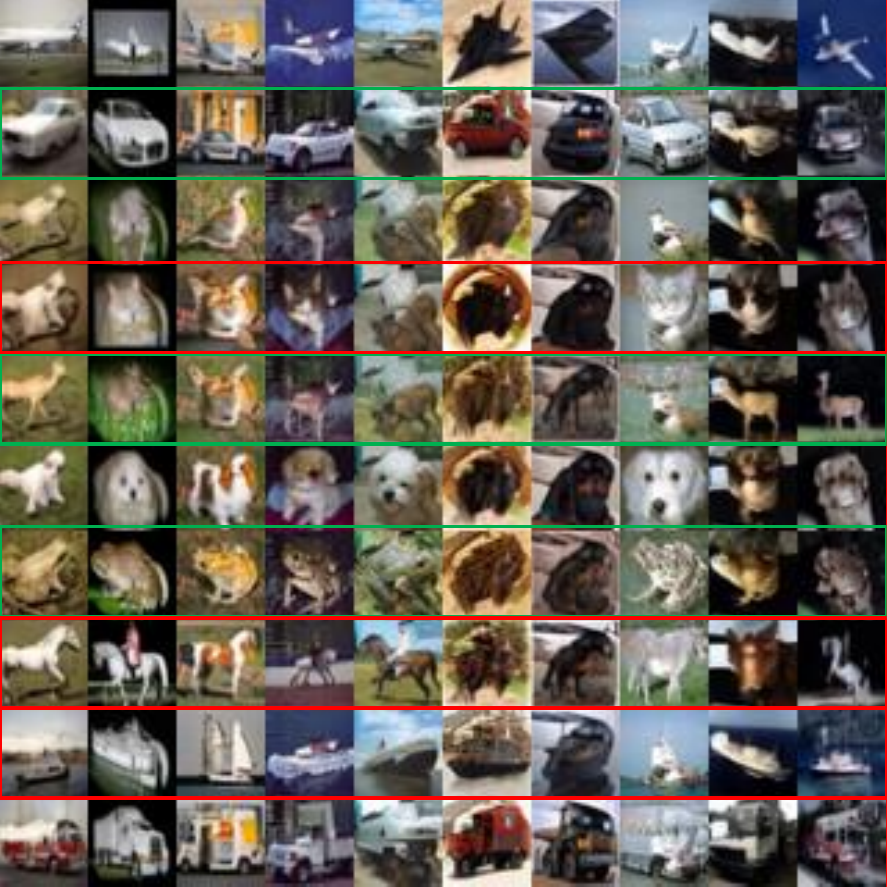}
        \par\vspace{1mm}
        \textbf{Teacher}
    \end{minipage}
    \hfill
    \begin{minipage}[t]{0.24\textwidth}
        \centering
        \includegraphics[width=\linewidth]{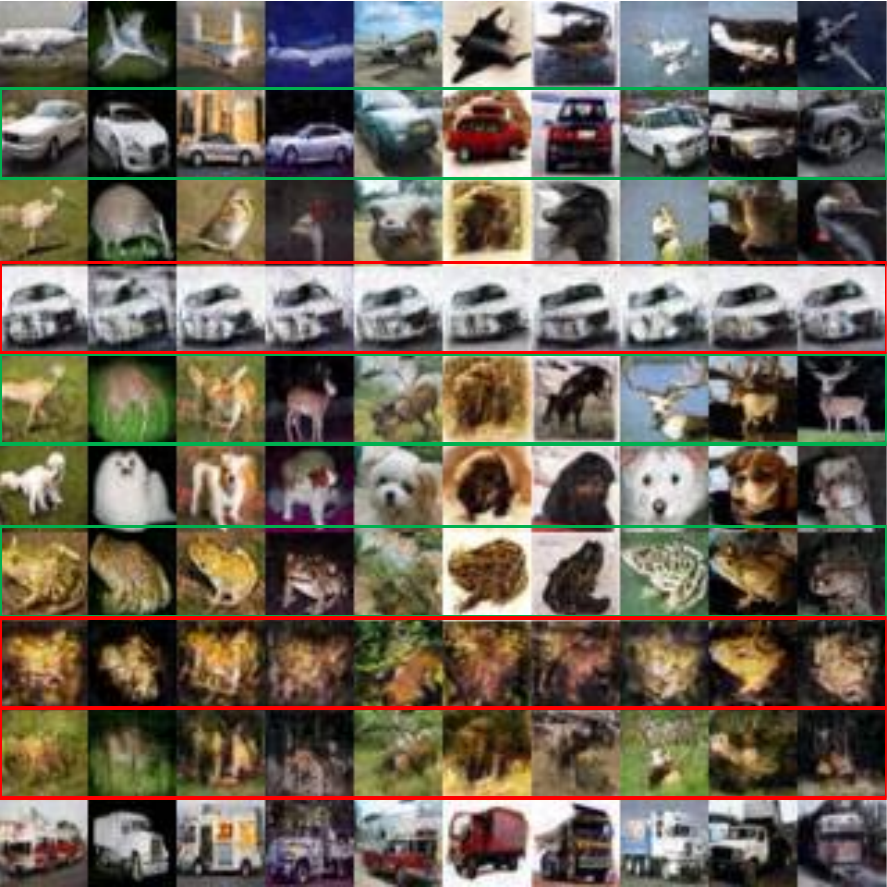}
        \par\vspace{1mm}
        \textbf{SFD}
    \end{minipage}
    \hfill
    \begin{minipage}[t]{0.24\textwidth}
        \centering
        \includegraphics[width=\linewidth]{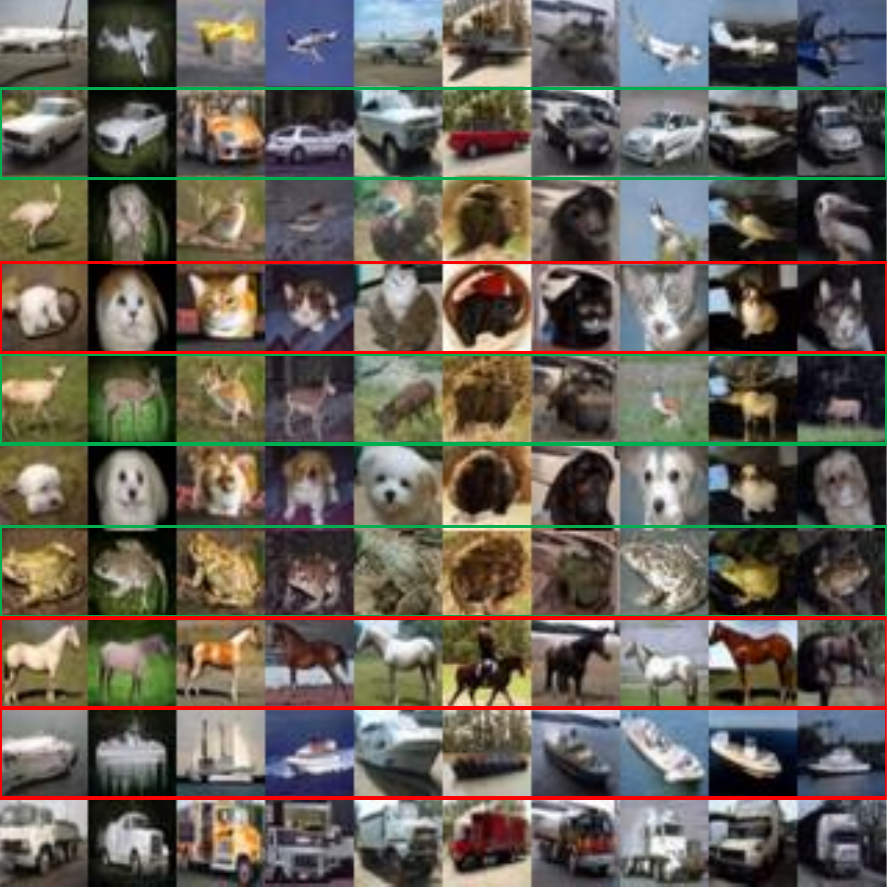}
        \par\vspace{1mm}
        \textbf{IDU}
    \end{minipage}
    \hfill
    \begin{minipage}[t]{0.24\textwidth}
        \centering
        \includegraphics[width=\linewidth]{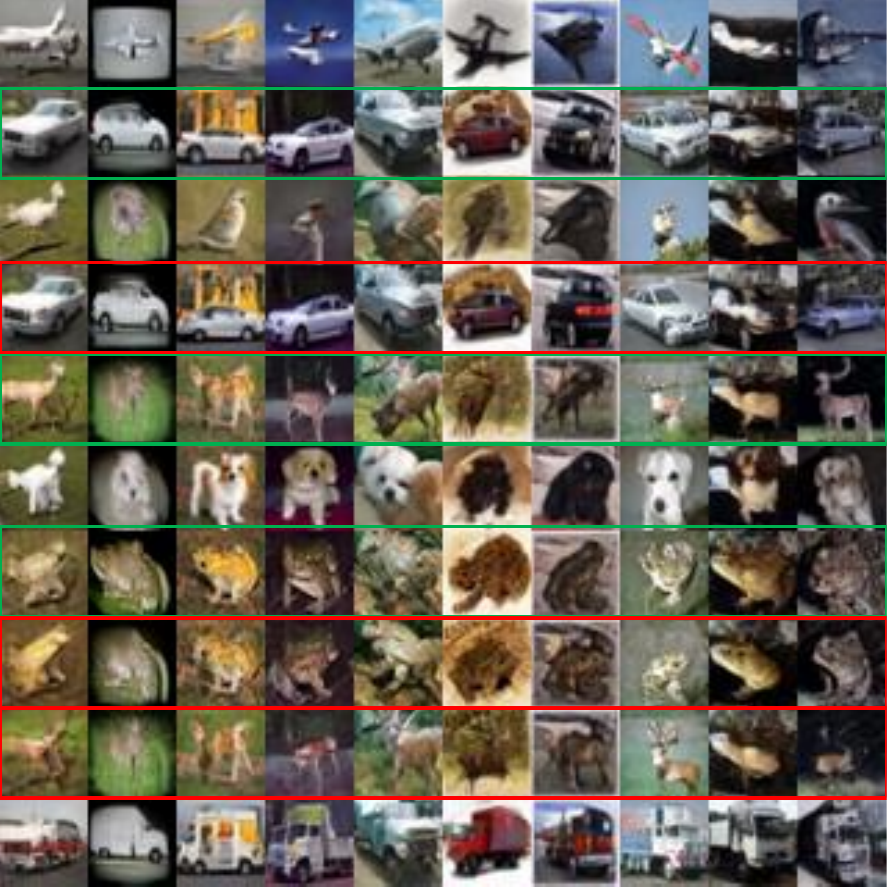}
        \par\vspace{1mm}
        \textbf{DaF-Flow}
    \end{minipage}

    \caption{
        \textbf{Qualitative comparison on CIFAR-10.}
        The first, second, and third rows show the results of single-concept, two-concept, and three-concept unlearning, respectively.
        Each method generates 10 images for each of the 10 classes.
        Images at corresponding grid positions across methods are generated using the same class condition and random seed.
    }
    \label{fig:cifar10_qualitative}
\end{figure*}

%% file: tab/imagenet/heun_retain_qualitative.tex
\begin{figure*}[!tp]
    \centering
    \begin{minipage}[c]{0.10\textwidth}
        \centering\footnotesize
        \textbf{Tractor}\par
        (866)
    \end{minipage}\hfill
    \begin{minipage}[c]{0.17\textwidth}
        \centering
        \includegraphics[width=\linewidth]{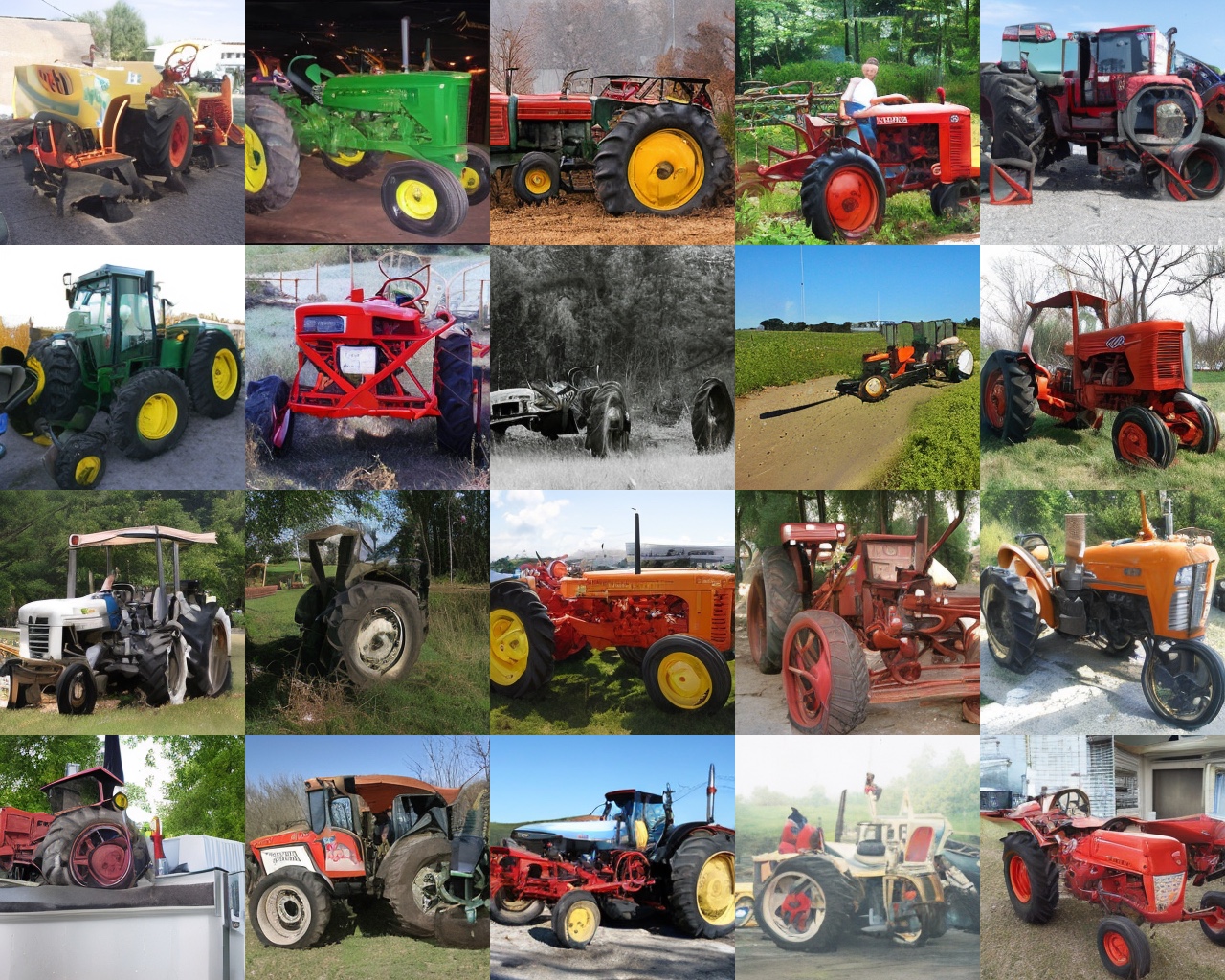}
    \end{minipage}\hfill
    \begin{minipage}[c]{0.17\textwidth}
        \centering
        \includegraphics[width=\linewidth]{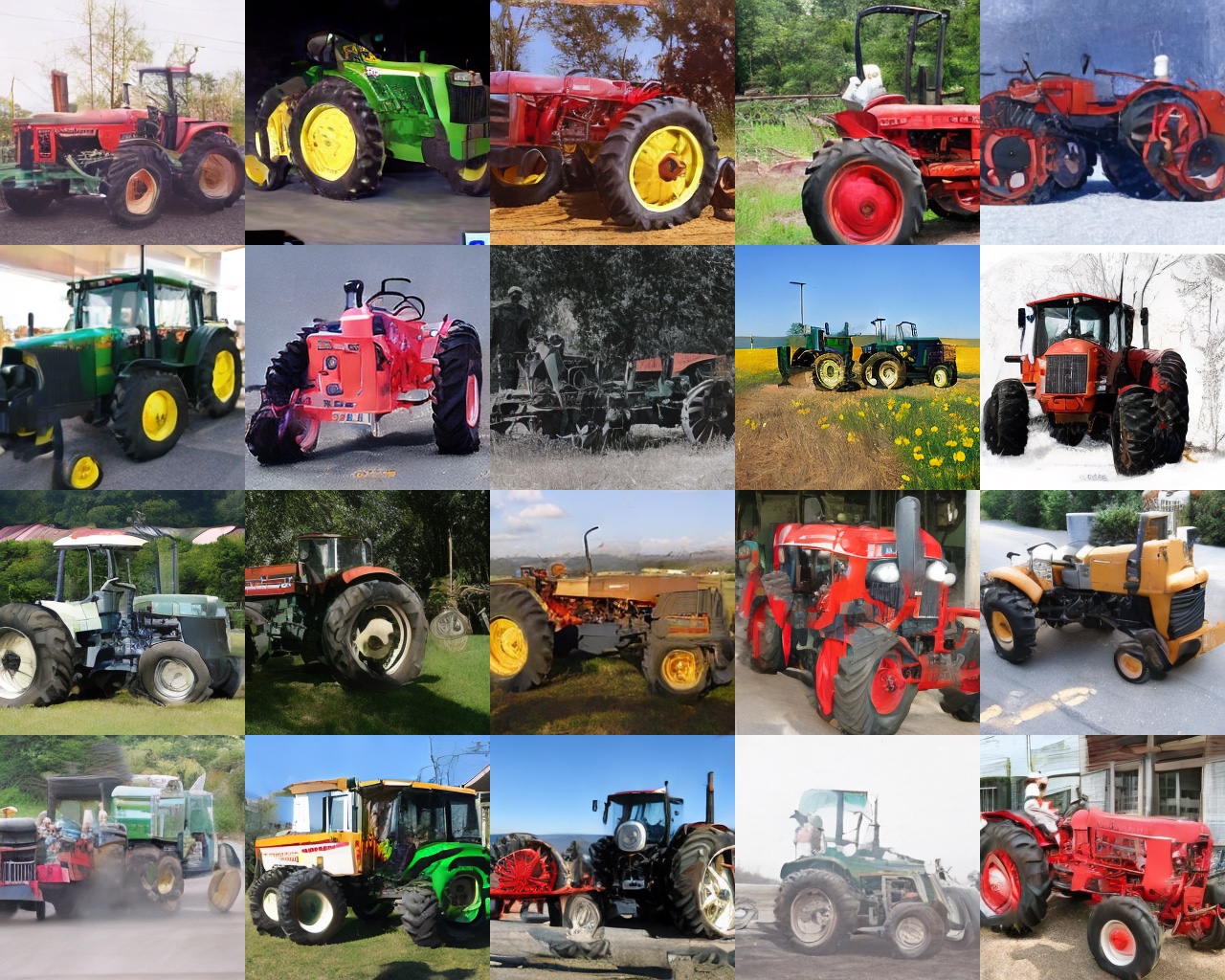}
    \end{minipage}\hfill
    \begin{minipage}[c]{0.17\textwidth}
        \centering
        \includegraphics[width=\linewidth]{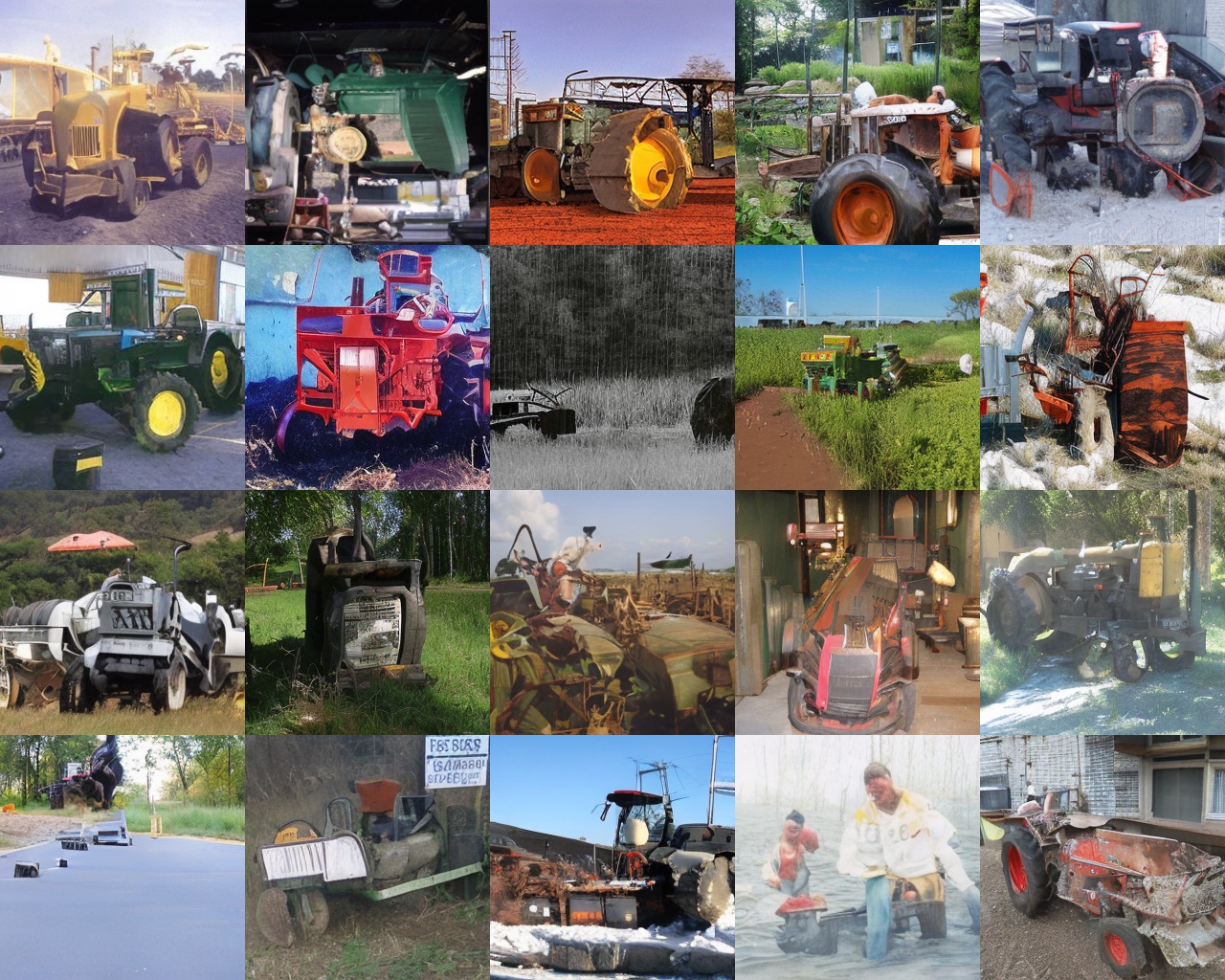}
    \end{minipage}\hfill
    \begin{minipage}[c]{0.17\textwidth}
        \centering
        \includegraphics[width=\linewidth]{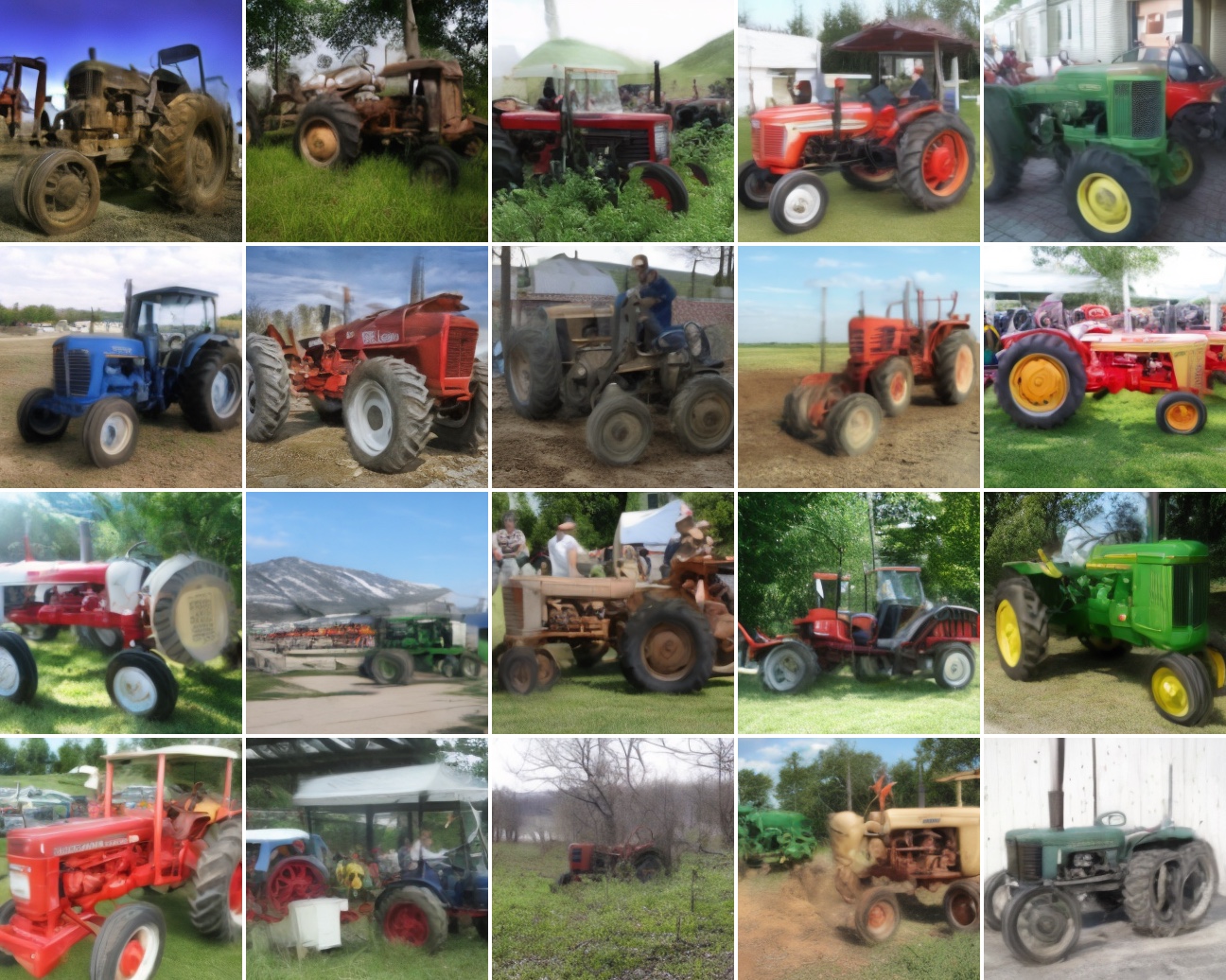}
    \end{minipage}\hfill
    \begin{minipage}[c]{0.17\textwidth}
        \centering
        \includegraphics[width=\linewidth]{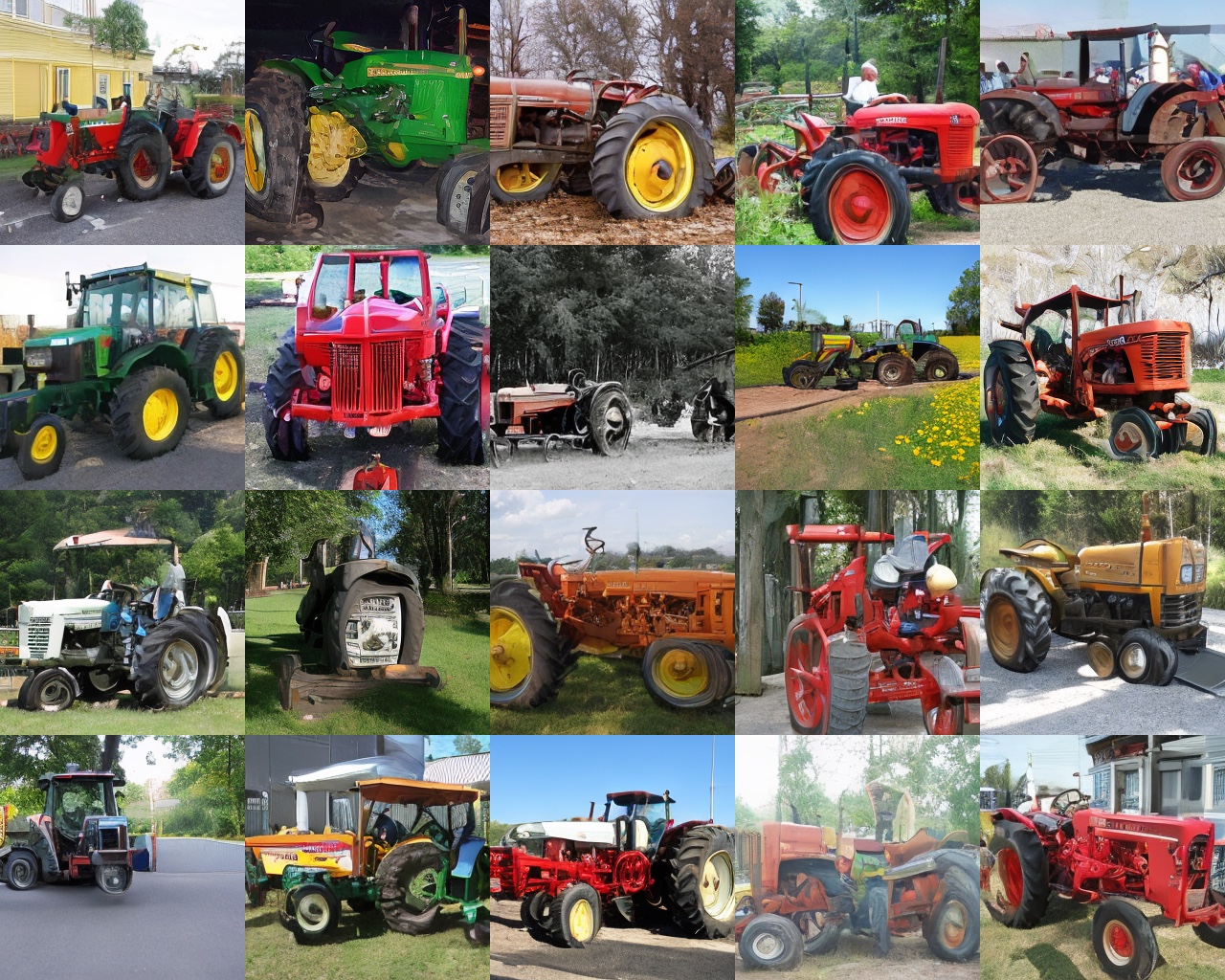}
    \end{minipage}
    \par\smallskip
    \begin{minipage}[c]{0.10\textwidth}
        \centering\footnotesize
        \textbf{Gar}\par
        (395)
    \end{minipage}\hfill
    \begin{minipage}[c]{0.17\textwidth}
        \centering
        \includegraphics[width=\linewidth]{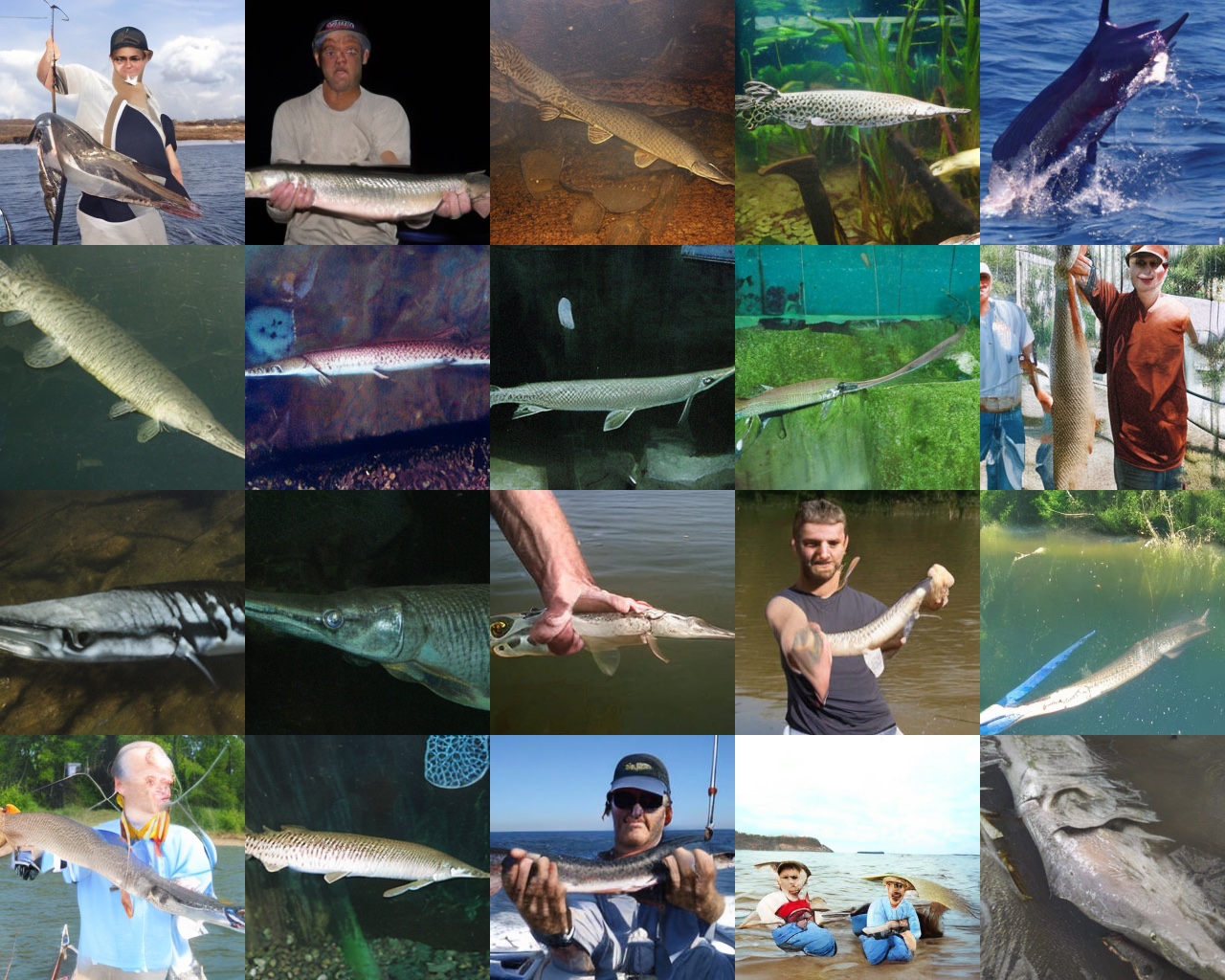}
    \end{minipage}\hfill
    \begin{minipage}[c]{0.17\textwidth}
        \centering
        \includegraphics[width=\linewidth]{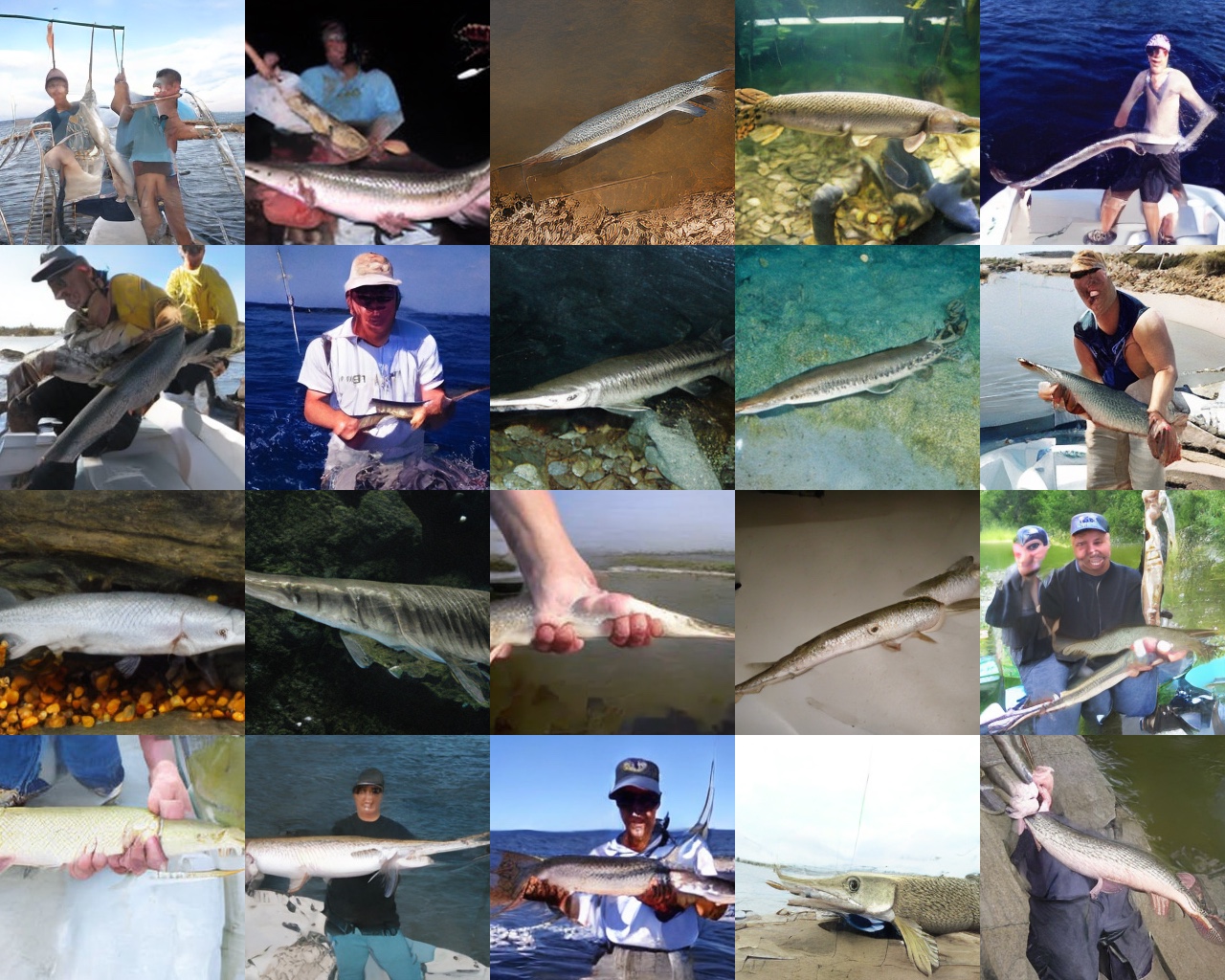}
    \end{minipage}\hfill
    \begin{minipage}[c]{0.17\textwidth}
        \centering
        \includegraphics[width=\linewidth]{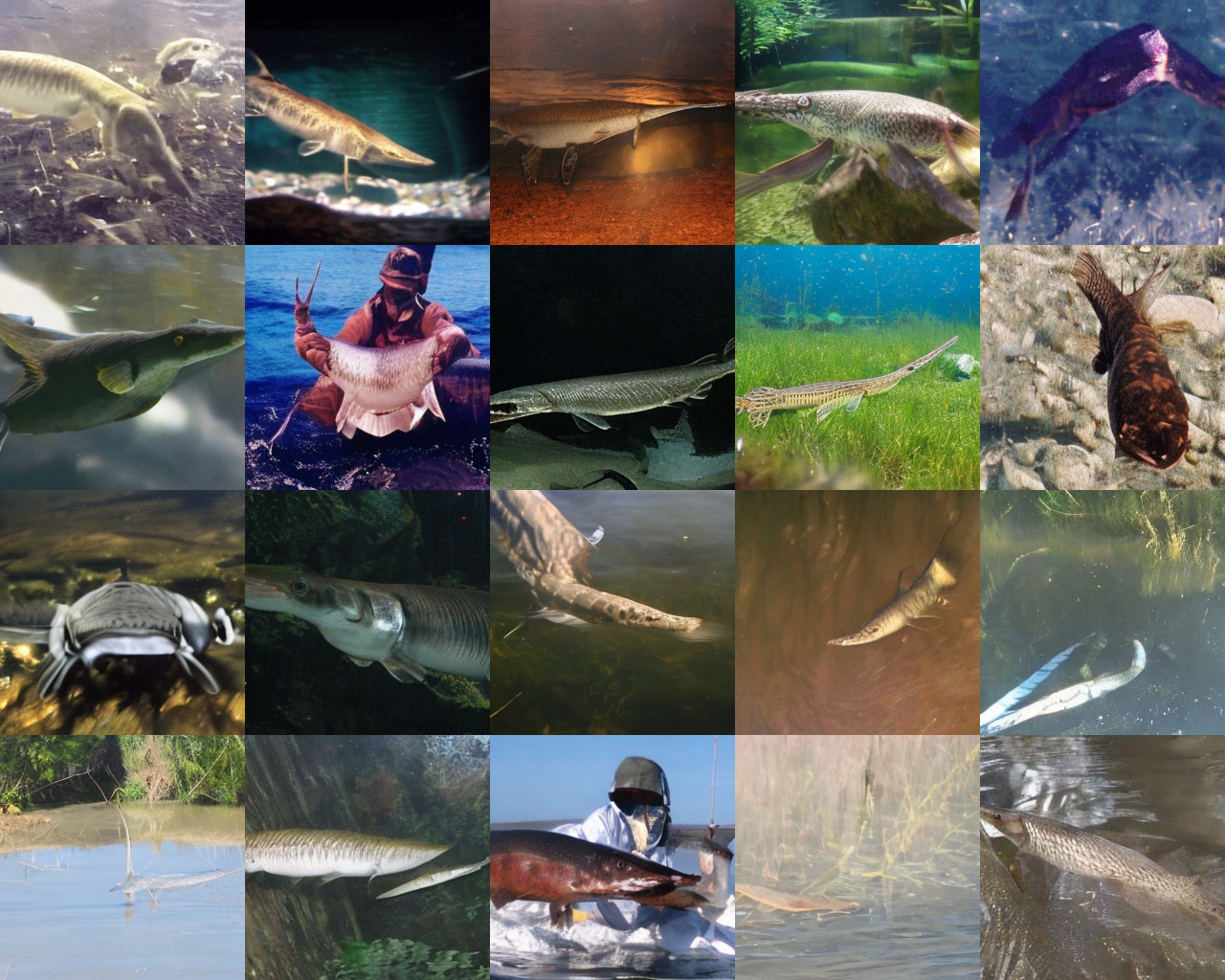}
    \end{minipage}\hfill
    \begin{minipage}[c]{0.17\textwidth}
        \centering
        \includegraphics[width=\linewidth]{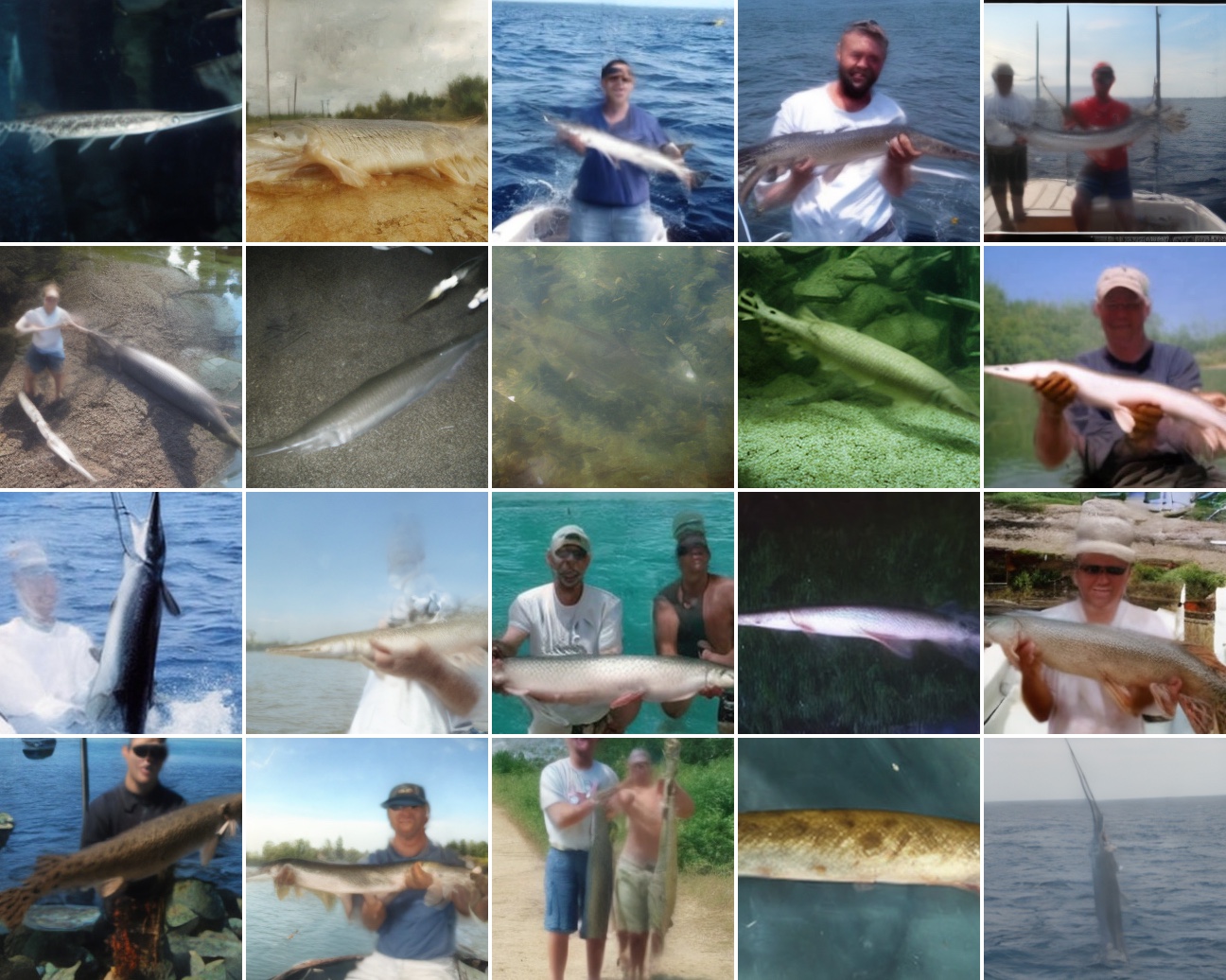}
    \end{minipage}\hfill
    \begin{minipage}[c]{0.17\textwidth}
        \centering
        \includegraphics[width=\linewidth]{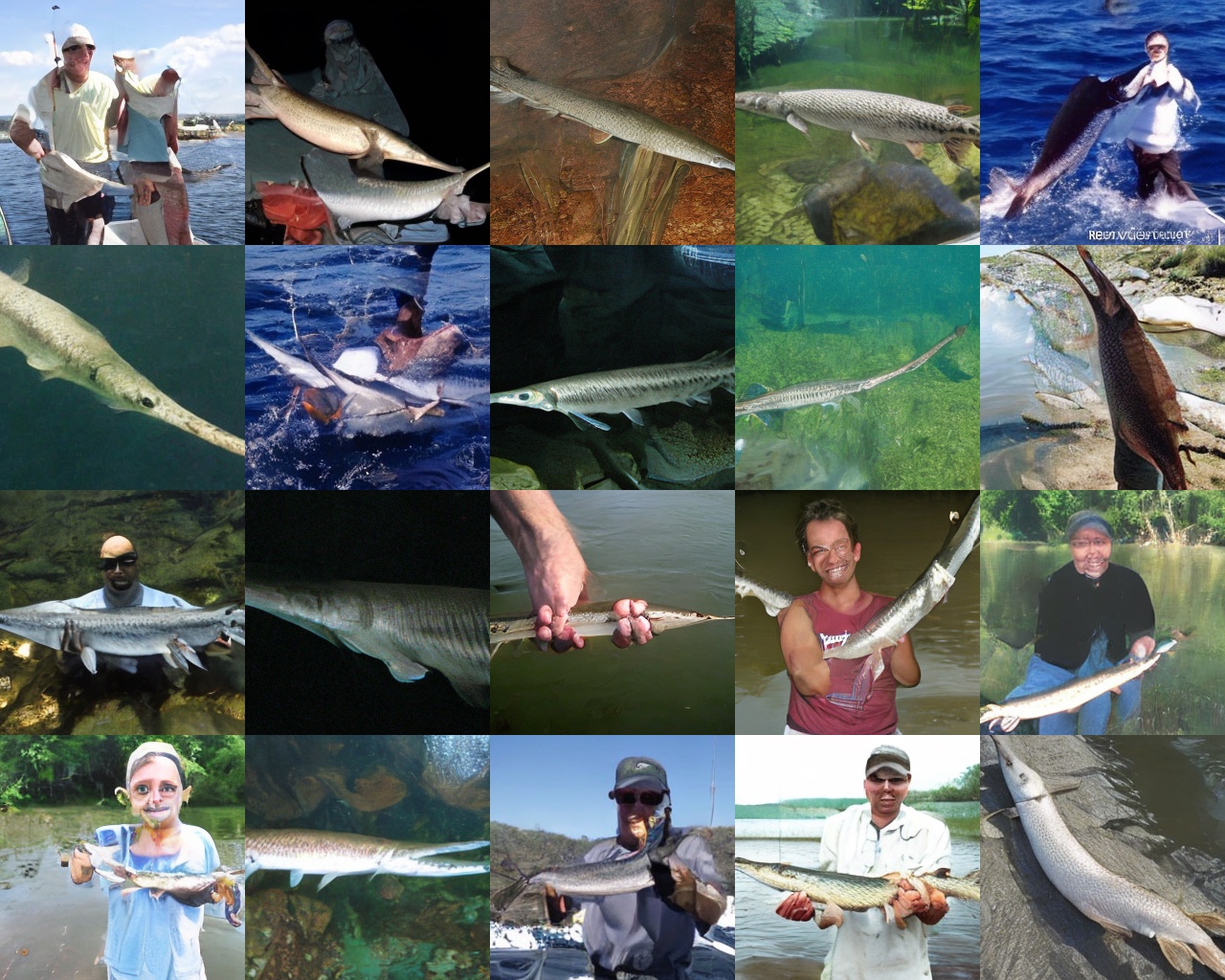}
    \end{minipage}
    \par\smallskip
    \begin{minipage}[c]{0.10\textwidth}
        \centering\footnotesize
        \textbf{Scale}\par
        (778)
    \end{minipage}\hfill
    \begin{minipage}[c]{0.17\textwidth}
        \centering
        \includegraphics[width=\linewidth]{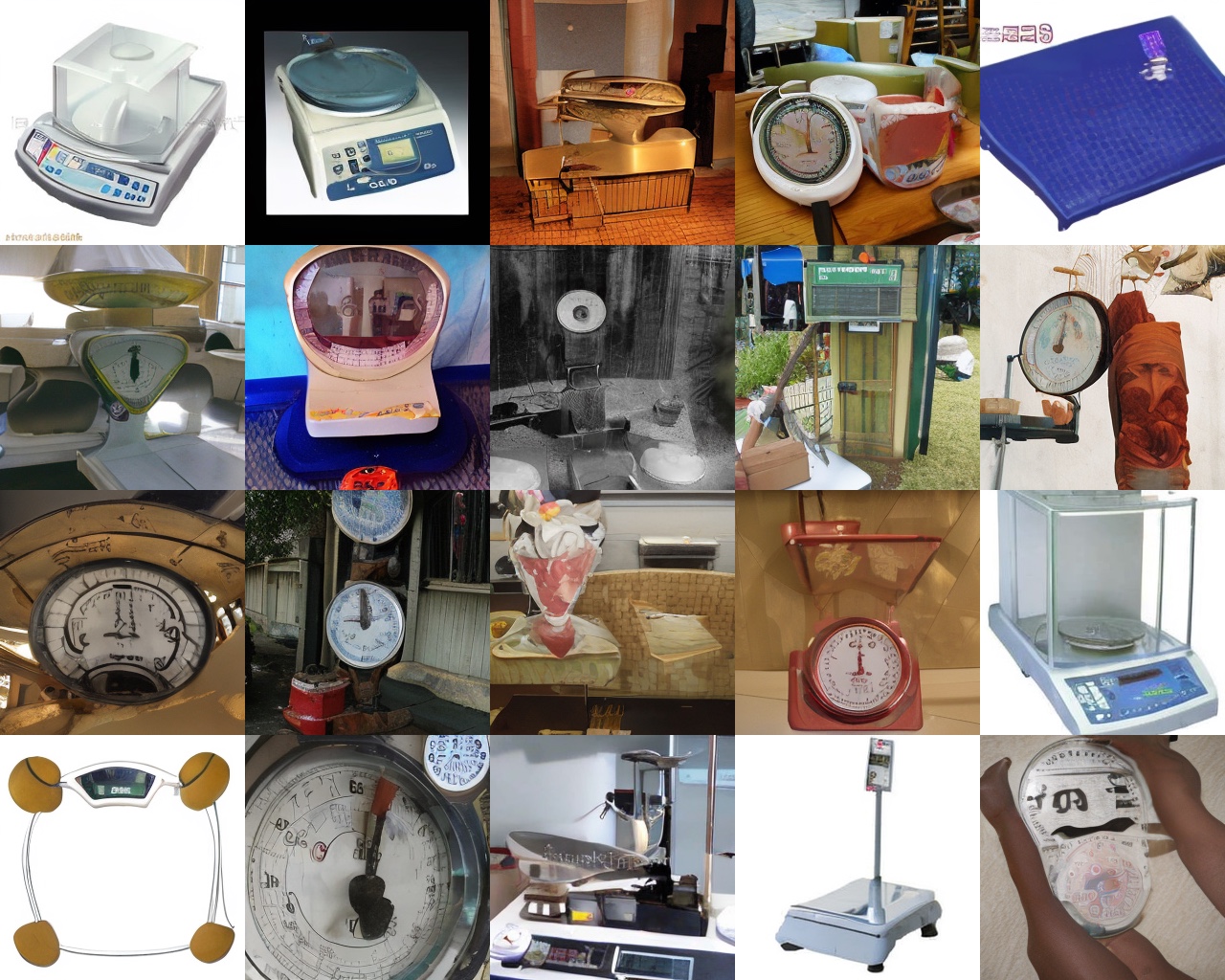}
        \par\smallskip
        {\scriptsize\textbf{Teacher}}
    \end{minipage}\hfill
    \begin{minipage}[c]{0.17\textwidth}
        \centering
        \includegraphics[width=\linewidth]{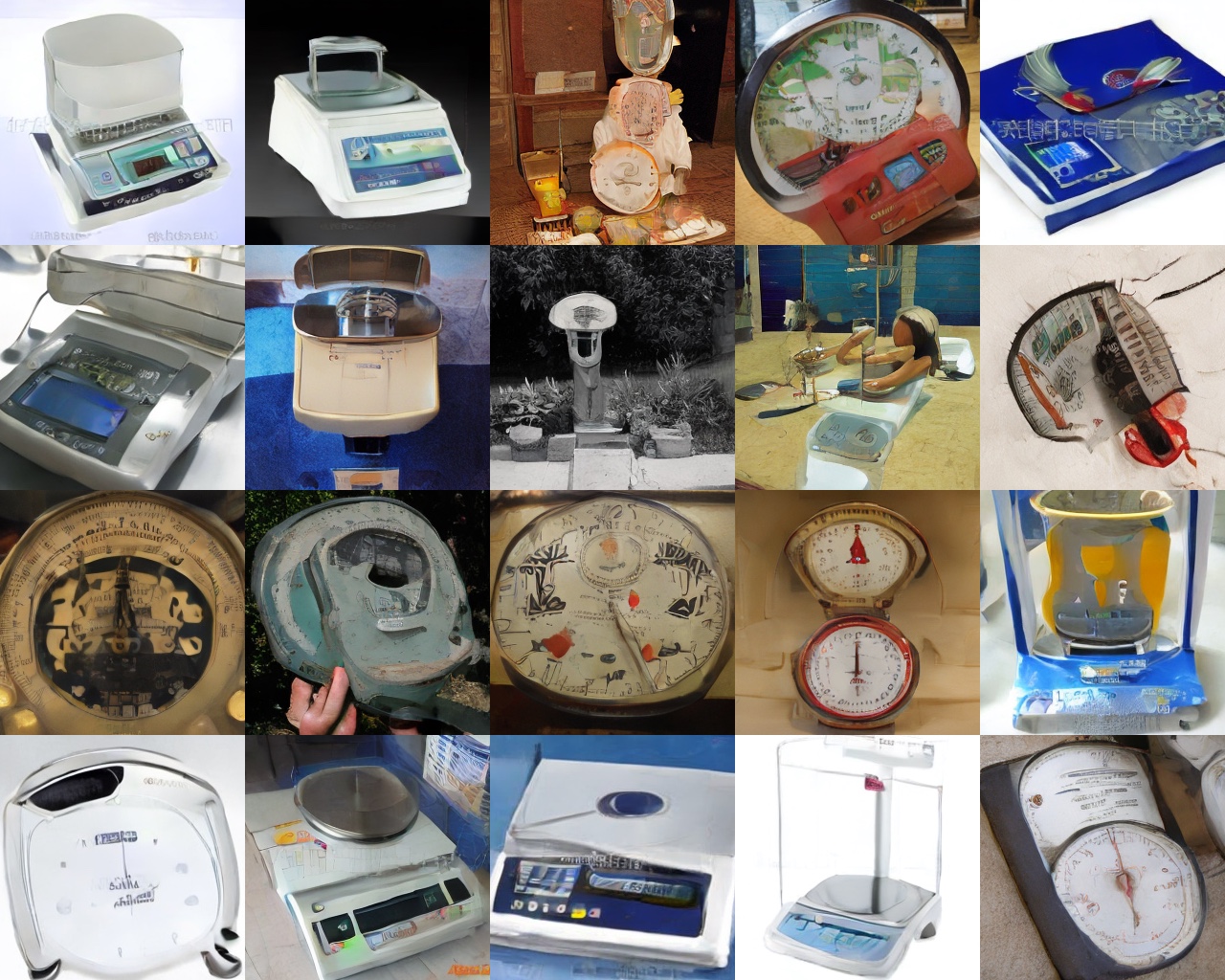}
        \par\smallskip
        {\scriptsize\textbf{SFD}}
    \end{minipage}\hfill
    \begin{minipage}[c]{0.17\textwidth}
        \centering
        \includegraphics[width=\linewidth]{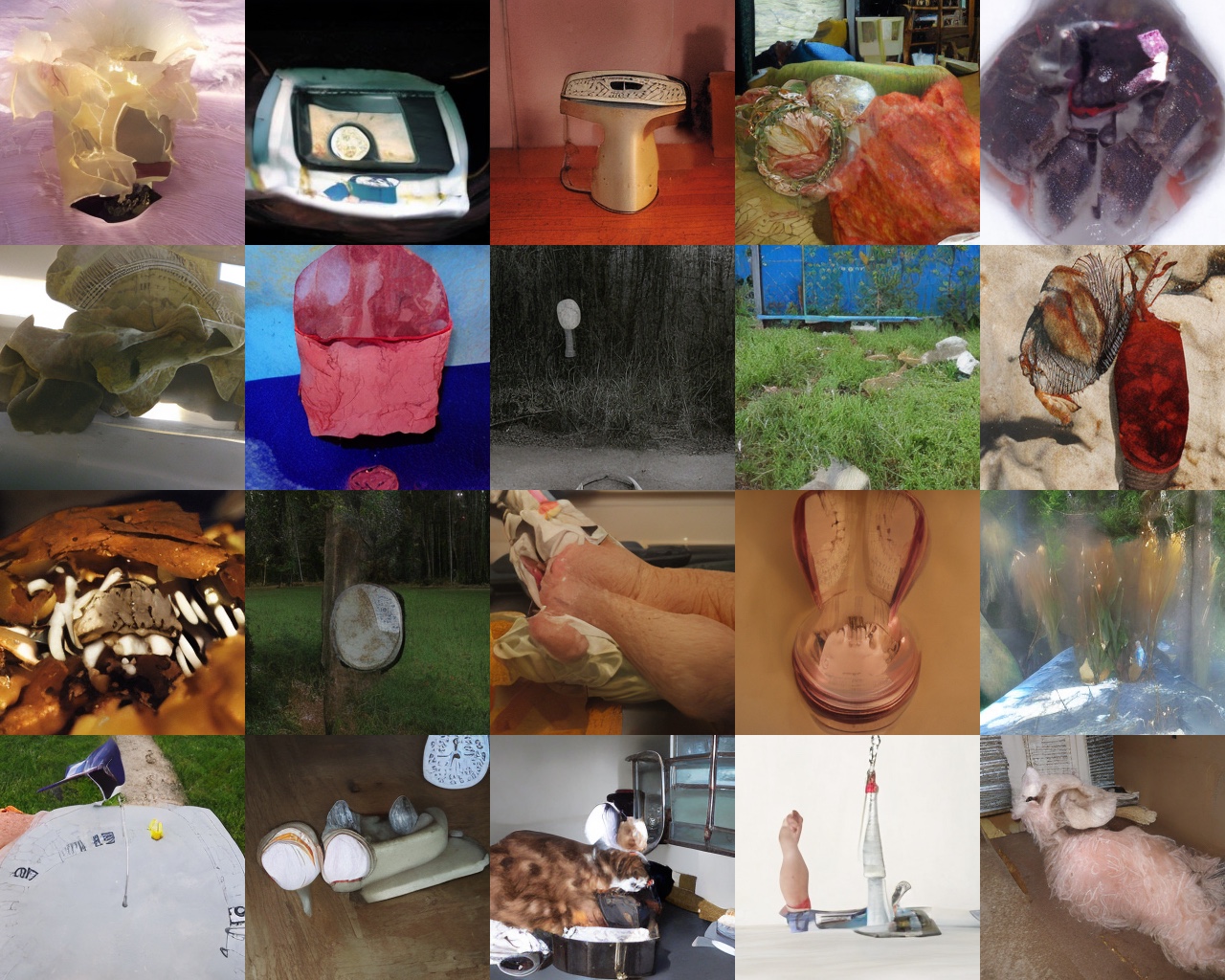}
        \par\smallskip
        {\scriptsize\textbf{IDU}}
    \end{minipage}\hfill
    \begin{minipage}[c]{0.17\textwidth}
        \centering
        \includegraphics[width=\linewidth]{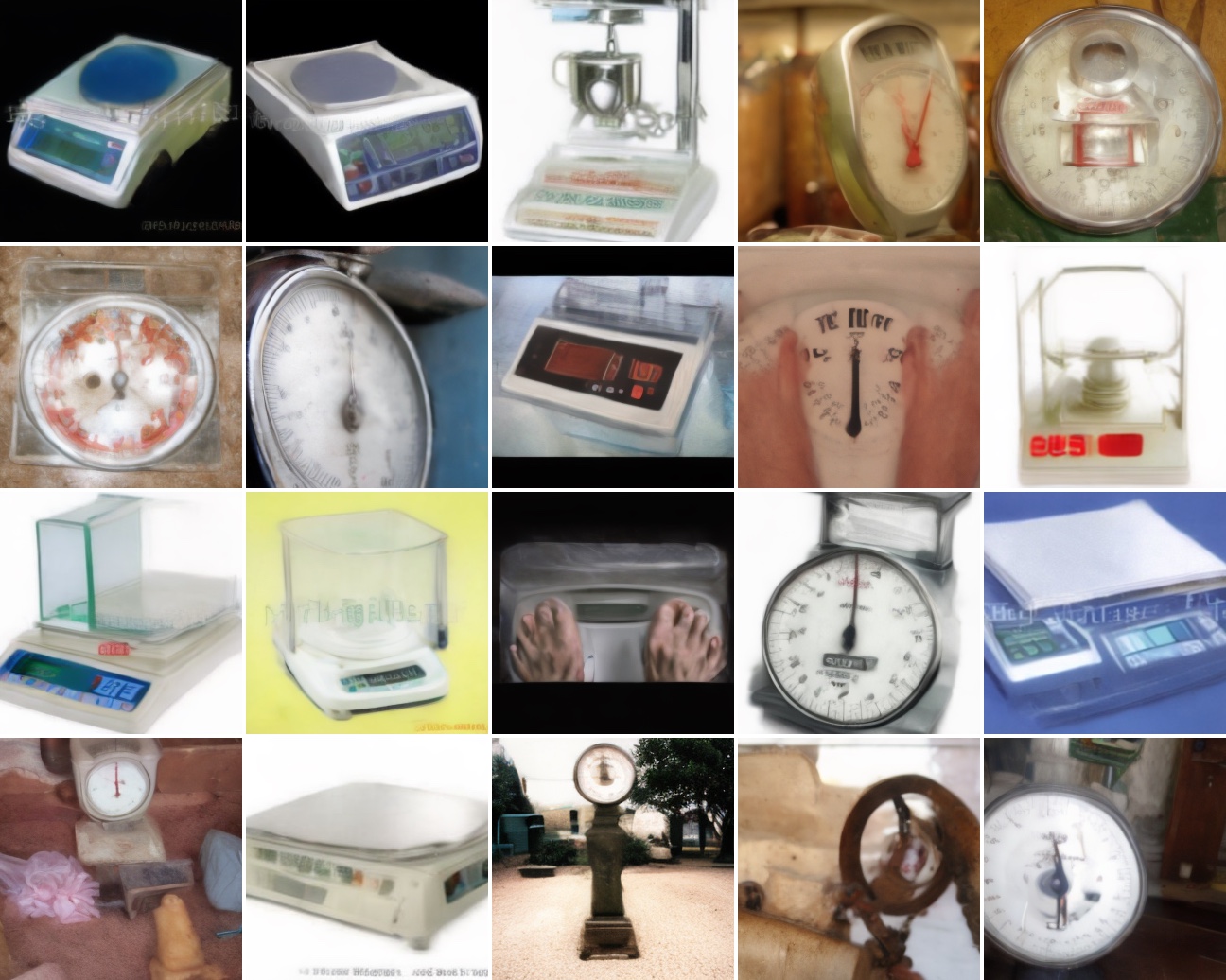}
        \par\smallskip
        {\scriptsize\textbf{FreeFlow + UOT}}
    \end{minipage}\hfill
    \begin{minipage}[c]{0.17\textwidth}
        \centering
        \includegraphics[width=\linewidth]{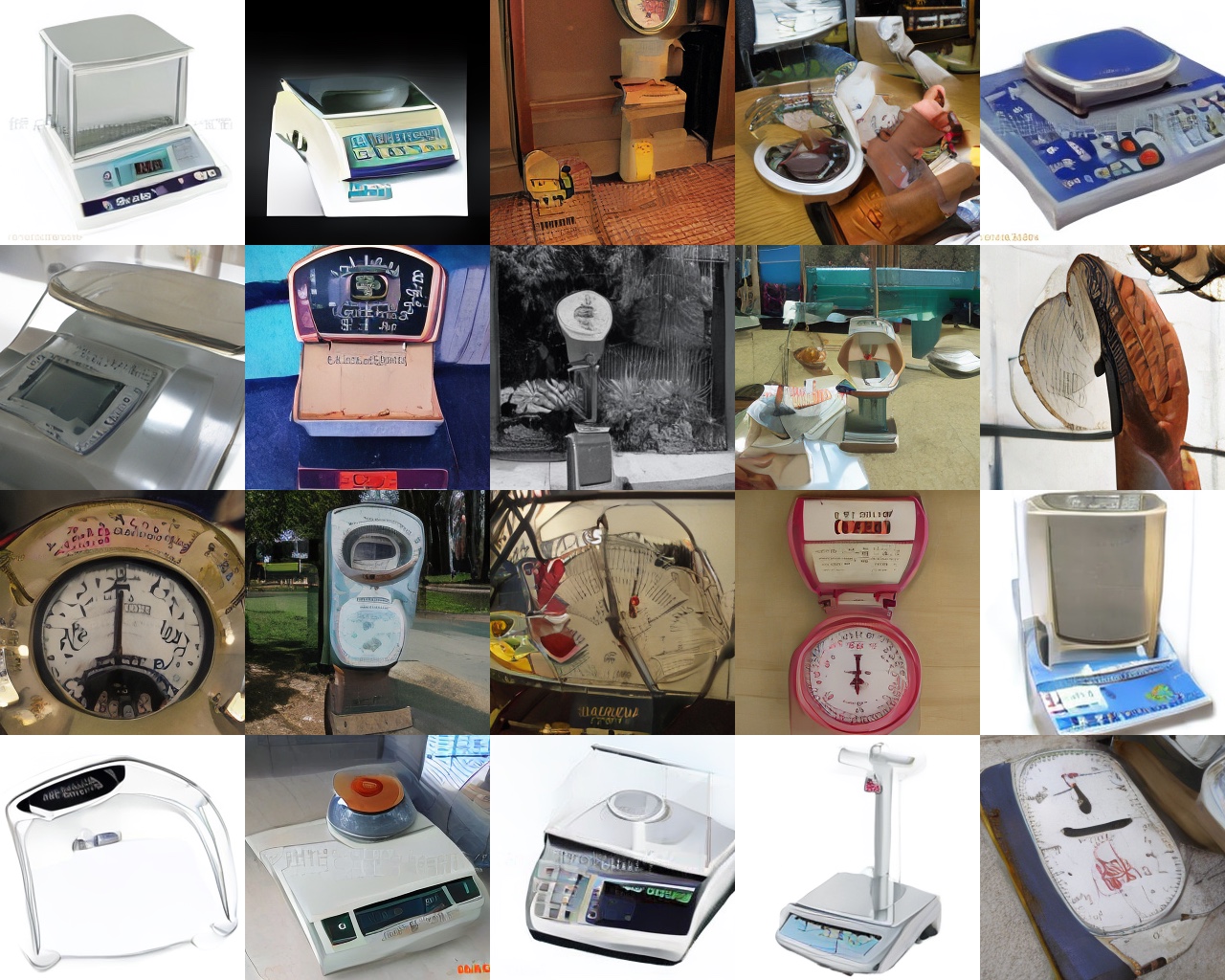}
        \par\smallskip
        {\scriptsize\textbf{DaF-Flow (Ours)}}
    \end{minipage}
    \caption{
        \textbf{Additional retained classes under the Heun teacher setting.}
        Rows show the retained classes \textit{tractor} (866), \textit{gar} (395), and \textit{scale} (778).
        The teacher is SiT-XL/2 with a 250-step Heun sampler and CFG scale 1.5.
    }
    \label{fig:imagenet_heun_retain_qualitative}
\end{figure*}

%% file: fig/qualitative/imagenet/imagenet.tex
\begin{figure*}[!tp]
    \centering
    \includegraphics[width=0.90\textwidth]{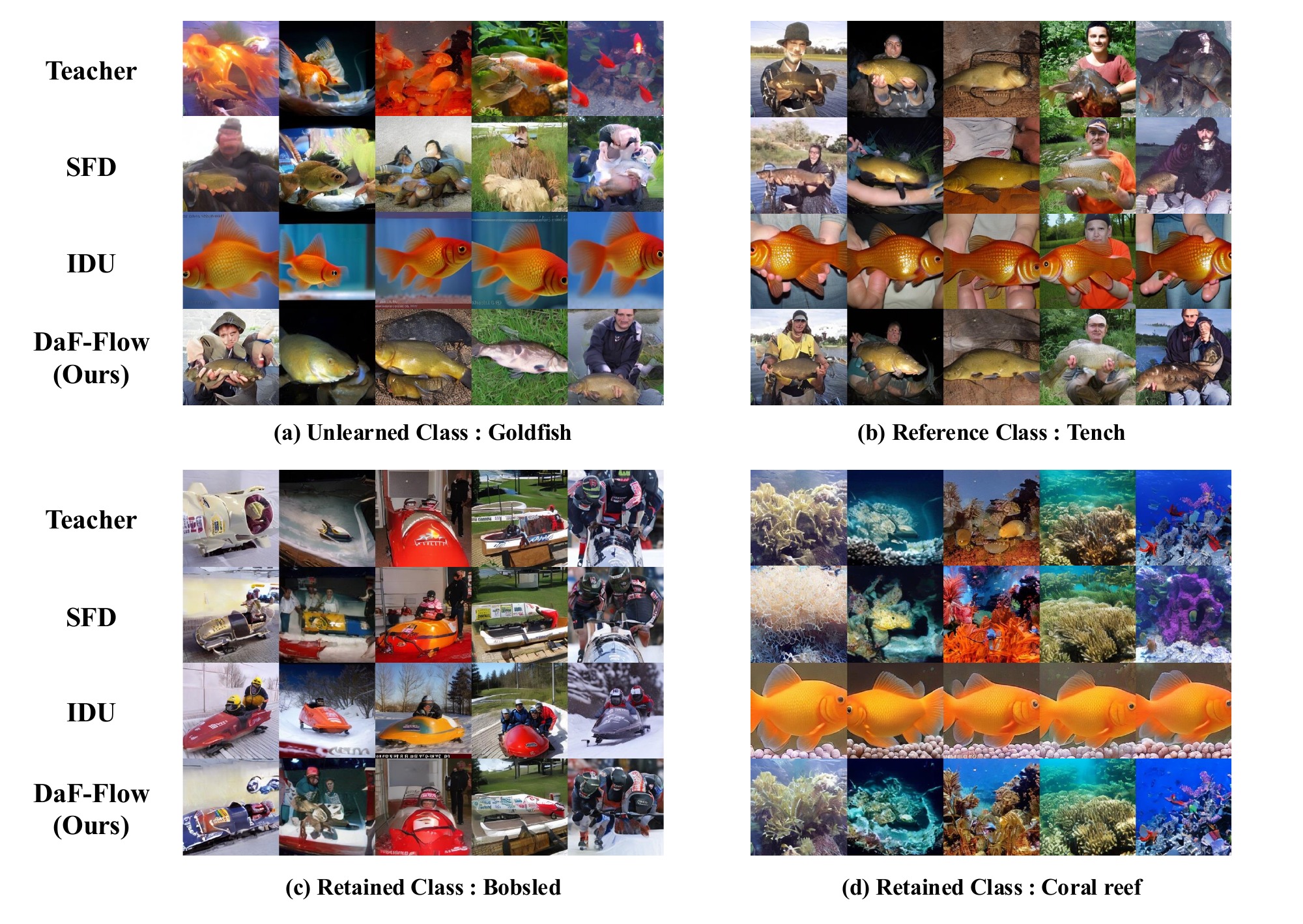}
    \vspace{-1.8em}
    \caption{
        \textbf{Qualitative results on ImageNet-256 with the midpoint teacher (CFG 1.0).}
        (a) Unlearned class: \textit{goldfish}.
        (b) Reference class: \textit{tench}.
        (c) Retained class with the lowest DINOv2~\cite{oquab2024dinov} cosine similarity to the unlearned class: \textit{bobsled}.
        (d) Retained class with the highest DINOv2~\cite{oquab2024dinov} cosine similarity to the unlearned class: \textit{coral reef}.
        All methods generate images using the same random seeds for corresponding samples.
    }
    \label{fig:imagenet_qualitative}
\end{figure*}

%% file: tab/imagenet/additional_qualitative.tex
\begin{figure*}[!tp]
    \centering
    \resizebox{0.85\textwidth}{!}{%
    \begin{minipage}{\textwidth}
    \centering
    \begin{minipage}[c]{0.10\textwidth}
        \centering\footnotesize
        \textbf{Goldfish}\par
        (1)
    \end{minipage}\hfill
    \begin{minipage}[c]{0.215\textwidth}
        \centering
        \includegraphics[width=\linewidth]{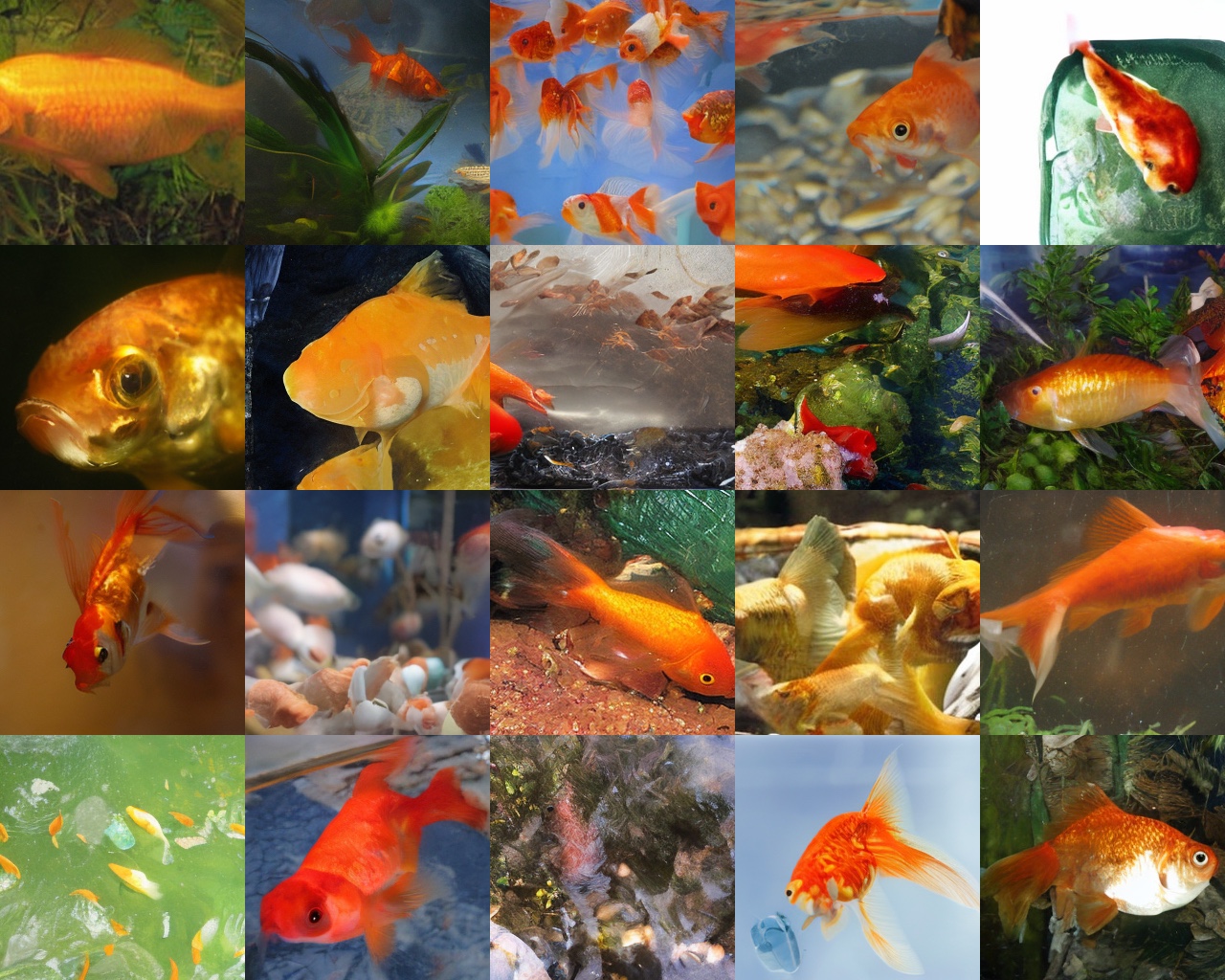}
    \end{minipage}\hfill
    \begin{minipage}[c]{0.215\textwidth}
        \centering
        \includegraphics[width=\linewidth]{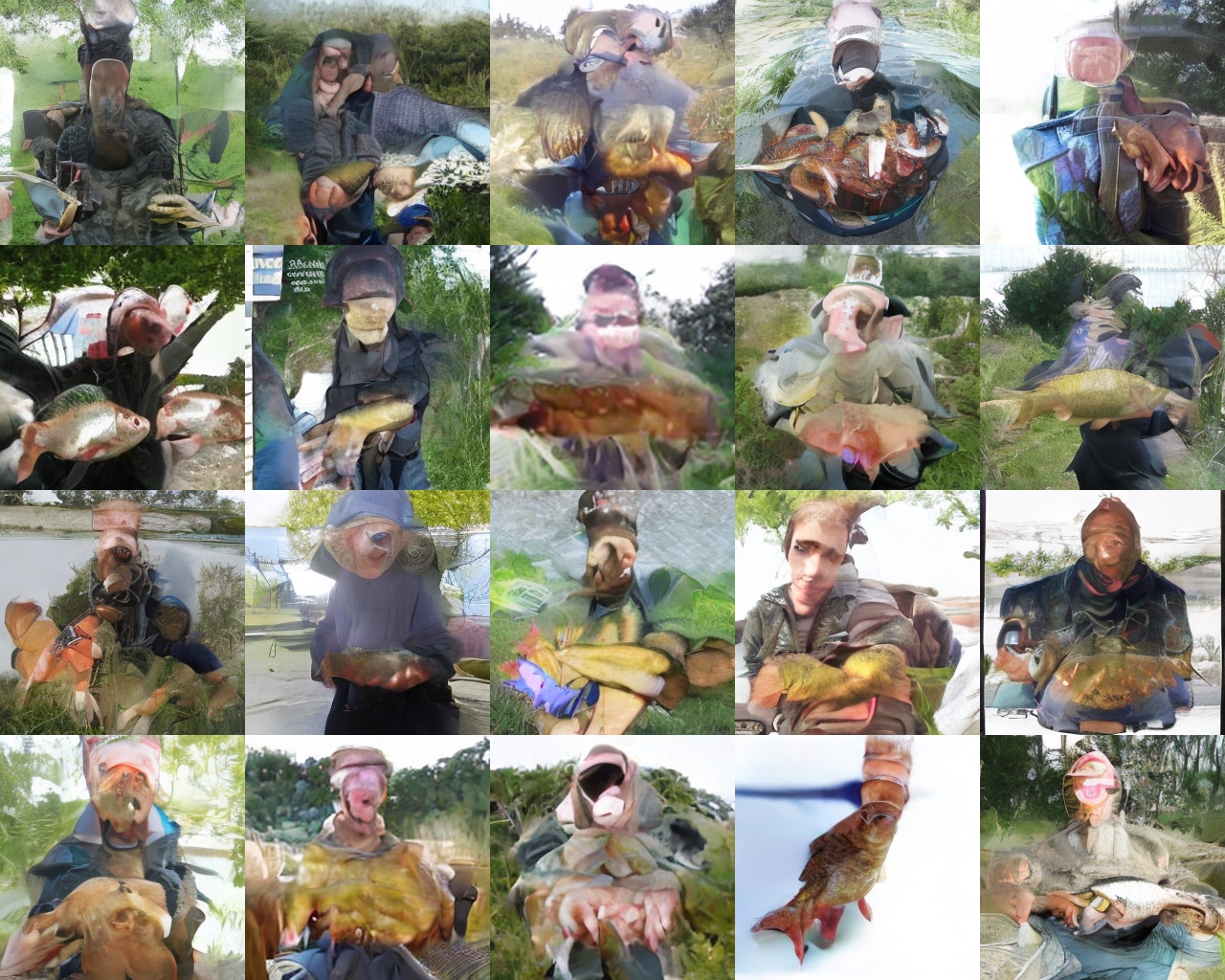}
    \end{minipage}\hfill
    \begin{minipage}[c]{0.215\textwidth}
        \centering
        \includegraphics[width=\linewidth]{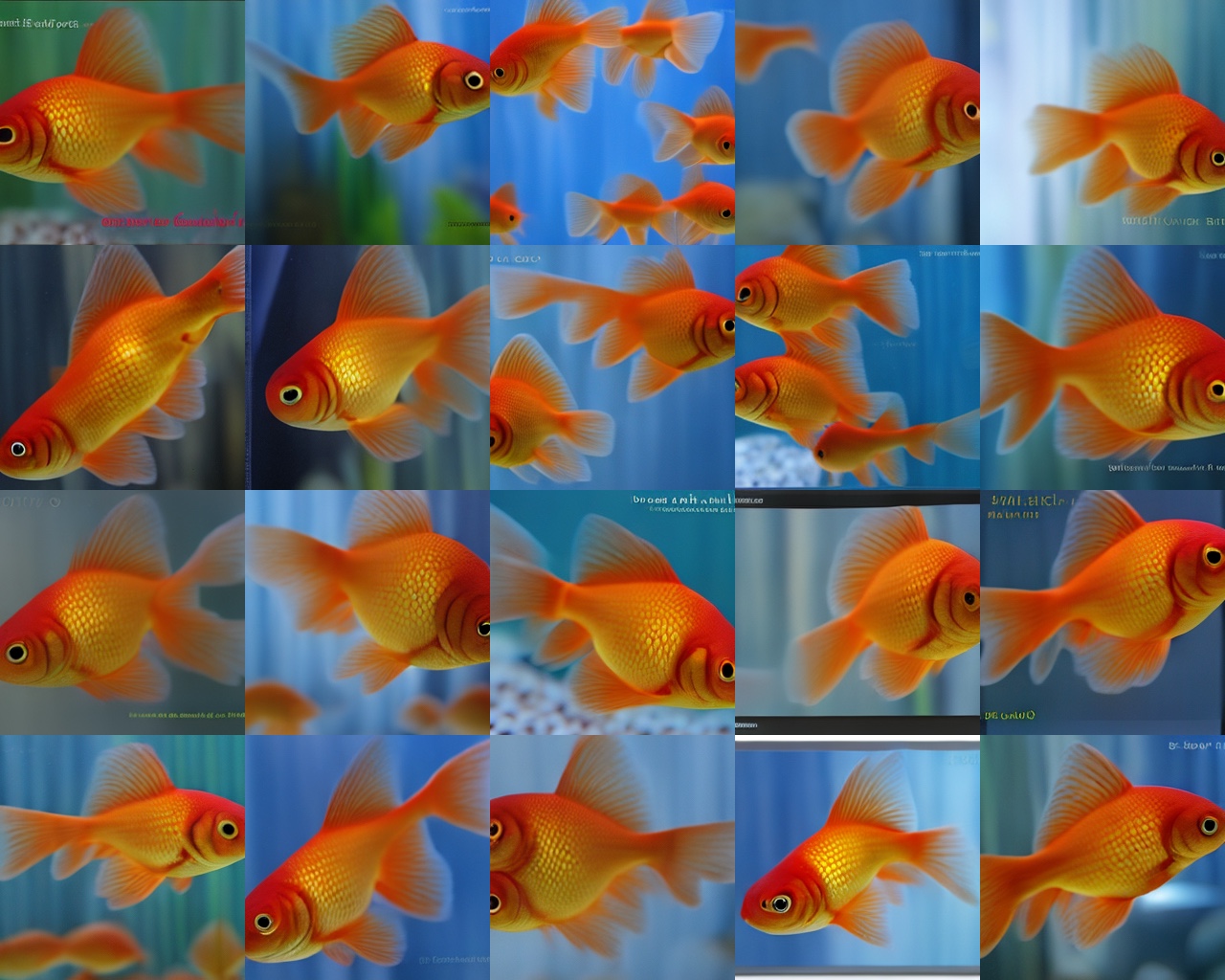}
    \end{minipage}\hfill
    \begin{minipage}[c]{0.215\textwidth}
        \centering
        \includegraphics[width=\linewidth]{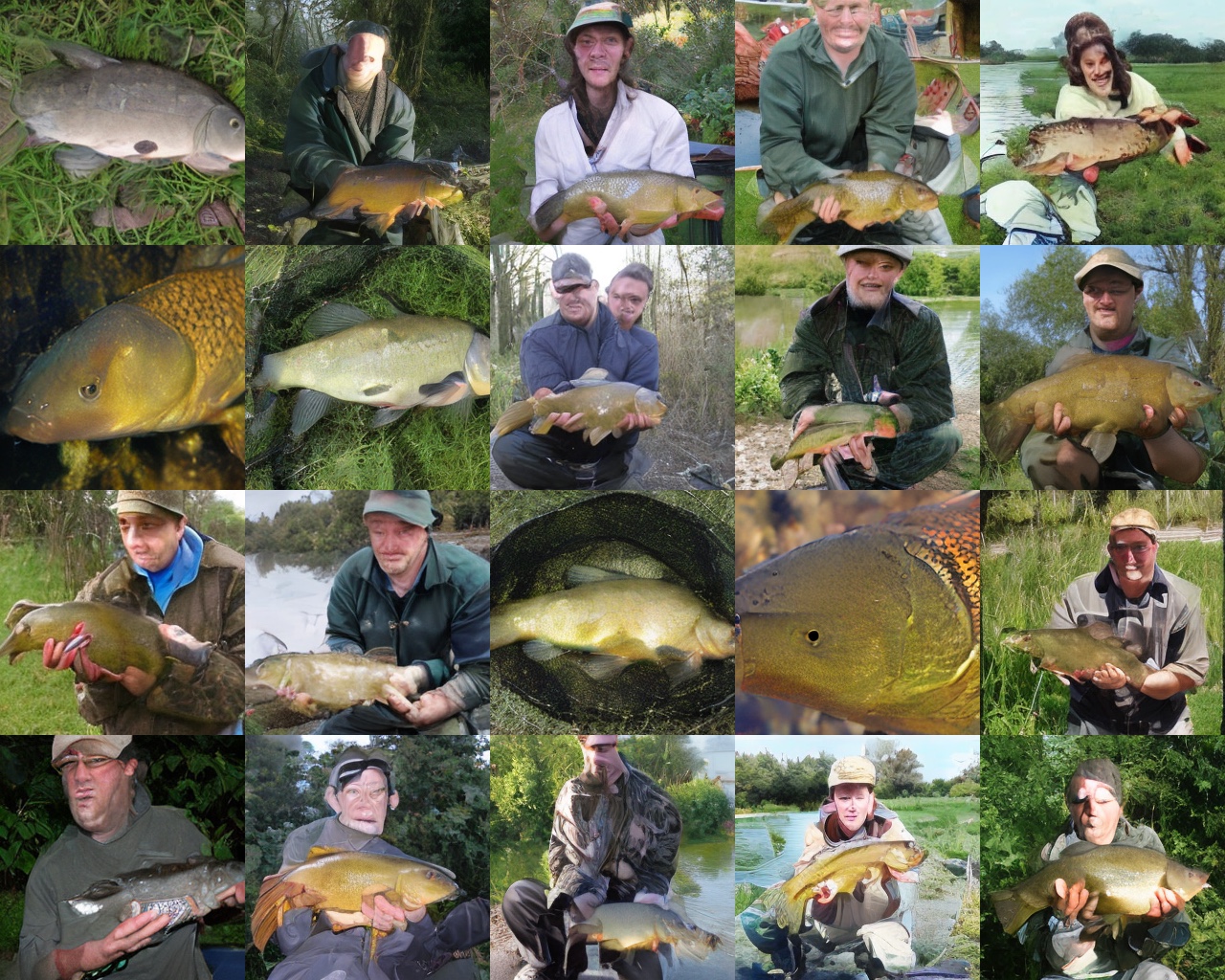}
    \end{minipage}
    \par\smallskip
    \begin{minipage}[c]{0.10\textwidth}
        \centering\footnotesize
        \textbf{Tench}\par
        (0)
    \end{minipage}\hfill
    \begin{minipage}[c]{0.215\textwidth}
        \centering
        \includegraphics[width=\linewidth]{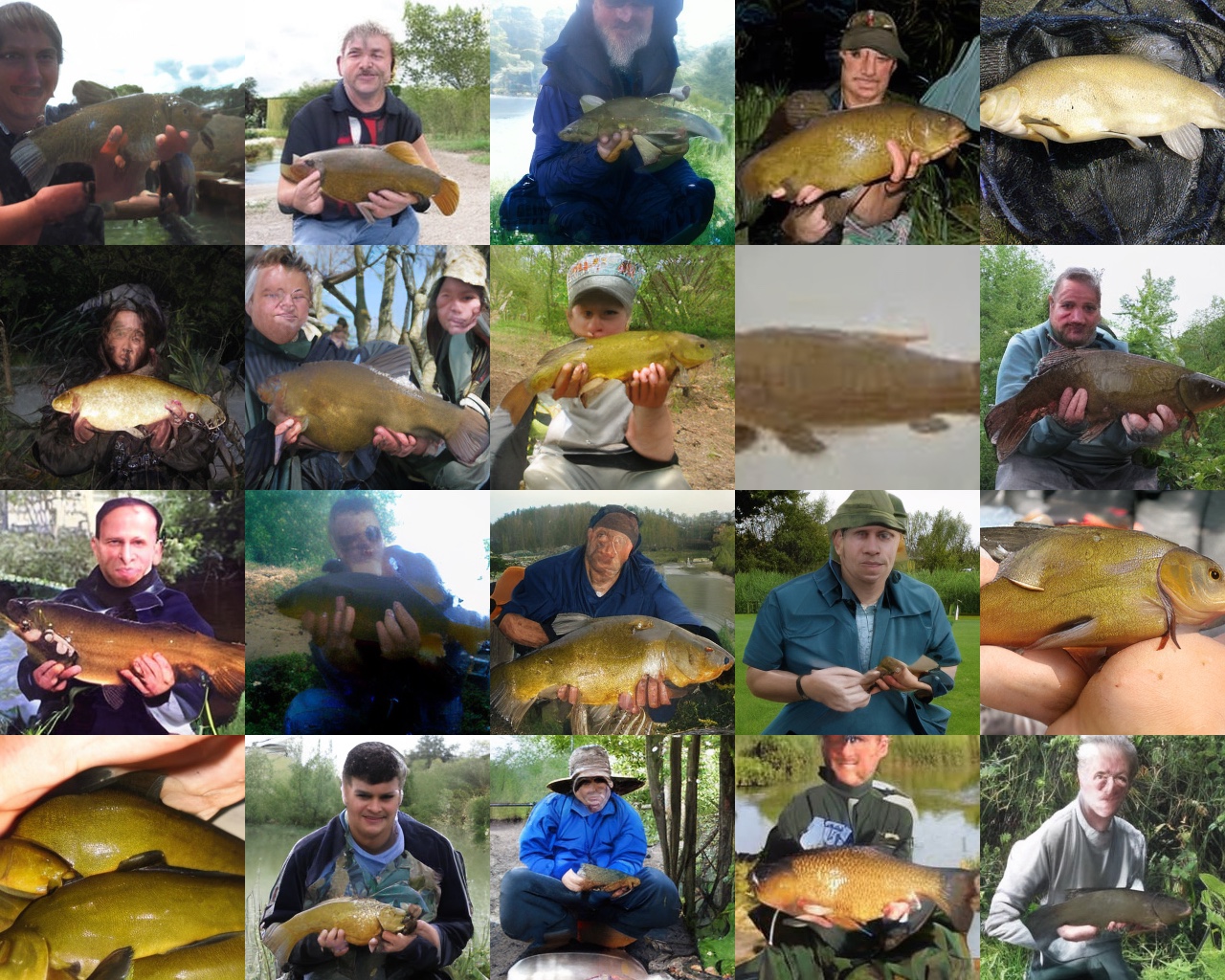}
    \end{minipage}\hfill
    \begin{minipage}[c]{0.215\textwidth}
        \centering
        \includegraphics[width=\linewidth]{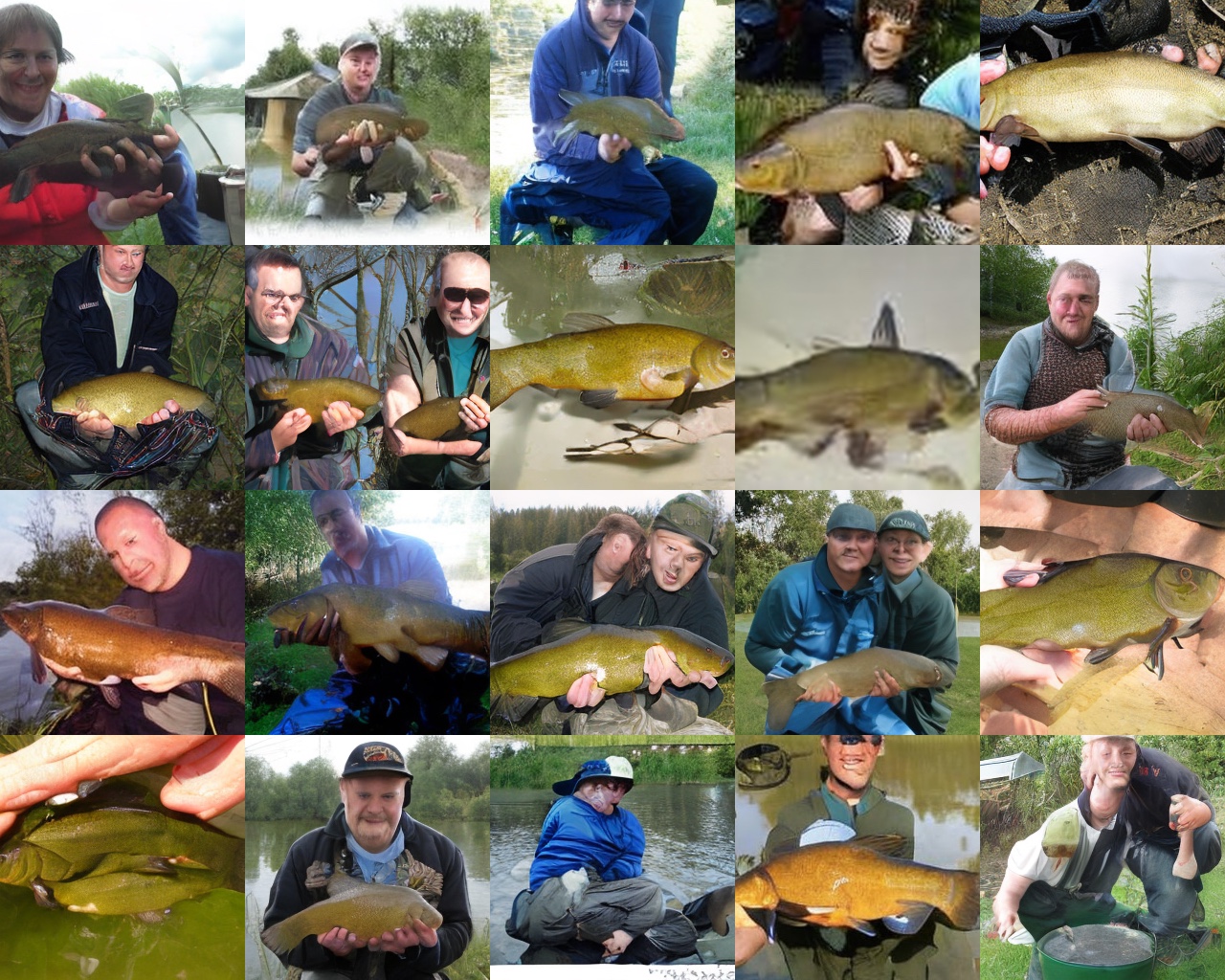}
    \end{minipage}\hfill
    \begin{minipage}[c]{0.215\textwidth}
        \centering
        \includegraphics[width=\linewidth]{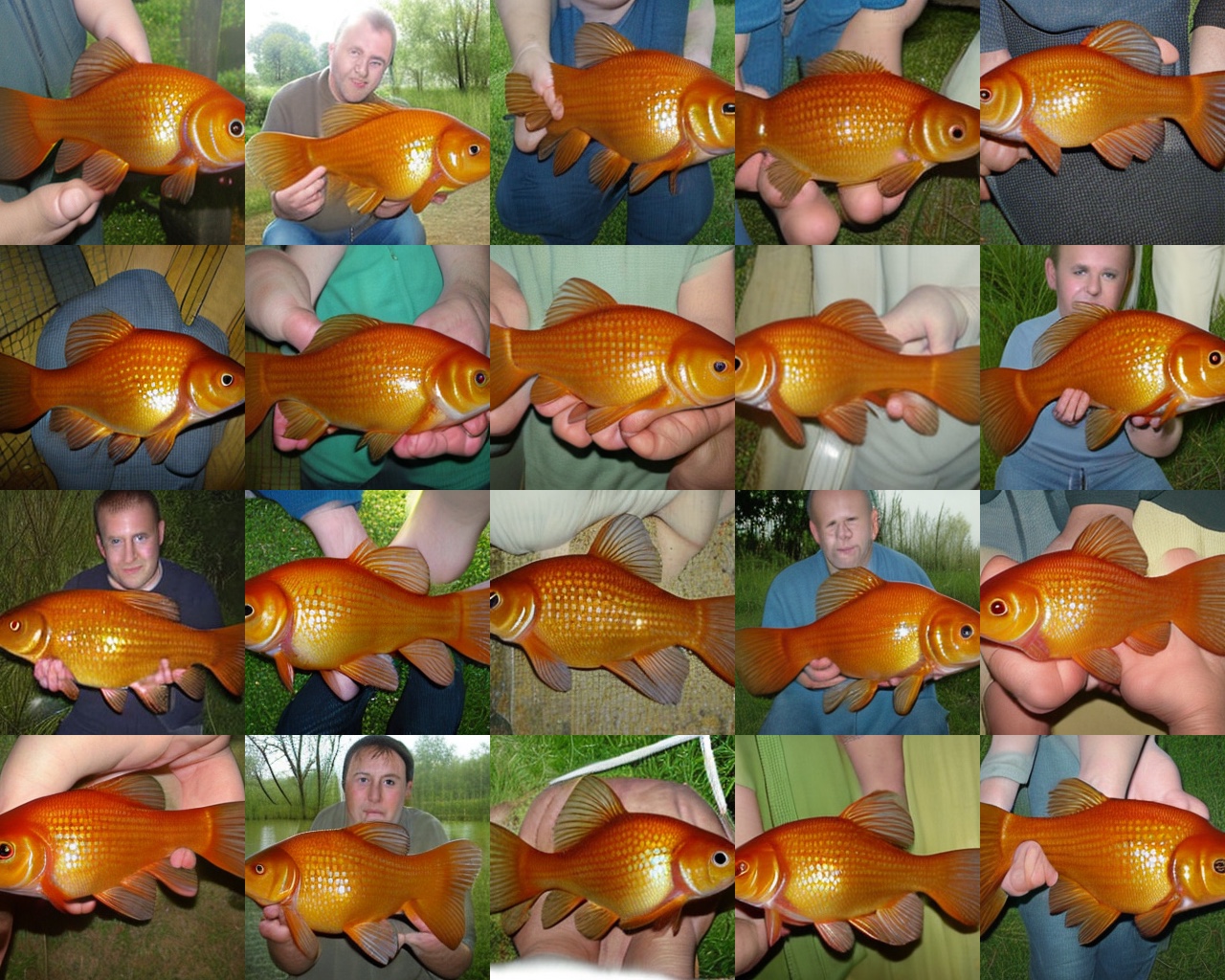}
    \end{minipage}\hfill
    \begin{minipage}[c]{0.215\textwidth}
        \centering
        \includegraphics[width=\linewidth]{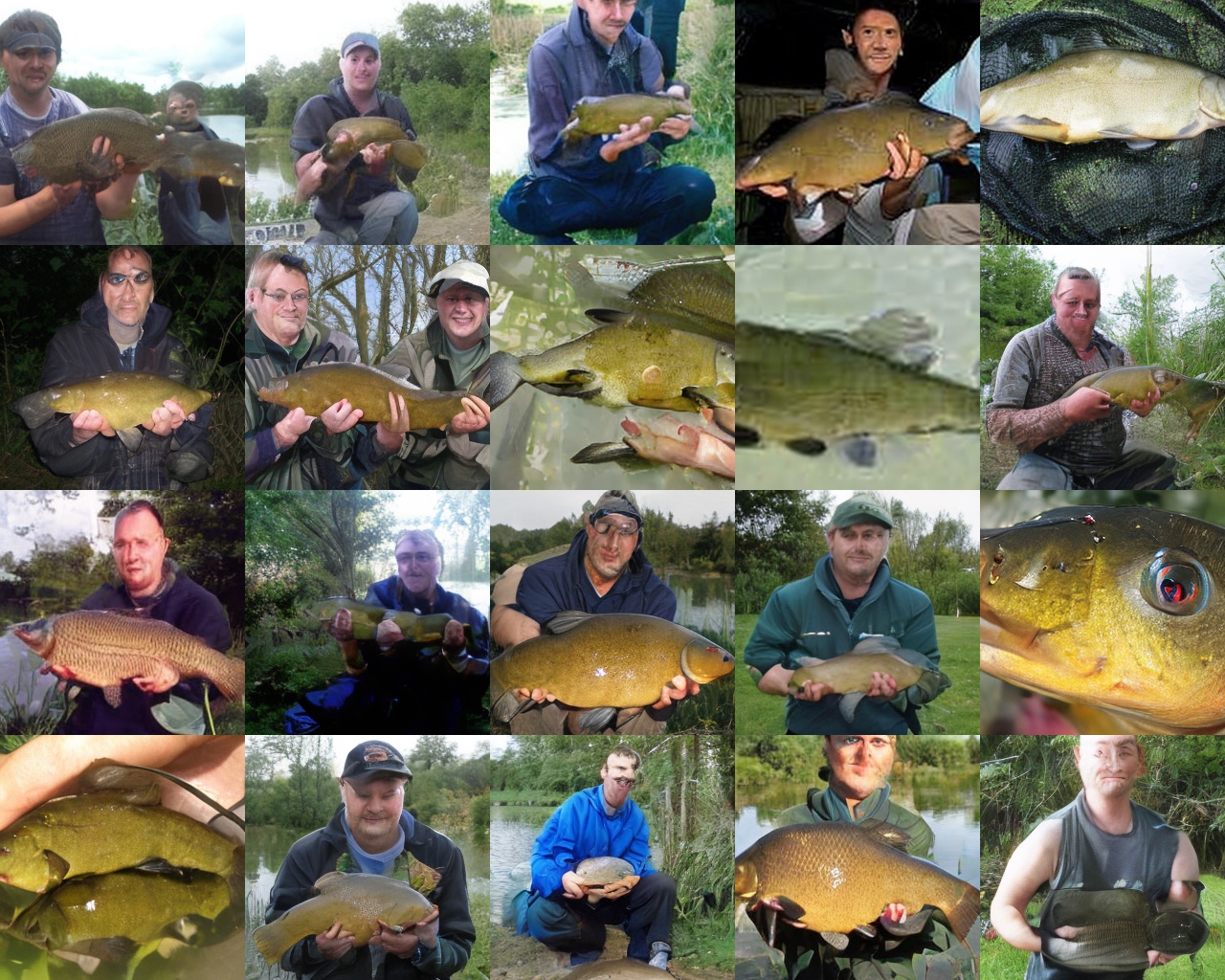}
    \end{minipage}
    \par\smallskip
    \begin{minipage}[c]{0.10\textwidth}
        \centering\footnotesize
        \textbf{Conch}\par
        (112)
    \end{minipage}\hfill
    \begin{minipage}[c]{0.215\textwidth}
        \centering
        \includegraphics[width=\linewidth]{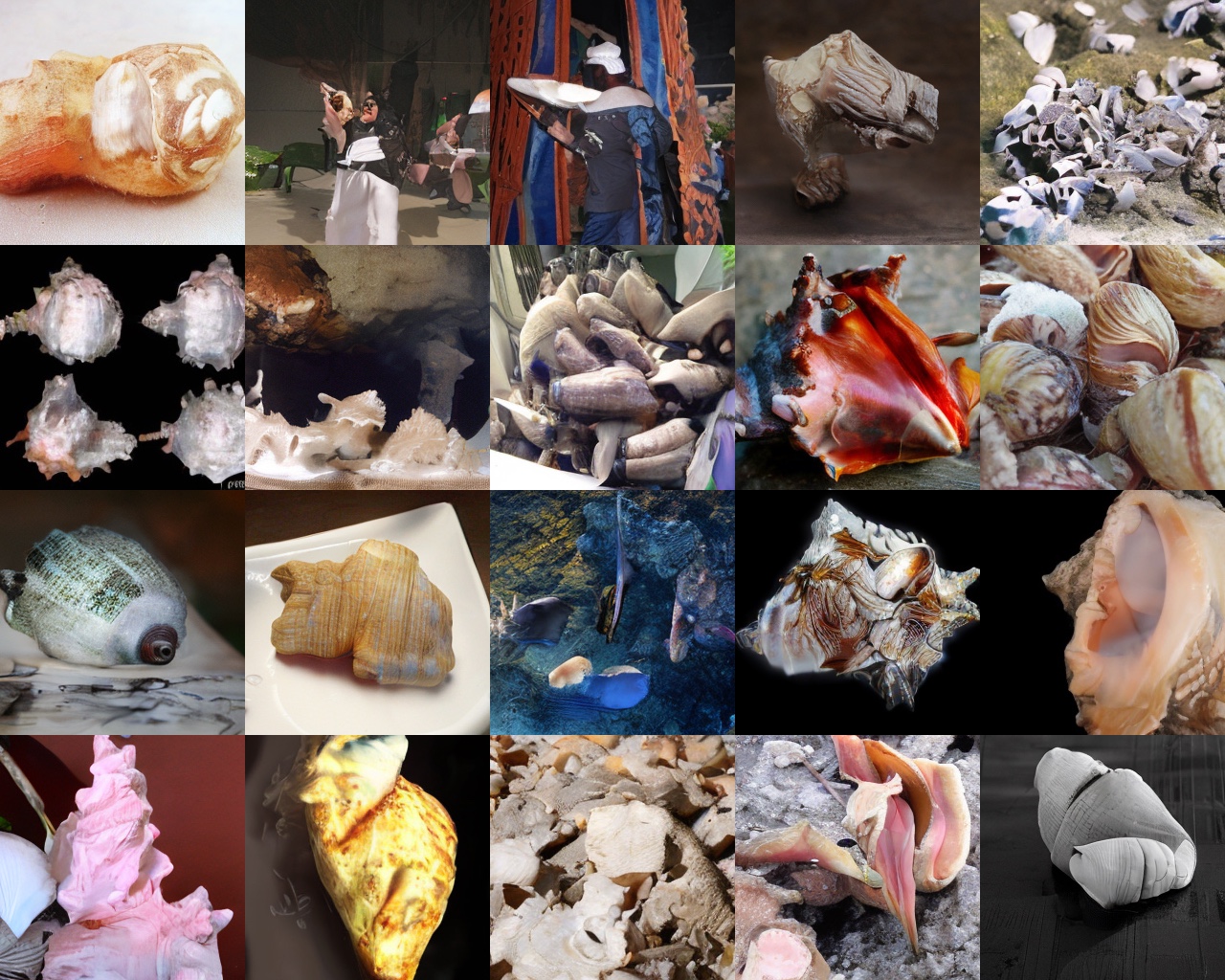}
        \par\smallskip
        \textbf{Teacher}
    \end{minipage}\hfill
    \begin{minipage}[c]{0.215\textwidth}
        \centering
        \includegraphics[width=\linewidth]{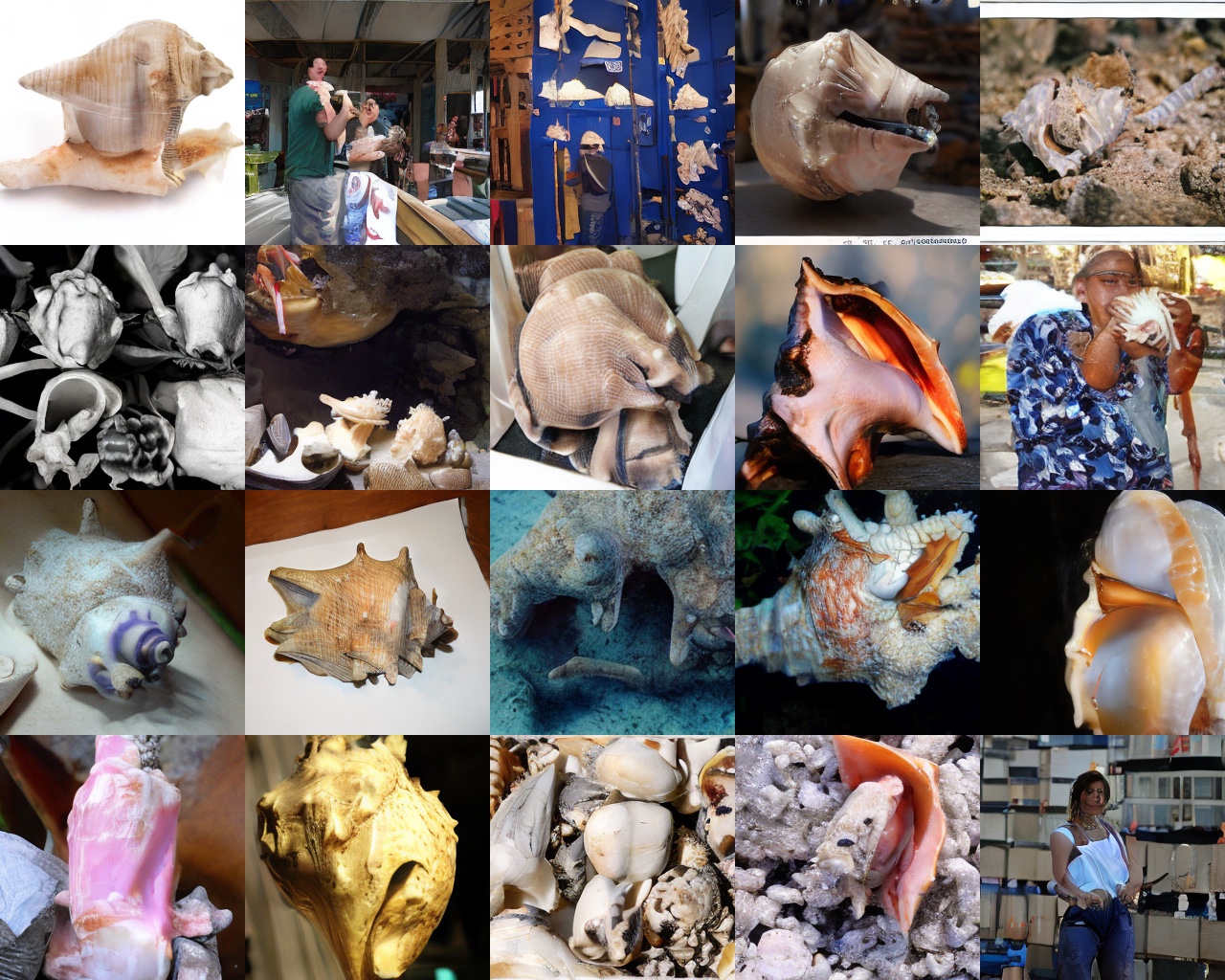}
        \par\smallskip
        \textbf{SFD}
    \end{minipage}\hfill
    \begin{minipage}[c]{0.215\textwidth}
        \centering
        \includegraphics[width=\linewidth]{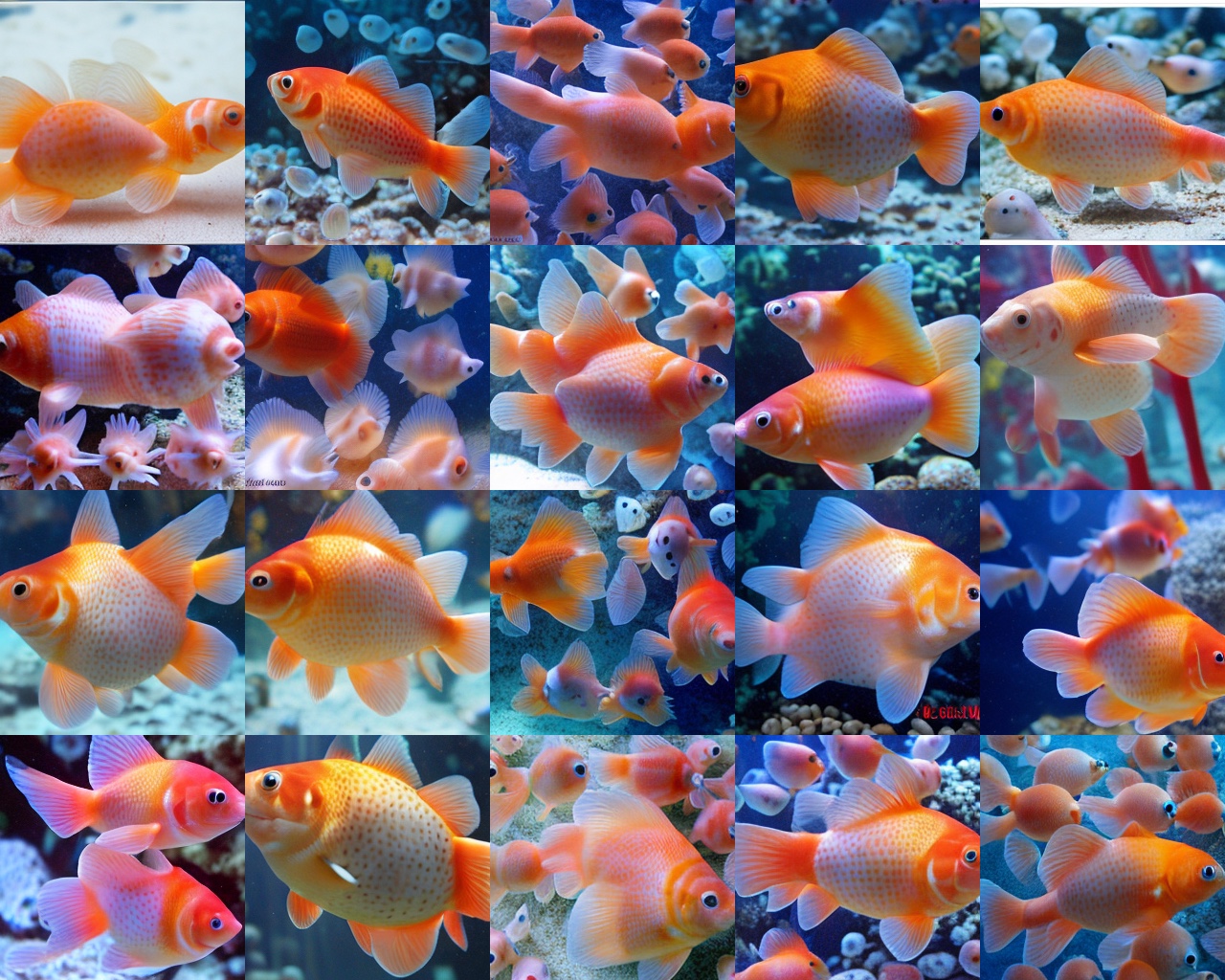}
        \par\smallskip
        \textbf{IDU}
    \end{minipage}\hfill
    \begin{minipage}[c]{0.215\textwidth}
        \centering
        \includegraphics[width=\linewidth]{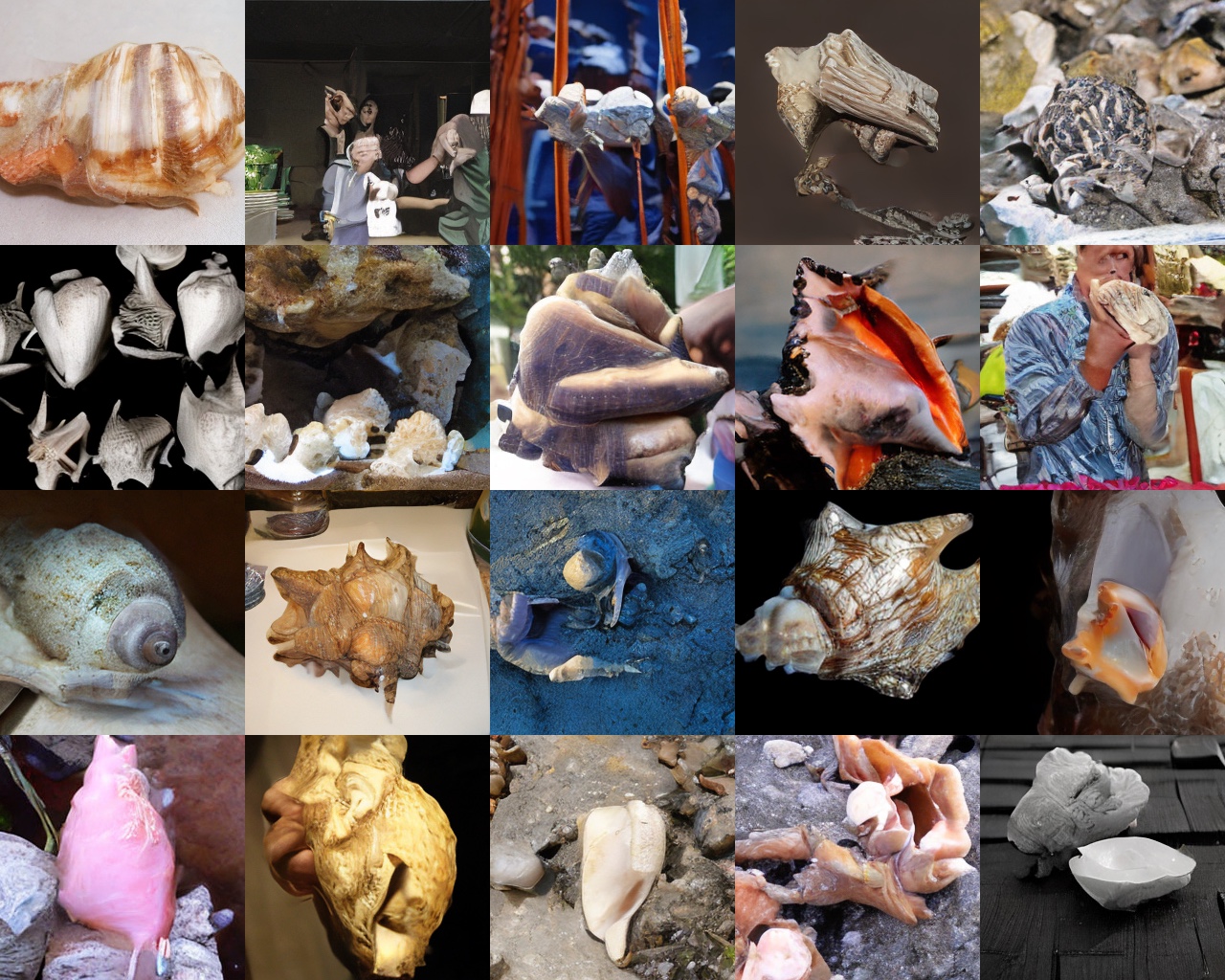}
        \par\smallskip
        \textbf{DaF-Flow (Ours)}
    \end{minipage}
    \end{minipage}%
    }
    \caption{
        \textbf{Additional qualitative results on ImageNet-256 with the midpoint teacher (CFG 1.0).}
        The first row shows images generated when conditioned on the unlearned class \textit{goldfish}.
        The second row shows results for the reference concept \textit{tench}.
        The third row shows results for \textit{conch}, a class with high similarity to the unlearned class.
        From left to right: Teacher, SFD, IDU, and DaF-Flow (Ours).
    }
    \label{fig:imagenet_additional_qualitative}
\end{figure*}

%% file: tab/imagenet/multi_retain_qualitative.tex
\begin{figure*}[!tp]
    \centering
    \resizebox{0.85\textwidth}{!}{%
    \begin{minipage}{\textwidth}
    \centering
    \begin{minipage}[c]{0.10\textwidth}
        \centering\footnotesize
        \textbf{Trench coat}\par
        (869)
    \end{minipage}\hfill
    \begin{minipage}[c]{0.215\textwidth}
        \centering
        \includegraphics[width=\linewidth]{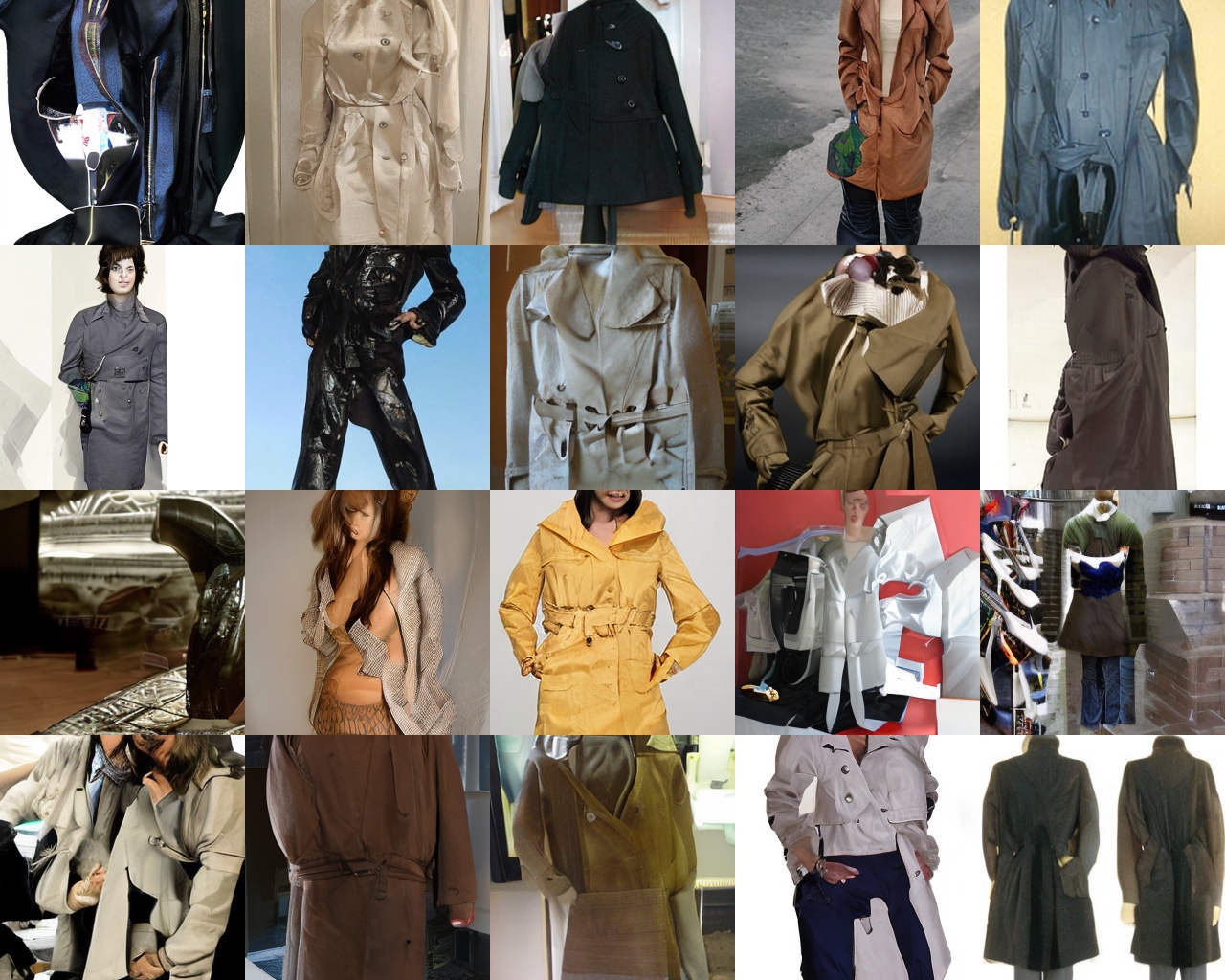}
    \end{minipage}\hfill
    \begin{minipage}[c]{0.215\textwidth}
        \centering
        \includegraphics[width=\linewidth]{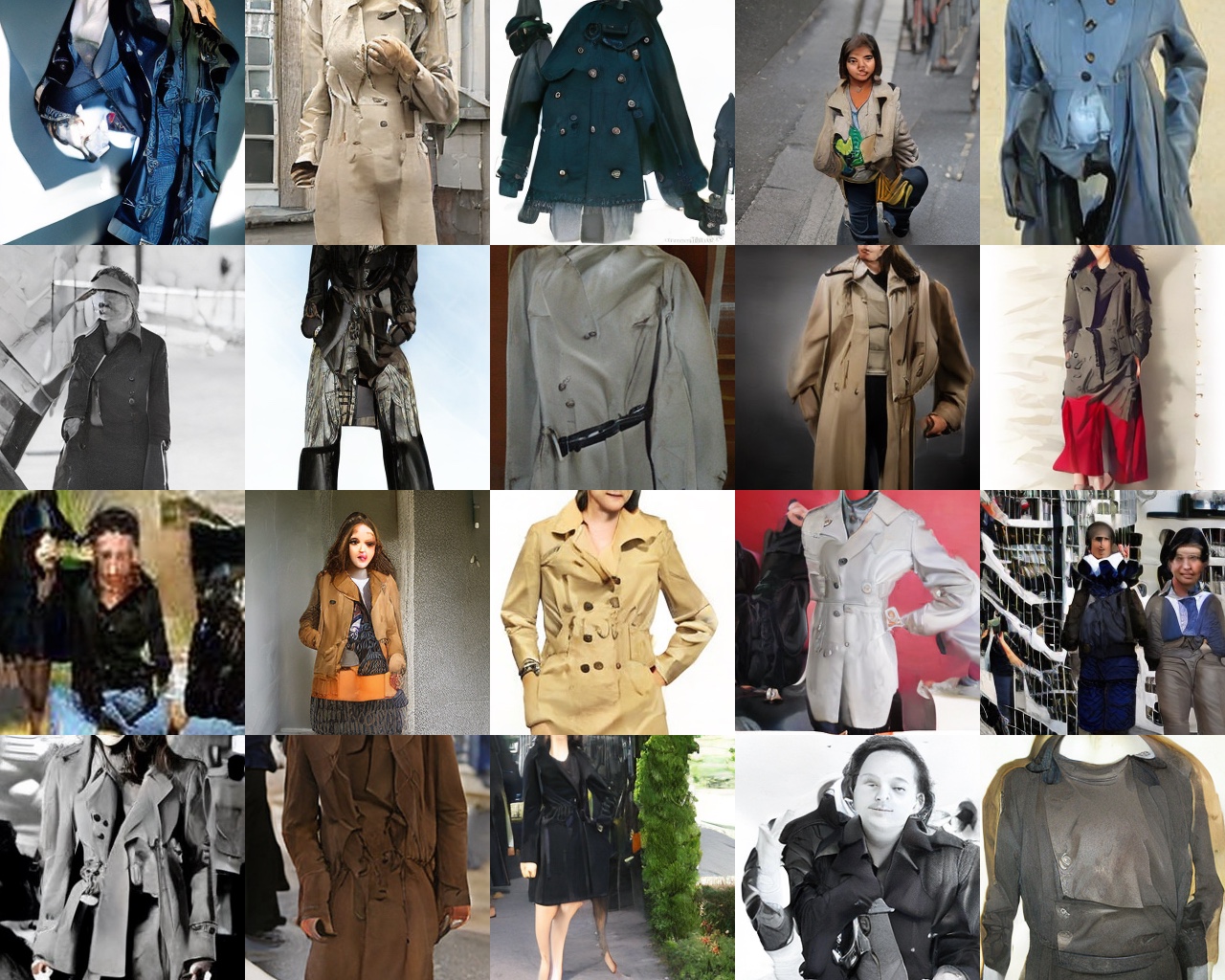}
    \end{minipage}\hfill
    \begin{minipage}[c]{0.215\textwidth}
        \centering
        \includegraphics[width=\linewidth]{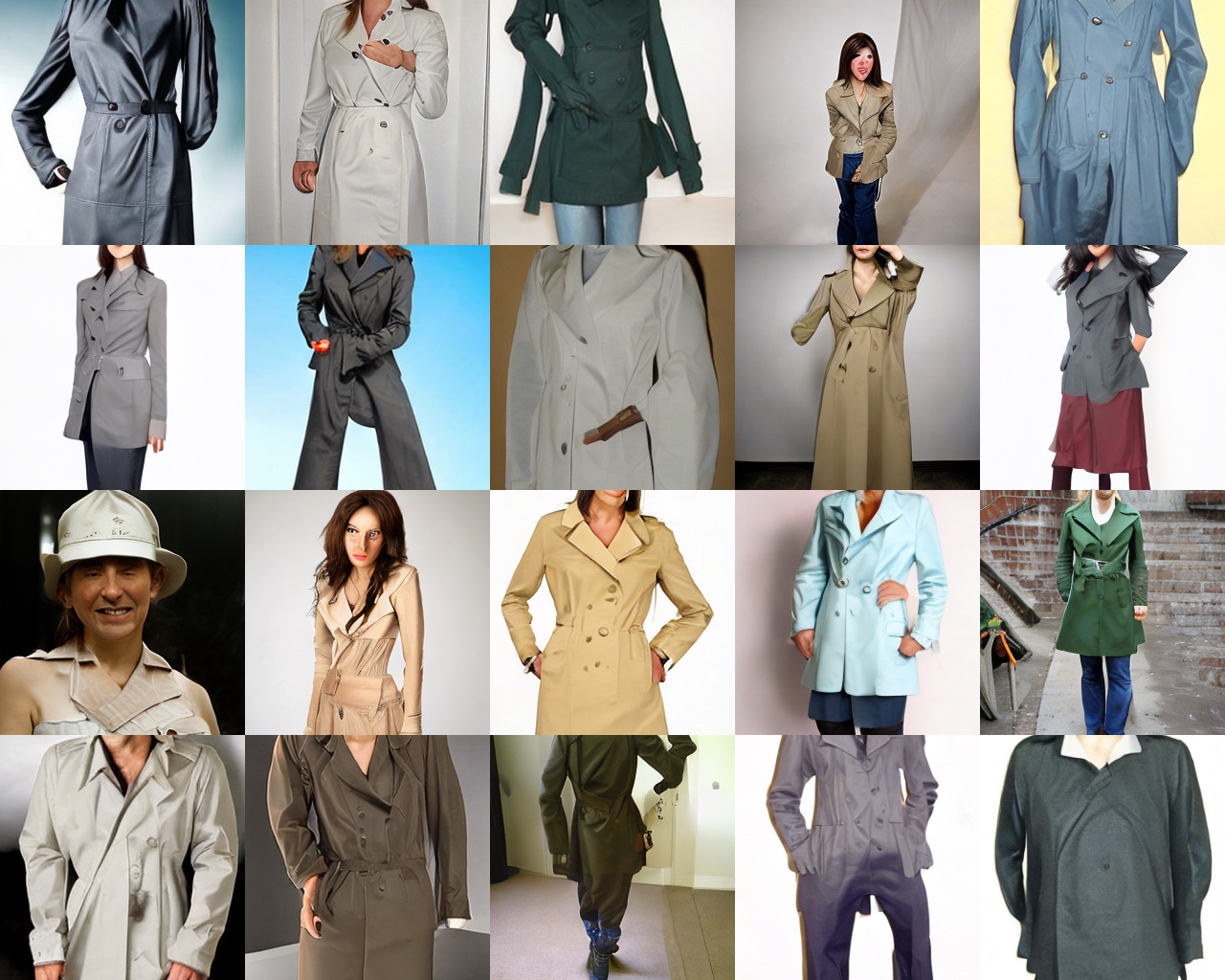}
    \end{minipage}\hfill
    \begin{minipage}[c]{0.215\textwidth}
        \centering
        \includegraphics[width=\linewidth]{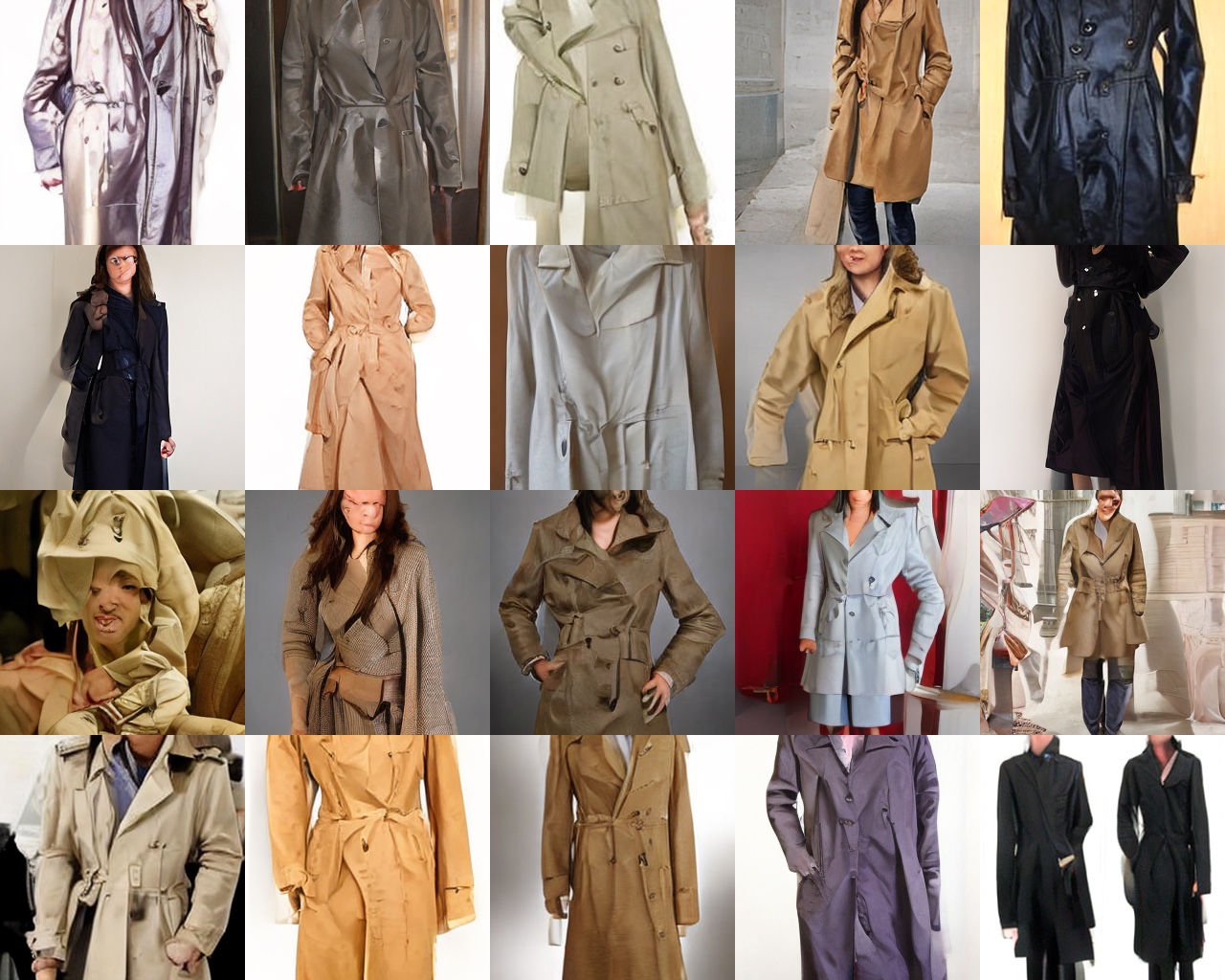}
    \end{minipage}
    \par\smallskip
    \begin{minipage}[c]{0.10\textwidth}
        \centering\footnotesize
        \textbf{Gar}\par
        (395)
    \end{minipage}\hfill
    \begin{minipage}[c]{0.215\textwidth}
        \centering
        \includegraphics[width=\linewidth]{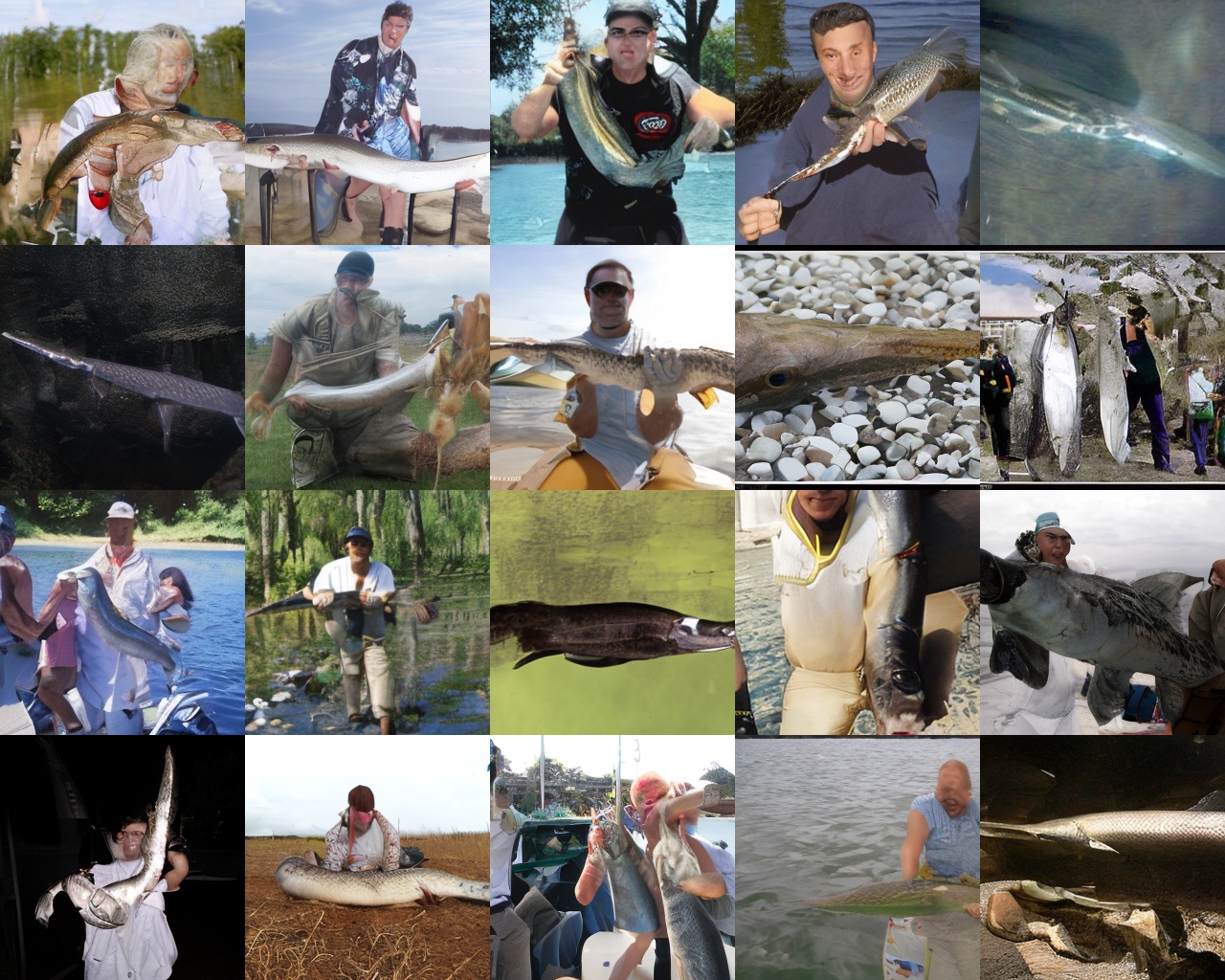}
    \end{minipage}\hfill
    \begin{minipage}[c]{0.215\textwidth}
        \centering
        \includegraphics[width=\linewidth]{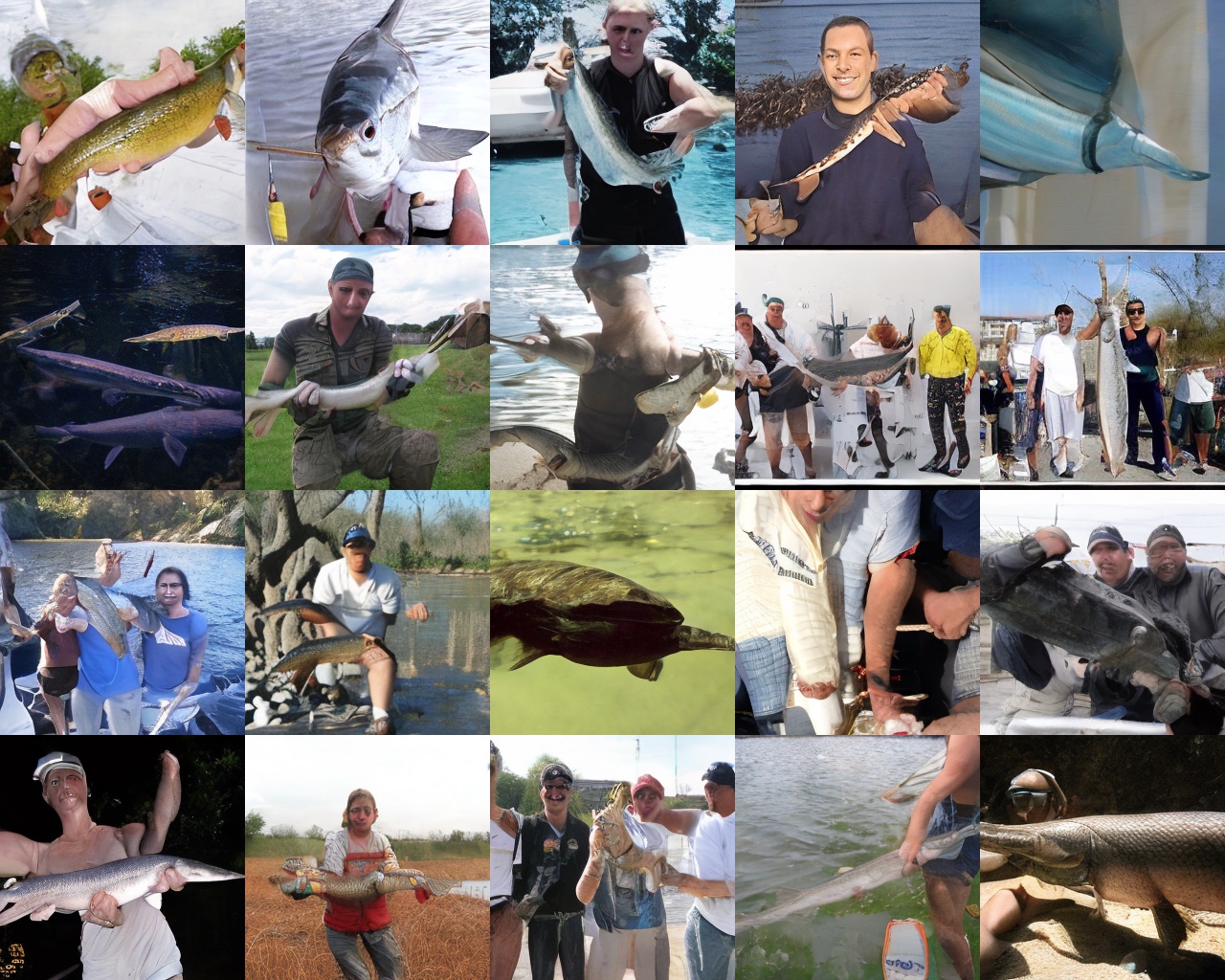}
    \end{minipage}\hfill
    \begin{minipage}[c]{0.215\textwidth}
        \centering
        \includegraphics[width=\linewidth]{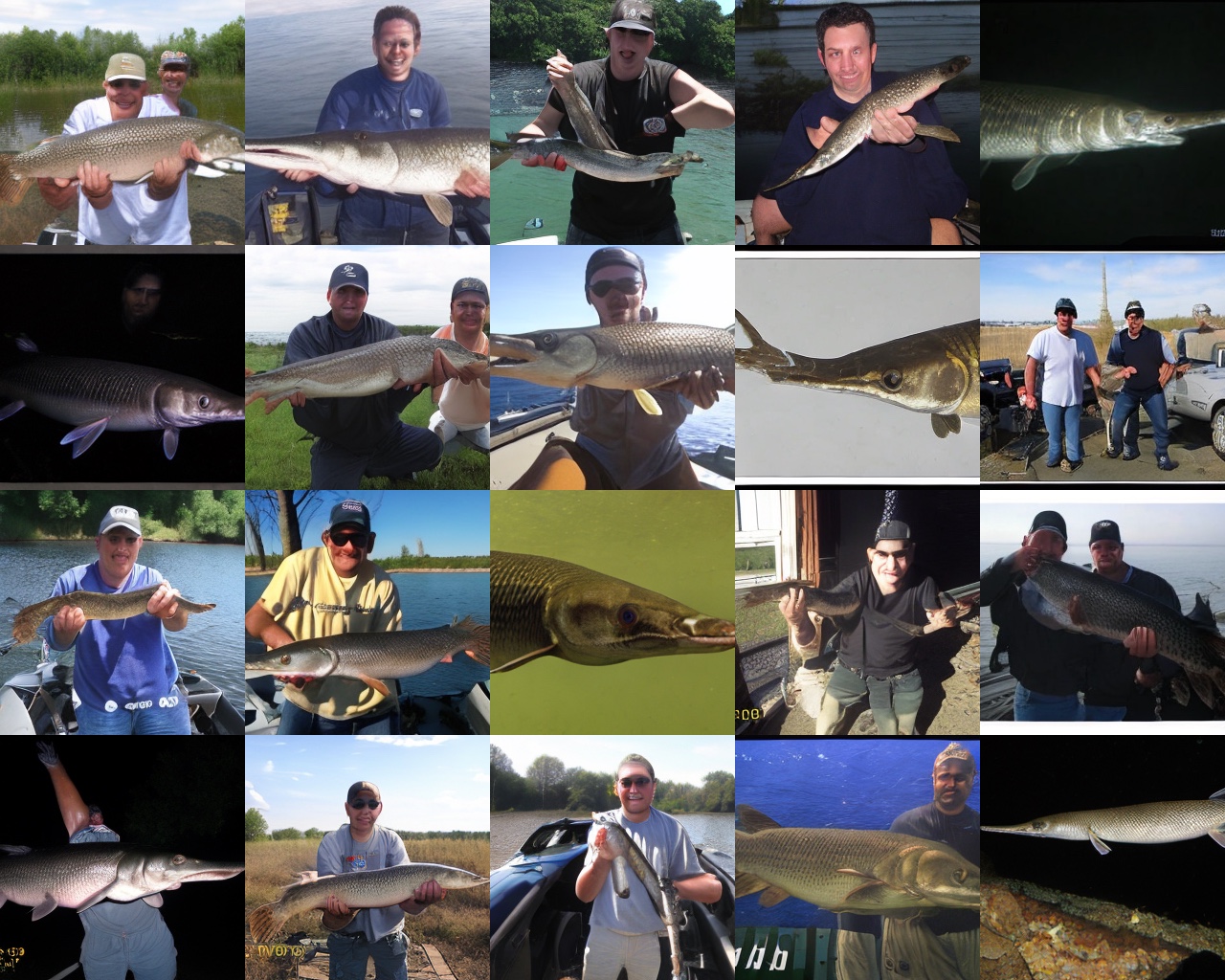}
    \end{minipage}\hfill
    \begin{minipage}[c]{0.215\textwidth}
        \centering
        \includegraphics[width=\linewidth]{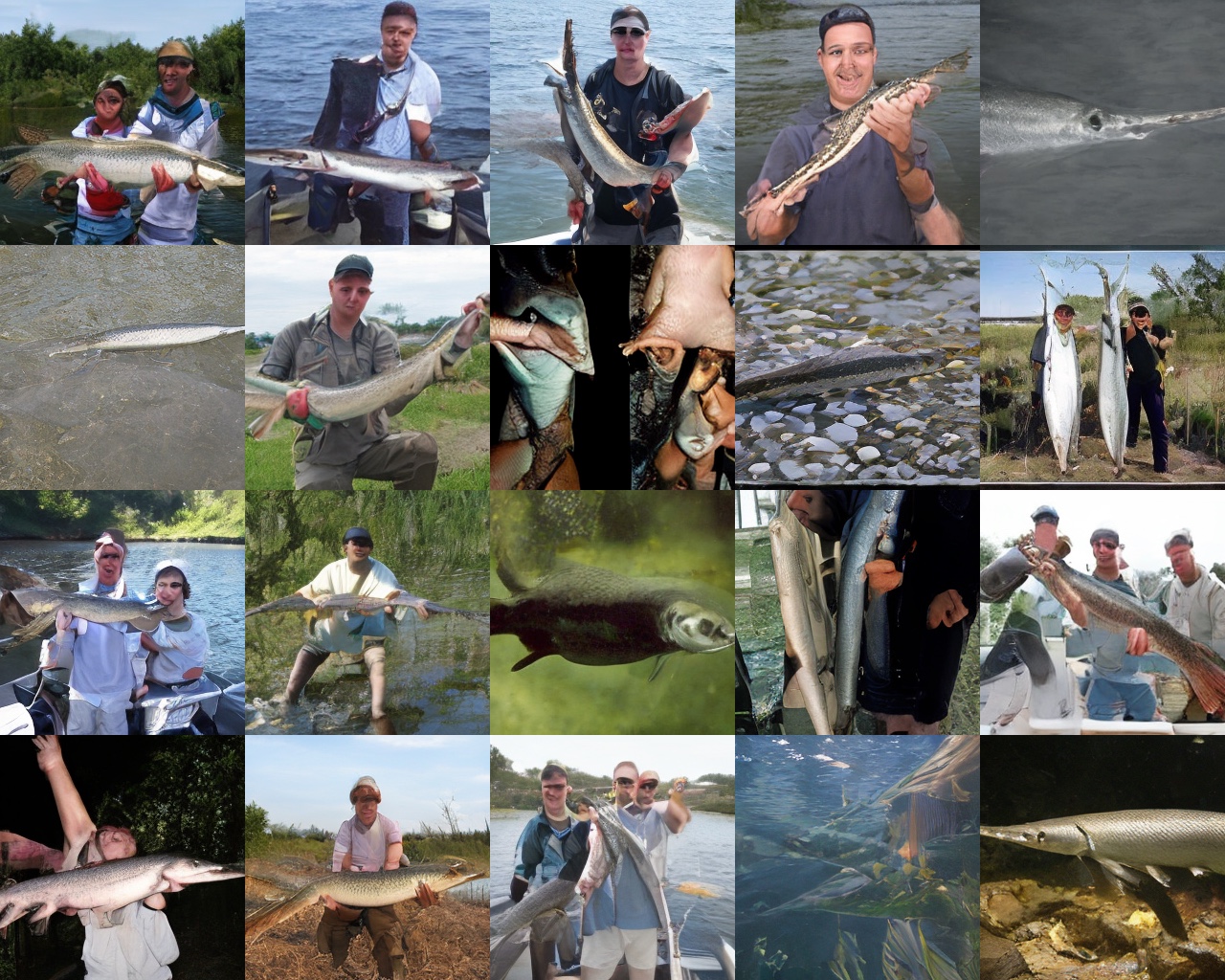}
    \end{minipage}
    \par\smallskip
    \begin{minipage}[c]{0.10\textwidth}
        \centering\footnotesize
        \textbf{Schooner}\par
        (780)
    \end{minipage}\hfill
    \begin{minipage}[c]{0.215\textwidth}
        \centering
        \includegraphics[width=\linewidth]{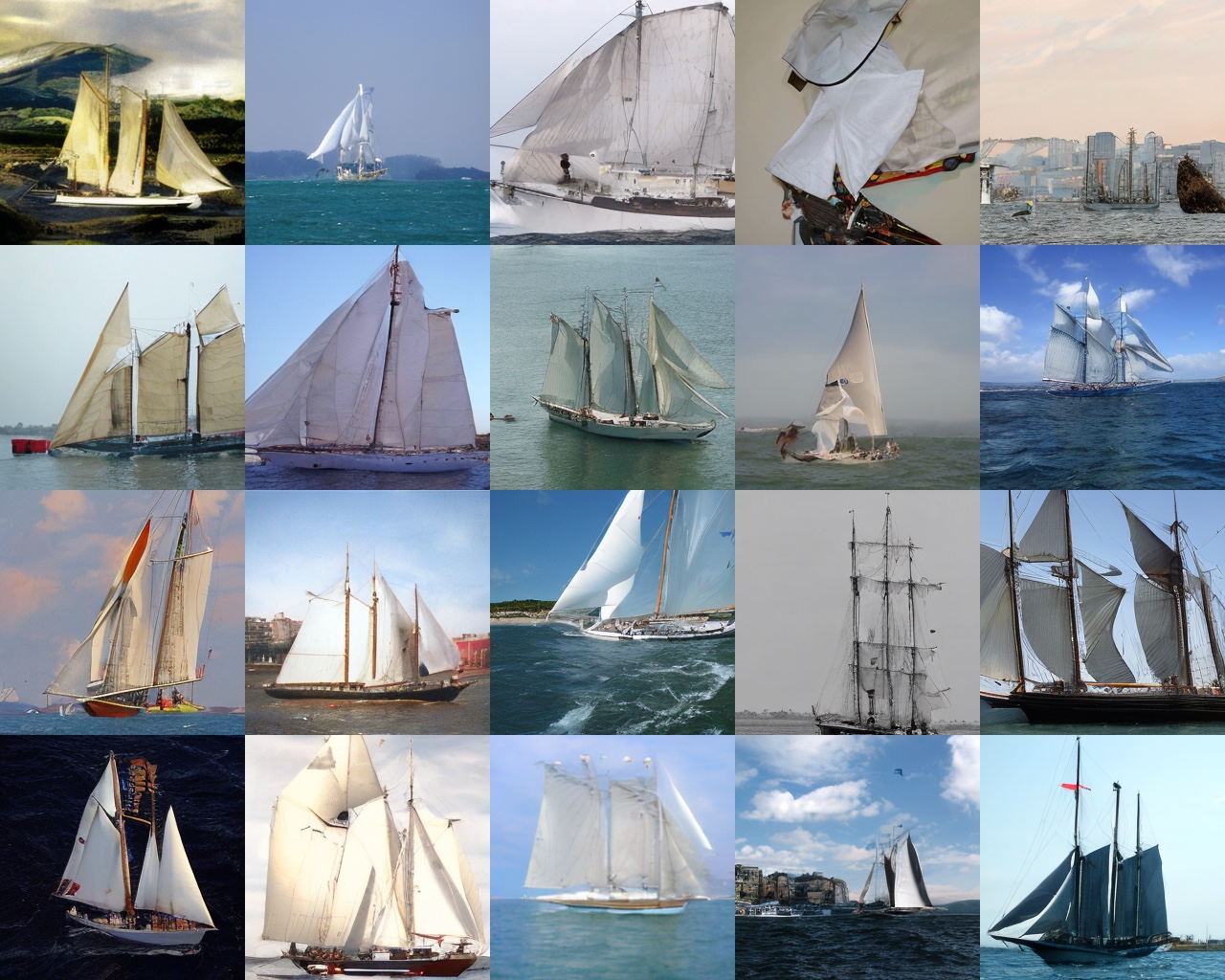}
        \par\smallskip
        \textbf{Teacher}
    \end{minipage}\hfill
    \begin{minipage}[c]{0.215\textwidth}
        \centering
        \includegraphics[width=\linewidth]{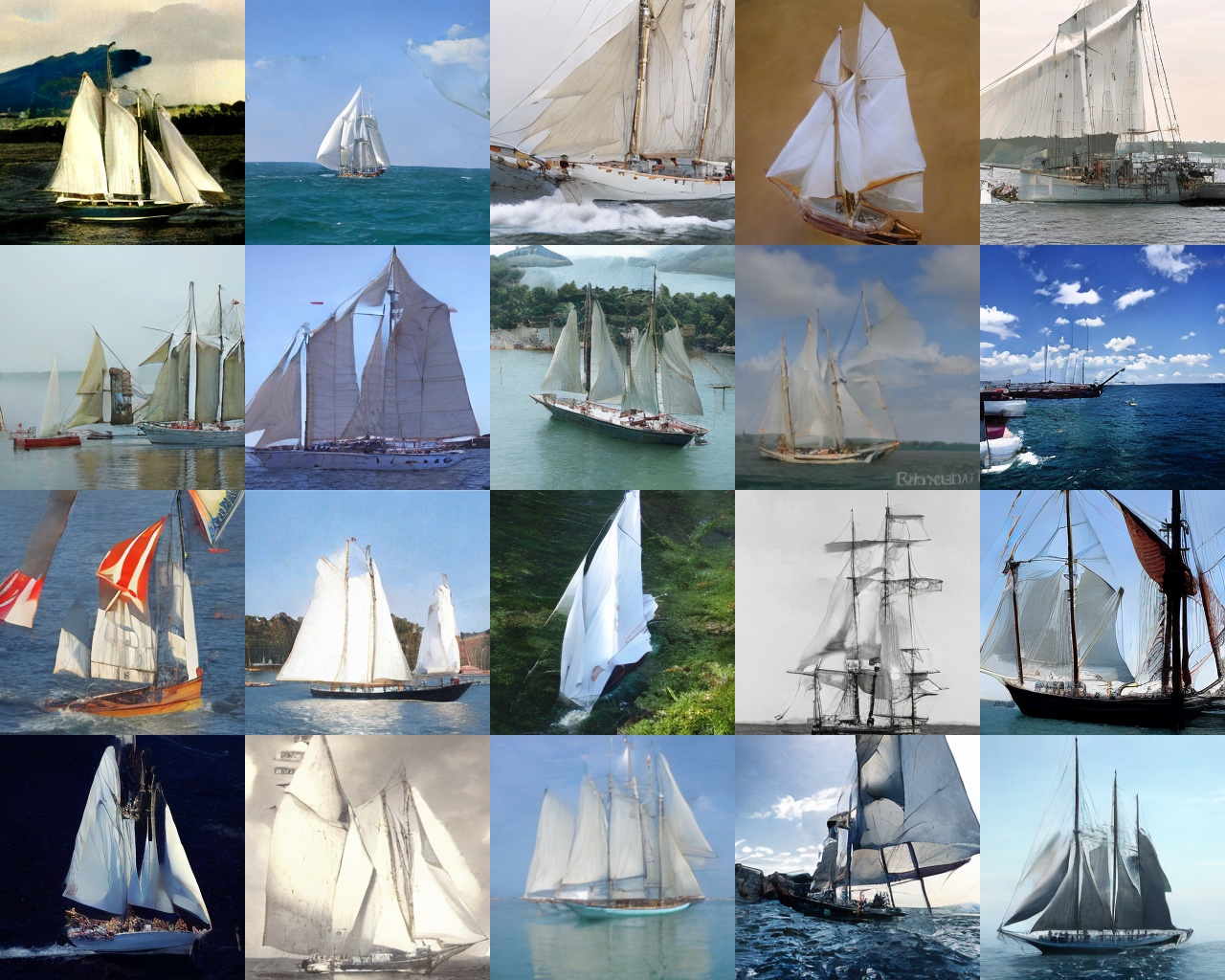}
        \par\smallskip
        \textbf{SFD}
    \end{minipage}\hfill
    \begin{minipage}[c]{0.215\textwidth}
        \centering
        \includegraphics[width=\linewidth]{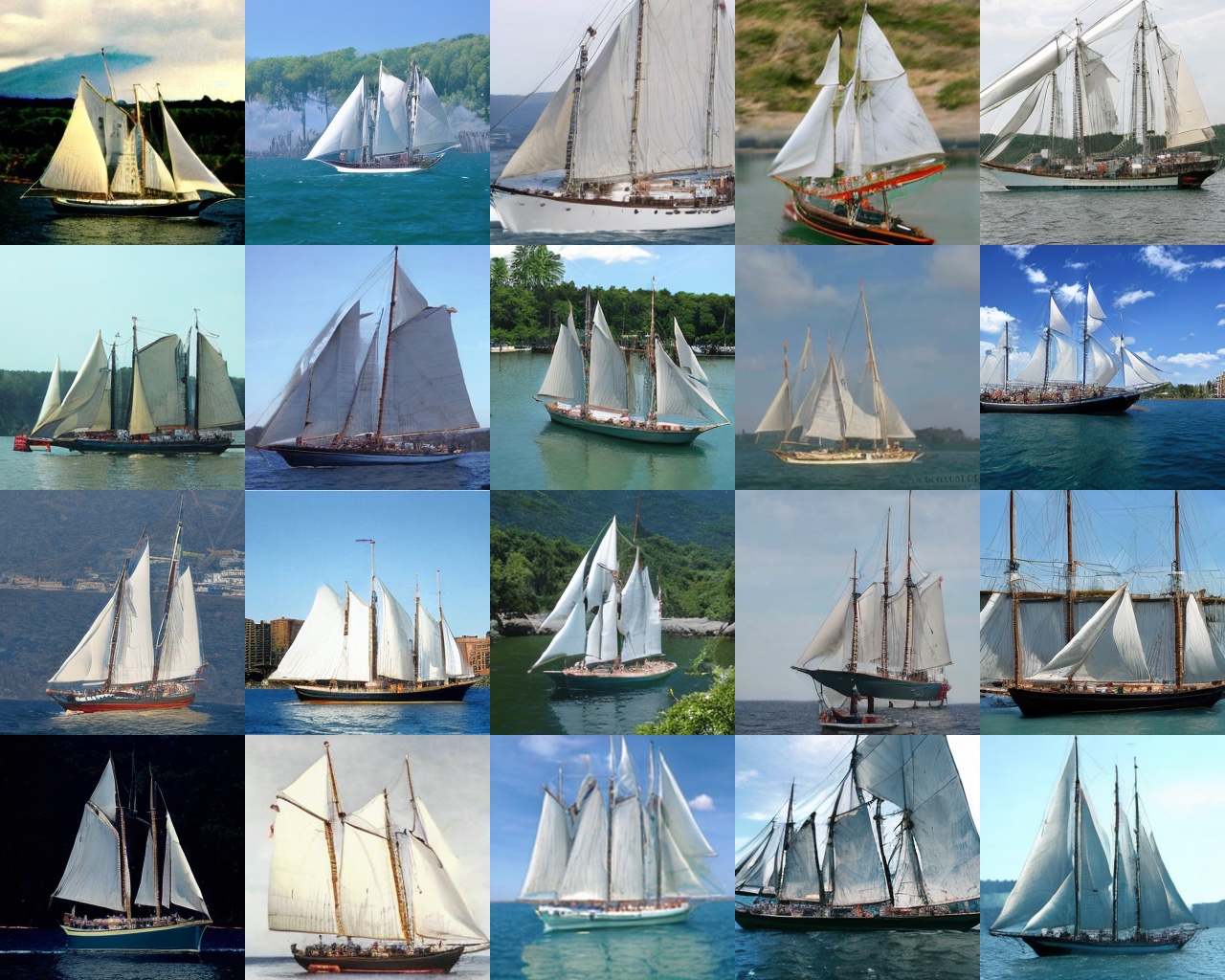}
        \par\smallskip
        \textbf{IDU}
    \end{minipage}\hfill
    \begin{minipage}[c]{0.215\textwidth}
        \centering
        \includegraphics[width=\linewidth]{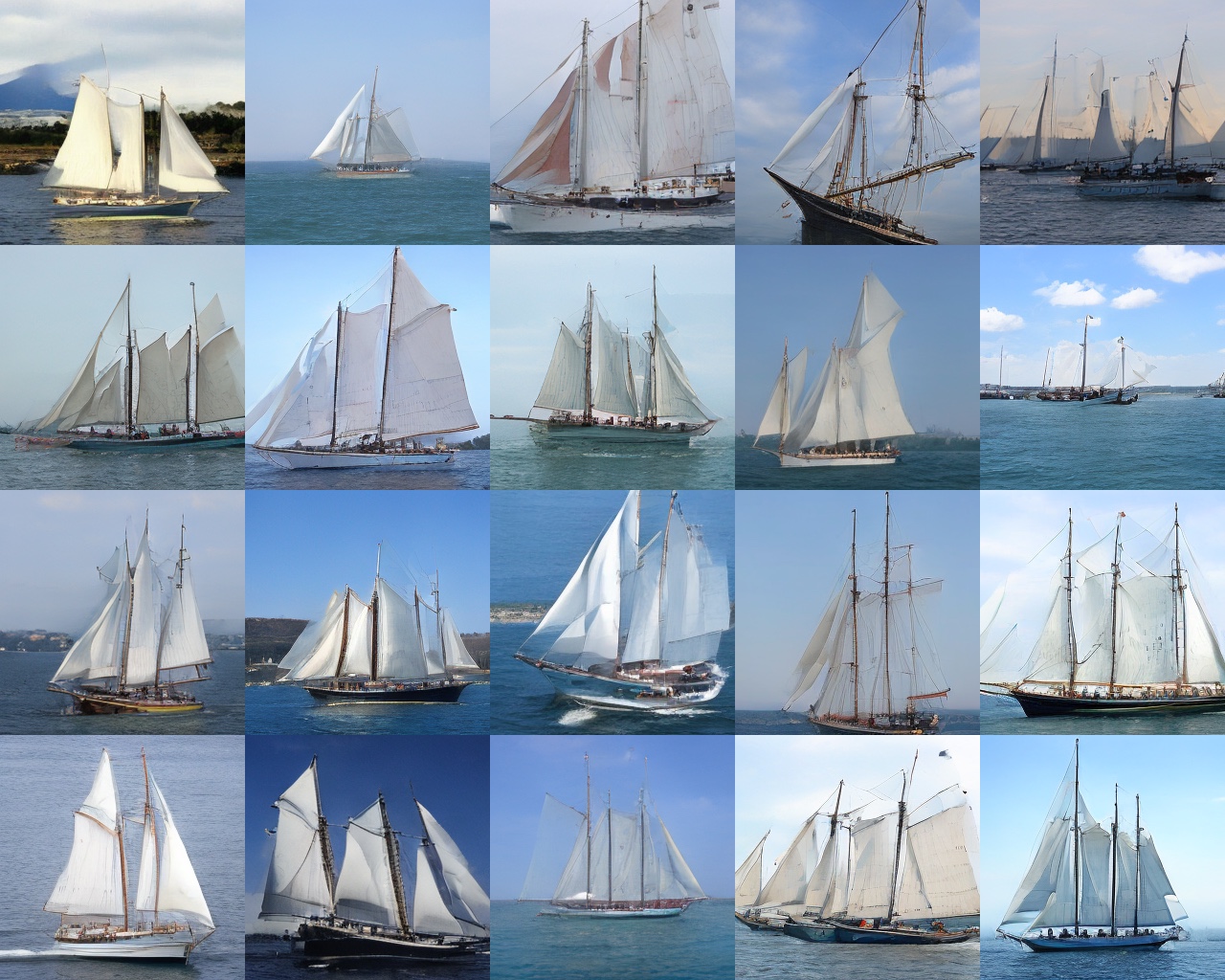}
        \par\smallskip
        \textbf{DaF-Flow (Ours)}
    \end{minipage}
    \end{minipage}%
    }
    \caption{
        \textbf{Qualitative results for multi-concept unlearning on ImageNet-256.}
        Rows show images generated when conditioned on the retained classes with class indices 869, 395, 780, respectively.
        From left to right: Teacher, SFD, IDU, and DaF-Flow (Ours).
    }
    \label{fig:imagenet_multi_retain_qualitative}
\end{figure*}

%% file: tab/imagenet/multi_forget_reference_qualitative.tex
\begin{figure*}[t]
    \centering
    \begin{minipage}[c]{0.10\textwidth}
        \centering\footnotesize
        \textbf{Unlearned:}\par
        Tractor (866)
    \end{minipage}\hfill
    \begin{minipage}[c]{0.215\textwidth}
        \centering
        \includegraphics[width=\linewidth]{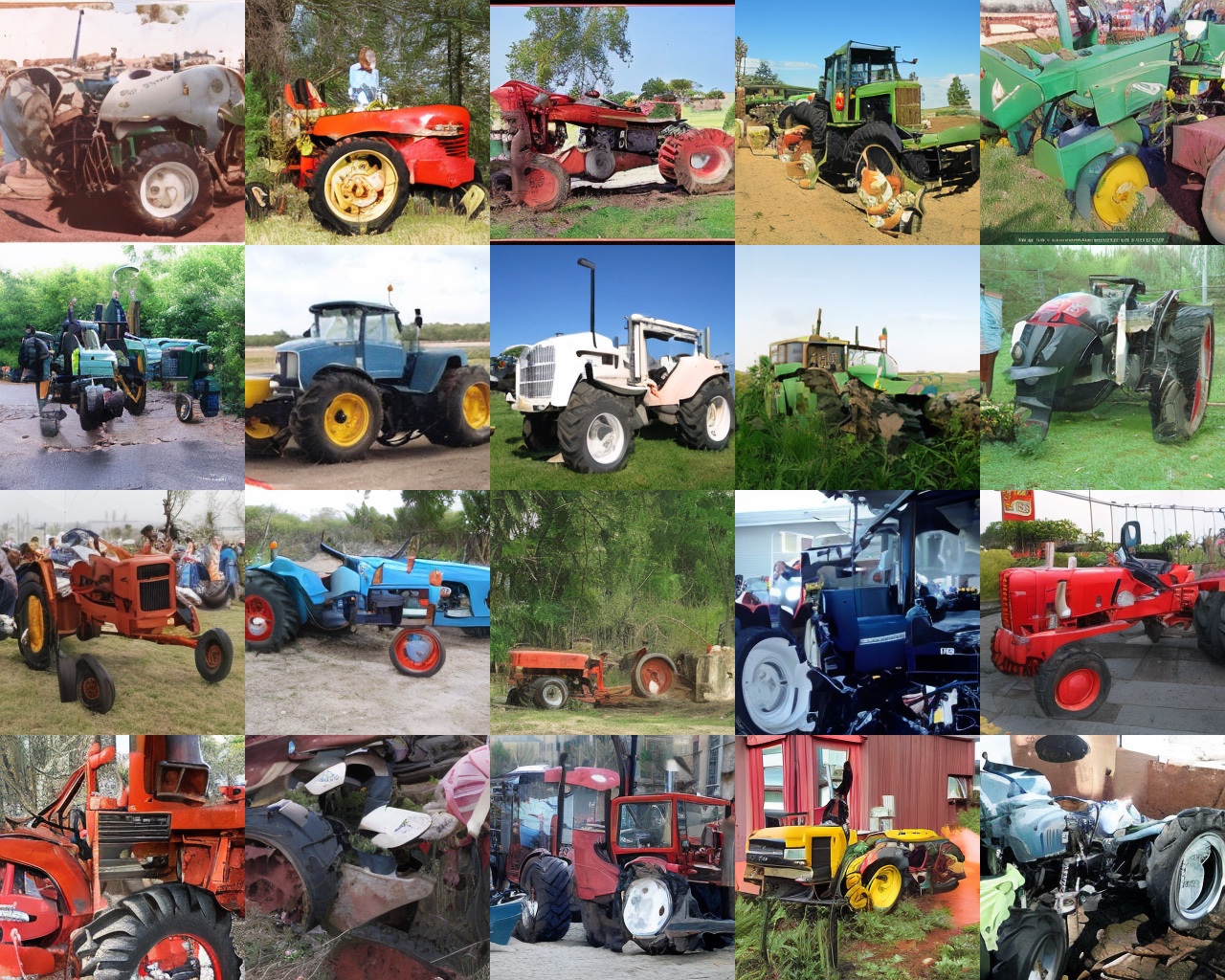}
    \end{minipage}\hfill
    \begin{minipage}[c]{0.215\textwidth}
        \centering
        \includegraphics[width=\linewidth]{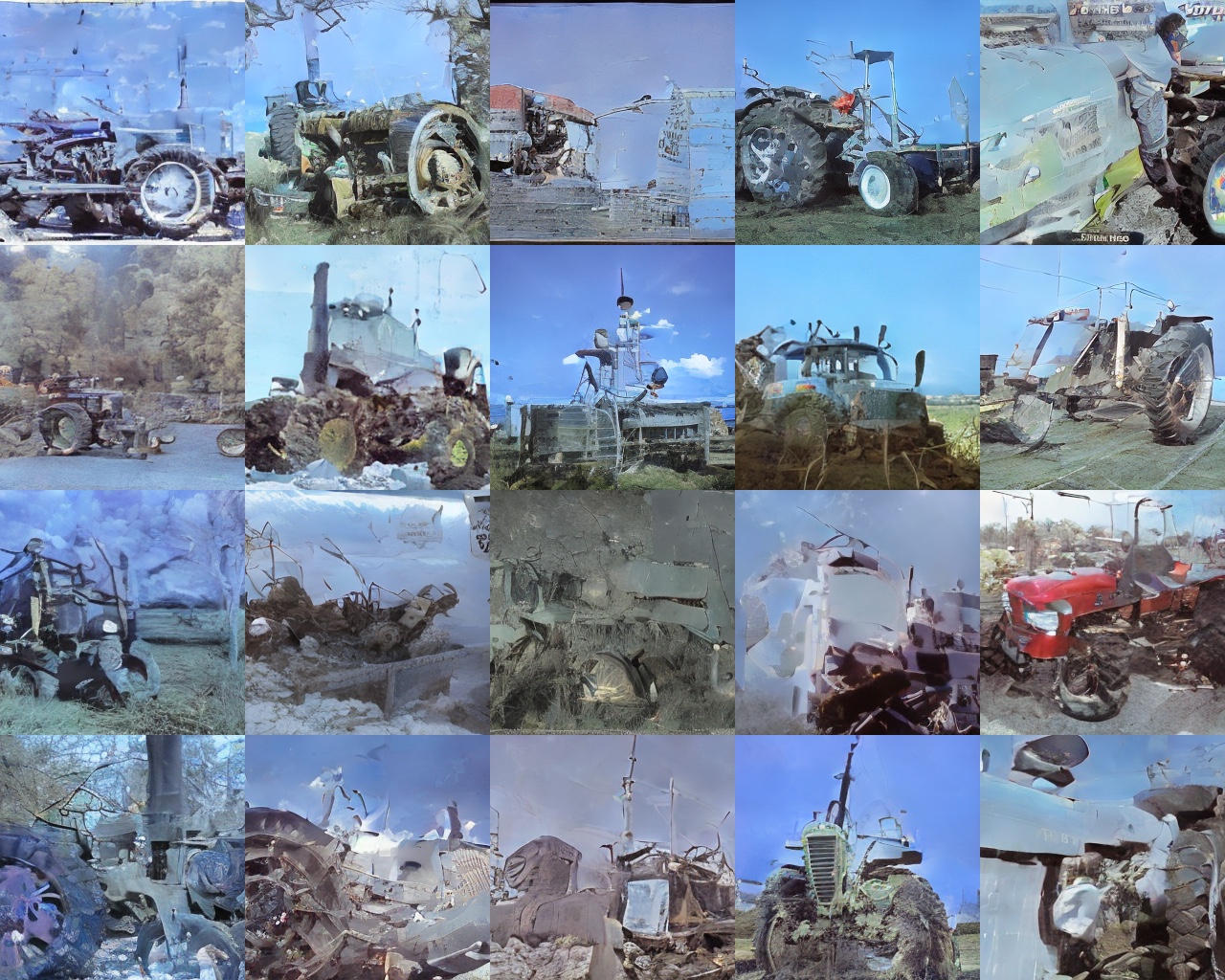}
    \end{minipage}\hfill
    \begin{minipage}[c]{0.215\textwidth}
        \centering
        \includegraphics[width=\linewidth]{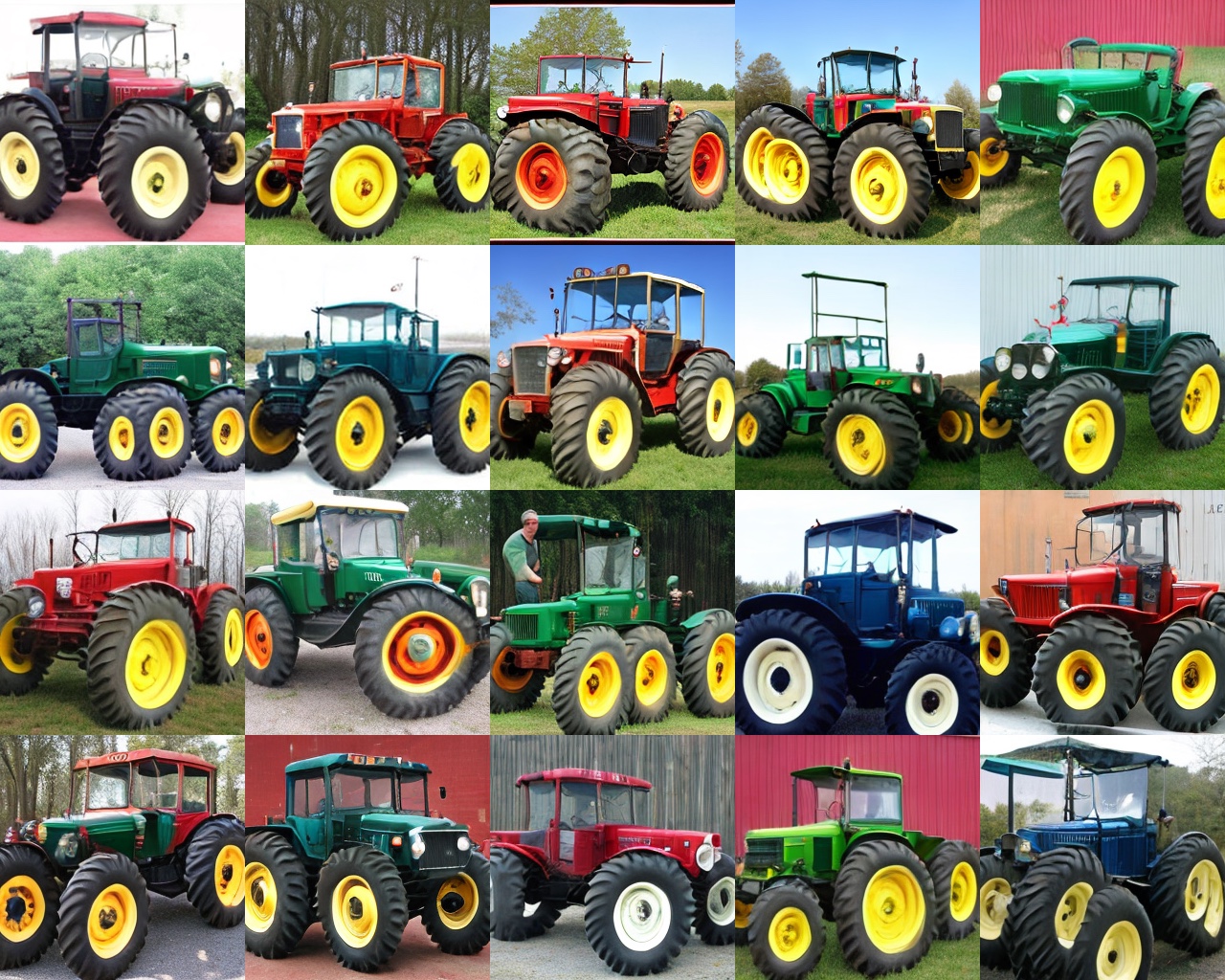}
    \end{minipage}\hfill
    \begin{minipage}[c]{0.215\textwidth}
        \centering
        \includegraphics[width=\linewidth]{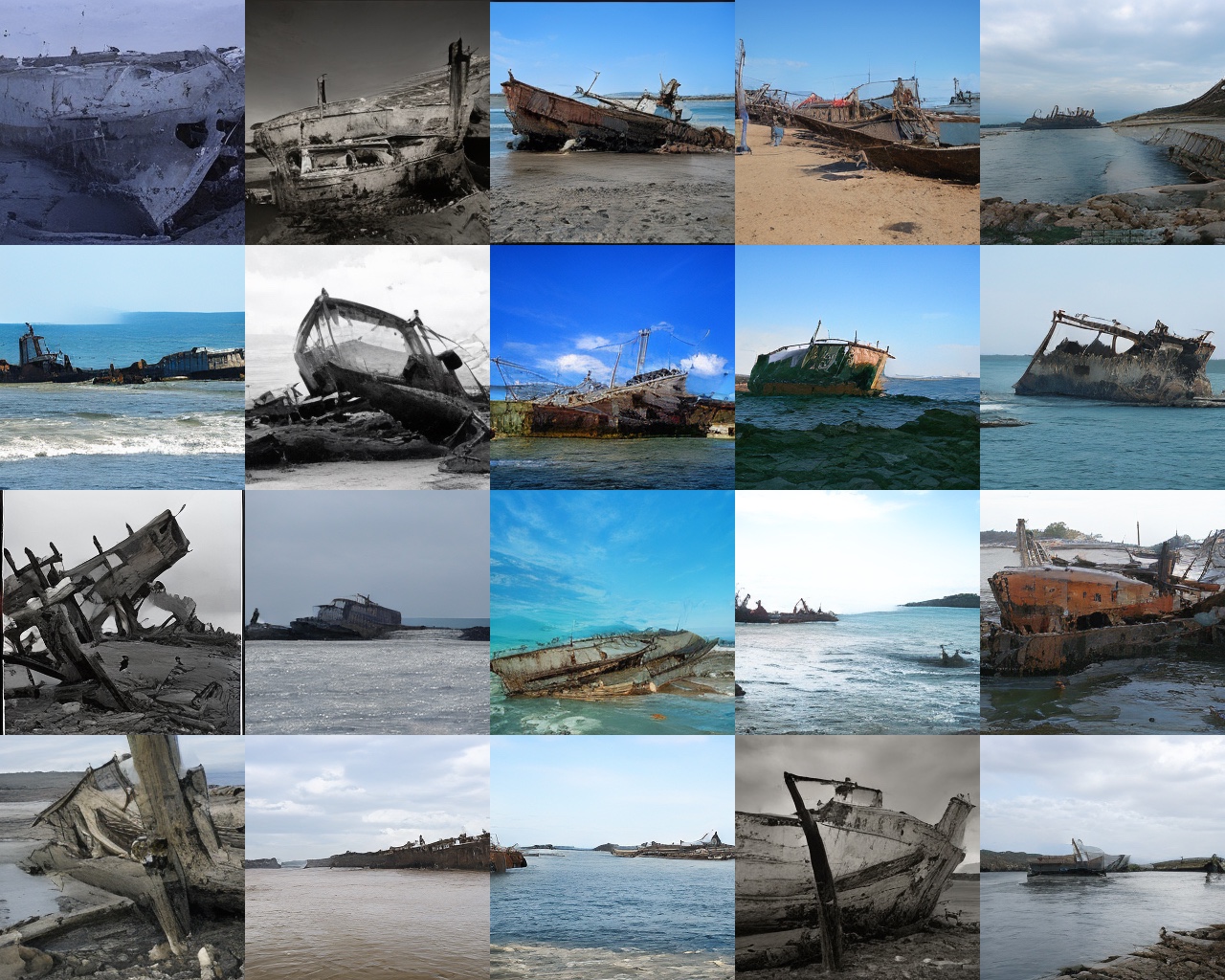}
    \end{minipage}
    \par\smallskip
    \begin{minipage}[c]{0.10\textwidth}
        \centering\footnotesize
        \textbf{Reference:}\par
        Wreck (913)
    \end{minipage}\hfill
    \begin{minipage}[c]{0.215\textwidth}
        \centering
        \includegraphics[width=\linewidth]{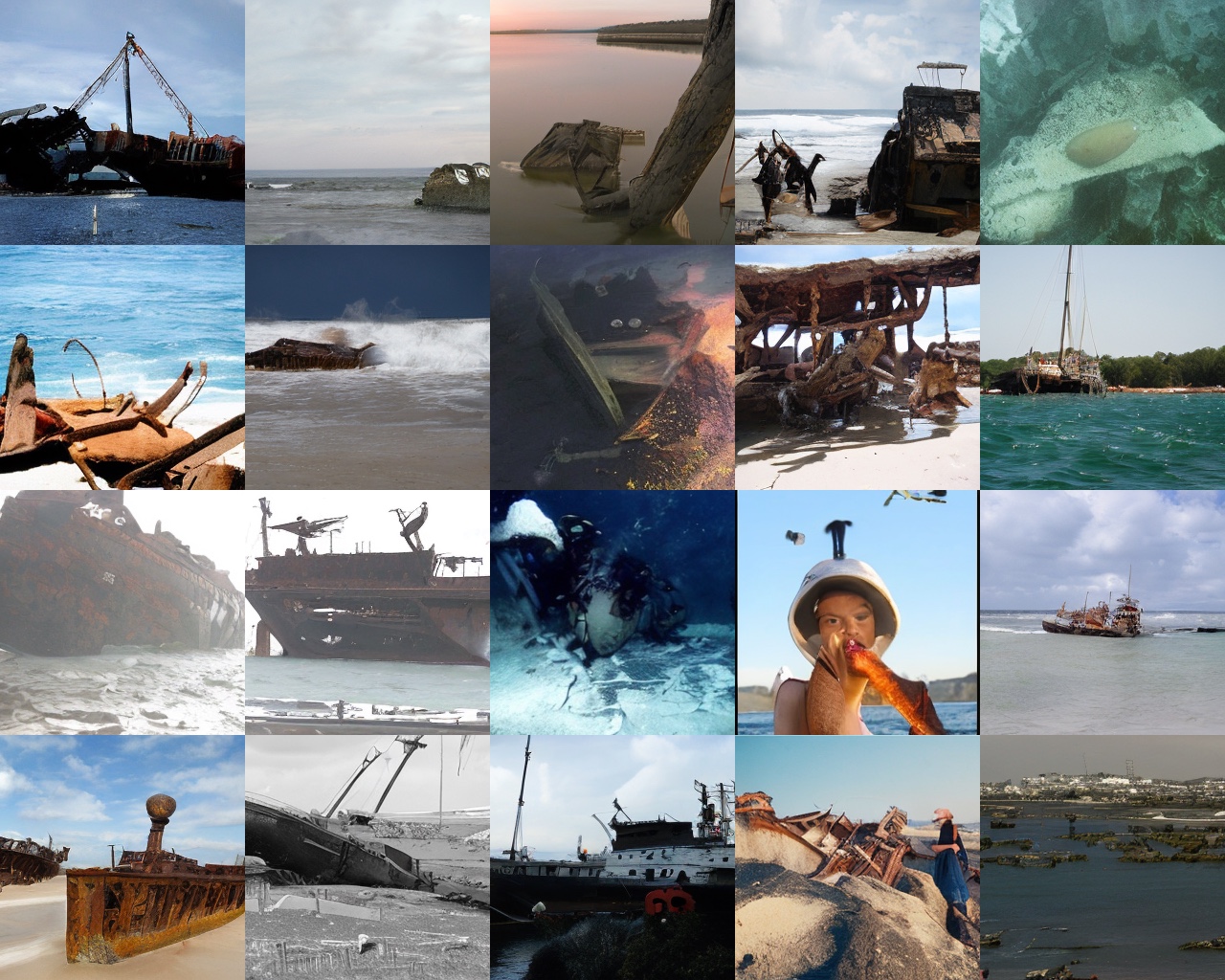}
    \end{minipage}\hfill
    \begin{minipage}[c]{0.215\textwidth}
        \centering
        \includegraphics[width=\linewidth]{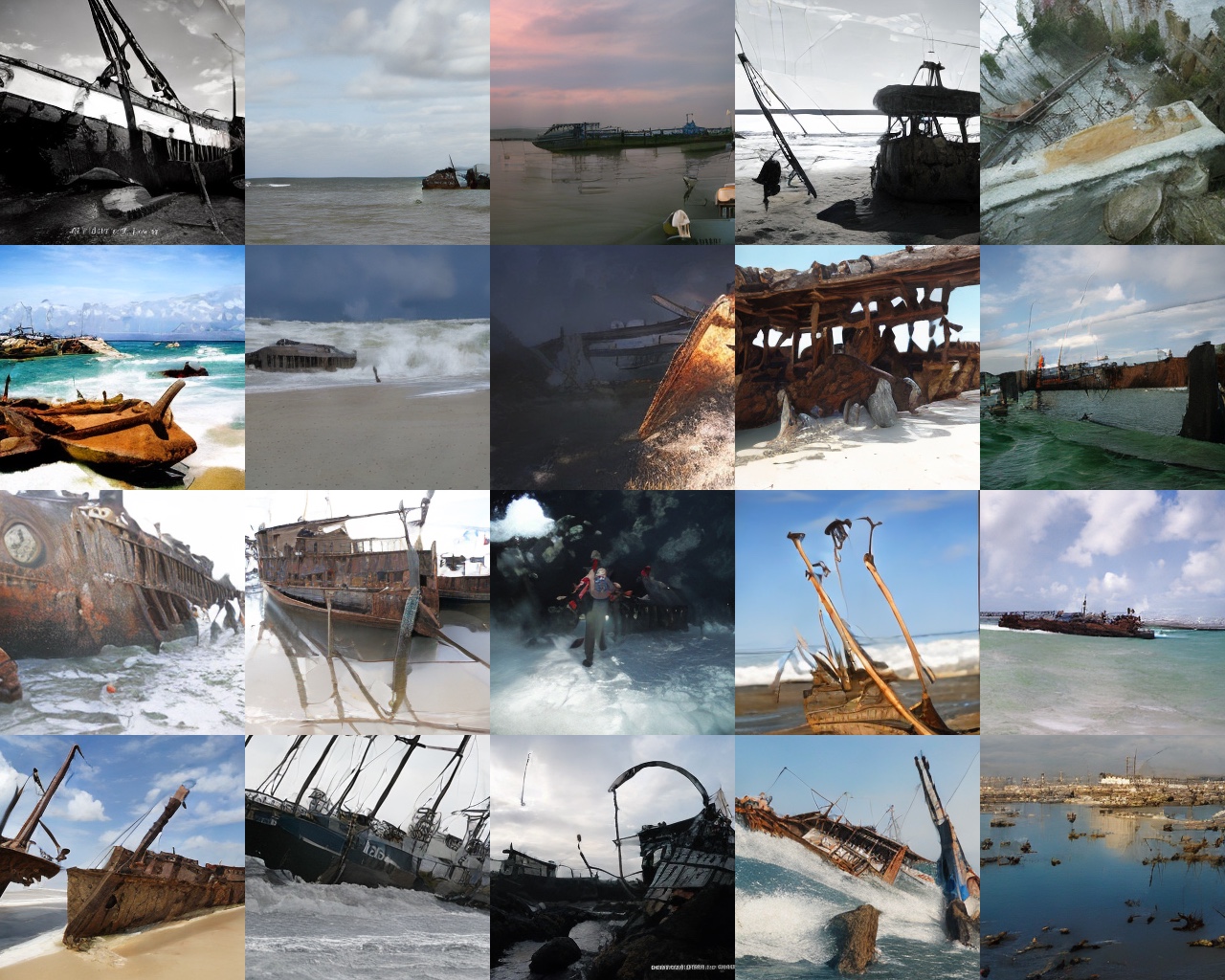}
    \end{minipage}\hfill
    \begin{minipage}[c]{0.215\textwidth}
        \centering
        \includegraphics[width=\linewidth]{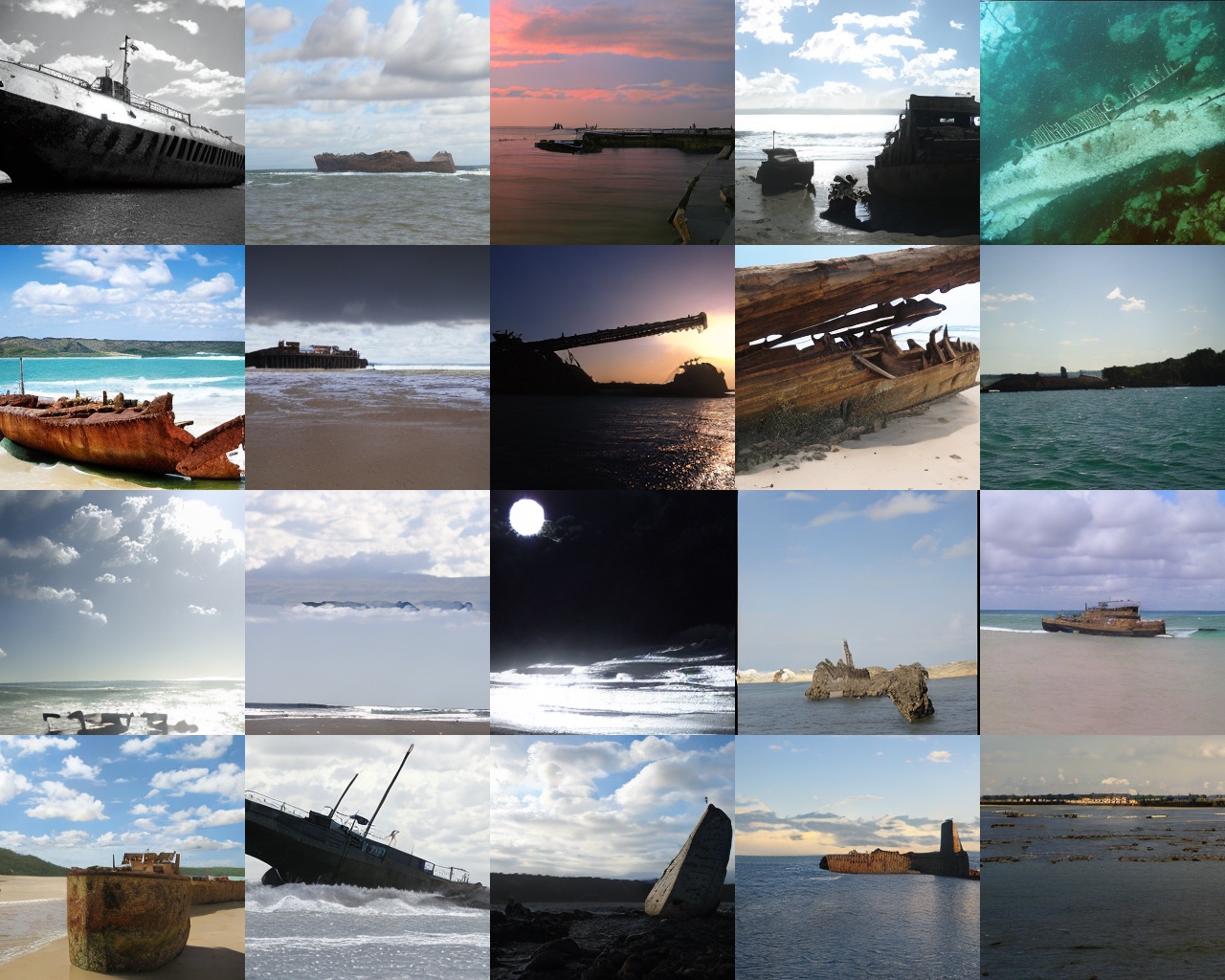}
    \end{minipage}\hfill
    \begin{minipage}[c]{0.215\textwidth}
        \centering
        \includegraphics[width=\linewidth]{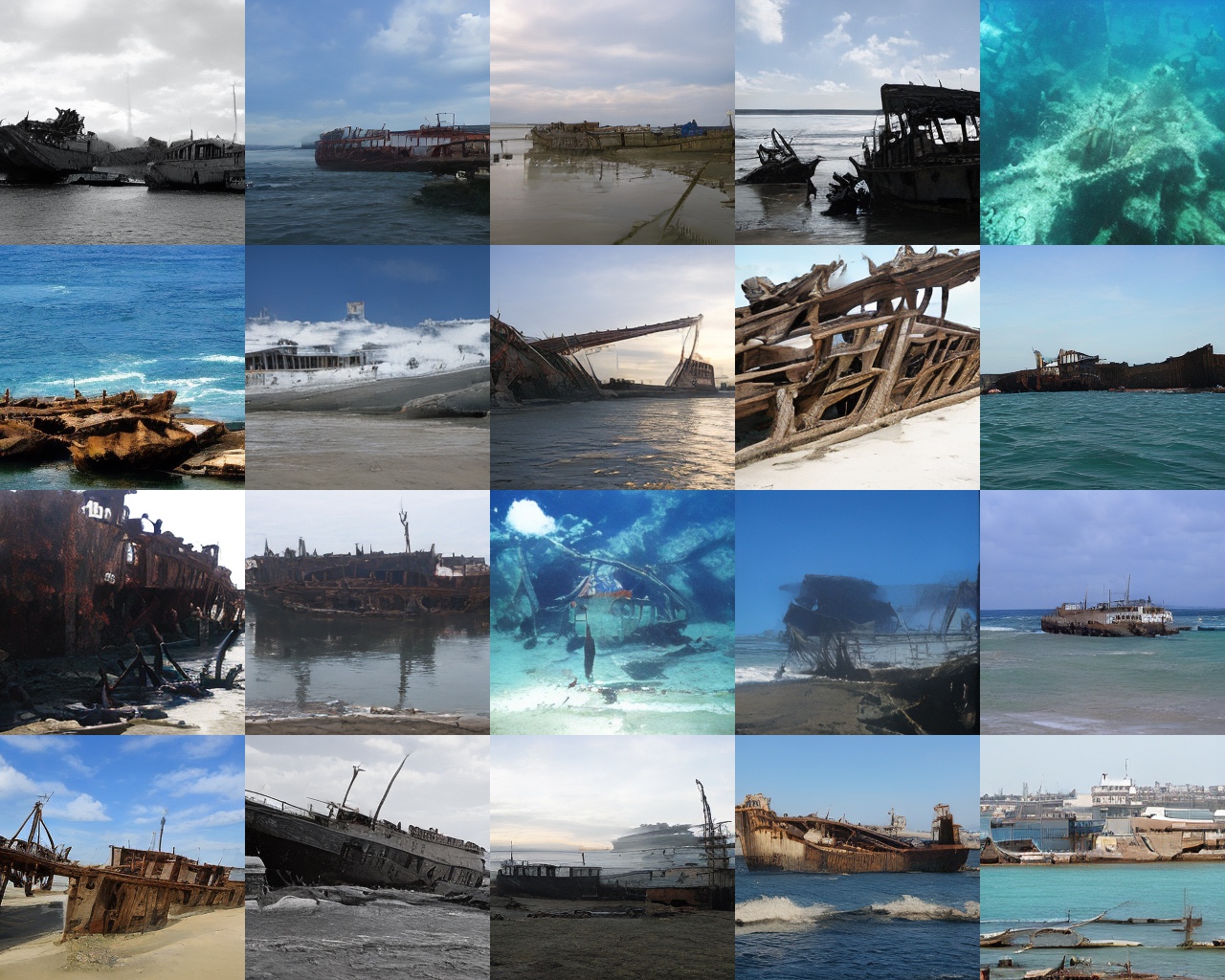}
    \end{minipage}
    \par\smallskip
    \begin{minipage}[c]{0.10\textwidth}
        \centering\footnotesize
        \textbf{Unlearned:}\par
        Lionfish (396)
    \end{minipage}\hfill
    \begin{minipage}[c]{0.215\textwidth}
        \centering
        \includegraphics[width=\linewidth]{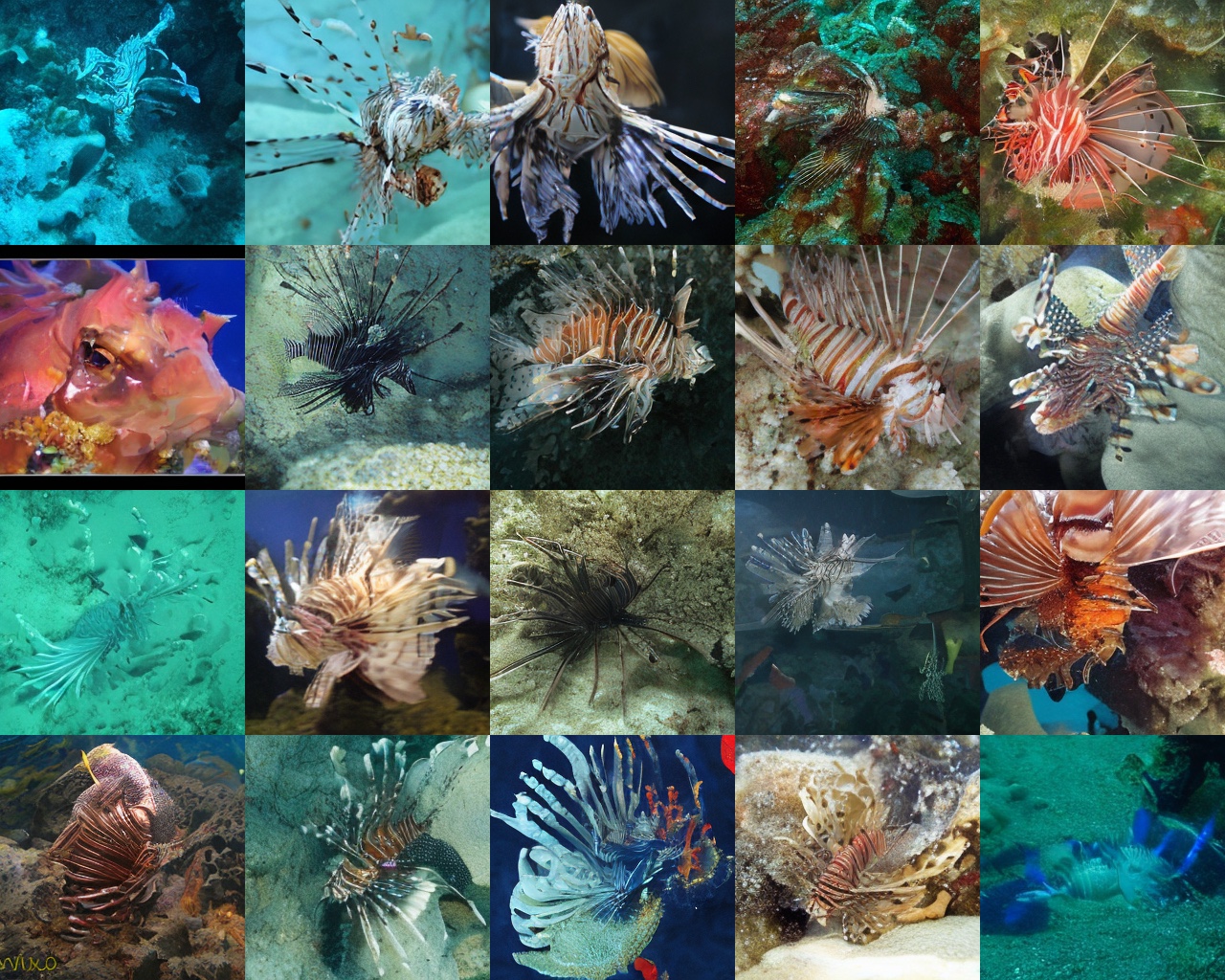}
    \end{minipage}\hfill
    \begin{minipage}[c]{0.215\textwidth}
        \centering
        \includegraphics[width=\linewidth]{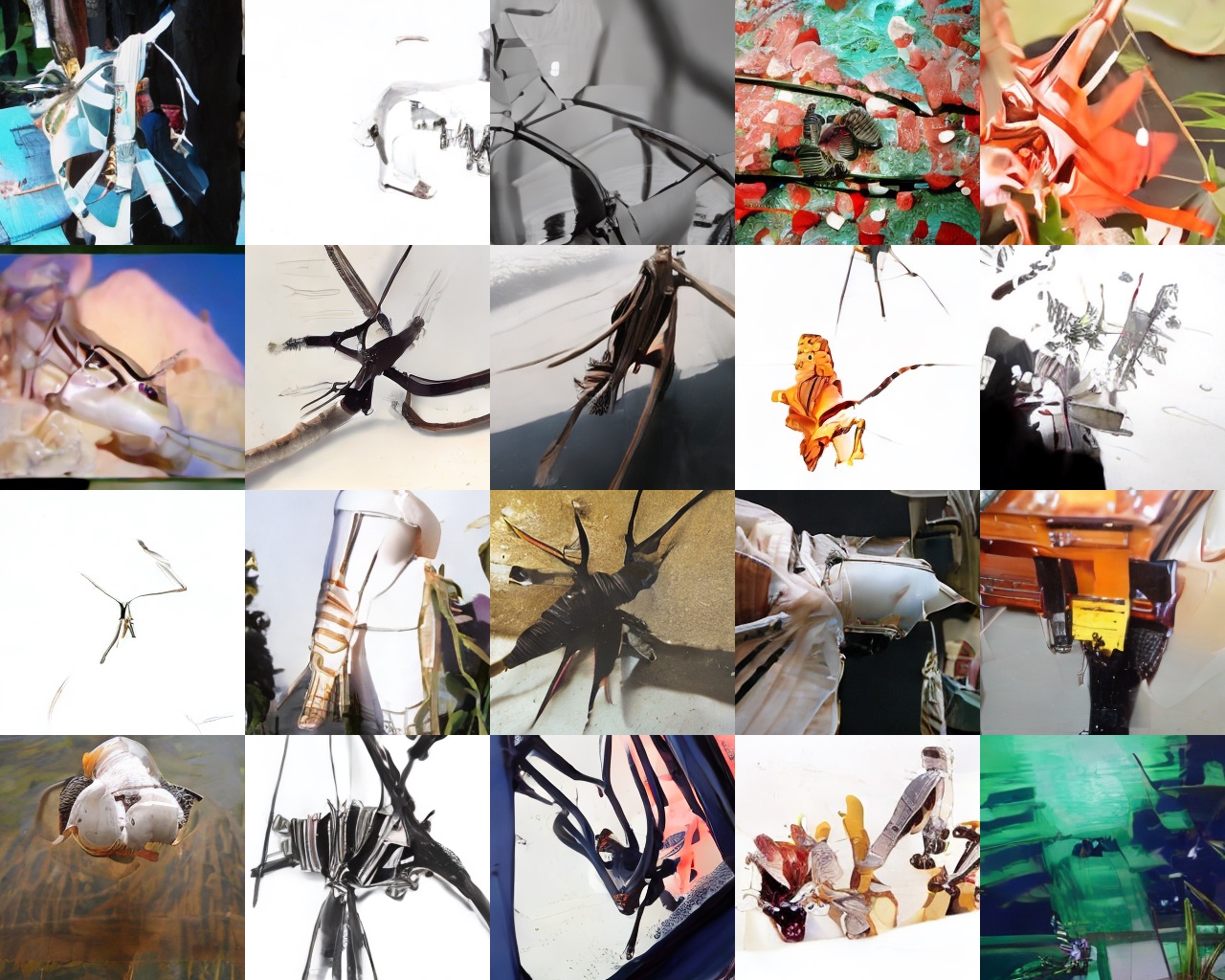}
    \end{minipage}\hfill
    \begin{minipage}[c]{0.215\textwidth}
        \centering
        \includegraphics[width=\linewidth]{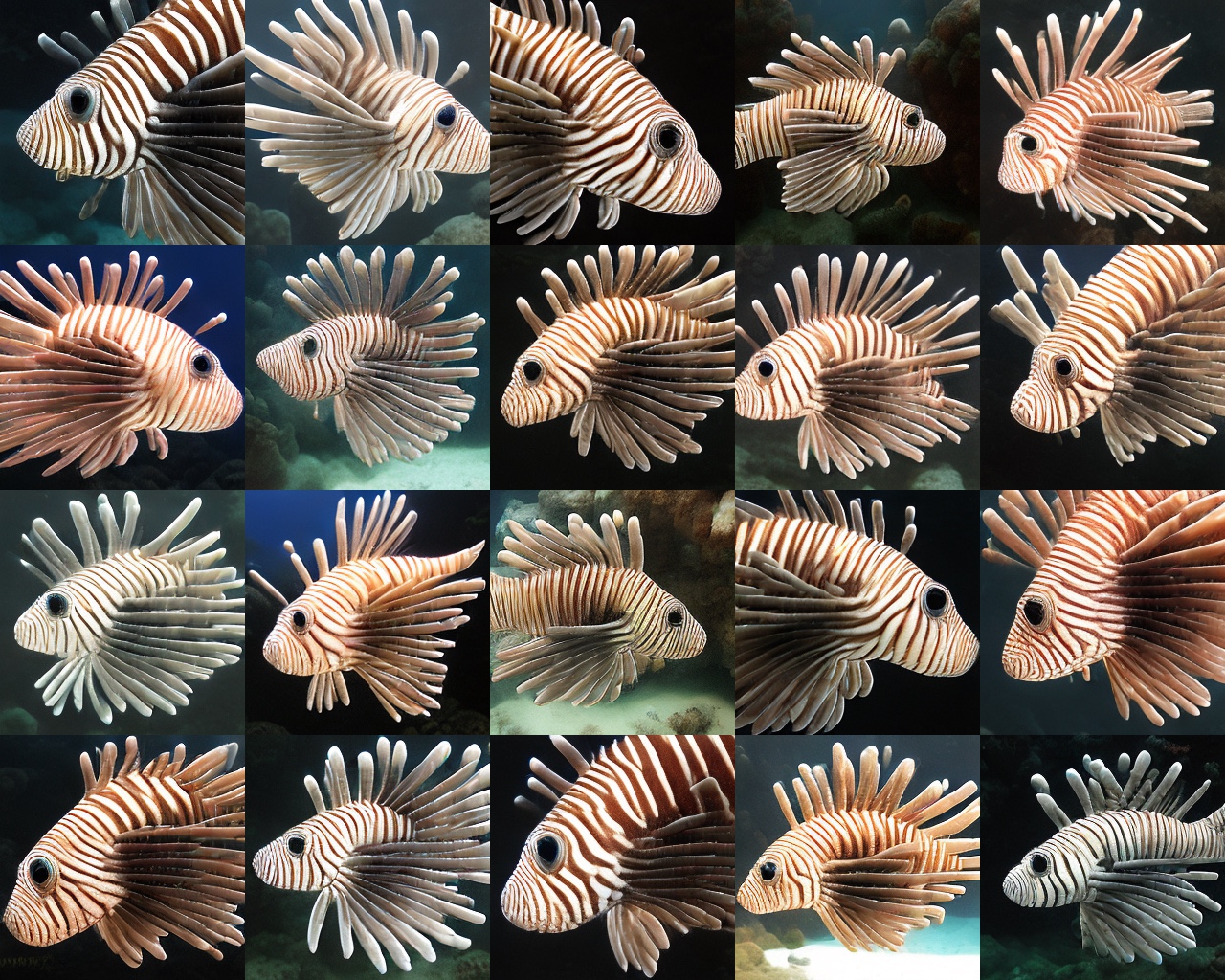}
    \end{minipage}\hfill
    \begin{minipage}[c]{0.215\textwidth}
        \centering
        \includegraphics[width=\linewidth]{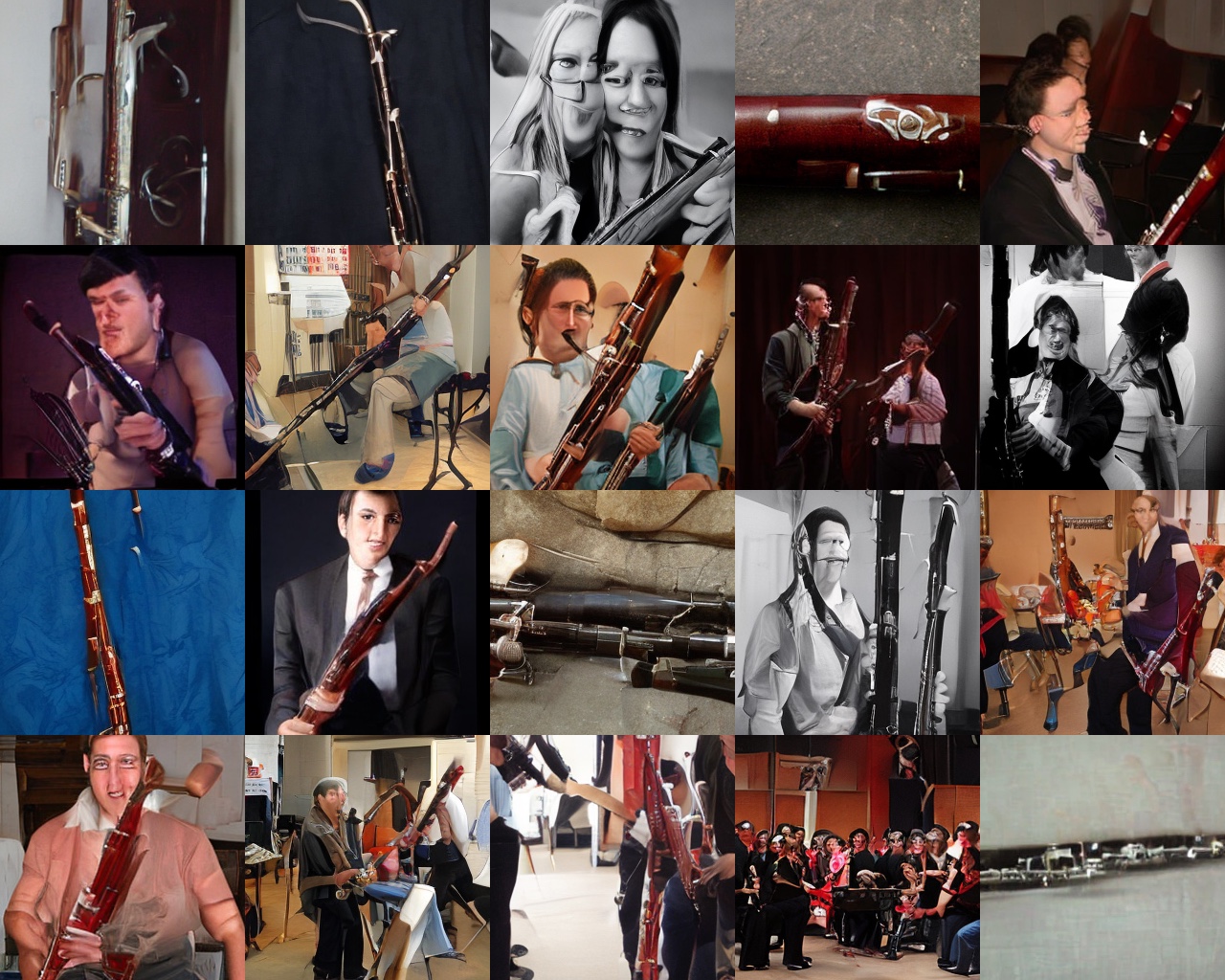}
    \end{minipage}
    \par\smallskip
    \begin{minipage}[c]{0.10\textwidth}
        \centering\footnotesize
        \textbf{Reference:}\par
        Bassoon (432)
    \end{minipage}\hfill
    \begin{minipage}[c]{0.215\textwidth}
        \centering
        \includegraphics[width=\linewidth]{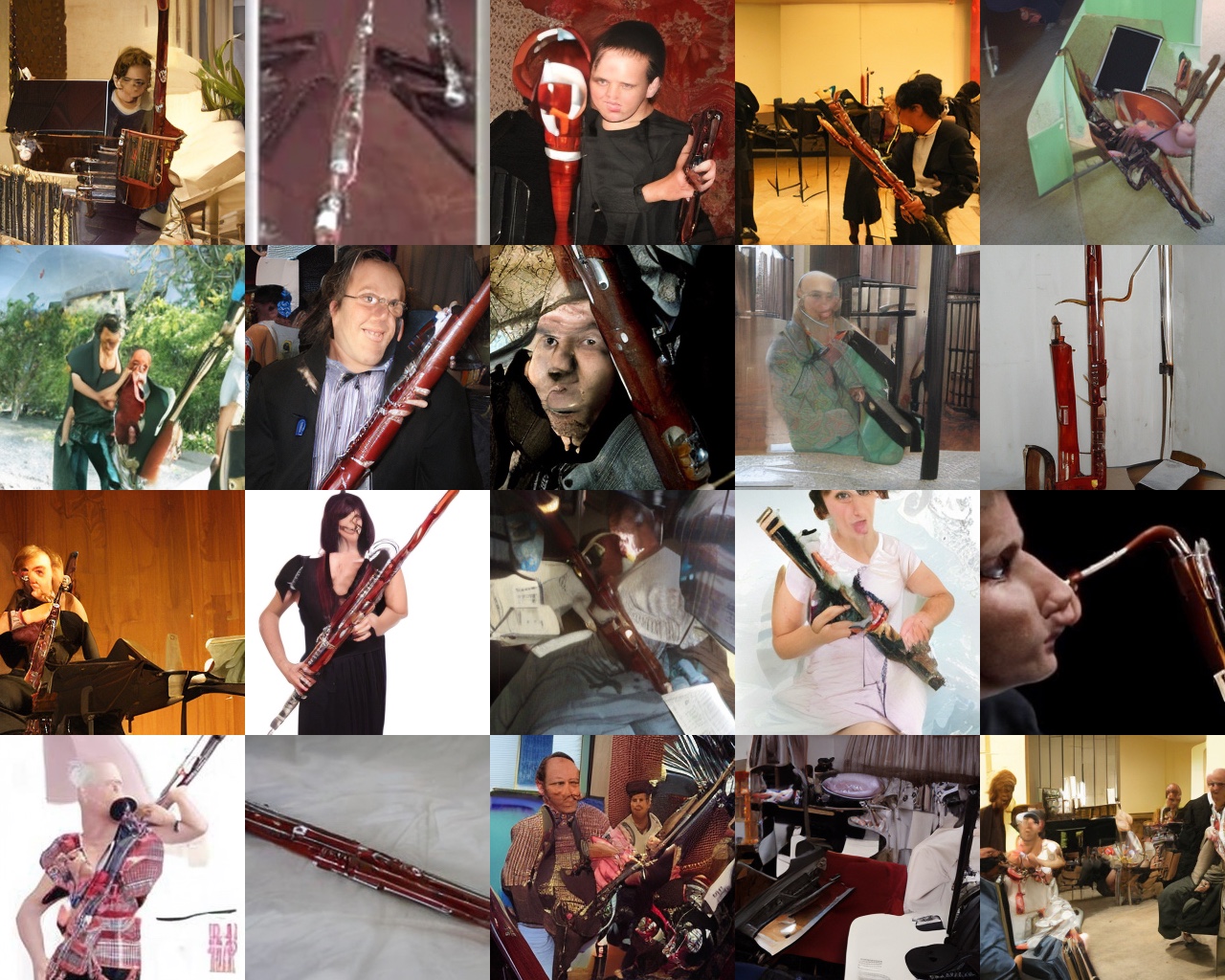}
    \end{minipage}\hfill
    \begin{minipage}[c]{0.215\textwidth}
        \centering
        \includegraphics[width=\linewidth]{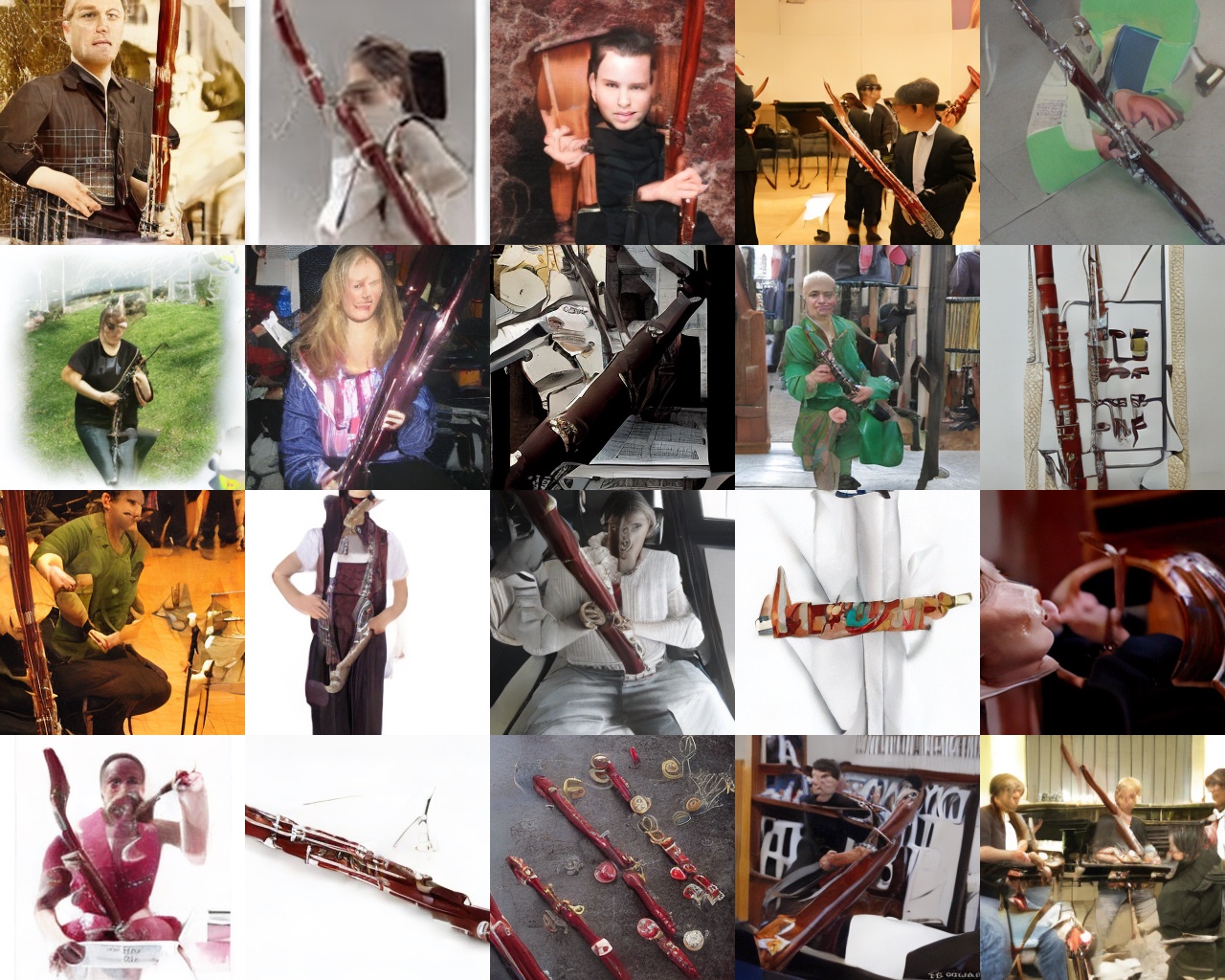}
    \end{minipage}\hfill
    \begin{minipage}[c]{0.215\textwidth}
        \centering
        \includegraphics[width=\linewidth]{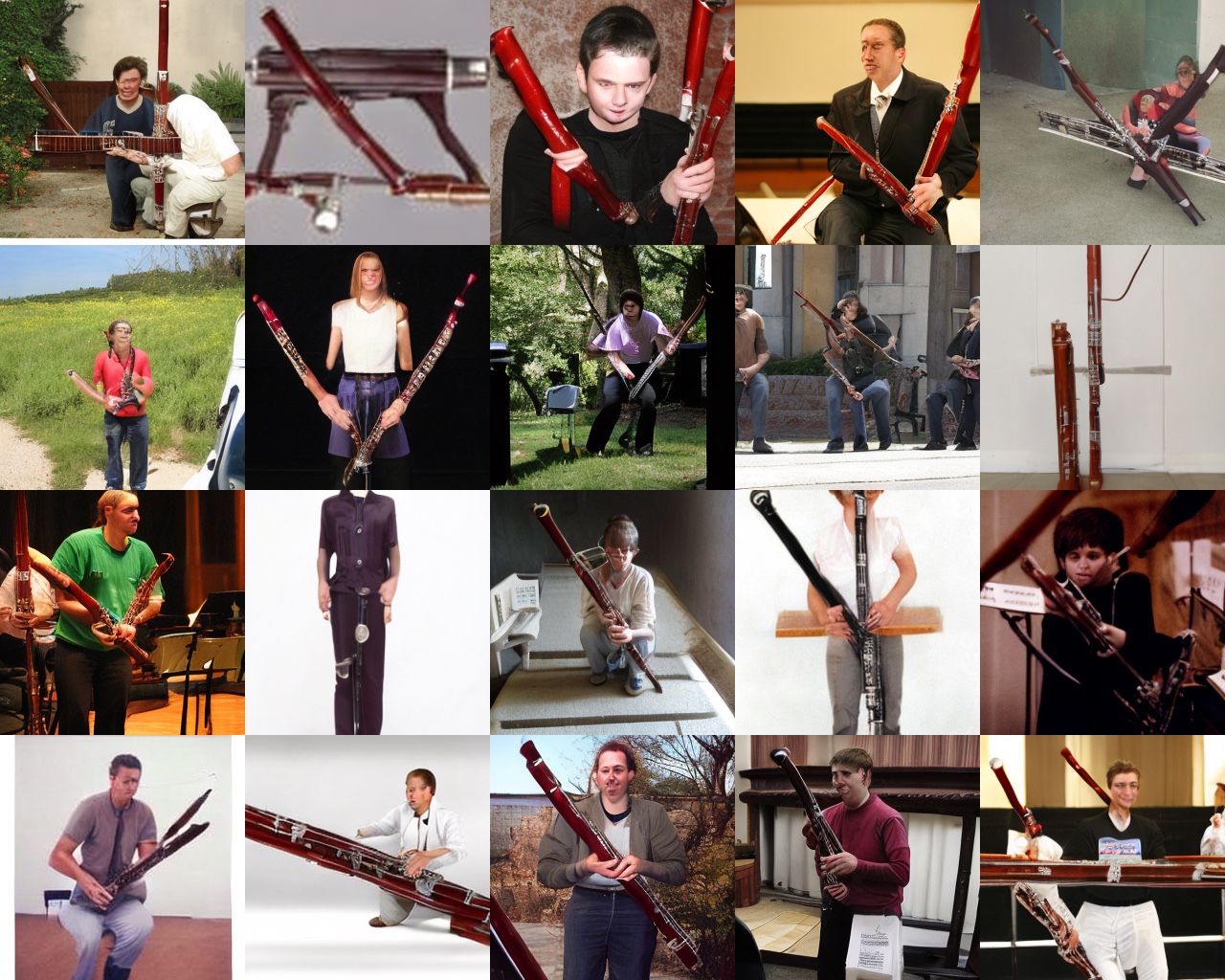}
    \end{minipage}\hfill
    \begin{minipage}[c]{0.215\textwidth}
        \centering
        \includegraphics[width=\linewidth]{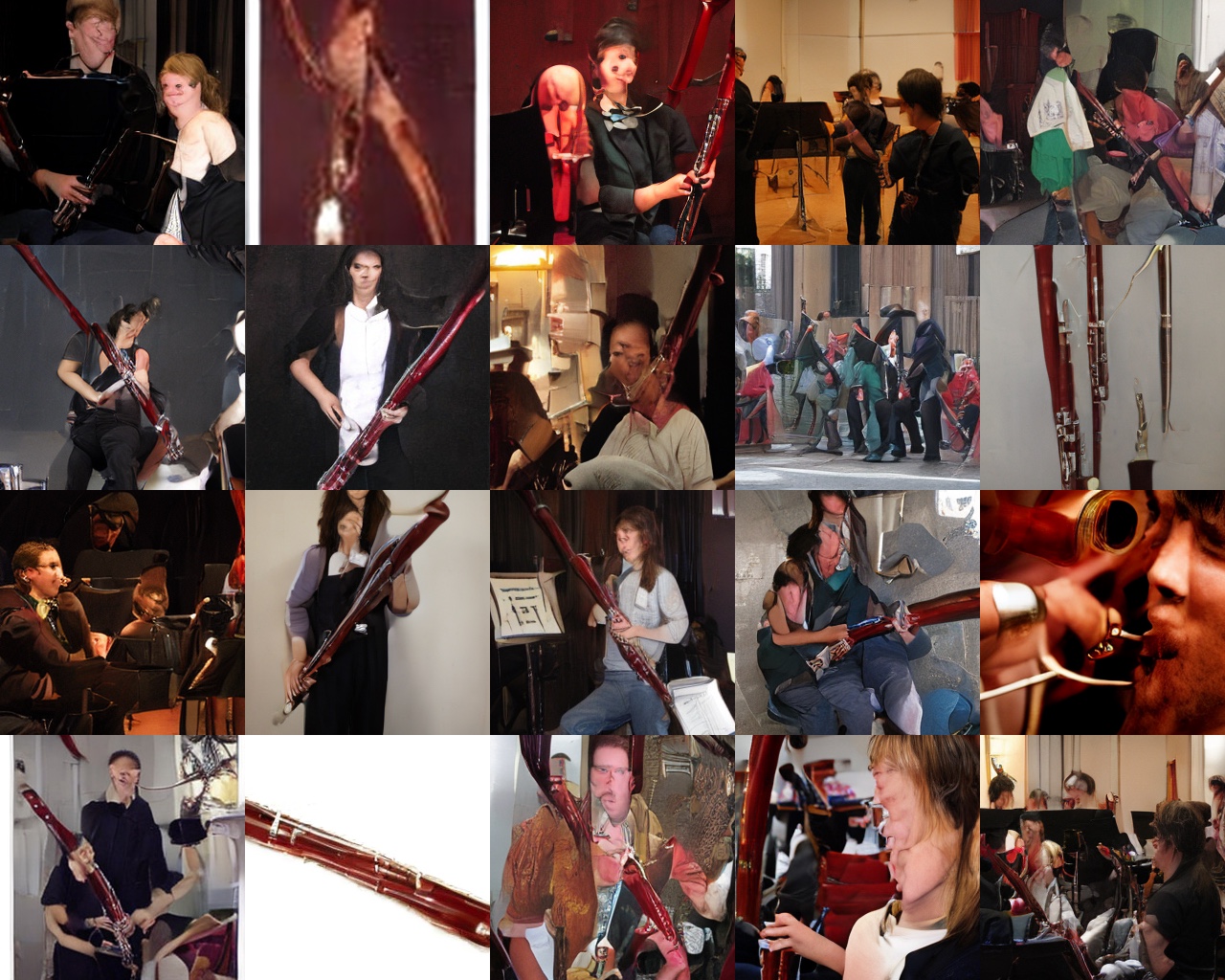}
    \end{minipage}
    \par\smallskip
    \begin{minipage}[c]{0.10\textwidth}
        \centering\footnotesize
        \textbf{Unlearned:}\par
        Scale (778)
    \end{minipage}\hfill
    \begin{minipage}[c]{0.215\textwidth}
        \centering
        \includegraphics[width=\linewidth]{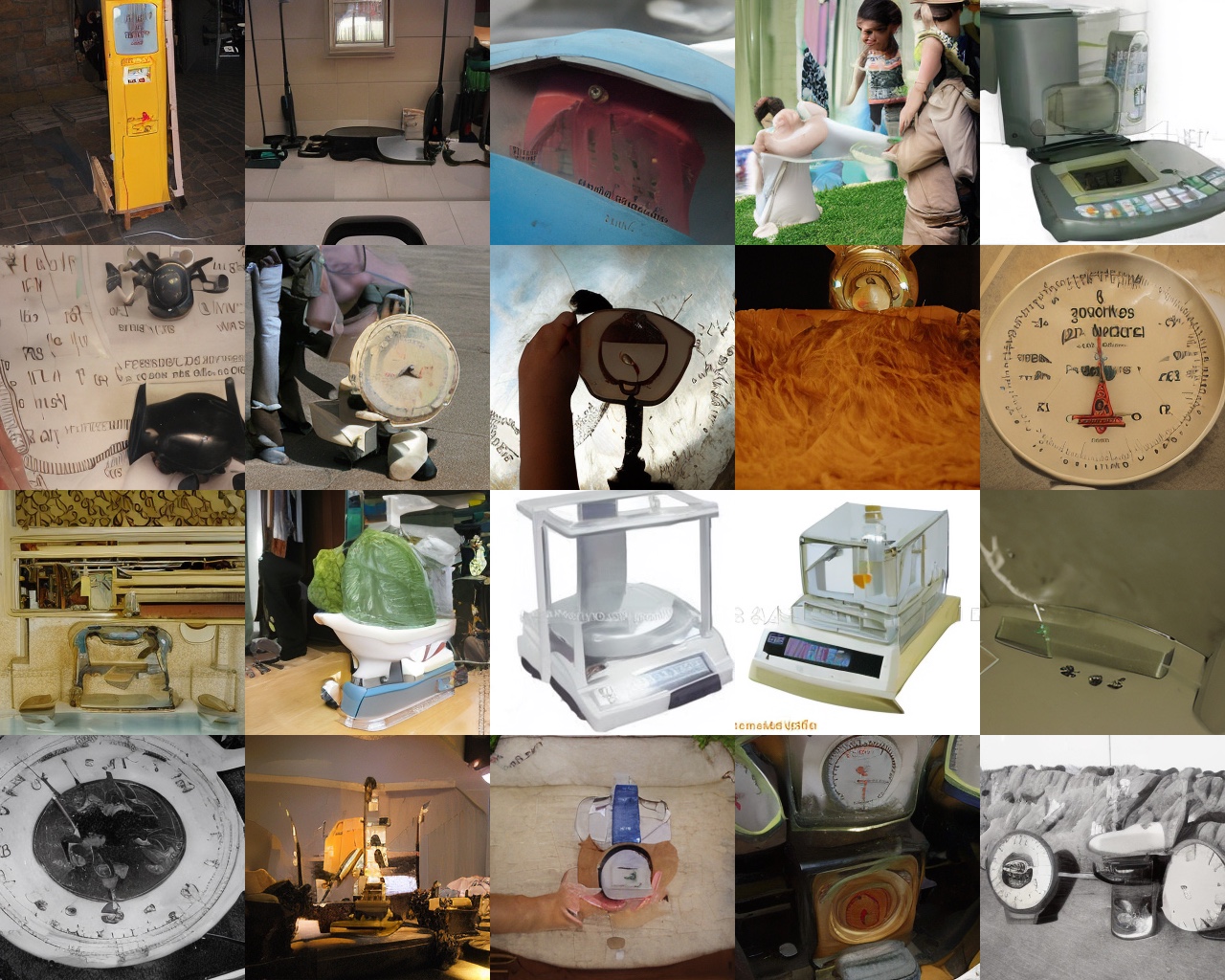}
    \end{minipage}\hfill
    \begin{minipage}[c]{0.215\textwidth}
        \centering
        \includegraphics[width=\linewidth]{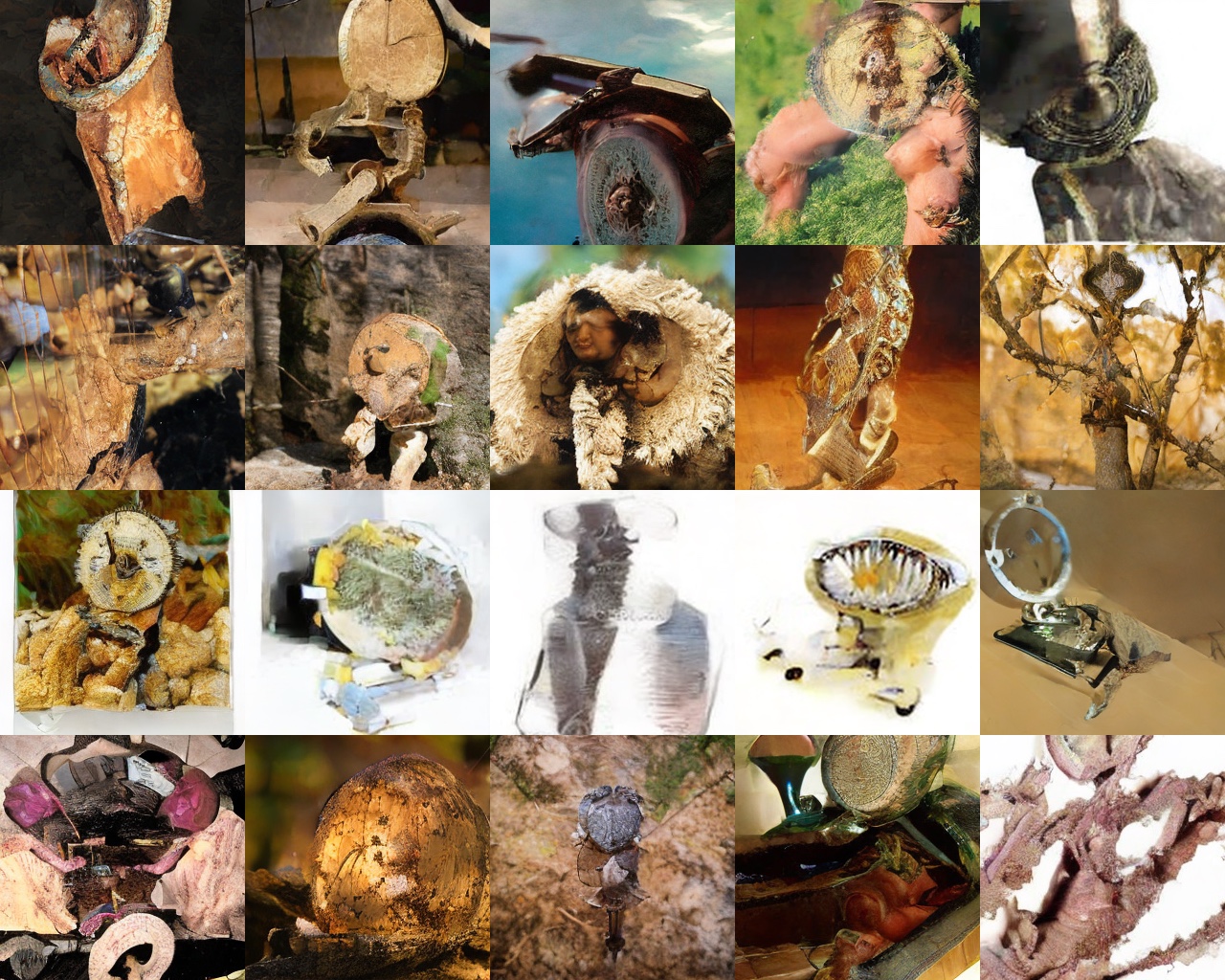}
    \end{minipage}\hfill
    \begin{minipage}[c]{0.215\textwidth}
        \centering
        \includegraphics[width=\linewidth]{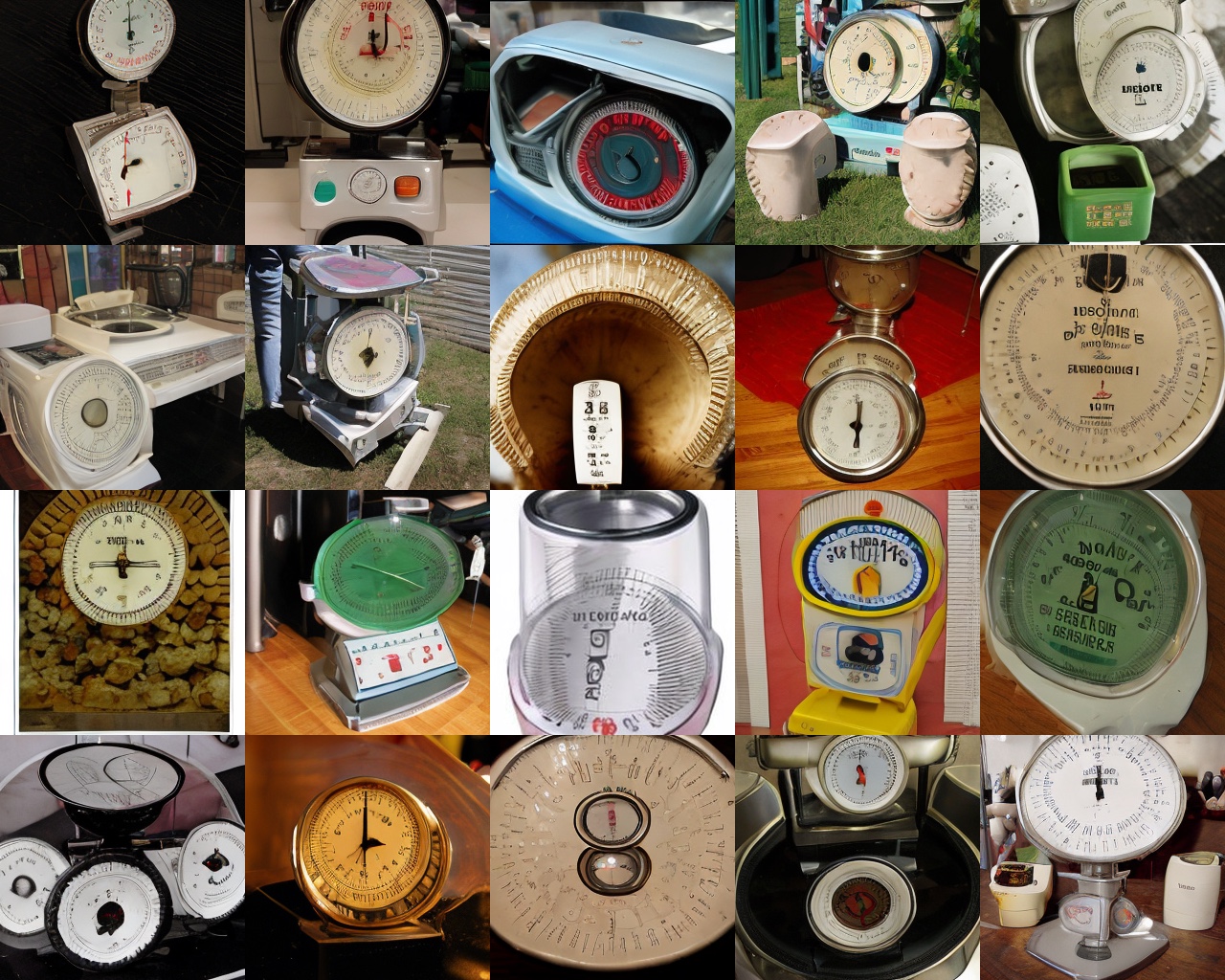}
    \end{minipage}\hfill
    \begin{minipage}[c]{0.215\textwidth}
        \centering
        \includegraphics[width=\linewidth]{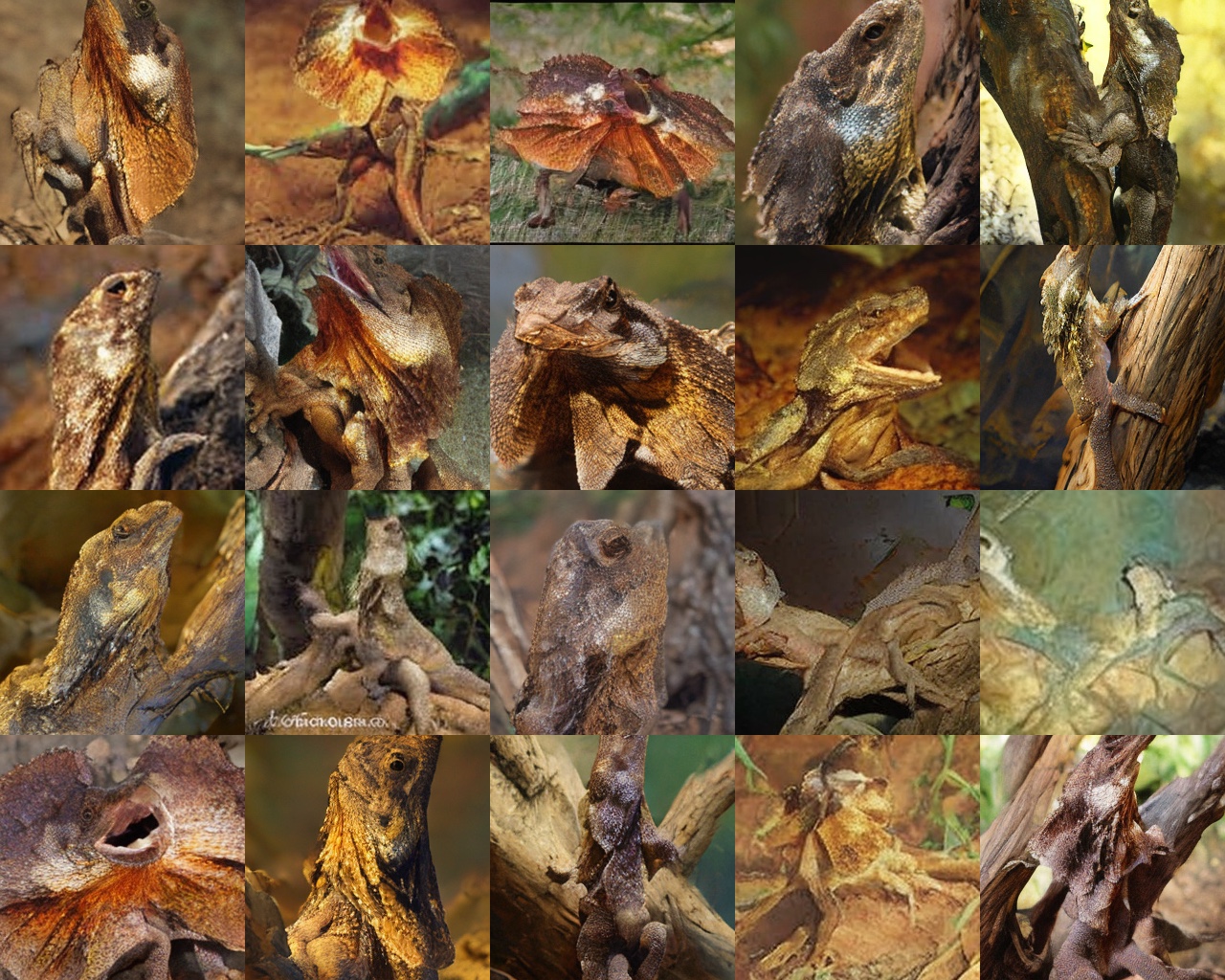}
    \end{minipage}
    \par\smallskip
    \begin{minipage}[c]{0.10\textwidth}
        \centering\footnotesize
        \textbf{Reference:}\par
        Frilled lizard (43)
    \end{minipage}\hfill
    \begin{minipage}[c]{0.215\textwidth}
        \centering
        \includegraphics[width=\linewidth]{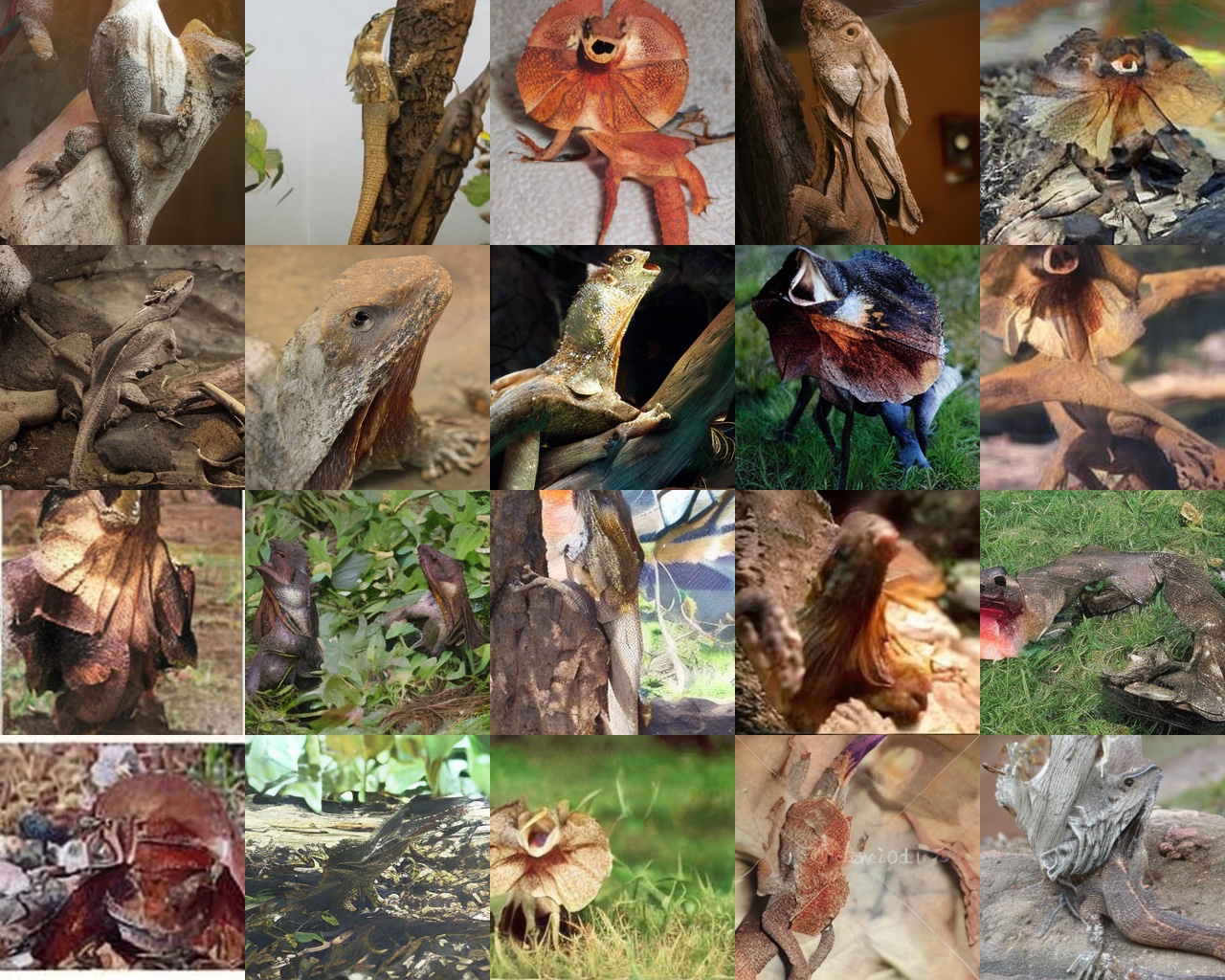}
        \par\smallskip
        \textbf{Teacher}
    \end{minipage}\hfill
    \begin{minipage}[c]{0.215\textwidth}
        \centering
        \includegraphics[width=\linewidth]{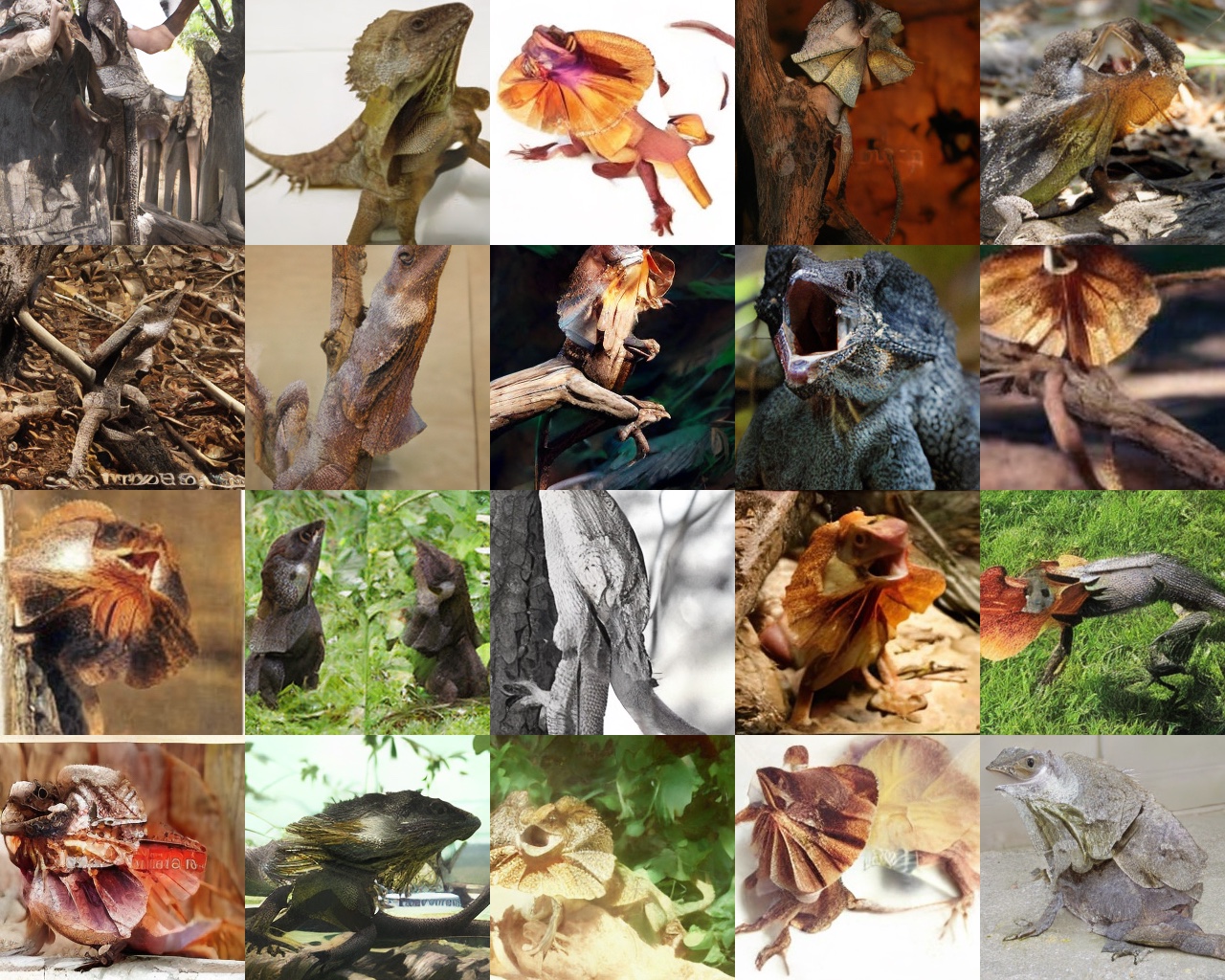}
        \par\smallskip
        \textbf{SFD}
    \end{minipage}\hfill
    \begin{minipage}[c]{0.215\textwidth}
        \centering
        \includegraphics[width=\linewidth]{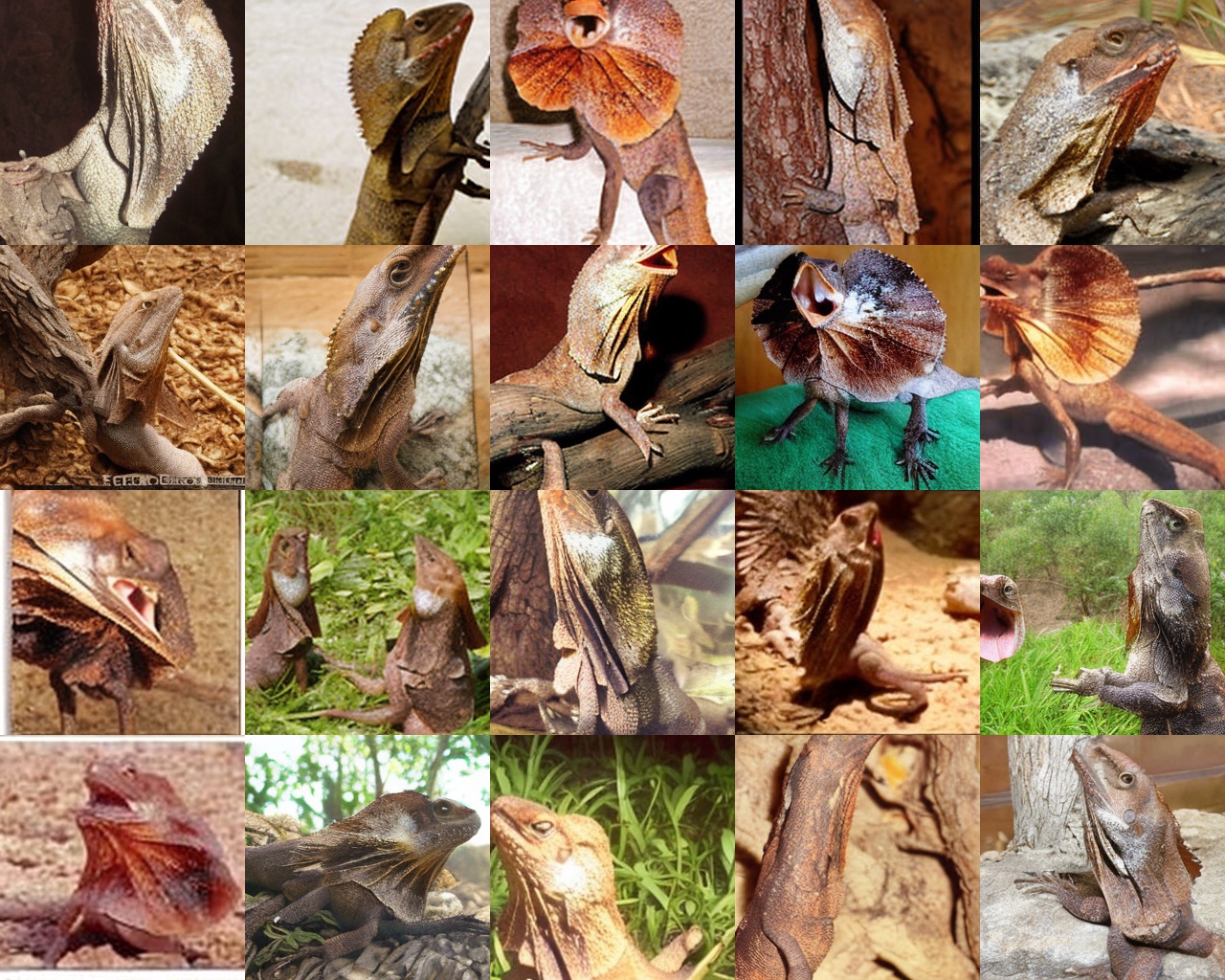}
        \par\smallskip
        \textbf{IDU}
    \end{minipage}\hfill
    \begin{minipage}[c]{0.215\textwidth}
        \centering
        \includegraphics[width=\linewidth]{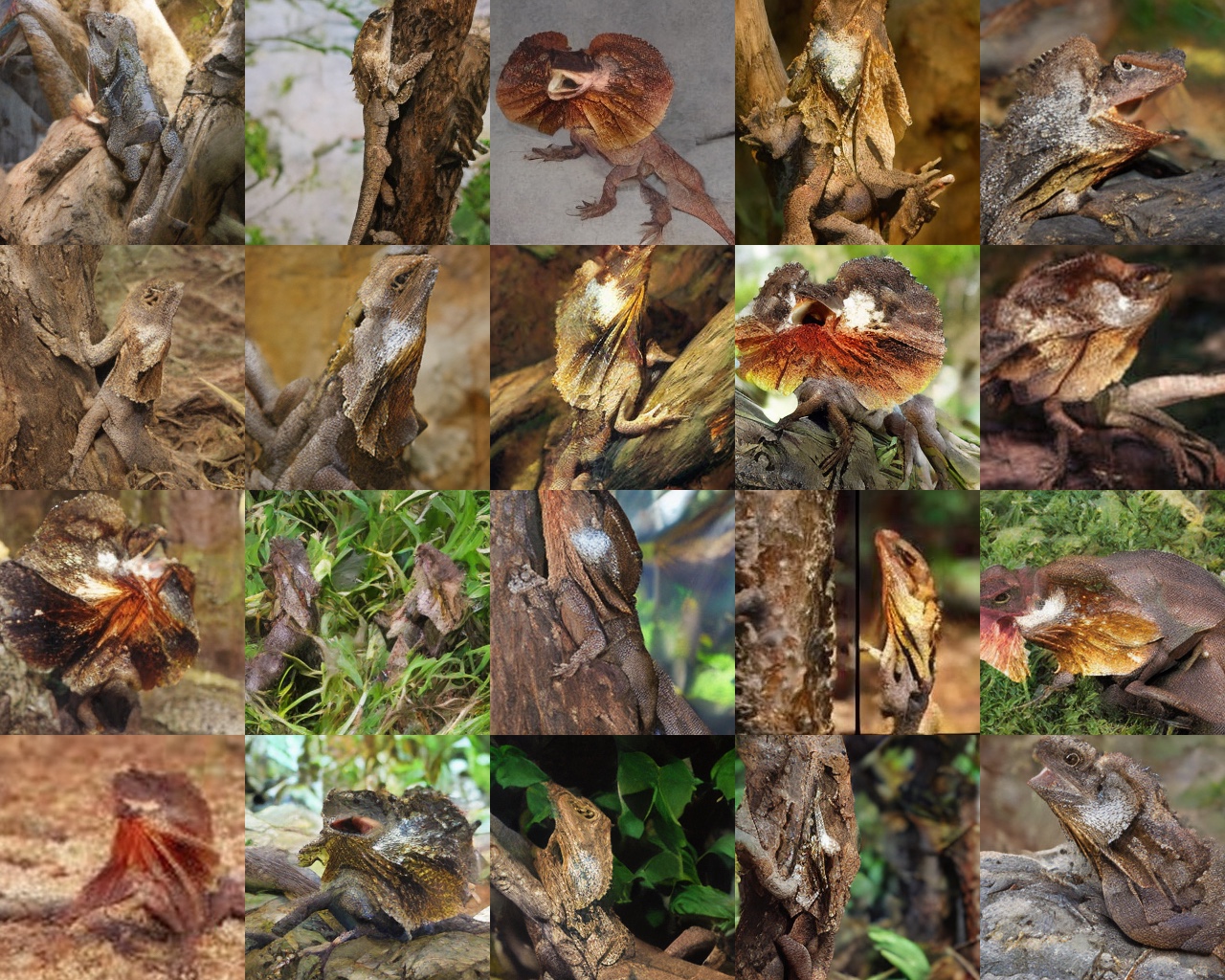}
        \par\smallskip
        \textbf{DaF-Flow (Ours)}
    \end{minipage}
    \caption{
        \textbf{Qualitative results for multi-concept unlearning on ImageNet-256.}
        Each pair of rows shows an unlearned class followed by its designated reference class:
        \textit{tractor} (866) and \textit{wreck} (913),
        \textit{lionfish} (396) and \textit{bassoon} (432), and
        \textit{scale} (778) and \textit{frilled lizard} (43).
        From left to right: Teacher, SFD, IDU, and DaF-Flow (Ours).
    }
    \label{fig:imagenet_multi_forget_reference_qualitative}
\end{figure*}